\documentclass{article}
\usepackage{main,times}

\renewcommand{\headrulewidth}{0pt}

\usepackage{amsmath,amsfonts,bm}

\def\eqref#1{equation~\ref{#1}}

\def\1{\bm{1}}

\DeclareMathAlphabet{\mathsfit}{\encodingdefault}{\sfdefault}{m}{sl}
\SetMathAlphabet{\mathsfit}{bold}{\encodingdefault}{\sfdefault}{bx}{n}

\newcommand{\E}{\mathbb{E}}

\newcommand{\R}{\mathbb{R}}

\newcommand{\KL}{D_{\mathrm{KL}}}

\newcommand{\Cov}{\mathrm{Cov}}

\usepackage{url}
\usepackage{amsmath,amssymb,amsthm,mathtools}
\usepackage{bm}
\usepackage{booktabs}
\usepackage{graphicx}
\usepackage{float}
\usepackage{algorithm}
\usepackage{algpseudocode}
\makeatletter
\def\theHALG@line{\thealgorithm.\arabic{ALG@line}}
\makeatother
\usepackage{wrapfig}
\usepackage{float}
\usepackage{tabularx}
\usepackage{microtype}
\usepackage{enumitem}
\usepackage{extarrows}
\usepackage{aliascnt}
\usepackage[table]{xcolor}
\usepackage{booktabs}
\usepackage{array}
\usepackage{longtable}
\usepackage{multirow}
\usepackage{xcolor}
\usepackage{amssymb}
\usepackage{graphicx}
\usepackage{pifont}
\usepackage{adjustbox}
\usepackage{tikz}
\usetikzlibrary{arrows.meta,positioning,calc}
\usepackage{xr-hyper}

\definecolor{MyRose}{HTML}{B95F6B}
\definecolor{MyBlue}{HTML}{6F91C4}
\definecolor{MyGray}{HTML}{4F5865}
\definecolor{deepblue}{RGB}{33,95,154}

\usepackage{hyperref}
\hypersetup{hidelinks}
\hypersetup{
    colorlinks=true,
    citecolor=deepblue,
    linkcolor=deepblue,
    urlcolor=black
}
\usepackage[nameinlink,capitalize,noabbrev]{cleveref}

\newcommand{\Bcheck}{\textcolor{MyBlue}{\checkmark}}
\newcommand{\Rcheck}{\textcolor{MyRose}{\checkmark}}
\newcommand{\BcheckSub}[1]{%
  \textcolor{MyBlue}{$\checkmark_{\mathrm{#1}}$}}
\newcommand{\BcheckSup}[1]{%
  \textcolor{MyBlue}{$\checkmark^{\mathrm{#1}}$}}
\newcommand{\Xmark}{\textcolor{MyGray}{\text{\sffamily\bfseries \ding{55}}}}
\newcommand{\NA}{--}

\newcommand{\WorkCell}[1]{%
  \citeauthor{#1}~(\citeyear{#1})%
}

\newcommand{\gsep}{%
  \hspace{2.5pt}\vrule width 0.35pt\hspace{2.5pt}}

\newtheorem{theorem}{Theorem}[section]
\newaliascnt{lemma}{theorem}
\newtheorem{lemma}[lemma]{Lemma}
\aliascntresetthe{lemma}
\newaliascnt{proposition}{theorem}
\newtheorem{proposition}[proposition]{Proposition}
\aliascntresetthe{proposition}
\newaliascnt{corollary}{theorem}
\newtheorem{corollary}[corollary]{Corollary}
\aliascntresetthe{corollary}
\theoremstyle{definition}
\newaliascnt{definition}{theorem}
\newtheorem{definition}[definition]{Definition}
\aliascntresetthe{definition}
\newaliascnt{assumption}{theorem}
\newtheorem{assumption}[assumption]{Assumption}
\aliascntresetthe{assumption}
\theoremstyle{remark}
\newaliascnt{remark}{theorem}
\newtheorem{remark}[remark]{Remark}
\aliascntresetthe{remark}
\newaliascnt{example}{theorem}
\newtheorem{example}[example]{Example}
\aliascntresetthe{example}

\newcommand{\calX}{\mathcal{X}}
\newcommand{\calZ}{\mathcal{Z}}
\newcommand{\calT}{\mathcal{T}}
\newcommand{\calM}{\mathcal{M}}
\newcommand{\calG}{\mathcal{G}}
\newcommand{\cT}{\calT}
\newcommand{\cG}{\calG}
\newcommand{\RR}{\mathbb{R}}
\newcommand{\EE}{\mathbb{E}}
\newcommand{\Pp}{\mathbb{P}}
\newcommand{\cH}{\mathcal{H}}
\newcommand{\cU}{\mathcal{U}}
\newcommand{\cC}{\mathcal{C}}
\newcommand{\pa}{\operatorname{pa}}
\newcommand{\an}{\operatorname{an}}
\newcommand{\de}{\operatorname{de}}
\newcommand{\supp}{\operatorname{supp}}
\newcommand{\Unif}{\operatorname{Unif}}
\newcommand{\Sink}{\operatorname{sink}}
\newcommand{\CFP}{\textsc{CFP}}
\newcommand{\dif}{\mathop{}\!\mathrm{d}}
\newcommand{\ind}{\mathbf{1}}
\newcommand{\folsim}{\mathrel{\sim_{\mathrm{fol}}}}
\newcommand{\Refl}{\mathsf{R}}
\newcommand{\bSigma}{\boldsymbol{\Sigma}}
\newcommand{\bsigma}{\boldsymbol{\sigma}}
\newcommand{\bLambda}{\boldsymbol{\Lambda}}
\newcommand{\blambda}{\boldsymbol{\lambda}}
\newcommand{\bmu}{\bm{\mu}}
\newcommand{\bSigmaX}{\bm{\Sigma}_{X}}
\newcommand{\bzeta}{\bm{\zeta}}
\newcommand{\bDelta}{\bm{\Delta}}
\newcommand{\bbeta}{\bm{\beta}}

\newcommand{\bxi}{\bm{\xi}}
\newcommand{\bPi}{\bm{\Pi}}
\newcommand{\bTheta}{\bm{\Theta}}
\newcommand{\bGamma}{\bm{\Gamma}}
\newcommand{\muc}{\mu^{\varphi}}
\newcommand{\norm}[1]{\left\lVert #1\right\rVert}
\newcommand{\abs}[1]{\left\lvert #1\right\rvert}
\newcommand{\op}{\mathrm{op}}

\newcommand{\TV}{\operatorname{TV}}
\newcommand{\diag}{\operatorname{diag}}
\newcommand{\tr}{\operatorname{tr}}

\newcommand{\sgn}{\operatorname{sgn}}
\newcommand{\logit}{\operatorname{logit}}
\newcommand{\Pred}{\operatorname{Pred}}
\newcommand{\Path}{\operatorname{Path}}
\newcommand{\rangeop}{\operatorname{range}}
\newcommand{\spanop}{\operatorname{span}}

\newcommand{\appendixcontentsline}[1]{%
    \noindent
    \makebox[2.2em][l]{\textbf{\ref*{#1}}}%
    \hyperref[#1]{\nameref*{#1}}%
    \nobreak\leaders\hbox{\kern.25em.\kern.25em}\hfill\nobreak
    \hyperref[#1]{\pageref*{#1}}\par
}
\newcommand{\appendixcontentssubline}[1]{%
    \noindent\hspace*{2.2em}%
    \makebox[2.8em][l]{\ref*{#1}}%
    \hyperref[#1]{\nameref*{#1}}%
    \nobreak\leaders\hbox{\kern.25em.\kern.25em}\hfill\nobreak
    \hyperref[#1]{\pageref*{#1}}\par
}

\title{Logarithmic Interventions Suffice for \\ Nonlinear Causal Representation Learning}

\author{Haofan Cao$^{1,2}$ \quad Zichen Hao$^{3}$ \quad Zhichao You$^{1}$\thanks{Corresponding author.} \quad Liang Guo$^{1}$ \quad Tianrui Li$^{1}$\\[0.2em]
$^{1}$Southwest Jiaotong University \quad $^{2}$University of Leeds \quad $^{3}$University of Bristol
\vspace{-0.2em}
}

\iclrfinalcopy 
\begin{document}

\maketitle
\fancyhead{}

\begin{abstract}
Causal representation learning aims to recover latent variables and their causal graph from nonlinear observations. However, existing identifiability results leave open full recovery under hidden multi-node intervention targets and replacement laws that vary across targets and environments. In this work, we show that same-unit factual-interventional pairs separate target identification from causal ordering. A minimum-code criterion over candidate residual charts and binary target codes recovers residual coordinates and intervention signatures (binary environment-target patterns) by selecting a minimum Hamming weight code consistent with paired invariances. After this alignment, coordinatewise normalization of environment density ratios isolates causal-order information from replacement distributions. We then introduce Conditional-foliation peeling (CFP), which compares the oriented-foliation structure of the resulting conditional CDFs to identify and recursively remove sinks, variables with no remaining children. For smooth scalar invertible-noise SCMs with an invertible decoder and fixed conditional supports, the paired laws identify endogenous variables up to permutation and componentwise strictly monotone transformations and recover the entire DAG, assuming positive paired-support densities and Terminal-response faithfulness (TRF). Any distinct nonzero signatures suffice, including codes of arbitrary rank and nesting. Matching upper and lower bounds show that the minimax number of labeled intervention environments, excluding the factual environment, is exactly $\lceil\log_2(d+1)\rceil$ for $d\ge2$.
\end{abstract}

\section{Introduction}
\label{sec:introduction}

Causal representation learning seeks latent variables whose relationships
support causal reasoning.  Same-unit factual--interventional pairs provide an
especially informative source: every untargeted mechanism reuses its
factual exogenous draw, so each pair records exact coordinatewise invariances
even though an unknown nonlinear decoder hides the coordinates
\citep{brehmer2022weakly}.  Existing results establish identification from
paired atomic changes \citep{brehmer2022weakly}, recover abstractions from
arbitrary-subset changes \citep{li2025causal}, or use collections of unpaired
environments \citep{vonkugelgen2023nonparametric,varici2025scorebased,
ng2025general,jin2024general}.  This leaves a central combined setting: recover
both the nonlinear causal variables and their full Directed Acyclic Graph (DAG) when every labeled
environment changes a hidden subset of mechanisms and the replacement distribution may
vary across targets and environments.

The difficulty separates into two coupled obstacles.  First, each node carries
a binary target signature across environments, and these signatures may form a
low-rank code with nested columns.  Pairwise support equalities must therefore
align latent coordinates for arbitrary code rank and nesting. 
Second, each environment ratio is a product of node-specific factors that depend on freely varying replacement distributions. Raw density variation consequently entangles these distributions with causal direction. Full recovery requires both a coordinate assignment for general binary codes and an order comparison that is invariant to the replacement distributions.

The paired laws provide one invariant for each obstacle.  Support invariances determine which residual coordinates can change, while normalizing environment ratios along each coordinate reveals how these changes propagate through the causal system.  Keeping these two signals
separate turns hidden intervention design into a code-alignment problem and
causal ordering into a geometric comparison.

The \textit{support invariant} identifies the residual chart and the hidden target
signatures.  A candidate chart maps the factual law to the uniform cube, and
its binary code records which coordinates may change in each pair.
The minimum-code criterion selects, among all support-consistent charts, a
target code of least Hamming weight.  
Positive densities on the paired supports, together with distinct nonzero target signatures, ensure that every resulting chart recovers the
true residual coordinates up to permutation and coordinate reflection.  The
same permutation aligns the target code, including codes of arbitrary rank and
nesting.

The \textit{ratio invariant} identifies causal order after this alignment. Each environment ratio factorizes over its targets, and each factor integrates to one along its own residual. For a current sink, coordinatewise normalization cancels the other target factors. The resulting conditional CDFs give an observable sink test: an untargeted sink has the identity CDF, whereas its targeted CDFs trace a shared oriented foliation that is invariant to the replacement distributions.  Terminal-response faithfulness (TRF) makes every
non-sink detectable through a current sink.  Conditional-foliation peeling
(\CFP) repeatedly applies this test, recovers an endogenous coordinate at each
step, and reads every direct edge from the inverse recovered map.

These two invariants identify scalar nonlinear structural causal models with
fixed conditional supports.  They recover residual variables up to permutation
and reflection, endogenous variables up to the corresponding componentwise
monotone transformations, and the entire DAG under the matched labels.  They
also make intervention complexity a sharp coding question: $m$ environments
provide $2^m-1$ nonzero signatures, and any $d$ distinct signatures suffice.
Matching collisions of the observed laws for zero or repeated columns prove that, for
$d\geq2$, exactly
$m^{\star}(d)=\lceil\log_2(d+1)\rceil$ labeled intervention environments are
necessary and sufficient.

The same analysis exposes a design--mechanism tradeoff.  Compressed
multi-target codes use terminal responses to reveal causal order; TRF follows
from sign-coherent nonzero edge responses and holds generically in an explicit
real-analytic nonlinear family.  With one atomic environment per node, each
endogenous coordinate is recovered directly, so the intervention design itself
supplies the ordering information.
We also develop a finite-sample procedure for affine--probit observations
with quadratic mechanisms. Using atomic pairs, it returns a graph when
simultaneous confidence intervals resolve all decisions, and abstains
otherwise. In exact arithmetic, the probability of returning an incorrect
graph is at most $\delta$. Across 800 evaluations spanning dimensions,
graph families, response regimes, and sample sizes, all 288 returned
graphs are correct. The correct-return rate rises from 0\% to 100\% as
sample size increases.
Our contributions are summarized as follows:
\vspace{-0.4em}
\begin{enumerate}[leftmargin=2.5em, labelsep=0.5em]
    \item \textit{Paired-support identification:} We show that same unit factual-interventional pairs identify residual coordinates and hidden multi-target signatures, even for arbitrary-rank and nested intervention codes.
    \vspace{-0.1em}
    \item \textit{Conditional-foliation peeling:} We introduce CFP, an observable sink-identification procedure that recursively recovers endogenous coordinates and causal order from normalized environment responses.
    \vspace{-0.1em}
    \item \textit{Full and optimal causal recovery:} We recover the entire DAG up to the natural representation ambiguities and prove the sharp intervention complexity \(m^\star(d)=\lceil \log_2(d+1)\rceil\).
\end{enumerate}
\vspace{-0.7em}

\section{Problem formulation}
\label{sec:problem}
\vspace{-0.6em}
\subsection{Latent structural model}
\vspace{-0.3em}
\label{sec:2.1}
Let $[d]=\{1,\ldots,d\}$ index the nodes of a DAG
$\calG=([d],E)$, with $d\geq1$.  Independent exogenous variables
$\mathbf U\sim\Unif((0,1)^d)$ generate the endogenous variables through
\begin{equation}
    Z_i=f_i(Z_{\pa(i)},U_i),
    \qquad i\in[d].
    \label{eq:scm}
\end{equation}
For every parent value, $u_i\mapsto f_i(z_{\pa(i)},u_i)$ is a strictly
increasing $C^2$ diffeomorphism from $(0,1)$ onto the same open interval
$I_i$.  Thus each mechanism has fixed conditional support.  Every displayed
parent is \emph{structurally active}, meaning that $f_i$ varies with that
parent.  Acyclicity then defines the triangular $C^2$ solution map
\vspace{-0.5em}
\begin{equation}
    F=(F_1,\ldots,F_d):(0,1)^d\to \calZ:=\prod_{i=1}^d I_i.
    \label{eq:solution-map}
\end{equation}
An unknown $C^2$ diffeomorphism $g:\calZ\to\calX$ produces the observation
$\mathbf X=g(\mathbf Z)$.  The inverse generative map $ q:=F^{-1}\circ g^{-1}:\calX\to(0,1)^d $ is the \emph{residual chart}.

\begin{figure}
    \centering
\includegraphics[width=0.85\linewidth]{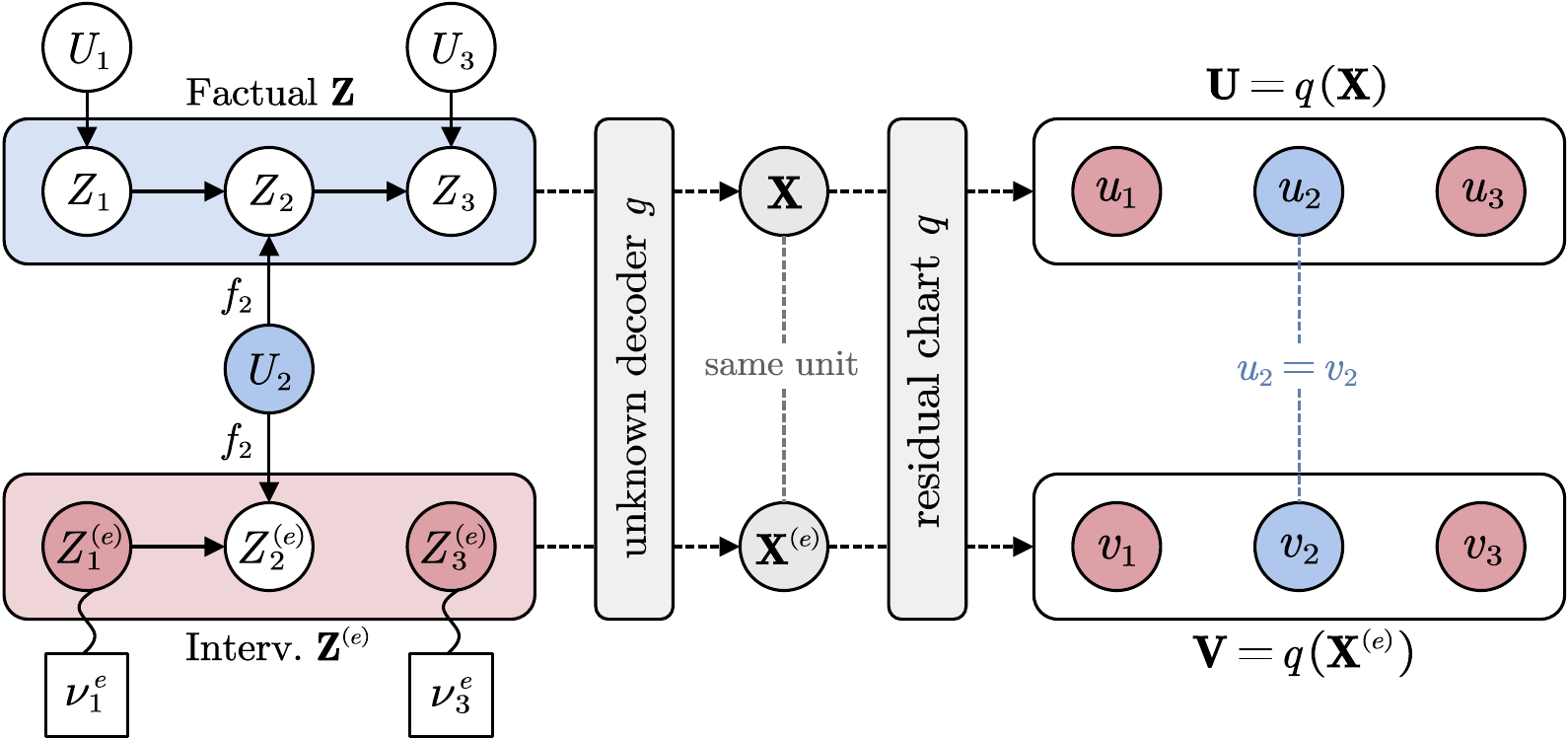}
\vspace{-1em}
    \caption{\textbf{Hidden multi-target intervention and same-unit residual invariance.} In environment \(e\), \(S_e=\{1,3\}\) and \(S_e^c=\{2\}\): nodes \(1\) and \(3\) are replaced, while node \(2\) reuses the factual mechanism and residual \(U_2\). The common residual chart \(q\) maps same-unit pair \((\mathbf{X},\mathbf{X}^{(e)})\) to \((\mathbf{U},\mathbf{V})\), yielding $u_2=v_2$ even though \(Z_2^{(e)}\) may change through the intervened ancestor \(Z_1^{(e)}\). Across environments, these paired-support equalities provide the signal for recovering hidden target signatures.}
    \vspace{-0.8em}
    \label{fig:placeholder}
\end{figure}

\subsection{Labeled paired interventions}
\label{sec:2.2}
Each of the $m$ labeled intervention environments has a hidden target set
$S_e\subseteq[d]$.  Given a factual draw $\mathbf U$, environment $e$ keeps
the factual mechanism and residual at $i\in S_e^{\mathrm c}$ and replaces each
target $i\in S_e$ by an independent draw $Z_i^{(e)}$ from a replacement distribution on $I_i$ with density $\nu_i^e$, where $\nu_i^e:I_i\to(0,\infty).$ Every $\nu_i^e$ is a positive $C^1$ probability density.  Replacement draws
are mutually independent and independent of $\mathbf U$, and their laws may
vary freely across targets and environments.

The observed law family consists of the factual law and the labeled paired
laws
\begin{equation}
    \calT=\left(P_0,\{P_e^{\mathrm{pair}}\}_{e=1}^m\right),
    \qquad P_0:=\mathcal L(\mathbf X),
    \qquad
    P_e^{\mathrm{pair}}=\mathcal L(\mathbf X,\mathbf X^{(e)}).
\end{equation}
Write $\mathbf U=q(\mathbf X)$ and $\mathbf V=q(\mathbf X^{(e)})$.  Their paired
support is
\begin{equation}
    \calM_e
    =\{(u,v)\in(0,1)^{2d}:u_{S_e^{\mathrm c}}=v_{S_e^{\mathrm c}}\}.
    \label{eq:pair-support}
\end{equation}
Let $\iota_e:(0,1)^d\times(0,1)^{S_e}\to\calM_e$ map $(u,w)$ to $(u,v)$,
where $v_{S_e}=w$ and $v_{S_e^{\mathrm c}}=u_{S_e^{\mathrm c}}$, and let
$\mu_e:=(\iota_e)_\#\mathrm{Leb}^{d+|S_e|}$.  Assume that
$(q,q)_\#P_e^{\mathrm{pair}}$ has a positive density relative to $\mu_e$
almost everywhere on $\calM_e$.  Consequently, $\calM_e$ is the relative
support of this pushforward law, and continuity extends pair equalities from
almost everywhere to the full support.

The \emph{target signatures} of nodes $i\in[d]$ are the binary columns
$\bsigma_i=(\ind\{i\in S_e\})_{e=1}^m\in\{0,1\}^m$, which are distinct and nonzero. Their containments are
unrestricted, so the code matrix
$\bSigma=[\bsigma_1\ \cdots\ \bsigma_d]$ may have rank below $d$.

\subsection{Terminal-response faithfulness}

Peeling distinguishes a non-sink through its effect on at least one remaining
sink.  Terminal-response faithfulness formalizes this requirement.  A set
$R\subseteq[d]$ is \emph{ancestor closed} if it contains every strict ancestor
of its nodes.  Write $\calG[R]$ for the induced subgraph, and let
$\an_{\calG[R]}(j)$ and $\de_{\calG[R]}(j)$ denote strict ancestors and
descendants in that graph.  When the graph is omitted, $\an(j)$ and $\de(j)$
refer to strict ancestors and descendants in $\calG$.  Recursive sink deletion
produces exactly such sets.  Ancestor closure makes $F_i$ a function of
$\mathbf U_R$ for every $i\in R$; denote this restriction by
$F_i^R:(0,1)^R\to I_i$.  Later formulas suppress the superscript when $R$ is
fixed.

\begin{assumption}[Terminal-response faithfulness (TRF)]
\label{ass:trf}
For every ancestor-closed $R$ and every non-sink $j$ of $\calG[R]$, there is a
sink $\ell\in\Sink(\calG[R])\cap\de_{\calG[R]}(j)$ such that
    $\partial_{u_j}F_\ell^R\not\equiv 0$ on $(0,1)^R.$
\end{assumption}

At every recovery step, each non-sink must influence at least one current sink descendant, with a total response that is not identically zero. This concerns the aggregate response across causal paths, beyond the activity of individual edges.
\Cref{prop:nonlinear-trf} gives two sufficient mechanism regimes, and
\Cref{prop:atomic-trf-free} replaces TRF with one atomic environment per node.

\subsection{Identification target}

Three transformations preserve the observed law family: relabeling residual
coordinates, reflecting a uniform residual $u_i\mapsto1-u_i$, and applying a
strictly monotone scalar transformation to each endogenous variable.  We call two
models \emph{causally equivalent} if one can be obtained from the other by
these transformations and the same node relabeling maps one DAG to the
other.  Our target is to identify this equivalence class from $\calT$ and to
identify the entire DAG within the matched labels.

\vspace{-0.5em}

\section{Conditional-foliation peeling}
\label{sec:method}
\begin{figure}[htbp]
    \centering
    \includegraphics[width=1\linewidth]{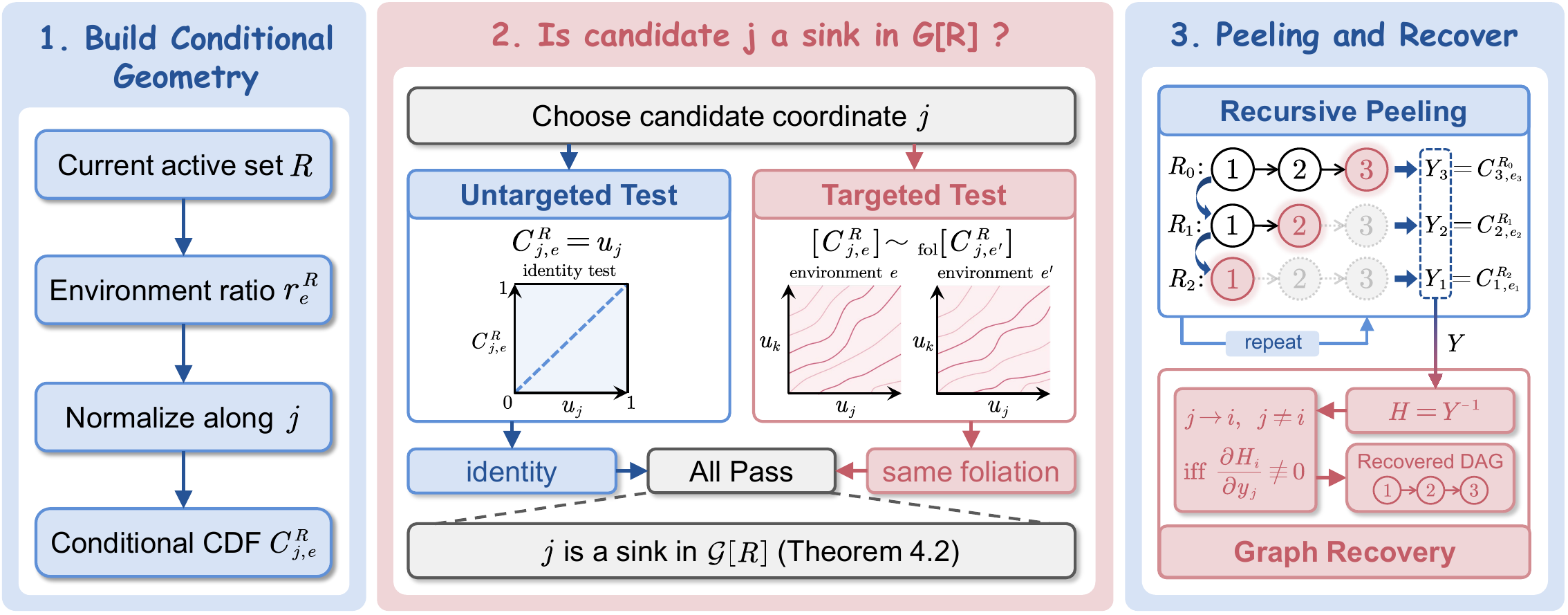}
    \vspace{-2em}
    \caption{\textbf{Conditional-foliation peeling (CFP) overview}. Starting from the residual coordinates and target signatures, CFP normalizes environment ratios to construct conditional CDFs, identifies current sinks through untargeted identity and targeted oriented-foliation tests, and recursively recovers and peels one endogenous coordinate at a time. After all coordinates are recovered, direct causal edges are read from the nonzero derivative pattern (i.e. inverse-Jacobian) of the inverse map $H = Y^{-1}$.}
    \vspace{-0.6em}
    \label{fig:CFP}
\end{figure}

\vspace{-0.4em}
\CFP{} extracts two complementary invariants from the paired laws.
Support invariance and minimum code align residual coordinates with hidden
target signatures. 
Coordinatewise normalization and integration then turn environment ratios into conditional CDFs. Comparing these CDFs across environments yields a sink test invariant to the replacement distributions.
Recursive sink removal constructs endogenous coordinates, whose
inverse map reveals the direct edges. Figure~\ref{fig:CFP} summarizes this pipeline, from normalized environment responses and sink identification to recursive coordinate recovery and final DAG reconstruction.
\vspace{-0.3em}

\subsection{Minimum-code chart}
\label{sec:minimum-code}
\vspace{-0.2em}
Minimum code resolves the coordinate assignment hidden by the nonlinear
decoder.  Let
$\mu_d$ be the uniform probability measure on $(0,1)^d$.  We optimize over
$C^1$ diffeomorphisms $h:\calX\to(0,1)^d$ and binary code matrices
$\bLambda=[\blambda_1\ \cdots\ \blambda_d]\in\{0,1\}^{m\times d}$ with distinct
nonzero columns.  Write $\lambda_{ej}$ for a candidate code entry and
$\sigma_{ei}$ for its true counterpart.  The population problem is
\begin{align}
    \underset{h,\bLambda}{\operatorname{minimize}}\quad
        &\|\bLambda\|_0
        \label{eq:min-code-objective}\\
    \text{subject to}\quad
        &h_\#P_0=\mu_d,
        \label{eq:joint-uniformity}\\
        &\EE_{P_e^{\mathrm{pair}}}
        \left[(h_j(\mathbf X)-h_j(\mathbf X^{(e)}))^2\right]=0,
        \quad (e,j)\text{ such that }\lambda_{ej}=0.
        \label{eq:pair-invariance}
\end{align}
Constraint~\eqref{eq:joint-uniformity} maps the factual law to the uniform cube,
and \eqref{eq:pair-invariance} makes coordinate $j$ invariant in every
environment with $\lambda_{ej}=0$.  The true pair $(q,\bSigma)$ is feasible.
If output coordinate $j$ depends nontrivially on residual $i$, every
environment targeting $i$ must mark $j$ as changeable.  The candidate signature
of $j$ therefore contains the union of the signatures of all residuals on
which it depends.  Summing these containments gives the code-weight lower
bound, and minimum weight selects the residual coordinates even when the
signature matrix has low rank or nested columns.
\Cref{thm:residual-identification} formalizes this argument.

\subsection{Environment-ratio factorization}
\label{sec:ratio-factorization}

To isolate causal-order information from variation in the replacement distributions, we first factorize each environment ratio.  The formulas below use the
true residual order; permutation and reflection transport them to every
recovered chart.  Let $p_0$ be the density of
$q(\mathbf X)=\mathbf U$ and let $p_e$ be the density of
$\mathbf V=q(\mathbf X^{(e)})$.  Since $p_0\equiv1$, the environment ratio is
    $r_e(u):= {p_e(u)} / {p_0(u)} = p_e(u)$.

The intervention construction and the triangular Jacobian of $F$ factorize
this ratio as
\begin{equation}
    r_e(u)=\prod_{i\in S_e}\rho_i^e(u),
    \qquad
    \rho_i^e(u)
    :=\nu_i^e(F_i(u))\,\partial_{u_i}F_i(u).
    \label{eq:ratio-factorization}
\end{equation}
Each factor depends on $u_i$ and the residuals of its ancestors.  Fixed
conditional support gives it unit mass along coordinate $i$:
\begin{equation}
    \int_0^1\rho_i^e(u_{-i},t)\,\dif t=1.
    \label{eq:factor-normalization}
\end{equation}
This identity puts factors from every environment on a common unit-mass scale.
The positive $C^1$ product in \eqref{eq:ratio-factorization} is the unique
continuous representative of the density ratio.

Sink marginalization preserves the normalized product structure.  Let $R$ be
the ancestor-closed set remaining after recovered sinks have been deleted, and
let $r_e^R$ be the ratio after marginalizing those sinks.  Then
\eqref{eq:factor-normalization} preserves the product form: $r_e^R(u_R)
    =\prod_{i\in S_e\cap R}\rho_i^e(u_R).$
Thus every peeling step retains the same factorization.
\Cref{app:ratio-identities} establishes the factorization and its preservation
under recursive marginalization.

\subsection{Conditional CDF foliations}
\label{sec:foliation}
\vspace{-0.4em}
Conditional CDFs retain the geometry of a mechanism while discarding the
environment-specific parameterization of its replacement distribution.  The sink test
therefore compares one coordinate across environments after conditioning on
the other active coordinates.  For $j\in R$, fixing the other active coordinates and varying $u_j$ traces a coordinate fiber. For environment $e$, define the fiber normalizer $\mathcal N_{j,e}^R$, conditional density $K_{j,e}^R$, and conditional CDF $C_{j,e}^R$:
\vspace{-0.2em}
\begin{align*}
    \mathcal N_{j,e}^R(u_{R\setminus\{j\}})
    &:=\int_0^1 r_e^R(u_{R\setminus\{j\}},t)\dif t, \qquad K_{j,e}^R(u_R) := \frac{r_e^R(u_R)}
    {\mathcal N_{j,e}^R(u_{R\setminus\{j\}})}\\
    C_{j,e}^R(u_R)
    &:=\int_0^{u_j}K_{j,e}^R(u_{R\setminus\{j\}},t)\,\dif t \,= \int_0^{u_j}\,\frac{r_e^R(u_{R\setminus\{j\}},t)}
    {\int_0^1 r_e^R(u_{R\setminus\{j\}},s)\dif s}\,\dif t.
\end{align*}
Integrability and positivity make the normalizer finite and positive on almost every fiber, yielding a conditional CDF that is absolutely continuous, strictly increasing in $u_j$, and ranges from zero to one. The comparisons below use the resulting almost-everywhere CDF class, which is determined by the observed law family.

For a current sink $j$ and an environment $e$ targeting $j$, the conditional CDF satisfies
$C_{j,e}^R(u_R)=N_j^e\bigl(F_j^R(u_R)\bigr),$
where $N_j^e$ is the CDF of the replacement distribution. Different replacement distributions relabel the level sets of $F_j^R$ while preserving those sets and their ordering.

\begin{definition}[Common oriented foliation]
\label{def:foliation}
Two conditional-CDF classes have the same oriented foliation, written
$[C_{j,e}^R]\folsim[C_{j,e'}^R]$, if there is an increasing
homeomorphism $\Gamma_{e,e'}:(0,1)\to(0,1)$ such that
\begin{equation}
    C_{j,e}^R=\Gamma_{e,e'}\circ C_{j,e'}^R
    \qquad\text{Lebesgue-a.e. on }(0,1)^R.
    \label{eq:foliation-equivalence}
\end{equation}
\end{definition}
The equivalence class records the shared leaves and their orientation while
allowing each environment to parameterize those leaves differently.

The foliation comparison also has a geometric differential form.  For $C^1$
versions with positive $u_j$ derivatives, finite normalizers, and connected
level sets of each reference conditional CDF, the equivalent criterion is
\begin{equation*}
    \dif C_{j,e}^R\wedge\dif C_{j,e'}^R=0
    \quad\text{on }(0,1)^R.
    \label{eq:wedge-test}
\end{equation*}
Thus the smooth form checks whether the two CDF gradients are collinear.  The
class-level definition remains the basis of the identification theorem.
\Cref{app:rigidity} makes the conditional-law classes version invariant and
relates the differential criterion to a global oriented foliation.

The sink test combines two observable consequences of terminality.  Fix any
minimum-code chart $(h,\bLambda)$.  Coordinate $j$ passes on active set $R$
when
\begin{align}
    C_{j,e}^R(u_R)&=u_j
    &&\text{Lebesgue-a.e. and for every }e\text{ with }\lambda_{ej}=0,
    \label{eq:nontarget-test}\\
    [C_{j,e}^R]&\folsim[C_{j,e'}^R]
    &&\text{for every }e,e'\text{ with }
      \lambda_{ej}=\lambda_{e'j}=1.
    \label{eq:target-foliation-test}
\end{align}
For a non-sink $j$, TRF selects a responsive descendant $\ell$ that is a sink of the current induced graph. If some environment targets $\ell$ but not $j$, the identity comparison fails. In the remaining case, distinct signatures force $\operatorname{supp}(\boldsymbol{\sigma}_\ell)\subsetneq\operatorname{supp}(\boldsymbol{\sigma}_j)$. Because $\boldsymbol{\sigma}_\ell$ is nonzero, there exists an environment targeting both nodes; strict inclusion guarantees another environment that targets $j$ but not $\ell$. The conditional CDFs of these two environments cannot share a common oriented foliation, so every non-sink fails at least one comparison (\Cref{app:proof-sink-theorem}).

\subsection{A three-node worked example}
\label{sec:worked-example}

Consider the chain $1\to2\to3$ with target sets $S_A=S_B=\{1,3\}$ and $S_C=\{1,2\}$. Use the smooth mechanisms and replacement distributions of \Cref{app:worked-example-details}. In $A$, node 3 is replaced uniformly on $(0,1)$; in $B$, its replacement CDF is $N_B(z)=z+\delta(z^2-z)$, where $0<\delta<1$. Its normalized conditional CDFs are
$$
C_{3,C}=u_3,\qquad C_{3,A}=F_3,\qquad C_{3,B}=N_B\circ F_3.
$$
Node 3 therefore satisfies the identity comparison in $C$ and the foliation comparison in $A,B$, because $N_B$ is strictly increasing.
Node 2 fails the identity comparison in $A$ while node 3 remains. Node 1 is targeted in every environment, so only the foliation comparison applies. Its conditional CDF in $A$ depends on $u_3$, whereas that in $C$ does not; hence they cannot share a common oriented foliation.

After marginalizing node 3, node 2 satisfies the identity comparison in $A,B$ and has a targeted CDF that is a monotone function of $F_2$ in $C$. Repeating the procedure gives the sink order $3,2,1$. \Cref{app:worked-example-details} gives the mechanisms and calculations.

\vspace{-0.5em}

\subsection{Peeling and graph recovery}
\label{sec:peeling}

\begin{wrapfigure}[19]{R}{0.545\textwidth} 
  \vspace{-4.4em}
  \begin{minipage}{\linewidth}
\begin{algorithm}[H]
\caption{Conditional-foliation peeling (CFP)}
\label{alg:population-cfp}
\begin{algorithmic}[1]
\Require observed law family $\calT$; a minimizer $(h,\bLambda)$
\Ensure sink order, endogenous coords. $Y$, DAG $\widehat E$

\State $R \gets [d]$, $\pi \gets ()$
\Comment{active nodes and sink order}

\While{$R \neq \varnothing$}
\vspace{2pt}
    \Statex \textit{\color{deepblue}1. Identify a current sink}
    \vspace{1pt}
    \State Form $\{[C_{j,e}^{R}] : j\in R,\ e\in[m]\}$
    \State $\mathcal S_R \gets
    \{j\in R :
    j \text{ passes \eqref{eq:nontarget-test} and
    {\color{deepblue} 12}}\}$
    \Statex 
\textit{\color{deepblue}2. Recover its coordinate and peel}
\vspace{1pt}
    \State Choose $j\in\mathcal S_R$ and $e_j$ such that $\lambda_{e_j,j}=1$
    \State $Y_j \gets C_{j,e_j}^{R}$;
    \quad $\pi \gets (\pi,j)$
    \State $R \gets R\setminus\{j\}$
    \Comment{peel the recovered sink}

\EndWhile
\vspace{2pt}
\Statex 
\textit{\color{deepblue}3. Recover direct edges}
\vspace{1pt}
\State $Y \gets (Y_1,\ldots,Y_d)$;
\quad $H \gets Y^{-1}$
\State $\widehat E \gets
\{\,j\to i :
j\neq i,\;
\partial_{y_j}H_i \not\equiv 0\,\}$

\State \Return $\pi$, $Y$, $\widehat E$
\Comment{sink order, coordinates, DAG}
\end{algorithmic}
\end{algorithm}
  \end{minipage}
  \vspace{-1em}
\end{wrapfigure}

\CFP{} applies the sink test recursively and turns each accepted sink into an
endogenous coordinate.  Algorithm~\ref{alg:population-cfp} gives the population
procedure.  Every conditional CDF is evaluated in the chosen minimum-code chart;
when a pointwise value is needed, we select a continuous monotone representative
of its almost-everywhere class.

By \Cref{thm:sink-characterization}, $\mathcal S_R$ is exactly the set of
current sinks and is nonempty at every iteration.  At termination,
$Y=M\circ F$ for a componentwise strictly monotone diffeomorphism $M$.  Letting
$\Psi:=F^{-1}$ and $H:=Y^{-1}=\Psi\circ M^{-1}$ gives
\begin{equation}
    j\to i,~~ j\ne i
    ~~\Longleftrightarrow~~
    \partial_{y_j}H_i\not\equiv0.
    \label{eq:edge-recovery}
\end{equation}
Componentwise $M$ preserves the derivative zero pattern of $\Psi$, so
\eqref{eq:edge-recovery} identifies direct edges
(\Cref{app:proof-full-identification}).  We use
$\mathbf A_{ij}=\ind\{i\to j\}$, with parents in rows and children in columns.

\Cref{sec:finite-sample-realization} replaces the population equalities with
simultaneous intervals and returns a graph once the residual chart, sink order,
and direct parents are uniquely determined.
\vspace{-0.5em}

\section{Identification results}
\label{sec:results}

We first identify residual coordinates and target signatures, then
characterize current sinks to establish full causal identification
and optimal intervention complexity. Appendix~\ref{sec:roadmap}
provides a roadmap of these theoretical results and the statistical guarantees,
with pointers to the corresponding proofs.

\vspace{-0.5em}
\subsection{Residual coordinates and target signatures}

Paired supports determine both the residual chart and the hidden target
signatures through the minimum-code chart.

\begin{theorem}[Minimum-code residual identification]
\label{thm:residual-identification}
Suppose the model satisfies the paired-support density condition in
Sections \ref{sec:2.1}--\ref{sec:2.2}, and its target signatures are distinct and nonzero.  Every
global minimizer $(h,\bLambda)$ of
\eqref{eq:min-code-objective}--\eqref{eq:pair-invariance} satisfies
\begin{equation}
    h=\Refl\circ\Pi\circ q,
    \label{eq:residual-identification}
\end{equation}
where $\Pi$ is a coordinate permutation and $\Refl$ independently applies either
$u_i\mapsto u_i$ or $u_i\mapsto1-u_i$.  The same permutation maps the columns
of $\bLambda$ to the target signatures in $\bSigma$.
\end{theorem}

The proof uses a nonzero Jacobian monomial to match candidate coordinates with
true residuals. Code containment and minimum weight align their target signatures. Signature inclusion then makes \(T=h\circ q^{-1}\) triangular after reordering. Requiring independent uniform outputs removes the remaining mixing, leaving coordinate reflections. Crucially, the argument uses distinct signatures rather than linear independence, so it covers codes of arbitrary rank and nesting (\Cref{app:proof-residual-identification}).

\subsection{Sink characterization}

Normalized environment ratios turn heterogeneous interventions into the
observable sink test.  Conditional CDFs are interpreted as the
almost-everywhere classes defined in \Cref{sec:foliation}.

\begin{theorem}[Conditional-foliation sink characterization]
\label{thm:sink-characterization}
Assume the model in \Cref{sec:problem}, including distinct, nonzero target signatures and TRF.  Fix any minimum-code
chart and use its recovered coordinate labels.  Let $R$ be an active set
obtained by deleting sinks.  For every $j\in R$,
\begin{equation}
    j\in\Sink(\calG[R])
    \quad\Longleftrightarrow\quad
    \eqref{eq:nontarget-test}\text{ and }
    \eqref{eq:target-foliation-test}\text{ hold}.
    \label{eq:sink-equivalence}
\end{equation}
The two comparisons are understood in the sense of \Cref{sec:foliation}.
\end{theorem}

For a sink, normalization yields the identity in untargeted environments and a
shared oriented foliation in targeted environments.  TRF guarantees that every
non-sink violates at least one comparison, making the test both observable and
exact; \Cref{app:proof-sink-theorem} gives the argument.

\subsection{Full causal identification}

The two invariants now compose: minimum code supplies the residual labels,
while conditional foliations supply a sink order and one endogenous coordinate
per deletion.

\begin{theorem}[Full identification from paired laws]
\label{thm:full-identification}
Under the assumptions of \Cref{thm:residual-identification} and
\Cref{thm:sink-characterization}, the observed law family $\calT$ identifies:
\begin{enumerate}[label=(\roman*),leftmargin=*,itemsep=1pt,topsep=2pt]
    \item the residual variables  $\mathbf U=q(\mathbf X)$ up to a common permutation and independent
    coordinate reflections;
    \item the endogenous variables up to the same permutation and independent
    componentwise strictly monotone transformations;
    \item and the entire DAG under the matched node labels.
\end{enumerate}
In particular, any two admissible models with the same observed law family are
causally equivalent in the sense of \Cref{sec:problem}.
The identified causal class and labeled DAG are invariant to the chosen
minimum-code chart, valid sink order, and targeting environment $e_j$ with
$\lambda_{e_j,j}=1$.
\end{theorem}

Each recovered sink supplies one monotone endogenous coordinate, and
marginalization preserves the product form on the next active set.  Induction
recovers all coordinates; the inverse-map derivative pattern then distinguishes
direct edges from longer ancestral paths.  The proof appears in
\Cref{app:proof-full-identification}.

\subsection{Optimal intervention complexity}

Logarithmic experiment complexity is classical for causal discovery with
observed variables and known intervention targets \citep{eberhardt2005number}. We establish the optimal count in our paired nonlinear setting with hidden targets.
Let $m^{\star}(d)$ be the smallest number in a target design that identifies every
$d$-node model of \Cref{thm:full-identification} while its target sets remain
hidden.  The design is chosen before observation, and its target signatures are
the minimax design variables.

\begin{corollary}[Optimal number of environments]
\label{cor:environment-count}
For $d\geq2$ under the structural, support, and terminal-response conditions
of \Cref{thm:full-identification}, the minimax number of labeled
interventional environments, excluding the factual environment, is
\begin{equation}
    m^{\star}(d)=\left\lceil\log_2(d+1)\right\rceil.
    \label{eq:exact-environment-count}
\end{equation}
For $d=1$, the allowed scalar monotone ambiguity makes the observational law
sufficient, and hence $m^{\star}(1)=0$.
\end{corollary}

With $m$ environments, the binary codebook offers $2^m-1$ nonzero target
signatures, so any $d$ of them can be assigned to the nodes and accepted by
\Cref{thm:sink-characterization}.  This counting limit is attainable, while
every smaller design forces
a zero or repeated column and hence a collision of observed laws
(\Cref{app:environment-lower-bound}).  The logarithmic count is therefore both
sufficient and necessary.

\subsection{Mechanism and design regimes}

TRF supplies a terminal response at every step for compressed multi-target
codes.  Atomic environments recover each coordinate directly.

\begin{proposition}[Identification from atomic environments]
\label{prop:atomic-trf-free}
Under the structural, decoder, replacement, and paired-support conditions in
\Cref{sec:problem}, suppose the design contains a labeled singleton environment
$e_i$ for every node $i$.  Then
the observed law family identifies the residual variables up to permutation and
reflection, the endogenous variables up to the same permutation and
componentwise strictly monotone transformations, and the entire DAG under the
matched labels.
\end{proposition}

Atomic environments give distinct nonzero target signatures.  Normalizing each
atomic environment ratio directly recovers its endogenous coordinate, after which
\eqref{eq:edge-recovery} identifies the DAG; see
\Cref{app:atomic-design}.
Two mechanism regimes guarantee TRF.

\begin{proposition}[Mechanism regimes implying terminal response]
\label{prop:nonlinear-trf}
Either of the following conditions implies Assumption~\ref{ass:trf}.
\begin{enumerate}[label=(\alph*),leftmargin=*,itemsep=2pt,topsep=2pt]
    \item Every displayed edge derivative $\partial_{z_k}f_i$ has a constant
    nonzero sign.
    All directed paths with the same ordered endpoints have the same product of
    edge-derivative signs.
    Then every ancestor has an everywhere nonzero response on every descendant.
    \item Fix a DAG, real-analytic increasing diffeomorphisms
    $\tau_i:\RR\to I_i$ with $\tau_i'>0$, and real-analytic edge maps
    $\phi_{ik}:I_k\to\RR$ with $\phi_{ik}'>0$.  Consider
    \begin{equation}
        Z_i=\tau_i\!\left(
        \logit(U_i)
        +\sum_{k\in\pa(i)}\theta_{ik}\phi_{ik}(Z_k)\right).
        \label{eq:analytic-fixed-support-family}
    \end{equation}
    Fix any $u^\circ\in(0,1)^d$.  If the edge-weight vector
    $\boldsymbol\theta$ has an
    absolutely continuous law, then with probability one every displayed edge
    is active and
    $\partial_{u_j}F_\ell(u^\circ)\ne0$ simultaneously for every strict
    ancestor--descendant pair $j\in\an(\ell)$.
\end{enumerate}
\end{proposition}

Together, the two regimes cover sign-coherent mechanisms and almost every
model in an explicit nonlinear analytic family.  The path expansion and
analytic zero-set arguments appear in \Cref{app:nonlinear-trf}, with the linear
specialization in \Cref{prop:linear-genericity}.

\subsection{Finite-sample realization}
\label{sec:finite-sample-realization}

At finite samples, the population argument becomes two statistical questions:
1) do paired differences determine the residual directions, 2) and do the estimated
responses determine a unique graph?  Simultaneous confidence intervals answer
both questions.  The rule returns the graph selected by every interval and
abstains while any sink or edge decision remains ambiguous.

For linear mixtures of probit-transformed residuals, pair differences estimate
the residual directions and target signatures.  Confidence intervals for the
normalized environment ratios then certify sinks, and fresh samples certify
direct edges.  \Cref{sec:probit-linear-finite-sample} develops this estimator and its
finite-sample bounds.

The numerical study uses an atomic quadratic model whose bounded-moment
score has the same zero set as the population conditional-CDF sink score.
For the environment targeting node \(j\), write
\(\mathbf V=q(\mathbf X^{(e_j)})\) and let \(\gamma_{kj}\) be the marginal-response moment defined in
\eqref{eq:fs-pair-moment}.  On an active set \(R\), the score
\begin{equation}
 s_{k,R}=\sum_{j\in R\setminus\{k\}}\gamma_{kj}^{2}, \qquad \gamma_{kj}:=3\mathbb{E}_{e_j}[(2V_k-1)(2V_j-1)]
 \label{eq:main-controlled-score}
\end{equation}
vanishes exactly when \(k\) is a sink.  An independent covariance system then
separates direct parents from more distant ancestors.  The proof and execution
order appear in \Cref{app:finite-sample} and
Algorithm~\ref{alg:finite-sample-cfp}.

\begin{figure*}[t]
 \centering
 \includegraphics[width=\textwidth]{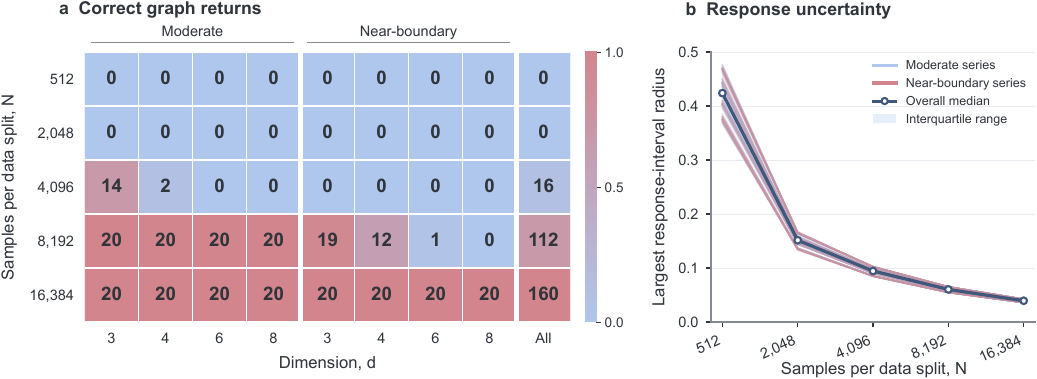}
 \caption{\textbf{More data turn abstention into correct graph recovery.}
 \textbf{a,} Correct returns by dimension and response regime (20 per cell; 160 overall).  At 16,384, all 160 evaluations return the
 correct graph; every earlier return is also correct.  \textbf{b,} Largest
 marginal-response interval radius for each replicate series; the {\color{deepblue} dark blue line}
 and band summarize the median and interquartile range across 160 series.}
 \label{fig:finite-sample-transition}
\end{figure*}

\begin{assumption}[Finite-sample model]
\label{ass:controlled-finite-sample}
The theorem instantiates the population model with the orthogonal
affine--probit chart and quadratic SCM in
Assumption~\ref{ass:fs-controlled-class}.  It uses one labeled atomic
environment per node, maximum indegree two, and response and edge margins that
separate the population decisions.
\end{assumption}

Independent samples estimate the chart, calibrate the response intervals, and
recover the graph after the sink order is fixed.  All thresholds are chosen
before sampling.  Each interval combines sampling, representation, and
roundoff error; its sampling contribution shrinks with \(N\).
\Cref{app:fs-numerics} derives the numerical enclosure.

\begin{corollary}[Selective finite-sample graph recovery]
\label{cor:selective-finite-sample}
Under the finite-sample model, let \(\widehat{\mathbf A}_N\) be the interval
rule's output from \(N\) samples per split and environment, and let
\(\mathbf A_\star\) be the true adjacency matrix.  Choose the simultaneous
intervals to have total coverage error at most \(\delta\).  Then
\begin{equation}
 \Pp\!\left\{\widehat{\mathbf A}_N\in\{\mathbf A_\star,\bot\}\right\}\geq1-\delta.
 \label{eq:selective-finite-sample}
\end{equation}
On the simultaneous coverage event, every resolved sink and parent decision
equals its population counterpart.  Resolving all decisions therefore gives
\(\widehat{\mathbf A}_N=\mathbf A_\star\); see
\Cref{thm:fs-selective-output}.
\end{corollary}

The numerical study measures how often additional data turn abstention into a
correct graph; \Cref{cor:selective-finite-sample} supplies the soundness guarantee.
Across four dimensions, four graph families, two response regimes, and five
sample sizes, the empirical correct-return rate rises from \(0\%\)
(\(0/160\)) to \(100\%\) (\(160/160\)).  The rule
returns 288 graphs over 800 evaluations, and all 288 have structural Hamming
distance zero.  A matched 2,700 evaluation study isolates the contribution of
same-unit pairing to chart and signature recovery.  Valid pairing reaches
\(50/50\) exact signature recovery from
\(N=16\) for \(d=3\) and from \(N=1024\) for \(d=8\); cyclic rematching produces
\(3/900\) recoveries.
\Cref{app:fs-design,app:fs-evidence,app:pairing-prerequisite} report the study
design and per-setting results.
\Cref{sec:mmd-upper} converts observed-law accuracy into target accuracy on
compact model classes, while \Cref{sec:probit-linear-finite-sample} gives the
constructive probit--linear estimator.  \Cref{sec:lower} identifies the response
scale required for reliable graph recovery, and \Cref{sec:robust-selective}
extends selective guarantees to contaminated channel laws.

\section{Discussion and Conclusion}
\label{sec:discussion}

We establish that logarithmically many labeled intervention environments
suffice for full causal identification in the nonlinear model class studied
here.  Same-unit pairs make this possible through two complementary signals.
Paired invariances provide the alignment signal: minimum code recovers
residual coordinates and hidden target signatures.  Normalized environment
responses provide the ordering signal even when replacement distributions vary across
targets and environments.  Conditional-foliation peeling (CFP) recovers causal order
and endogenous coordinates, and the inverse coordinate map reveals direct
edges.  Together, these signals identify the causal
representation up to permutation and componentwise strictly monotone
transformations, along with entire DAG.

This separation makes intervention design an optimal coding problem.
Distinct nonzero signatures suffice even for low-rank or nested codes.
At the population level, matching upper and lower bounds show that
$\lceil\log_2(d+1)\rceil$ labeled intervention environments are necessary and
sufficient for uniform identification when $d\geq2$.
This exposes a design-mechanism tradeoff: compressed multi-target designs use the terminal responses
guaranteed by TRF to reveal causal order, while atomic environments recover
each endogenous coordinate directly.

The finite-sample analysis shows how these identification steps lead to
reliable graph recovery.  In the atomic affine-probit model with quadratic
mechanisms, simultaneous confidence intervals ensure that the procedure
returns the true graph or abstains with probability at least $1-\delta$.
Across 800 evaluations, all 288 returned graphs are correct; at the largest
tested sample size, all 160 evaluations recover the correct graph.
By combining what interventions preserve with how their effects propagate, same-unit pairing recovers nonlinear causal variables together with the graph that connects them. Full nonlinear causal identification is therefore achievable at the counting limit of intervention codes.

\clearpage

\section*{AI use statement}
Generative AI tools were used to polish parts of the writing, assist with portions of the experiment code, and help formalize parts of the exposition. All AI-assisted outputs were reviewed and verified by the authors, who take responsibility for final content. Further details are provided in Appendix \ref{sec:llm-usage-statement}.

\bibliography{main}
\bibliographystyle{main}

\clearpage
\appendix

\begin{center}
    {\Large\bfseries Appendix}
\end{center}
\vspace{1.25\baselineskip}

\section*{Appendix contents}
\begingroup
\normalsize
\setlength{\parskip}{3pt}
\appendixcontentsline{sec:llm-usage-statement}
\appendixcontentsline{sec:roadmap}
\appendixcontentsline{sec:glossary}
\appendixcontentsline{sec:related-work}
\appendixcontentsline{app:proof-residual-identification}
\appendixcontentsline{app:ratio-identities}
\appendixcontentsline{app:rigidity}
\appendixcontentsline{app:worked-example-details}
\appendixcontentsline{app:proof-sink-theorem}
\appendixcontentsline{app:proof-full-identification}
\appendixcontentssubline{app:atomic-design}
\appendixcontentsline{app:environment-lower-bound}
\appendixcontentsline{app:nonlinear-trf}
\appendixcontentssubline{app:linear-genericity}
\appendixcontentsline{sec:mmd-upper}
\appendixcontentsline{sec:probit-linear-finite-sample}
\appendixcontentssubline{sec:residual-chart-recovery}
\appendixcontentssubline{sec:independent-sample-construction}
\appendixcontentssubline{sec:legendre-module}
\appendixcontentssubline{sec:general-estimator-conditions}
\appendixcontentssubline{sec:certified-sink-scores}
\appendixcontentssubline{sec:adaptive-simultaneous-event}
\appendixcontentssubline{sec:independent-graph-recovery}
\appendixcontentsline{sec:lower}
\appendixcontentsline{sec:robust-selective}
\appendixcontentssubline{sec:robust-sample-groups}
\appendixcontentsline{app:finite-sample}
\appendixcontentssubline{app:fs-model}
\appendixcontentssubline{app:fs-chart}
\appendixcontentssubline{app:fs-response-peeling}
\appendixcontentssubline{app:fs-direct-graph}
\appendixcontentssubline{app:fs-numerics}
\appendixcontentssubline{app:fs-selective-theorem}
\appendixcontentssubline{app:fs-evidence}
\appendixcontentssubline{app:pairing-prerequisite}
\appendixcontentssubline{app:fs-design}
\appendixcontentsline{app:identification-boundaries}
\appendixcontentssubline{app:trf-cancellation}
\appendixcontentssubline{app:conditional-law-regularity}
\endgroup
\clearpage
\section{AI use statement}
\label{sec:llm-usage-statement}

We appreciate the rapid progress of LLMs and the valuable assistance they provide to researchers in the machine learning community. In this work, LLMs were used in the following ways:
\begin{enumerate}
    \item LLMs were occasionally used to polish and improve the writing.
    \item LLMs assisted in writing parts of the code for the finite-sample experiments.
    \item In \Cref{sec:probit-linear-finite-sample}, due to the complexity of the presentation and the multiple levels of notation involved, LLMs assisted in formalizing parts of the exposition more rigorously to avoid notational conflicts and ambiguities.
\end{enumerate}
All AI-assisted outputs and revisions were carefully reviewed and verified by the authors. The theoretical contributions and experimental analyses were developed and carried out by the authors.

\section{Theoretical roadmap}
The roadmap below summarizes the identification, intervention-complexity,
and statistical results, with parenthetical letters indicating the
appendices containing their proofs or detailed analyses.
\vspace{-1em}
\begin{figure}[H]
\label{sec:roadmap}
\begingroup
\renewcommand{\sfdefault}{lmss}
\providecommand{\RoadmapRef}[2]{\hyperref[#1]{#2~\ref*{#1}}}
\providecommand{\RoadmapProof}[1]{\hyperref[#1]{\ref*{#1}}}
\definecolor{deepblue}{RGB}{33,95,154}
\definecolor{roadmapFill}{HTML}{F1F5F8}
\def\RoadmapVerticalGap{3mm}
\hypersetup{linkcolor=deepblue,citecolor=deepblue,urlcolor=deepblue,filecolor=deepblue}
\begin{tikzpicture}[
  x=1cm,y=1cm,
  font=\sffamily\fontsize{9.5}{11.5}\selectfont,
  result/.style={draw=black,line width=.8pt,fill=roadmapFill,
    rounded corners=2pt,text=black,align=center,
    text width=2.75cm,minimum height=1.30cm,inner xsep=4pt,inner ysep=5pt},
  support/.style={draw=black,line width=.5pt,fill=white,
    rounded corners=2pt,text=black,align=center,
    text width=2.75cm,minimum height=.84cm,inner xsep=4pt,inner ysep=4pt},
  statistical/.style={support,text width=2.15cm,minimum height=1.30cm},
  flow/.style={-{Stealth[length=4.5pt,width=4pt]},draw=black,line width=.8pt},
  dependency/.style={-{Stealth[length=4pt,width=3.5pt]},draw=black,line width=.55pt},
  heading/.style={anchor=west,font=\sffamily\bfseries\fontsize{10}{12}\selectfont,text=black},
  index/.style={fill=white,text=black,inner sep=2pt,font=\sffamily\fontsize{9}{11}\selectfont}
]

\node[result] (residual) at (0,0)
  {\textbf{Residuals and}\\\textbf{target signatures}\\[3pt]
   \RoadmapRef{thm:residual-identification}{Thm.}~(\RoadmapProof{app:proof-residual-identification})};
\node[result] (sink) at (3.5,0)
  {\textbf{Current-sink}\\\textbf{characterization}\\[3pt]
   \RoadmapRef{thm:sink-characterization}{Thm.}~(\RoadmapProof{app:proof-sink-theorem})};
\node[result] (full) at (7,0)
  {\textbf{Full causal}\\\textbf{identification}\\[3pt]
   \RoadmapRef{thm:full-identification}{Thm.}~(\RoadmapProof{app:proof-full-identification})};
\node[result] (count) at (10.5,0)
  {\textbf{Optimal count}\\\textbf{of environments}\\[3pt]
   \RoadmapRef{cor:environment-count}{Cor.}~(\RoadmapProof{app:environment-lower-bound})};

\draw[flow] (residual) -- (sink);
\draw[flow] (sink) -- (full);
\draw[flow] (full) -- (count);

\node[support,anchor=south] (trf) at ($(sink.north)+(0,\RoadmapVerticalGap)$)
  {TRF regimes\\[3pt]
   \RoadmapRef{prop:nonlinear-trf}{Prop.}~(\RoadmapProof{app:nonlinear-trf})};
\node[support,anchor=south] (lower) at ($(count.north)+(0,\RoadmapVerticalGap)$)
  {Design lower bound\\[3pt]\RoadmapRef{prop:signature-collisions}{Prop.}};
\node[support,anchor=north] (atomic) at ($(residual.south)+(0,-\RoadmapVerticalGap)$)
  {Atomic\\identification\\[3pt]
   \RoadmapRef{prop:atomic-trf-free}{Prop.}~(\RoadmapProof{app:atomic-design})};

\node[heading] at ($(trf.north)+(-5,.45)$) {Identification and intervention complexity};

\draw[dependency] (trf.south) -- (sink.north);
\draw[dependency] (lower.south) -- (count.north);
\draw[dependency] (residual.south) -- (atomic.north);

\coordinate (statheading) at ($(atomic.south)+(0,-.45)$);
\node[heading] at ($(statheading)+(-1.50,-1.5mm)$) {Statistical theory};
\coordinate (interface) at ($(statheading)+(5.3,-.50)$);

\node[statistical,anchor=north] (constructive) at ($(interface)+(-5.3,-\RoadmapVerticalGap)$)
  {Constructive\\recovery\\[3pt]\RoadmapRef{thm:controlled-graph-final}{Thm.}~(\RoadmapProof{sec:probit-linear-finite-sample})};
\node[statistical,anchor=north] (quadratic) at ($(interface)+(-2.65,-\RoadmapVerticalGap)$)
  {Atomic-model\\guarantee\\[3pt]\RoadmapRef{cor:selective-finite-sample}{Cor.}~(\RoadmapProof{app:finite-sample})};
\node[statistical,anchor=north] (distribution) at ($(interface)+(0,-\RoadmapVerticalGap)$)
  {Distributional\\theory\\[3pt]\RoadmapRef{sec:mmd-upper}{App.}};
\node[statistical,anchor=north] (robust) at ($(interface)+(3.1,-\RoadmapVerticalGap)$)
  {Robust\\recovery\\[3pt]\RoadmapRef{thm:robust-outer-set}{Thm.}~(\RoadmapProof{sec:robust-selective})};
\node[statistical,anchor=north] (sample) at ($(interface)+(5.75,-\RoadmapVerticalGap)$)
  {Sample\\lower bounds\\[3pt]\RoadmapRef{thm:le-cam}{Thm.}~(\RoadmapProof{sec:lower})};

\draw[draw=black,line width=.55pt]
  (full.south) -- (full.center |- interface) -- (interface);
\draw[dependency] (interface) -- (distribution.north);
\draw[dependency] (interface) -- (constructive.center |- interface) -- (constructive.north);
\node[index] at (full.center |- statheading) {\RoadmapRef{ass:population-interface}{Ass.}};
\draw[dependency] (distribution.east) -- node[index,above=2pt]
  {\RoadmapProof{lem:embedding-concentration}} (robust.west);

\end{tikzpicture}
\endgroup
\end{figure}

\section{Glossary of key concepts}
\label{sec:glossary}
\begingroup
\makeatletter
\let\GlossaryMakeCaption\LT@makecaption
\long\def\LT@makecaption#1#2#3{%
  \GlossaryMakeCaption{#1}{\normalsize #2}{\normalsize #3}}
\makeatother
\small
\setlength{\LTcapwidth}{\linewidth}
\setlength{\tabcolsep}{5pt}
\renewcommand{\arraystretch}{1.06}
\setlength{\LTleft}{0pt}
\setlength{\LTright}{0pt}
\setlength{\LTpre}{5pt}
\setlength{\LTpost}{5pt}
\providecommand{\GlossaryRef}[2]{\hyperref[#1]{#2~\ref*{#1}}}
\begin{longtable}{@{}
  >{\raggedright\arraybackslash}p{\dimexpr.19\linewidth-.76\tabcolsep\relax}
  >{\raggedright\arraybackslash}p{\dimexpr.68\linewidth-2.56\tabcolsep\relax}
  >{\raggedright\arraybackslash}p{\dimexpr.13\linewidth-.68\tabcolsep\relax}@{}}
\caption{Key concepts. Reading pointers link to the corresponding definitions and analyses.}\label{tab:concept-glossary}\vspace{-0.5em}\\
\toprule
\textbf{Term} & \textbf{Meaning, role and intuition} & \textbf{References} \\
\midrule
\endfirsthead
\multicolumn{3}{@{}l}{\textit{Table~\ref{tab:concept-glossary} continued}}\\[4pt]
\toprule
\textbf{Term} & \textbf{Meaning, role and intuition} & \textbf{References} \\
\midrule
\endhead
\midrule
\multicolumn{3}{r@{}}{\footnotesize\textit{Continued on the next page}}\\
\endfoot
\bottomrule
\endlastfoot
\textbf{Residual chart}
& The inverse map \(q=F^{-1}\circ g^{-1}\) places observations from all environments in the factual model's residual coordinates. Factual observations yield independent uniform \(\mathbf U=q(\mathbf X)\); interventional observations yield \(\mathbf V=q(\mathbf X^{(e)})\). Non-targeted nodes have equal residual values within each pair.
& \GlossaryRef{eq:solution-map}{Equation}\newline \GlossaryRef{eq:pair-support}{Equation}\newline \GlossaryRef{fig:placeholder}{Figure} \\
\addlinespace[6pt]
\textbf{Paired support}
& The support \(\calM_e\) of \((\mathbf U,\mathbf V)\) is determined by \(u_i=v_i\) for non-targeted nodes. The paired law has a positive density in the coordinates of this set. These equalities provide constraints for recovering the residual chart.
& \GlossaryRef{eq:pair-support}{Equation}\newline \GlossaryRef{fig:placeholder}{Figure}\newline \GlossaryRef{lem:full-support-lifting}{Lemma} \\
\addlinespace[6pt]
\textbf{Target signature}
& The binary vector \(\bsigma_i\) records whether node \(i\) is targeted in each environment. Each environment contributes one bit. Distinct nonzero signatures distinguish nodes and let us align their residual coordinates across environments.
& \GlossaryRef{eq:pair-support}{Equation}\newline \GlossaryRef{sec:minimum-code}{Section}\newline \GlossaryRef{app:proof-sink-theorem}{Section} \\
\addlinespace[6pt]
\textbf{Minimum-code chart}
& Among invertible charts that give independent uniform factual coordinates and satisfy the paired equalities specified by a binary target matrix, minimize the matrix's number of ones. This recovers residual coordinates and signatures using the fewest target assignments for the given environments.
& \GlossaryRef{sec:minimum-code}{Section}\newline \GlossaryRef{thm:residual-identification}{Theorem}\newline \GlossaryRef{app:proof-residual-identification}{Section} \\
\addlinespace[6pt]
\textbf{Environment ratio}
& The ratio \(r_e=p_e/p_0\) compares interventional and factual densities in residual coordinates. Since \(p_0\equiv1\), it equals the intervention residual density. Its factorization into targeted-node contributions persists after marginalizing sinks and supports recursive construction of conditional CDFs.
& \GlossaryRef{sec:ratio-factorization}{Section}\newline \GlossaryRef{app:ratio-identities}{Section}\newline \GlossaryRef{app:proof-sink-theorem}{Section} \\
\addlinespace[6pt]
\textbf{Fiber normalizer}
& Fixing the other active coordinates and varying \(u_j\) traces a coordinate fiber. Integrating \(r_e^R\) along it gives the normalizer. On almost every fiber, dividing by this integral gives a conditional density; accumulating that density up to \(u_j\) gives the conditional CDF.
& \GlossaryRef{sec:foliation}{Section}\newline \GlossaryRef{lem:conditional-cdf-class}{Lemma}\newline \GlossaryRef{sec:independent-sample-construction}{Section} \\
\addlinespace[6pt]
\textbf{Common oriented foliation}
& For fixed \(j,R\), two conditional-CDF classes are related almost everywhere by one increasing relabeling of their values throughout the active domain. This describes shared level sets and their ordering. At a targeted current sink, gradients are normal to those sets; replacement distributions rescale them pointwise by positive factors, preserving their direction.
& \GlossaryRef{def:foliation}{Definition}\newline \GlossaryRef{app:proof-sink-theorem}{Section}\newline \GlossaryRef{sec:independent-sample-construction}{Section} \\
\addlinespace[6pt]
\textbf{Terminal-response faithfulness (TRF)}
& For every ancestor-closed set, each non-sink has a current sink descendant whose value depends nontrivially on the non-sink's residual. Thus an upstream influence remains visible at a terminal node throughout peeling, providing a signal for the CDF comparisons to exclude non-sinks.
& \GlossaryRef{ass:trf}{Assump.}\newline \GlossaryRef{app:proof-sink-theorem}{Section}\newline \GlossaryRef{app:nonlinear-trf}{Section}\newline \GlossaryRef{app:trf-cancellation}{Section} \\
\addlinespace[6pt]
\textbf{Conditional-foliation peeling (CFP)}
& The procedure identifies current sinks using identity CDFs in non-targeting environments and common oriented foliations in targeting environments. It recovers each sink's endogenous coordinate and marginalizes its residual, then repeats. Reversing the removal order gives a causal order; the inverse recovered map reveals direct edges.
& \GlossaryRef{sec:peeling}{Section}\newline \GlossaryRef{alg:population-cfp}{Algorithm}\newline \GlossaryRef{fig:CFP}{Figure}\newline \GlossaryRef{app:proof-full-identification}{Section} \\
\end{longtable}
\endgroup

\section{Related work}
\label{sec:related-work}
\raggedbottom

\paragraph{Paired changes.}
Paired methods use sample correspondence to turn unchanged mechanisms into
observable invariances.  Sparse before--after perturbations identify latent
blocks from target-overlap patterns \citep{ahuja2022sparse}, while random atomic
interventions identify nonlinear latent variables and their causal model
\citep{brehmer2022weakly}.  Arbitrary target sets support recovery of causal
abstractions, with finer resolution supplied by singleton intersections
\citep{li2025causal}; support geometry gives related atomic and block-affine
guarantees \citep{ahuja2023interventional}.  We consider same-unit pairs with
hidden multi-node targets and replacement distributions that vary across
node--environment pairs.  The signature matrix may have arbitrary rank and
nested columns.  The recovery target is the nonlinear
endogenous representation together with the full DAG.

\paragraph{Unpaired nonlinear identification.}
Unpaired methods exchange sample correspondence for additional environment
structure or distributional variation.  Two atomic domains per node, together
with supplied groups that share a target, identify variables up to componentwise
diffeomorphism and the DAG up to isomorphism
\citep{vonkugelgen2023nonparametric}.  Causal Component Analysis takes the DAG
and target sets as observed and identifies components under atomic
interventions or target blocks under repeated multi-target regimes
\citep{liang2023causal}.  Score-based causal representation learning recovers
variables and graph from two
stochastic hard interventions per node with latent target groupings
\citep{varici2025scorebased}.  General-environment results recover the DAG under
nonparametric mixing while identifying some variables only up to
transformations that involve surrounding parents \citep{ng2025general};
mechanism-sparsity objectives yield partial or,
under a graph condition, complete disentanglement for temporally mediated
effects \citep{lachapelle2026mechanism}.  Hidden single-node interventions also
identify Gaussian linear SCMs behind nonlinear decoders
\citep{buchholz2023learning}.  Our result instead uses same-unit pairing to
recover hidden multi-target signatures and resolves the nonlinear variables and
matched DAG from the same paired laws.

\paragraph{Multi-target and auxiliary environments.}
Multi-target identifiability depends jointly on the observation interface and
the requested recovery target. Under linear mixing, variance diversity
identifies variables from multi-node interventions \citep{bing2024multinode},
and hard versus soft interventions support different targets under their
respective diversity conditions \citep{varici2024unknown}. General unpaired
environments identify a linear DAG while some variables remain mixed with
surrounding parents; the nonlinear extension uses supplied groups of
environments with a shared target and retains the same ambiguity
\citep{jin2024general}. Linear disentanglement from nodewise coverage
\citep{squires2023linear}, multi-view conditional-CDF uniformization
\citep{yao2024multiview}, and observed-SCM graph recovery from auxiliary
Gaussian-noise rescalings \citep{montagna2026identifiability} provide distinct
data and recovery interfaces.

The number of intervention environments is a further design consideration.
For $d\ge2$ directly observed variables with known multi-node targets, the
tight worst-case bound is $\lfloor\log_2 d\rfloor+1$ experiments, counting
passive observation when used \citep{eberhardt2005number}. In causal
representation learning, logarithmic target-set designs give finite-sample
recovery of variables, targets, and the DAG in a linear factor--SEM
\citep{lee2026beyond}. Our result addresses this design question with
same-unit factual--interventional pairs, an unknown nonlinear decoder, and
hidden multi-node targets. Under our structural, support, and TRF conditions,
these pairs identify the endogenous variables and their full DAG up to
causal equivalence. The exact minimax count is
$\lceil\log_2(d+1)\rceil$ labeled interventional environments for $d\ge2$,
excluding the factual environment.

\Cref{tab:closest-work} positions the closest results by the information exposed
to the learner and the causal object each method identifies.  We recover
nonlinear variables and their matched DAG from same-unit pairs with hidden
multi-node targets and heterogeneous replacement distributions.

\begin{table*}[t]
\centering
\caption{Closest identifiability results by data interface, intervention information, model class, and recovery target.
\textcolor{MyBlue}{Blue $\checkmark$} marks recovered/identified quantities; 
\textcolor{MyRose}{red $\checkmark$} marks information assumed known or given; 
\Xmark\ means not recovered; elsewhere, \NA\ means not applicable or not separately specified.}
\label{tab:closest-work}

\fontsize{11}{12}\selectfont
\renewcommand{\arraystretch}{1.12}
\setlength{\tabcolsep}{1.7pt}

\begin{adjustbox}{max width=\textwidth}
\begin{tabular}{
@{}l
ccccc
@{\gsep}
cc
@{\gsep}
ccc
@{\gsep}
l@{}
}

\toprule

\multirow{2}{*}{\textbf{Work}}
&
\multicolumn{5}{c}{\textbf{Data / interventions}}
&
\multicolumn{2}{c}{\textbf{Model}}
&
\multicolumn{3}{c}{\textbf{Identifiability}}
&
\multirow{2}{*}{\textbf{\qquad \quad ~ Condition}}
\\[-1pt]

\cmidrule(lr){2-6}
\cmidrule(lr){7-8}
\cmidrule(lr){9-11}

&
\textbf{P/U}
&
\textbf{Int.}
&
\textbf{Type}
&
\textbf{Tgt.}
&
\textbf{Aux.}
&
\textbf{Map}
&
\textbf{Causal}
&
\textbf{Vars.}
&
\textbf{DAG}
&
\textbf{Extra / qual.}
&
\\

\midrule

\WorkCell{eberhardt2005number}
& \NA
& MT
& perf.
& \Rcheck
& \NA
& \NA
& CBN
& \Rcheck
& \Bcheck
& \NA
& Log.\ designs; CI oracle
\\

\WorkCell{brehmer2022weakly}
& P
& A
& perf.
& \NA
& \NA
& dec.
& NL-SCM
& \Bcheck
& \Bcheck
& SCM
& Atomic coverage
\\

\WorkCell{vonkugelgen2023nonparametric}
& U
& A
& perf.
& ?
& \NA
& mix.
& NL-SCM
& \Bcheck
& \Bcheck
& \NA
& $2$ discr.\ perf./node + meta.
\\

\WorkCell{liang2023causal}
& U
& A/MT
& perf.
& \Rcheck
& \NA
& mix.
& NL-CBN
& A:\,\BcheckSub{comp.}
& \Rcheck
& MT:\,blk.
& Discr.\ + MT blk.\ coverage
\\

\WorkCell{bing2024multinode}
& U
& MT
& \NA
& \NA
& \NA
& L-mix.
& NL-ANM
& \Bcheck
& \Xmark
& \NA
& Variance diversity
\\

\WorkCell{varici2024unknown}
& U
& MT
& H/S
& ?
& \NA
& L-mix.
& gen.-SCM
& \BcheckSup{H}
& \BcheckSup{H}
& anc.$^{\mathrm{S}}$
& Diverse environments
\\

\WorkCell{jin2024general}
& U
& Gen.
& \NA
& \NA
& \NA
& L-mix.
& L-SCM
& \BcheckSub{SNA}
& \Bcheck
& \NA
& $K\!\geq\! d$; nodewise diversity
\\

\WorkCell{li2025causal}
& P
& Sub.
& \NA
& \NA
& \NA
& \NA
& NL-CRL
& \Xmark
& \Xmark
& abstr.
& Singleton $\cap$ refine variables
\\

\WorkCell{varici2025scorebased}
& U
& A
& hard
& ?
& \NA
& gen.-map
& NL-SCM
& \Bcheck
& \Bcheck
& \NA
& two hard interventions/node
\\

\WorkCell{ng2025general}
& U
& Gen.
& \NA
& \NA
& \NA
& mix.
& NL-SCM
& \BcheckSub{SPM}
& \Bcheck
& \NA
& Third-derivative changes
\\

\WorkCell{lachapelle2026mechanism}
& U
& MT
& \NA
& ?
& temp.
& NL-mix.
& temp.\ eff.
& \multicolumn{3}{c}{partial $\rightarrow$ complete$^{\dagger}$}
& Mechanism sparsity
\\

\WorkCell{lee2026beyond}
& U
& MT
& \NA
& ?
& \NA
& L-fact.
& SEM
& \Bcheck
& \Bcheck
& targets
& Log.\ designs; 2 scales/design
\\

\specialrule{0.7pt}{2pt}{1.5pt}

\textbf{Ours}
& \textbf{P}
& \textbf{MT}
& \NA
& \textbf{hidden}
& \NA
& \textbf{dec.}
& \textbf{NL-SCM}
& \BcheckSub{endog.}
& \BcheckSub{full}
& \NA
& \textbf{min-code + ratios + opt.\ log}
\\

\bottomrule
\end{tabular}
\end{adjustbox}

\vspace{4pt}

\begin{minipage}{\textwidth}
\scriptsize
\raggedright
\textit{Key.}
\textbf{P/U:} paired/unpaired samples; 
\textbf{Int.:} intervention class; 
\textbf{Tgt.:} target information; 
\textbf{Aux.:} auxiliary information; 
\textbf{A/MT:} atomic/multi-target; 
\textbf{Gen.:} general; 
\textbf{Sub.:} subset;  
\textbf{H/S:} hard/soft; 
\textbf{temp.:} temporal auxiliary observations; 
\textbf{NL/L:} nonlinear/linear; 
\textbf{ANM:} additive-noise model;
\textbf{dec./mix./fact.:} decoder/mixing/factor; 
\textbf{SCM/CBN/SEM/CRL:} structural causal model / causal Bayesian network / structural equation model / causal representation learning; 
\textbf{comp.:} componentwise ambiguity; 
\textbf{blk.:} block ambiguity; 
\textbf{anc.:} ancestors; 
\textbf{SNA/SPM:} surrounded-node ambiguity / surrounding-parent mixing;  
\textbf{abstr.:} abstraction;
\textbf{endog.:} endogenous. 
$^\dagger$ Complete recovery holds under the stated graph condition.
\end{minipage}

\end{table*}
\section{Residual and signature identification}
\label{app:proof-residual-identification}

\paragraph{Noise normalization.} We first justify the uniform-noise representation used in \Cref{sec:2.1}. Let $\widetilde U_1,\dots,\widetilde U_d$ be independent exogenous variables with strictly positive $C^1$ densities on open intervals $J_i$ and CDFs $F_{\widetilde U_i}$. Assume the original mechanisms $\widetilde f_i$ satisfy the $C^2$ regularity and structural activity conditions of \Cref{sec:2.1}, and that for each parent value the noise map $\widetilde u_i\mapsto\widetilde f_i(z_{\operatorname{pa}(i)},\widetilde u_i)$ is a strictly increasing diffeomorphism from $J_i$ onto the same fixed interval $I_i$. Each $F_{\widetilde U_i}:J_i\to(0,1)$ is a strictly increasing $C^2$ diffeomorphism. Define
$$
U_i=F_{\widetilde U_i}(\widetilde U_i),\qquad
f_i(z_{\operatorname{pa}(i)},u_i)
=\widetilde f_i\!\left(z_{\operatorname{pa}(i)},
F_{\widetilde U_i}^{-1}(u_i)\right).
$$
The transformed noises are independent $\operatorname{Unif}(0,1)$ variables. Composing each mechanism with the corresponding inverse CDF leaves the endogenous variables unchanged while preserving $C^2$ regularity, fixed conditional supports, and structurally active parents.

Under the interventions of \Cref{sec:2.2}, the same replacement draws produce the same endogenous variables. At untargeted nodes, sharing $\widetilde U_i$ is equivalent to sharing $U_i$. With the same observation map $g$, the factual law $P_0$ and every paired law $P_e^{\mathrm{pair}}$ are therefore unchanged. In the original noise coordinates, the paired support consists of pairs $(\widetilde u,\widetilde v)$ satisfying $\widetilde u_{S_e^c}=\widetilde v_{S_e^c}$. The coordinatewise CDF map sends this support onto $\mathcal M_e$. In the free support coordinates, its Jacobian determinant is positive, so an intrinsic paired density that is positive almost everywhere before the transformation remains positive almost everywhere after it.

The coordinate change also preserves the response structure needed for TRF. Let $\widetilde F_\ell^R$ denote the original solution coordinate on an ancestor-closed active set $R$. At corresponding noise values,
$$
\partial_{u_j}F_\ell^R(u_R)
=
\partial_{\widetilde u_j}\widetilde F_\ell^R(\widetilde u_R)
\left(F_{\widetilde U_j}^{-1}\right)'(u_j),
\qquad
\widetilde u_i=F_{\widetilde U_i}^{-1}(u_i).
$$
Because the inverse-CDF derivative is everywhere positive, each partial derivative vanishes identically exactly when the original one does, so TRF is preserved. 

\paragraph{Proof roadmap.} We now prove \Cref{thm:residual-identification} in the standardized residual coordinates. The proof isolates the three ingredients behind residual identification:
1) full-support lifting, 2) minimum-code signature matching, 3) and rigidity of
product-uniform triangular maps. Intuitively, paired invariances first extend to the full paired support, yielding Jacobian zeros. Minimum code weight then aligns the target signatures and yields a triangular map after reordering. Finally, product uniformity leaves only coordinate reflections.
Throughout this appendix, $\supp(a)$ and
$\|a\|_0$ denote the support and Hamming weight of a binary vector $a$; for a binary matrix,
$\|\bLambda\|_0:=\sum_{j=1}^d\|\blambda_j\|_0$ is the elementwise Hamming
weight.  We use the intrinsic measure $\mu_e$ on $\calM_e$ defined in
\Cref{sec:problem}. 

\begin{lemma}[Full-support lifting]
\label{lem:full-support-lifting}
Fix an environment $e$ and an output coordinate $j$.  Let
$T:(0,1)^d\to\R^d$ be continuous.  If
$T_j(\mathbf U)=T_j(\mathbf V)$ almost surely under environment $e$, then
\begin{equation}
    T_j(u)=T_j(v) \qquad \text{for every }(u,v)\in\calM_e.
    \label{eq:pointwise-pair-invariance}
\end{equation}
If $T$ is $C^1$, then
\begin{equation}
    i\in S_e \quad\Longrightarrow\quad
    \partial_{u_i}T_j\equiv0.
    \label{eq:target-derivative-zero}
\end{equation}
\end{lemma}

\begin{proof}
Let $p_e^{\mathrm{pair}}$ be the density of $(\mathbf U,\mathbf V)$ with respect to $\mu_e$.
By assumption, $
        p_e^{\mathrm{pair}}(u,v)>0
        $ for $\mu_e$-almost every $(u,v)\in\calM_e$.
Fix an output coordinate $j$ and define the nonnegative continuous function
    \begin{equation*}
        \Delta_j(u,v):=\big(T_j(u)-T_j(v)\big)^2,
        \qquad (u,v)\in\calM_e.
    \end{equation*}
The almost-sure equality in the lemma is equivalent to
\begin{equation}
    0
    =\E\big[\Delta_j(\mathbf U,\mathbf V)\big] 
    =\int_{\calM_e}\Delta_j(u,v)
      p_e^{\mathrm{pair}}(u,v)\,\dif\mu_e(u,v).
    \label{eq:pair-difference-zero-integral}
\end{equation}

Suppose, for contradiction, that
$\Delta_j(u^\circ,v^\circ)>0$ at some point of $\calM_e$.  Continuity of
$\Delta_j$ in the relative topology gives a relatively open neighborhood
$O\subset\calM_e$ of $(u^\circ,v^\circ)$ and a number
$\varepsilon>0$ such that
\begin{equation}
    \Delta_j(u,v)\geq\varepsilon
    \qquad\text{for every }(u,v)\in O.
    \label{eq:positive-pair-neighborhood}
\end{equation}
The parametrization $\iota_e$ in \Cref{sec:problem} is a homeomorphism onto
$\calM_e$.  Hence $\iota_e^{-1}(O)$ is a nonempty open subset of
$(0,1)^d\times(0,1)^{S_e}$ and has positive Lebesgue measure.  By the
definition $\mu_e=(\iota_e)_\#\mathrm{Leb}^{d+|S_e|}$,
\begin{equation}
    \mu_e(O)=\mathrm{Leb}^{d+|S_e|}(\iota_e^{-1}(O))>0.
    \label{eq:positive-relative-open-measure}
\end{equation}
For $n\geq1$, set $O_n:=O\cap\{(u,v):p_e^{\mathrm{pair}}(u,v)\geq 1/n\}.$

Because $p_e^{\mathrm{pair}}>0$ almost everywhere on $O$,
$O\setminus\bigcup_{n\geq1}O_n$ is $\mu_e$-null. Equation \ref{eq:positive-relative-open-measure} and countable subadditivity imply
that $\mu_e(O_n)>0$ for at least one $n$.  For that $n$,
\begin{equation}
    \int_O p_e^{\mathrm{pair}}(u,v)\,\dif\mu_e(u,v)
    \geq \frac{1}{n}\mu_e(O_n)>0.
    \label{eq:positive-pair-neighborhood-mass}
\end{equation}
Combining \eqref{eq:positive-pair-neighborhood} and
\eqref{eq:positive-pair-neighborhood-mass} yields
    \begin{equation*}
        \int_{\calM_e}\Delta_j p_e^{\mathrm{pair}}\,\dif\mu_e
        \geq
        \varepsilon\int_O p_e^{\mathrm{pair}}\,\dif\mu_e
        >0,
    \end{equation*}
contradicting \eqref{eq:pair-difference-zero-integral}.  Therefore
$\Delta_j\equiv0$ on $\calM_e$, which proves
\eqref{eq:pointwise-pair-invariance}.

For the differential conclusion, fix an arbitrary
$u\in(0,1)^d$ and an arbitrary target coordinate $i\in S_e$.  Choose
$\delta>0$ such that $u_i+t\in(0,1)$ whenever $|t|<\delta$, and set $v(t):=u+t\mathbf e_i, ~|t|<\delta.$
Because $i\in S_e$, the curve satisfies
$u_{S_e^{\mathrm c}}=v(t)_{S_e^{\mathrm c}}$, hence $(u,v(t))\in\calM_e$.  The pointwise
identity already proved gives
    \begin{equation*}
        T_j(v(t))=T_j(u)
        \qquad\text{for every }|t|<\delta.
    \end{equation*}
The left side is differentiable at $t=0$, and the chain rule gives
    \begin{equation*}
        0
        =\left.\frac{\dif}{\dif t}T_j(v(t))\right|_{t=0}
        =\mathrm{D}T_j(u)\mathbf e_i
        =\partial_{u_i}T_j(u).
    \end{equation*}
Since $u$ was arbitrary, $\partial_{u_i}T_j\equiv0$, proving
\eqref{eq:target-derivative-zero}.
\end{proof}

\begin{lemma}[Jacobian--code containment]
\label{lem:jacobian-code-containment}
Let $(h,\bLambda)$ be feasible for
\eqref{eq:min-code-objective}--\eqref{eq:pair-invariance}, put
$T=h\circ q^{-1}$, and let $\blambda_j$ be column $j$ of $\bLambda$.  Then
\begin{equation}
    \partial_{u_i}T_j\not\equiv0
    \quad\Longrightarrow\quad
    \supp(\bsigma_i)\subseteq\supp(\blambda_j).
    \label{eq:appendix-jacobian-containment}
\end{equation}
Moreover, every feasible pair obeys
\begin{equation}
    \|\bLambda\|_0\geq\|\bSigma\|_0.
    \label{eq:code-weight-lower-bound}
\end{equation}
\end{lemma}

\begin{proof}
Fix input coordinate $i$, output coordinate $j$, and environment
$e\in\supp(\bsigma_i)$.  By definition of the true signature,
$e\in\supp(\bsigma_i)$ is equivalent to $i\in S_e$.  If $\lambda_{ej}=0$, the
feasibility constraint \eqref{eq:pair-invariance} states that $\E_{P_e^{\mathrm{pair}}}
           \big[(h_j(\mathbf X)-h_j(\mathbf X^{(e)}))^2\big]=0.$
In true residual coordinates this is
$T_j(\mathbf U)=T_j(\mathbf V)$ almost surely.  Applying
\Cref{lem:full-support-lifting} therefore gives
\begin{equation}
    \lambda_{ej}=0\ \text{ and }\ e\in\supp(\bsigma_i)
    \quad\Longrightarrow\quad
    \partial_{u_i}T_j\equiv0.
    \label{eq:single-environment-containment-implication}
\end{equation}
Taking the contrapositive of
\eqref{eq:single-environment-containment-implication} for each
$e\in\supp(\bsigma_i)$ gives
    \begin{align*}
        \partial_{u_i}T_j\not\equiv0
        &\quad\Longrightarrow\quad \lambda_{ej}=1
           \quad\text{for every }e\in\supp(\bsigma_i) \\
        &\quad\Longrightarrow\quad
        \supp(\bsigma_i)\subseteq\supp(\blambda_j),
    \end{align*}
which is \eqref{eq:appendix-jacobian-containment}.

For the weight lower bound, fix an arbitrary
$u^\circ\in(0,1)^d$.  Since $T$ is a $C^1$ diffeomorphism, the inverse
function theorem gives
\begin{equation}
    \det \mathrm{D}T(u^\circ)\ne0.
    \label{eq:matching-nonzero-determinant}
\end{equation}
The Leibniz expansion is
\begin{equation}
    \det \mathrm{D}T(u^\circ)
    =\sum_{\pi\in\mathfrak S_d}
       \sgn(\pi)
       \prod_{i=1}^d
       \partial_{u_i}T_{\pi(i)}(u^\circ).
    \label{eq:matching-leibniz-expansion}
\end{equation}
If every product in \eqref{eq:matching-leibniz-expansion} were zero, then
the determinant would be zero, contradicting
\eqref{eq:matching-nonzero-determinant}.  Hence there exists a permutation
$\pi\in\mathfrak S_d$ such that
    $
        \prod_{i=1}^d
           \partial_{u_i}T_{\pi(i)}(u^\circ)\ne0.
    $
The selected product is nonzero, so every factor is nonzero.  Hence, for each
$i$,
    \begin{equation*}
        \partial_{u_i}T_{\pi(i)}(u^\circ)\ne0
        \quad\Longrightarrow\quad
        \partial_{u_i}T_{\pi(i)}\not\equiv0.
    \end{equation*}
The nonzero value at $u^\circ$ shows that each matched derivative is a nonzero
function on the cube.  Thus the global containment implication
\eqref{eq:appendix-jacobian-containment} applies to every matched pair.
Applying \eqref{eq:appendix-jacobian-containment} coordinate by coordinate
gives
\begin{equation}
    \supp(\bsigma_i)\subseteq\supp(\blambda_{\pi(i)}),
    \qquad i=1,\ldots,d.
    \label{eq:matched-support-inclusions}
\end{equation}
Taking cardinalities in \eqref{eq:matched-support-inclusions}, summing, and
using bijectivity of $\pi$ yields
$$
    \|\bSigma\|_0
    =\sum_{i=1}^d\|\bsigma_i\|_0 \leq\sum_{i=1}^d\|\blambda_{\pi(i)}\|_0 
    =\sum_{j=1}^d\|\blambda_j\|_0 
    =\|\bLambda\|_0.
    $$
This is \eqref{eq:code-weight-lower-bound}.
\end{proof}

\begin{lemma}[Exact code matching]
\label{lem:exact-code-matching}
If $(h,\bLambda)$ is a global minimizer of the constrained problem
\eqref{eq:min-code-objective}--\eqref{eq:pair-invariance}, then for some permutation
$\pi$,
\begin{equation}
    \blambda_{\pi(i)}=\bsigma_i \qquad\text{for all }i\in[d].
    \label{eq:exact-code-matching}
\end{equation}
After applying this output permutation, any linear extension of strict
signature inclusion makes $\mathrm{D}T$ lower triangular.
\end{lemma}

\begin{proof}
The true pair $(q,\bSigma)$ is feasible.
Because $q(\mathbf X)=\mathbf U$ under the factual law and $\mathbf U\sim\mu_d$, $q_\#P_0=\mu_d,$
so \eqref{eq:joint-uniformity} holds.  If $\sigma_{ej}=0$, then
$j\notin S_e$.  The paired construction reuses $U_j$, and the factual
structural inverse applied to the counterfactual returns the same residual:
    \begin{equation*}
        q_j(\mathbf X)=U_j=V_j=q_j(\mathbf X^{(e)}).
    \end{equation*}
Thus every constraint in \eqref{eq:pair-invariance} also holds.  The assumed
nonzero, pairwise distinct true signatures ensure that $\bSigma$ belongs to
the admissible code class.  Consequently,
\begin{equation}
    \min_{(h,\bLambda)\ \mathrm{feasible}}\|\bLambda\|_0
    \leq\|\bSigma\|_0.
    \label{eq:true-code-upper-bound}
\end{equation}

On the other hand, \Cref{lem:jacobian-code-containment} applies to every
feasible pair and gives
\begin{equation}
    \|\bLambda\|_0\geq\|\bSigma\|_0.
    \label{eq:all-code-lower-bound}
\end{equation}
For a global minimizer, \eqref{eq:true-code-upper-bound} and
\eqref{eq:all-code-lower-bound} therefore force
\begin{equation}
    \|\bLambda\|_0=\|\bSigma\|_0.
    \label{eq:optimal-code-weight-equality}
\end{equation}

Let $\pi$ be the permutation selected from the nonzero determinant monomial
in the proof of \Cref{lem:jacobian-code-containment}.  Define the coordinate
gaps $\delta_i:=\|\blambda_{\pi(i)}\|_0-\|\bsigma_i\|_0,~ i\in[d].$
The support inclusions \eqref{eq:matched-support-inclusions} imply
$\delta_i\geq0$.  Moreover,
    \begin{align*}
        \sum_{i=1}^d\delta_i
        =\sum_{i=1}^d\|\blambda_{\pi(i)}\|_0
          -\sum_{i=1}^d\|\bsigma_i\|_0 
        =\|\bLambda\|_0-\|\bSigma\|_0  = 0,
    \end{align*}
where the final equality is
\eqref{eq:optimal-code-weight-equality}.  Since every $\delta_i\geq0$, the zero
sum gives $\delta_i=0$ for every $i$, hence $\|\blambda_{\pi(i)}\|_0=\|\bsigma_i\|_0
        ~\text{for every }i.$
Each $\supp(\bsigma_i)$ is a finite subset of
$\supp(\blambda_{\pi(i)})$ with the same cardinality.  The two supports are
therefore equal, and binary-valuedness gives $\blambda_{\pi(i)}=\bsigma_i~\text{for every }i,$
which proves \eqref{eq:exact-code-matching}.

For the triangular form, relabel the outputs by $\pi$
so that $\blambda_i=\bsigma_i$.  Then
\eqref{eq:appendix-jacobian-containment} becomes
\begin{equation}
    \partial_{u_k}T_i\not\equiv0
    \quad\Longrightarrow\quad
    \supp(\bsigma_k)\subseteq\supp(\bsigma_i).
    \label{eq:poset-triangularity}
\end{equation}
Define a strict partial order by $k\prec i
        ~\Longleftrightarrow~
        \supp(\bsigma_k)\subsetneq\supp(\bsigma_i).$

The signatures are pairwise distinct, so whenever $k\ne i$, the inclusion in
\eqref{eq:poset-triangularity} is strict.  Choose a linear extension of
$\prec$.  Apply the same reindexing to the matched input and output
coordinates; this simultaneous conjugation by a permutation preserves both
product-uniformity and the matched code identities.  In this common order, if
$k>i$ and $\partial_{u_k}T_i\not\equiv0$, then
\eqref{eq:poset-triangularity} would imply $k\prec i$, which requires
$k<i$, a contradiction.  Therefore
\begin{equation}
    \partial_{u_k}T_i\equiv0
    \qquad\text{whenever }k>i.
    \label{eq:global-lower-triangular-zeros}
\end{equation}
Equation \ref{eq:global-lower-triangular-zeros} says precisely that
$\mathrm{D}T(u)$ is lower triangular for every $u\in(0,1)^d$.
\end{proof}

\begin{lemma}[Dependence implied by a triangular Jacobian]
\label{lem:triangular-dependence}
Let $G:(0,1)^d\to\R^d$ be $C^1$ and suppose
$\partial_{u_k}G_i\equiv0$ whenever $k>i$.  Then there is a $C^1$ function
$g_i:(0,1)^i\to\R$ such that
\begin{equation*}
    G_i(u)=g_i(u_1,\ldots,u_i).
    \label{eq:triangular-coordinate-dependence}
\end{equation*}
\end{lemma}

\begin{proof}
Fix $i$ and two points $u,v\in(0,1)^d$ with
$u_{1:i}=v_{1:i}$.  Replace the tail coordinates of $u$ by those of $v$ one
at a time.  At the replacement of coordinate $k>i$, the fundamental theorem
of calculus gives
    \begin{equation*}
        G_i(\ldots,v_k,\ldots)-G_i(\ldots,u_k,\ldots)
        =\int_{u_k}^{v_k}\partial_{u_k}G_i(\ldots,t,\ldots)\,\dif t
        =0.
    \end{equation*}
After all tail coordinates have been replaced, we obtain $G_i(u)=G_i(v)$.
Thus $G_i$ is constant on every fiber of the projection
$u\mapsto u_{1:i}$.  Fix $c\in(0,1)^{d-i}$ and define
    $
        g_i(a):=G_i(a,c), a\in(0,1)^i.
    $

For $i=d$, $c$ is the unique empty tuple, so the same definition applies.
Fiber constancy gives $G_i(u)=g_i(u_{1:i})$, and restriction of the $C^1$
map $G_i$ to this fixed tail section gives $g_i\in C^1$.
\end{proof}

\begin{lemma}[Scalar uniform-preserving rigidity]
\label{lem:scalar-uniform-rigidity}
Let $\tau:(0,1)\to(0,1)$ be $C^1$ with $\tau'(t)\ne0$ for every $t$.
If $W\sim\Unif(0,1)$ and $\tau(W)\sim\Unif(0,1)$, then
\begin{equation}
    \tau(t)=t\quad\text{for all }t,
    \qquad\text{or}\qquad
    \tau(t)=1-t\quad\text{for all }t.
    \label{eq:scalar-uniform-rigidity}
\end{equation}
\end{lemma}

\begin{proof}
Continuity and nonvanishing of $\tau'$ on the connected interval imply that
$\tau'$ has a constant sign.  First suppose $\tau'>0$.  Strict monotonicity
then gives, for every $t\in(0,1)$,
    \begin{align*}
        \tau(t)
        &=\Pp\big(\tau(W)\leq\tau(t)\big)
          &&\text{because $\tau(W)$ is uniform} \\
        &=\Pp(W\leq t)
          &&\text{because $\tau$ is increasing} \\
        &=t.
    \end{align*}
If $\tau'<0$, then $\tau$ is strictly decreasing and $\tau(t) =\Pp\big(\tau(W)\leq\tau(t)\big) =\Pp(W\geq t) 
=1-t$.

These are the two alternatives in \eqref{eq:scalar-uniform-rigidity}.
\end{proof}

\begin{lemma}[Triangular product-uniform rigidity]
\label{lem:triangular-uniform-rigidity}
Let $T:(0,1)^d\to(0,1)^d$ be a $C^1$ diffeomorphism with lower-triangular
Jacobian.  If $T_\#\mu_d=\mu_d$, then there are fixed signs
$s_i\in\{-1,1\}$ such that
\begin{equation}
    T_i(u)=
    \begin{cases}
       u_i,&s_i=1,\\
       1-u_i,&s_i=-1.
    \end{cases}
    \label{eq:triangular-uniform-form}
\end{equation}
\end{lemma}

\begin{proof}
By \Cref{lem:triangular-dependence}, for each $i$ there is a $C^1$ map
$\tau_i$ such that
\begin{equation}
    T_i(u)=\tau_i(u_{1:i-1},u_i).
    \label{eq:triangular-tau-representation}
\end{equation}
Because $\mathrm{D}T(u)$ is lower triangular,
\begin{equation}
    \det \mathrm{D}T(u)=\prod_{k=1}^d\partial_{u_k}T_k(u).
    \label{eq:triangular-determinant-product}
\end{equation}
The diffeomorphism assumption gives $\det \mathrm{D}T(u)\ne0$ for every $u$.
Equation \ref{eq:triangular-determinant-product} therefore implies
\begin{equation}
    \partial_{u_i}T_i(u)\ne0
    \qquad\text{for every }i\text{ and every }u.
    \label{eq:nonzero-triangular-diagonal}
\end{equation}
For fixed $i$, the sign of $\partial_{u_i}T_i$ is a continuous map from the
connected cube to $\{-1,1\}$, and is therefore constant.  Denote this sign by
$s_i$.

Let $\mathbf U\sim\mu_d$.  We prove \eqref{eq:triangular-uniform-form} by
induction on $i$.  
For $i=1$, \eqref{eq:triangular-tau-representation} gives
$T_1(\mathbf U)=\tau_1(U_1)$.  The first marginal of $T(\mathbf U)$ is uniform because
$T_\#\mu_d=\mu_d$. Applying
\Cref{lem:scalar-uniform-rigidity} gives $T_1(\mathbf U)=U_1~\text{if }s_1=1$, ~$ T_1(\mathbf U)=1-U_1~\text{if }s_1=-1.$

Fix $i\geq2$ and assume that the claimed formula holds for
$T_1,\ldots,T_{i-1}$.  Put $\mathbf A:=\mathbf U_{1:i-1}$.  The induction hypothesis makes
the map $\mathbf A\longmapsto T_{1:i-1}(\mathbf U)$
a coordinatewise identity/reflection and hence a bimeasurable bijection.
Consequently, $\sigma(\mathbf A)=\sigma(T_{1:i-1}(\mathbf U)),$
so conditioning on either random vector gives the same conditional laws.

The output vector $T(\mathbf U)$ has the product-uniform law.  In particular,
$T_i(\mathbf U)$ is independent of $T_{1:i-1}(\mathbf U)$ and is uniform.  Therefore, for
Lebesgue-almost every $a\in(0,1)^{i-1}$,
\begin{equation*}
    \mathcal L\big(T_i(\mathbf U)\mid \mathbf A=a\big)
    =\mathcal L\big(\tau_i(a,U_i)\mid \mathbf A=a\big)
    =\tau_i(a,\cdot)_\#\Unif(0,1)
    =\Unif(0,1).
\end{equation*}
Here the middle equality uses independence of $U_i$ and
$\mathbf A=\mathbf U_{1:i-1}$, which gives
$\mathcal L(U_i\mid \mathbf A=a)=\Unif(0,1)$ for almost every $a$.
The derivative of $t\mapsto\tau_i(a,t)$ has the fixed sign $s_i$ by
\eqref{eq:nonzero-triangular-diagonal}.  Hence
there is a full-measure set $E_i\subset(0,1)^{i-1}$ such that, for every
$a\in E_i$, \Cref{lem:scalar-uniform-rigidity} gives simultaneously for
all $t\in(0,1)$,
\begin{equation}
    \tau_i(a,t)=
    \begin{cases}
        t,&s_i=1,\\
        1-t,&s_i=-1.
    \end{cases}
    \label{eq:conditional-scalar-rigidity}
\end{equation}
The set $E_i$ is dense: every nonempty open subset of
$(0,1)^{i-1}$ has positive Lebesgue measure.  For an arbitrary $a$, choose a
sequence $a_n\in E_i$ with $a_n\to a$.  Continuity of
$\tau_i$ in its first argument and
\eqref{eq:conditional-scalar-rigidity} imply the same formula at $a$.
This completes the induction for every $i$, proving
\eqref{eq:triangular-uniform-form} pointwise on the cube.
\end{proof}

\begin{proof}[Proof of \Cref{thm:residual-identification}]
Let $(h,\bLambda)$ be an arbitrary global minimizer and put $T=h\circ q^{-1}$.
By \Cref{lem:exact-code-matching}, choose $\pi$ such that
$\blambda_{\pi(i)}=\bsigma_i$ for every $i$.  Let $\Pi_\pi$ be the permutation
map defined by $(\Pi_\pi y)_i=y_{\pi(i)}$; then $\Pi_\pi T$ has matched input and
output labels.  Let $\Pi_Q$ simultaneously place those matched labels in a linear
extension of strict signature inclusion.  The conjugated map
\begin{equation}
    \overline T:=\Pi_Q\Pi_\pi T\Pi_Q^{-1}
    \label{eq:fully-relabelled-residual-map}
\end{equation}
has a lower-triangular Jacobian everywhere by
\eqref{eq:global-lower-triangular-zeros}.

The factual pushforward constraints give
    \begin{align*}
        T_\#\mu_d
        &=(h\circ q^{-1})_\#(q_\#P_0) \\
        &=h_\#P_0 \\
        &=\mu_d.
    \end{align*}
Permutation maps preserve $\mu_d$, so
$\overline T_\#\mu_d=\mu_d$.  By
\Cref{lem:triangular-uniform-rigidity}, there is a coordinatewise reflection
$\Refl_0$ such that $\overline T=\Refl_0$.  Solving
\eqref{eq:fully-relabelled-residual-map} for the successive relabelings gives
\begin{align*}
    \Pi_\pi T
    &=\Pi_Q^{-1}\Refl_0\Pi_Q
      =:\Refl_1, \notag\\
    T
    &=\Pi_\pi^{-1}\Refl_1 \notag\\
    &=(\Pi_\pi^{-1}\Refl_1\Pi_\pi)\Pi_\pi^{-1}
      =:\Refl\,\Pi,
\end{align*}
where $\Refl_1$ and $\Refl$ remain coordinatewise reflections because a
permutation only reorders their signs, and $\Pi:=\Pi_\pi^{-1}$ is a coordinate
permutation.  Since $T=h\circ q^{-1}$,
\begin{equation*}
    h=\Refl\circ\Pi\circ q.
\end{equation*}
The definition of $\Pi_\pi$ also shows that output coordinate $\pi(i)$ matches
true coordinate $i$, so the same $\Pi$ matches the recovered columns to the
true target signatures.
\end{proof}

\section{Environment ratios and marginal peeling}
\label{app:ratio-identities}

Ratio factorization isolates heterogeneous replacement distributions into nodewise
terms, and reverse-topological integration makes sink peeling exact.

\begin{lemma}[Reflection conjugacy]
\label{lem:reflection-conjugacy}
Let $\Refl:(0,1)^d\to(0,1)^d$ be a coordinatewise identity/reflection map and
let $\widetilde u=\Refl(u)$.  Conjugating the residual chart and every density by
$\Refl$ preserves (i) zero/nonzero derivative statements, (ii) the non-target
conditional-CDF identity, and (iii) almost-everywhere common oriented
foliations.  If the $j$th coordinate is reflected, the conditional-CDF
classes transform as
\begin{equation}
    \widetilde C_{j,e}(\widetilde u)
    =1-C_{j,e}\big(\Refl(\widetilde u)\big)
    \qquad\text{almost everywhere};
    \label{eq:reflected-conditional-cdf}
\end{equation}
if it is unchanged, it transforms as
$\widetilde C_{j,e}(\widetilde u)=C_{j,e}(\Refl(\widetilde u))$.
\end{lemma}

\begin{proof}
Every coordinate reflection is an involution, so $\Refl^{-1}=\Refl$.
The Jacobian determinant of $\Refl$ has absolute value one, so the conjugated
density is
\begin{equation}
    \widetilde r_e(\widetilde u)=r_e(\Refl(\widetilde u)).
    \label{eq:reflected-density}
\end{equation}
For every $k$, the chain rule multiplies a $u_k$ derivative by the nonzero
constant $\partial_{\widetilde u_k}\Refl_k\in\{-1,1\}$.  Thus a derivative is
identically zero in one orientation exactly when it is identically zero in the
other.  For either orientation of coordinate $j$, substituting
\eqref{eq:reflected-density} into the conditional normalizer and using
$s=t$ (unchanged) or $s=1-t$ (reflected) gives
\begin{equation}
    \widetilde{\mathcal N}_{j,e}(\widetilde u_{-j})
    =\int_0^1
      r_e\big(\Refl_{-j}(\widetilde u_{-j}),\Refl_j(t)\big)\,\dif t 
    =\int_0^1
      r_e\big(\Refl_{-j}(\widetilde u_{-j}),s\big)\,\dif s 
    =\mathcal N_{j,e}\big(\Refl_{-j}(\widetilde u_{-j})\big).
    \label{eq:reflected-conditional-normalizer}
\end{equation}
Here $\Refl_{-j}$ is the coordinatewise reflection with coordinate $j$
omitted.  It preserves Lebesgue-null sets, so the exceptional conditioning
set in the new orientation is exactly the pullback of the old one.  Dividing
\eqref{eq:reflected-density} by
\eqref{eq:reflected-conditional-normalizer} gives
$\widetilde K_{j,e}(\widetilde u)=K_{j,e}(\Refl(\widetilde u))$ on every good
fiber.  If coordinate $j$ is unchanged, integrating from zero to
$\widetilde u_j$ gives
$\widetilde C_{j,e}(\widetilde u)=C_{j,e}(\Refl(\widetilde u))$.

Suppose instead that $\Refl_j(\widetilde u_j)=1-\widetilde u_j$.  On the
corresponding full-measure good set, the conditional normalizer is unchanged
because the substitution $s=1-t$ reverses the limits, and therefore
    \begin{align*}
        \widetilde C_{j,e}(\widetilde u)
        =\int_0^{\widetilde u_j}K_{j,e}((\Refl(\widetilde u))_{-j},1-t)\,\dif t 
        =\int_{1-\widetilde u_j}^{1}K_{j,e}((\Refl(\widetilde u))_{-j},s)\,\dif s 
        =1-C_{j,e}(\Refl(\widetilde u)).
    \end{align*}
This proves \eqref{eq:reflected-conditional-cdf} as an equality of
conditional-law classes.  The non-target identity is preserved in both cases:
if $C_{j,e}(u)=u_j$, then the unchanged formula gives
$\widetilde C_{j,e}(\widetilde u)=\widetilde u_j$, while the reflected formula
gives
$\widetilde C_{j,e}(\widetilde u)=1-(1-\widetilde u_j)=\widetilde u_j$.
In particular, if
$C_{j,e}=\Gamma\circ C_{j,e'}$ almost everywhere, then the reflected CDFs obey
\begin{equation*}
    \widetilde C_{j,e}
    =\widetilde\Gamma\circ\widetilde C_{j,e'},
    \qquad
    \widetilde\Gamma(s):=1-\Gamma(1-s),
\end{equation*}
almost everywhere.  The map $\widetilde\Gamma$ is again an increasing
homeomorphism.  Hence the orientation and all tests are invariant.
\end{proof}

Reflection invariance permits the remaining arguments to use the true residual
orientation and then transfer each conclusion to the recovered orientation.

\begin{lemma}[Heterogeneous ratio factorization]
\label{lem:ratio-factorization}
For every environment $e$, the marginal density of
$\mathbf V=q(\mathbf X^{(e)})$ is
\begin{equation}
    p_e(v)=\prod_{i\in S_e}
    \nu_i^e(F_i(v))\,\partial_{v_i}F_i(v).
    \label{eq:appendix-ratio-factorization}
\end{equation}
Each factor $\rho_i^e$ in \eqref{eq:ratio-factorization} is positive, depends
only on $v_i$ and residual ancestors of $i$, and satisfies
\eqref{eq:factor-normalization}.
\end{lemma}

\begin{proof}
Fix a topological ordering in which every parent precedes its child.  Define
the mixed-coordinate map $A_e$ by
\begin{equation*}
    [A_e(v)]_i:=
    \begin{cases}
        v_i,&i\notin S_e,\\
        F_i(v),&i\in S_e.
    \end{cases}
\end{equation*}
For each coordinate, set
    \begin{equation*}
        J_{e,i}:=
        \begin{cases}
            (0,1),&i\notin S_e,\\
        I_i,&i\in S_e,
    \end{cases}
        \qquad
        \mathcal A_e:=\prod_{i=1}^dJ_{e,i}.
    \end{equation*}
Thus $A_e:(0,1)^d\to\mathcal A_e$ preserves the original coordinate order.

We first construct the inverse.  Let $a$ be a point in this codomain and
recover $v$ in topological order.  

If $i\notin S_e$, set $v_i:=a_i.$

If $i\in S_e$, all residual ancestors $v_{\an(i)}$ have already been
recovered.  The scalar map $t\longmapsto F_i(v_{\an(i)},t)
        =f_i\big(F_{\pa(i)}(v),t\big)$
is a strictly increasing $C^2$ diffeomorphism from $(0,1)$ onto the fixed
interval $I_i$.  It therefore has a unique inverse, and we set $v_i:=F_i(v_{\an(i)},\cdot)^{-1}(a_i).$

This recursion proves both existence and uniqueness of $A_e^{-1}(a)$.
It remains to verify joint regularity in the already recovered ancestors and
in $a_i$.  For $i\in S_e$, define
$
        G_i(x,t,a_i):=F_i(x,t)-a_i,
        ~x=v_{\an(i)}.
$
The parent solution coordinates are functions of $v_{\an(i)}$, so
\begin{align*}
    \partial_tG_i(x,t,a_i)
    =\partial_{v_i}F_i(x,t) 
    =\partial_{u_i}f_i(F_{\pa(i)}(x),t) 
    >0.
\end{align*}
The parametric implicit-function theorem therefore gives a local $C^1$
solution $t=\psi_i(x,a_i)$.  Scalar injectivity makes this solution unique,
so local branches agree on every overlap and define a global $C^1$ inverse
in $(x,a_i)$.  Induction in topological order, composing $\psi_i$ with the
previously recovered ancestor coordinates, makes every coordinate of
$A_e^{-1}$ jointly $C^1$.  Hence $A_e$ is a $C^1$ diffeomorphism.

The Jacobian is triangular in the same topological order.  Indeed, for
$i\notin S_e$, the $i$th row has diagonal entry
$\partial_{v_i}[A_e(v)]_i=1$.  For $i\in S_e$, acyclicity makes $F_i$ depend
on $v_i$ and residual ancestors only, and hence
    \begin{equation*}
        \partial_{v_i}[A_e(v)]_i=\partial_{v_i}F_i(v)>0.
    \end{equation*}
Thus
\begin{equation}
    \det \mathrm{D}A_e(v)
    =\prod_{i\in S_e}\partial_{v_i}F_i(v).
    \label{eq:intervention-jacobian-determinant}
\end{equation}

Let $\mathbf V=q(\mathbf X^{(e)})$.  For $i\notin S_e$, the residual inverse recovers the
reused exogenous coordinate.  Explicitly, $F(\mathbf V)=\mathbf Z^{(e)}$, and a non-targeted
equation satisfies
\begin{align*}
    f_i(F_{\pa(i)}(\mathbf V),V_i)
    &=F_i(\mathbf V) \notag\\
    &=Z_i^{(e)} \notag\\
    &=f_i(Z_{\pa(i)}^{(e)},U_i) \notag\\
    &=f_i(F_{\pa(i)}(\mathbf V),U_i).
\end{align*}
Injectivity of $f_i$ in its last argument gives $V_i=U_i$.  For
$i\in S_e$, the definition of $q=F^{-1}\circ g^{-1}$ gives
$F_i(\mathbf V)=Z_i^{(e)}$, the independent replacement draw.  Hence the mixed vector
$A_e(\mathbf V)$ consists of independent unit-density uniforms in non-target
coordinates and independent replacement variables in target coordinates.
Its density is therefore
\begin{equation*}
    p_{A_e(\mathbf V)}(a)=\prod_{i\in S_e}\nu_i^e(a_i).
\end{equation*}
Applying the change-of-variables theorem to $a=A_e(v)$ and using
\eqref{eq:intervention-jacobian-determinant} gives
\begin{align*}
    p_e(v)
    &=p_{A_e(\mathbf V)}(A_e(v))|\det \mathrm{D}A_e(v)| \notag\\
    &=\prod_{i\in S_e}\nu_i^e(F_i(v))
      \prod_{i\in S_e}\partial_{v_i}F_i(v)
    =\prod_{i\in S_e}
      \nu_i^e(F_i(v))\,\partial_{v_i}F_i(v).
\end{align*}
This is \eqref{eq:appendix-ratio-factorization}.

For the dependence claim, $F_i(v)$ is obtained by solving the equations for
the ancestors of $i$ followed by the equation at $i$.  Consequently, $\rho_i^e(v):=\nu_i^e(F_i(v))\partial_{v_i}F_i(v)$
depends on $v_i$ and $v_{\an(i)}$ and is independent of descendant residuals.
It is positive and $C^1$ because $\nu_i^e$ is positive $C^1$, $F_i$ is
$C^2$, and $\partial_{v_i}F_i>0$.

Finally fix $v_{-i}$ and write
$\varphi_i(t):=F_i(v_{-i},t)$.  The fixed-support assumption says that
$\varphi_i$ is an increasing diffeomorphism from $(0,1)$ onto $I_i$.
For $0<a<b<1$, the ordinary change of variables
$z=\varphi_i(t)$ and $\dif z=\varphi_i'(t)\dif t$ gives
\begin{equation}
    \int_a^b\rho_i^e(v_{-i},t)\,\dif t
    =\int_a^b
      \nu_i^e(\varphi_i(t))\varphi_i'(t)\,\dif t 
    =\int_{\varphi_i(a)}^{\varphi_i(b)}\nu_i^e(z)\,\dif z.
    \label{eq:factor-normalization-truncated}
\end{equation}
Both integrands are nonnegative.  Letting $a\downarrow0$ and $b\uparrow1$
and applying monotone convergence to
\eqref{eq:factor-normalization-truncated} yields
\begin{align}
    \int_0^1\rho_i^e(v_{-i},t)\,\dif t
    =\int_{I_i}\nu_i^e(z)\,\dif z 
    =1.
    \label{eq:factor-normalization-expanded}
\end{align}
Here onto monotonicity gives $\varphi_i((0,1))=I_i$, including finite or
infinite open endpoints.
The fixed conditional support $I_i$ makes the final integral independent of
$v_{-i}$.
\end{proof}

\begin{lemma}[Sink marginalization]
\label{lem:sink-marginalization}
Let $R$ be ancestor closed and let $\overline R=[d]\setminus R$.
Marginalizing $p_e$ over $u_{\overline R}$ gives
\begin{equation}
    p_e^R(u_R)=\prod_{i\in S_e\cap R}\rho_i^e(u_R).
    \label{eq:appendix-active-ratio}
\end{equation}
The factual marginal on $R$ remains uniform, so $r_e^R=p_e^R$.
\end{lemma}

\begin{proof}
Let $\overline R=[d]\setminus R$.  Since $R$ is ancestor closed,
$\overline R$ is descendant closed: if $i\in\overline R$ and
$i\to\cdots\to k$, then $k\in\overline R$.  Set
$n_R:=|\overline R|$ and choose an ordering
$i_1,\ldots,i_{n_R}$ of $\overline R$ in reverse topological order,
so every proper descendant of $i_t$ occurs among
$i_1,\ldots,i_{t-1}$.  Define the partial marginal integrals
    \begin{equation*}
        G_0(u):=\prod_{k\in S_e}\rho_k^e(u),
    \end{equation*}
and, recursively,
    \begin{equation*}
        G_t(u_{[d]\setminus\{i_1,\ldots,i_t\}})
        :=\int_0^1G_{t-1}(u_{[d]\setminus\{i_1,\ldots,i_{t-1}\}})\,\dif u_{i_t}.
    \end{equation*}
The function $G_0=p_e$ is nonnegative and integrates to one.  Tonelli's
theorem therefore permits these repeated integrations in the chosen order,
including temporarily infinite fiber integrals on a null set.
We prove by induction that
\begin{equation}
    G_t=\prod_{k\in S_e\setminus\{i_1,\ldots,i_t\}}\rho_k^e,
    \label{eq:reverse-marginal-invariant}
\end{equation}
with all remaining variables held fixed.

The case $t=0$ is the definition of $G_0$.  Assume the invariant for $t-1$,
set $L_{t-1}:=S_e\setminus\{i_1,\ldots,i_{t-1}\}$,
and consider $i=i_t$.  If a remaining factor $\rho_k^e$ with $k\ne i$
depended on $u_i$, then $i$ would be an ancestor of $k$.  If $k\in R$,
ancestor closure would imply $i\in R$, contradicting $i\in\overline R$.  If
$k\in\overline R$, then $k$ is a proper descendant of $i$ and would already have been
removed from the product because of the reverse topological ordering.  Thus
among the factors remaining in \eqref{eq:reverse-marginal-invariant}, dependence
on $u_i$ is confined to the factor indexed by $i$.

The induction step therefore separates the $u_i$ factor explicitly:
\begin{equation*}
    G_t
    =\underbrace{ 
      \prod_{k\in L_{t-1}\setminus\{i\}}\rho_k^e  }
      _{\text{independent of }u_i}
      \begin{cases}
      \displaystyle\int_0^1\rho_i^e(u_{-i},s)\,\dif s,
          &i\in S_e,\\[1.2ex]
      \displaystyle\int_0^1 1\,\dif s,
          &i\notin S_e
      \end{cases} 
    =\prod_{k\in S_e\setminus\{i_1,\ldots,i_t\}}\rho_k^e.
\end{equation*}
The first integral equals one by
\eqref{eq:factor-normalization-expanded}; the second equals one because
$(0,1)$ has unit length.  This proves the invariant at step $t$.  At
$t=n_R$,
    \begin{equation*}
        p_e^R(u_R)=G_{n_R}(u_R)
        =\prod_{k\in S_e\cap R}\rho_k^e(u_R),
    \end{equation*}
which is \eqref{eq:appendix-active-ratio}.  Finally, the factual residual
law is product uniform, so its marginal on $R$ has density one.  Therefore
$r_e^R=p_e^R$.
For every remaining $k\in R$, ancestor closure gives $\an(k)\subseteq R$,
so each displayed $\rho_k^e$ genuinely depends only on $u_R$.  We interpret
an empty product as one; this covers both $R=[d]$ and $R=\varnothing$.
\end{proof}

\section{Conditional-law and rigidity lemmas}
\label{app:rigidity}

Version-invariant conditional laws and rigidity convert ratio factors into
exact identity and foliation criteria.

\begin{lemma}[Version-invariant conditional CDF]
\label{lem:conditional-cdf-class}
Let $r:(0,1)^R\to(0,\infty)$ be a positive probability density, so
$\int_{(0,1)^R}r(u)\,\dif u=1$, and fix $j\in R$.  Define
\begin{equation}
    \mathcal N_j^r(u_{R\setminus\{j\}})
    :=\int_0^1r(u_{R\setminus\{j\}},t)\,\dif t.
    \label{eq:abstract-conditional-normalizer}
\end{equation}
Then the set $\Omega_j^r
    :=\{u_{R\setminus\{j\}}:0<\mathcal N_j^r(u_{R\setminus\{j\}})<\infty\}$
has full Lebesgue measure.  On $\Omega_j^r\times(0,1)$,
\begin{equation}
    K_j^r(u)
    :=\frac{r(u)}{\mathcal N_j^r(u_{R\setminus\{j\}})},
    \qquad
    C_j^r(u)
    :=\int_0^{u_j}K_j^r(u_{R\setminus\{j\}},t)\,\dif t
    \label{eq:abstract-conditional-cdf}
\end{equation}
are respectively a regular conditional density and CDF.  For almost every
conditioning value, $C_j^r$ is absolutely continuous and strictly increasing
in $u_j$, has boundary limits zero and one, and satisfies
\begin{equation}
    \partial_{u_j}C_j^r=K_j^r>0
    \quad\text{for almost every }u_j.
    \label{eq:fibrewise-cdf-derivative}
\end{equation}
Arbitrary measurable conditional-CDF extensions outside $\Omega_j^r$ produce the
same Lebesgue-a.e. equivalence class, and every regular conditional version
belongs to that class.
\end{lemma}

\begin{proof}
Write $w=u_{R\setminus\{j\}}$.  Because $r\geq0$, Tonelli's theorem applies
directly and gives
    \begin{equation*}
        \int_{(0,1)^{R\setminus\{j\}}}\mathcal N_j^r(w)\,\dif w
        =\int_{(0,1)^R}r(u)\,\dif u<\infty.
    \end{equation*}
Thus $\mathcal N_j^r<\infty$ almost everywhere.  Positivity of $r$ gives
$\mathcal N_j^r(w)>0$ whenever it is finite because the integrand is positive
throughout $(0,1)$.  Hence
$\Omega_j^r$ has full Lebesgue measure.

Let $A\subseteq(0,1)^{R\setminus\{j\}}$ and $B\subseteq(0,1)$ be Borel sets.
On $\Omega_j^r$, the definition of $K_j^r$ gives
\begin{align}
    \int_{A\cap\Omega_j^r}\left[\int_B K_j^r(w,t)\,\dif t\right]
      \mathcal N_j^r(w)\,\dif w
    &=\int_{A\cap\Omega_j^r}\int_B
      \frac{r(w,t)}{\mathcal N_j^r(w)}
      \mathcal N_j^r(w)\,\dif t\,\dif w \notag\\
    &=\int_A\int_B r(w,t)\,\dif t\,\dif w.
    \label{eq:conditional-kernel-disintegration}
\end{align}
The exceptional conditioning set is Lebesgue-null and therefore contributes
zero to both sides.  Equation
\ref{eq:conditional-kernel-disintegration} is the defining disintegration
identity for the conditional law of $u_j$ given $w$; its conditioning marginal
has density $\mathcal N_j^r$.  Thus $K_j^r$ is a regular conditional density
on the good conditioning set.  On its null complement, set
$K_j^r(w,t)=1$ and $C_j^r(w,t)=t$; this measurable probability-kernel
extension completes a regular conditional version and preserves its
almost-everywhere class.  Integrating $K_j^r$ over $(0,u_j]$ gives the CDF
$C_j^r$ in \eqref{eq:abstract-conditional-cdf}.

On each good fiber, $K_j^r$ is positive and integrates to one.  The fundamental
theorem for Lebesgue integrals therefore makes $C_j^r(w,\cdot)$ absolutely
continuous, gives its endpoint limits zero and one, and yields
\eqref{eq:fibrewise-cdf-derivative}.  Since $\mathcal N_j^r$ is positive and
finite Lebesgue-almost everywhere, the conditioning marginal and Lebesgue
measure have the same null sets.  Almost-sure uniqueness of regular
conditional kernels then makes every regular conditional version agree with
\eqref{eq:abstract-conditional-cdf} for Lebesgue-almost every conditioning
value.  In particular, two explicit extensions can differ only on
$((0,1)^{R\setminus\{j\}}\setminus\Omega_j^r)\times(0,1)$, which is a null set.
\end{proof}

\begin{lemma}[Conditional identity forces score independence]
\label{lem:conditional-identity-score}
Let $r$ be as in \Cref{lem:conditional-cdf-class} and additionally $C^1$.
If its conditional-CDF class satisfies
\begin{equation}
    C_j^r(u)=u_j
    \quad\text{for Lebesgue-almost every }u,
    \label{eq:abstract-conditional-identity}
\end{equation}
then
\begin{equation}
    \partial_{u_j}\log r\equiv0
    \quad\text{on }(0,1)^R.
    \label{eq:abstract-score-independence}
\end{equation}
\end{lemma}

\begin{proof}
By Fubini, for almost every $w\in\Omega_j^r$ the equality in
\eqref{eq:abstract-conditional-identity} holds for almost every $u_j$.
Both sides are continuous in $u_j$ on that fiber, so they agree everywhere
there.  Their almost-everywhere derivatives therefore agree, and
\eqref{eq:fibrewise-cdf-derivative} gives $K_j^r(w,u_j)=1$ for almost every
$u_j$.  Hence $r(w,u_j)=\mathcal N_j^r(w)
        ~\text{for almost every }u_j.$
Continuity of $r$ in $u_j$ upgrades this equality to every $u_j$ on every
such good fiber.  Therefore $\partial_{u_j}\log r=0$ on a full-measure subset
of $(0,1)^R$.  This score is continuous because $r$ is positive and $C^1$;
a continuous function that vanishes almost everywhere on an open set
vanishes everywhere, proving \eqref{eq:abstract-score-independence}.
\end{proof}

\begin{lemma}[Foliation transfers absent-coordinate scores]
\label{lem:ae-foliation-score-transfer}
Let $r$ and $s$ be positive $C^1$ probability densities on $(0,1)^R$, and
let $j,\ell\in R$ be distinct.  Suppose that $s$ is independent of
$u_\ell$ and that
\begin{equation}
    [C_j^r]\folsim[C_j^s].
    \label{eq:abstract-ae-foliation}
\end{equation}
Then $\partial_{u_j}\log r$ is independent of $u_\ell$ on the entire open
cube.
\end{lemma}

\begin{proof}
Write $w=u_{R\setminus\{j,\ell\}}$.  Since $s$ is independent of $u_\ell$,
both its fiber normalizer in the $u_j$ direction and its conditional density
are independent of $u_\ell$ wherever they are finite.  We may therefore
choose one measurable conditional-CDF representative with values in $(0,1)$, $\widetilde C_j^s(w,u_j)$
for all $u_\ell$, setting it equal to $u_j$ on exceptional $w$-fibers.
By \eqref{eq:abstract-ae-foliation}, there is an increasing homeomorphism
$\Gamma$ such that $G(w,u_j):=\Gamma(\widetilde C_j^s(w,u_j))$
is a representative of $C_j^r$ that is independent of $u_\ell$.
Indeed, changing $\widetilde C_j^s$ on a null set changes its composition with
the fixed continuous map $\Gamma$ only on that same null set.

Fubini's theorem supplies a full-measure set of $w$ such that the set
    \begin{equation*}
        A_w:=\left\{a\in(0,1):
        \begin{array}{l}
          \text{the $r$-conditional fiber at $(w,a)$ is good, and}\\
          C_j^r(w,a,u_j)=G(w,u_j)\text{ for almost every }u_j
        \end{array}\right\}
    \end{equation*}
has full measure in $(0,1)$.  Equivalently, for every $a\in A_w$,
\begin{equation}
    C_j^r(w,a,u_j)=G(w,u_j)
    \quad\text{for almost every }u_j.
    \label{eq:ae-common-one-dimensional-fibre}
\end{equation}
Fix such a $w$ and any $a,b\in A_w$.  The corresponding two fibers of
$C_j^r$ are absolutely continuous in $u_j$ by
\Cref{lem:conditional-cdf-class}, and both agree almost everywhere with
$G(w,\cdot)$ by \eqref{eq:ae-common-one-dimensional-fibre}.  They therefore
agree everywhere, and their derivatives $K_j^r$ agree almost everywhere.
Because $r$ is positive and $C^1$ and the fiber normalizers are positive
constants in $u_j$, the two conditional densities are positive $C^1$
functions of $u_j$.  Their almost-everywhere equality therefore holds
everywhere, as does the equality of their log derivatives.
On a good fiber,
    \begin{equation*}
        K_j^r=\frac{r}{\mathcal N_j^r},
        \qquad
        \partial_{u_j}\log K_j^r
        =\partial_{u_j}\log r,
    \end{equation*}
because $\mathcal N_j^r$ is finite, positive, and independent of $u_j$.  The
$u_j$-log derivatives are thus equal for almost every pair of good
$u_\ell$-fibers.  Put $\psi=\partial_{u_j}\log r$ and define the pairwise
difference
    \begin{equation*}
        \Delta_\psi(w,a,b,u_j)
        :=\psi(w,a,u_j)-\psi(w,b,u_j).
    \end{equation*}
The preceding argument and Fubini's theorem give
$\Delta_\psi=0$ almost everywhere on its open product domain.  Since $r$ is
positive and $C^1$, $\psi$ and hence $\Delta_\psi$ are continuous.  A continuous
function that is zero almost everywhere on an open set is zero everywhere.
Thus $\psi$ is independent of $u_\ell$ at every point.
\end{proof}

\begin{lemma}[Normalized-score rigidity]
\label{lem:normalized-score-rigidity}
Let $\rho(s,t,w)>0$ be $C^1$ on a product of open intervals, with
\begin{equation*}
    \int_0^1\rho(s,t,w)\,\dif t=1
    \quad\text{for every }(s,w).
\end{equation*}
If $\partial_s\log\rho(s,t,w)$ is independent of $t$, then it is identically
zero.
\end{lemma}

\begin{proof}
Fix an arbitrary value of $w$ and an arbitrary base point $s_0$ in the
$s$-interval.  By hypothesis there is a function $b$ such that
\begin{equation}
    \partial_s\log\rho(s,t,w)=b(s,w)
    \qquad\text{for every }t.
    \label{eq:rigidity-score-independent-variable}
\end{equation}
Define
\begin{equation}
    \Xi(s,w):=\int_{s_0}^{s}b(\xi,w)\,\dif\xi.
    \label{eq:rigidity-score-antiderivative}
\end{equation}
Since $\rho>0$ and $\rho$ is $C^1$, $\log\rho$ is $C^1$.  The fundamental
theorem of calculus applied to \eqref{eq:rigidity-score-independent-variable}
gives, for every $t$,
    \begin{equation*}
        \log\rho(s,t,w)-\log\rho(s_0,t,w) =\int_{s_0}^{s}\partial_\xi\log\rho(\xi,t,w)\,\dif\xi 
        =\int_{s_0}^{s}b(\xi,w)\,\dif\xi 
        =\Xi(s,w).
    \end{equation*}
Exponentiating yields
\begin{equation*}
\rho(s,t,w)=e^{\Xi(s,w)}\rho(s_0,t,w).
\end{equation*}
Integrate both sides over $t\in(0,1)$.  The normalization at $s$ and at
$s_0$ gives
    \begin{equation*}
        1
        =\int_0^1\rho(s,t,w)\,\dif t 
        =e^{\Xi(s,w)}\int_0^1\rho(s_0,t,w)\,\dif t 
        =e^{\Xi(s,w)}.
    \end{equation*}
Because $\Xi$ is real valued, $e^{\Xi(s,w)}=1$ implies $\Xi(s,w)=0$ for every
$s$.  Differentiating \eqref{eq:rigidity-score-antiderivative} now gives
$b(s,w)=\partial_s\Xi(s,w)=0$.  Hence
\eqref{eq:rigidity-score-independent-variable} vanishes identically.
\end{proof}

Write $\alpha_{ji}^e=\partial_{u_j}\log\rho_i^e$.
\begin{lemma}[Terminal response transfer]
\label{lem:terminal-response-transfer}
Suppose $j$ is a strict ancestor of $\ell$ and
$\partial_{u_j}F_\ell\not\equiv0$.  For every environment $e$ targeting
$\ell$,
\begin{equation*}
    \alpha_{j\ell}^e\not\equiv0,
    \qquad
    \alpha_{j\ell}^e\text{ varies with }u_\ell.
\end{equation*}
\end{lemma}

\begin{proof}
Write $I_\ell=(\alpha_\ell,\beta_\ell)$, allowing infinite endpoints, and
define
$   N_\ell^e(z):=\int_{\alpha_\ell}^{z}\nu_\ell^e(y)\,\dif y.
    \label{eq:replacement-cdf-definition}
$

Positivity and normalization of $\nu_\ell^e$ make
$N_\ell^e:I_\ell\to(0,1)$ a strictly increasing $C^1$ diffeomorphism.

Fix $u_{-\ell}$ and put
$\varphi(t):=F_\ell(u_{-\ell},t)$.  Scalar noise solvability and the fixed
conditional range imply
\begin{equation*}
\varphi'(t)=\partial_{u_\ell}F_\ell(u_{-\ell},t)>0,
    \qquad
    \varphi(0+)=\alpha_\ell,
    \qquad
    \varphi(1-)=\beta_\ell.
\end{equation*}
Using the definition
$\rho_\ell^e=\nu_\ell^e(F_\ell)\partial_{u_\ell}F_\ell$ and substituting
$y=\varphi(t)$ gives, for every $u_\ell\in(0,1)$,
\begin{equation}
    \int_0^{u_\ell}\rho_\ell^e(u_{-\ell},t)\,\dif t
    =\int_0^{u_\ell}\nu_\ell^e(\varphi(t))\varphi'(t)\,\dif t 
    =\int_{\alpha_\ell}^{\varphi(u_\ell)}
      \nu_\ell^e(y)\,\dif y 
    =N_\ell^e(F_\ell(u)).
    \label{eq:terminal-cdf-identity}
\end{equation}

We prove the first assertion by contradiction.  Suppose
$\alpha_{j\ell}^e\equiv0$.  Since $\rho_\ell^e>0$,
\begin{equation}
    0=\alpha_{j\ell}^e
    =\partial_{u_j}\log\rho_\ell^e
    =\frac{\partial_{u_j}\rho_\ell^e}{\rho_\ell^e}
    \quad\Longrightarrow\quad
    \partial_{u_j}\rho_\ell^e\equiv0.
    \label{eq:zero-log-score-zero-density-derivative}
\end{equation}
For every fixed value of the other coordinates, the $u_j$-interval is
connected.  The fundamental theorem of calculus applied to
\eqref{eq:zero-log-score-zero-density-derivative} therefore shows that
$\rho_\ell^e$ is independent of $u_j$.  The integral on the left side of
\eqref{eq:terminal-cdf-identity} is then independent of $u_j$, and so is
$N_\ell^e(F_\ell(u))$.  Applying the inverse of the injective map
$N_\ell^e$ gives that $F_\ell(u)$ is independent of $u_j$.  Hence $\partial_{u_j}F_\ell\equiv0,$
contradicting the response hypothesis.  We conclude that
$\alpha_{j\ell}^e\not\equiv0$.

For the second assertion, suppose that $\alpha_{j\ell}^e$ is independent of
$u_\ell$.  In \Cref{lem:normalized-score-rigidity}, set
    \begin{equation*}
        s=u_j,\qquad t=u_\ell,\qquad
        w=u_{[d]\setminus\{j,\ell\}},\qquad
        \rho=\rho_\ell^e.
    \end{equation*}
The variables $j$ and $\ell$ are distinct because $j$ is a strict ancestor
of the terminal descendant $\ell$.  The required normalization is exactly
\eqref{eq:factor-normalization}.  The rigidity lemma would therefore imply
$\alpha_{j\ell}^e\equiv0$, contradicting the first part.  Thus
$\alpha_{j\ell}^e$ varies with $u_\ell$.
\end{proof}

\begin{lemma}[Within-environment response independence]
\label{lem:response-independence}
Fix $(e,j)$ and an ancestor-closed active set $R$.  The nonzero functions
$
    \left\{\alpha_{ji}^e:
    i\in S_e\cap R,\ \alpha_{ji}^e\not\equiv0\right\}
$
are linearly independent over constant coefficients.
\end{lemma}

\begin{proof}
Let
    $
        \mathcal I_{e,j}^R:=
        \{i\in S_e\cap R:\alpha_{ji}^e\not\equiv0\}, ~
        J:=\{i\in \mathcal I_{e,j}^R:c_i\ne0\}
    $.
Because $\rho_i^e$ depends only on $u_i$ and residual ancestors of $i$, 
\begin{equation}
    i\in \mathcal I_{e,j}^R
    \quad\Longrightarrow\quad
    i=j\ \text{ or }\ j\in\an(i).
    \label{eq:response-index-descendant-property}
\end{equation}

Suppose, for contradiction, that the family is linearly dependent over
constant coefficients.  Then there are constants $c_i$, not all zero, such
that
\begin{equation}
    \sum_{i\in \mathcal I_{e,j}^R}c_i \alpha_{ji}^e(u_R)=0
    \quad\text{for every }u_R\in(0,1)^R.
    \label{eq:putative-response-linear-relation}
\end{equation}
The set $J$ defined above is finite and nonempty.  Choose $i^\star\in J$ that is maximal
under the DAG ancestor order restricted to $J$.

First consider $i^\star=j$.  By
\eqref{eq:response-index-descendant-property}, every other element of $J$
would be a proper descendant of $j$, contradicting maximality of $j$.
Therefore $J=\{j\}$, and
\eqref{eq:putative-response-linear-relation} reduces to $c_j \alpha_{jj}^e\equiv0$.
Since $c_j\ne0$, this contradicts $\alpha_{jj}^e\not\equiv0$, the definition of
$j\in \mathcal I_{e,j}^R$.

It remains to consider $i^\star\ne j$.  Fix any
$k\in J\setminus\{i^\star\}$.  If $\alpha_{jk}^e$ depended on $u_{i^\star}$, then
$\rho_k^e$ would depend on that coordinate.  The ancestral dependence of
$\rho_k^e$ would imply
$i^\star=k~\text{or} ~ i^\star\in\an(k).$

The first alternative is excluded by the choice of $k$, and the second says
that $k$ is a proper descendant of $i^\star$, contradicting maximality.
Thus every $\alpha_{jk}^e$ with $k\in J\setminus\{i^\star\}$ is independent of
$u_{i^\star}$.  Solving
\eqref{eq:putative-response-linear-relation} for the maximal term gives
\begin{equation}
    \alpha_{j i^\star}^e
    =-\frac{1}{c_{i^\star}}
      \sum_{k\in J\setminus\{i^\star\}}c_k \alpha_{jk}^e,
    \label{eq:maximal-response-solved-relation}
\end{equation}
so $\alpha_{j i^\star}^e$ is also independent of $u_{i^\star}$.

Apply \Cref{lem:normalized-score-rigidity} to $\rho_{i^\star}^e$ with
$s=u_j,~~ t=u_{i^\star},~~
        w=u_{R\setminus\{j,i^\star\}}.$
Separate normalization supplies the lemma's integral hypothesis, and
\eqref{eq:maximal-response-solved-relation} supplies score independence from
$t$.  The lemma gives $\alpha_{j i^\star}^e\equiv0$, contradicting
$i^\star\in \mathcal I_{e,j}^R$.  Thus only the trivial constant-coefficient
relation exists, and the family is linearly independent.
\end{proof}

\begin{lemma}[Smooth foliation criterion]
\label{lem:global-foliation}
Let $C_1,C_2:(0,1)^R\to(0,1)$ be $C^1$ conditional CDFs with positive
$u_j$ derivatives and boundary limits zero and one as $u_j$ tends to zero and
one.  Then
\begin{equation*}
    \dif C_1\wedge\dif C_2=0
    \quad\Longleftrightarrow\quad
    [C_1]\folsim[C_2].
    \label{eq:global-foliation-criterion}
\end{equation*}
Whenever either condition holds, the relation has a pointwise representative
$C_1=\Gamma\circ C_2$ with an increasing $C^1$ diffeomorphism
$\Gamma:(0,1)\to(0,1)$.
\end{lemma}

\begin{proof}
Suppose first that $[C_1]\folsim[C_2]$.  By definition there is an
increasing homeomorphism $\Gamma$ such that $C_1=\Gamma\circ C_2$ almost
everywhere.  Both sides are continuous, so the equality holds everywhere.
Fix a conditioning value $w_0\in(0,1)^{R\setminus\{j\}}$, interpreted as the
unique point when $R=\{j\}$, and write $C_{2,w_0}(t)=C_2(w_0,t)$.  Positivity of
$\partial_{u_j}C_2$ and the boundary limits make $C_{2,w_0}$ a $C^1$
diffeomorphism from $(0,1)$ onto $(0,1)$.  The pointwise equality identifies
the original homeomorphism as
    \begin{equation*}
        \Gamma(c)=C_1\bigl(w_0,C_{2,w_0}^{-1}(c)\bigr).
    \end{equation*}
The one-dimensional inverse function theorem now gives $\Gamma\in C^1$ and
\begin{equation}
    \Gamma'(c)
    =\frac{\partial_{u_j}C_1\bigl(w_0,C_{2,w_0}^{-1}(c)\bigr)}
           {\partial_{u_j}C_2\bigl(w_0,C_{2,w_0}^{-1}(c)\bigr)}>0.
    \label{eq:smooth-ae-gamma-derivative}
\end{equation}
The map $\Gamma$ was already a homeomorphism of $(0,1)$ onto itself, and
\eqref{eq:smooth-ae-gamma-derivative} shows that its derivative is everywhere
nonzero.  Applying the inverse function theorem at every point gives a
$C^1$ inverse, so $\Gamma$ is a $C^1$ diffeomorphism.  The chain rule gives
$\dif C_1=\Gamma'(C_2)\,\dif C_2.$
The wedge product of a one-form with a scalar multiple of itself is zero, so $\dif C_1\wedge\dif C_2
        =\Gamma'(C_2)\,\dif C_2\wedge\dif C_2=0.$

Conversely, assume $\dif C_1\wedge\dif C_2=0$.  At an arbitrary
point $u$ and for every coordinate $k\ne j$, the coefficient of
$\dif u_k\wedge\dif u_j$ is zero:
\begin{equation}
    \partial_{u_k}C_1(u)\,\partial_{u_j}C_2(u)
    -\partial_{u_j}C_1(u)\,\partial_{u_k}C_2(u)=0.
    \label{eq:wedge-coordinate-identity}
\end{equation}
Because $\partial_{u_j}C_2>0$, define
$\alpha(u):=
        \frac{\partial_{u_j}C_1(u)}{\partial_{u_j}C_2(u)}>0.$
Dividing \eqref{eq:wedge-coordinate-identity} by
$\partial_{u_j}C_2(u)$ gives
$\partial_{u_k}C_1(u)=\alpha(u)\partial_{u_k}C_2(u)
        ~(k\ne j).$
The same identity holds for $k=j$ by the definition of $\alpha$, hence
\begin{equation}
    \dif C_1(u)=\alpha(u)\,\dif C_2(u)
    \qquad\text{for every }u.
    \label{eq:global-gradient-proportionality}
\end{equation}

Let $\mathcal W:=(0,1)^{R\setminus\{j\}}$; when $|R|=1$, interpret
$\mathcal W$ as a singleton.  Fix $c\in(0,1)$ and $w\in\mathcal W$.  The map
$t\longmapsto C_2(w,t)$
is strictly increasing, with limits zero and one at the two endpoints.
Therefore there is a unique number $s_c(w)\in(0,1)$ satisfying
\begin{equation}
    C_2(w,s_c(w))=c.
    \label{eq:global-level-section}
\end{equation}
Since $\partial_{u_j}C_2>0$, the implicit function theorem makes $s_c$ locally
$C^1$.  Uniqueness in \eqref{eq:global-level-section} makes the local
solutions agree on overlaps, so $s_c$ is a globally defined $C^1$ function.
Consequently,
\begin{equation*}
    C_2^{-1}(c)=\{(w,s_c(w)):w\in\mathcal W\}.
\end{equation*}
For any $w_0,w_1\in\mathcal W$, convexity of $\mathcal W$ and the $C^1$
regularity of $s_c$ make
    \begin{equation*}
        \gamma(t):=\bigl((1-t)w_0+t w_1,
        s_c((1-t)w_0+t w_1)\bigr)
    \end{equation*}
a $C^1$ path in $C_2^{-1}(c)$.  Hence every fiber is $C^1$ path connected.
Along such a path,
\eqref{eq:global-gradient-proportionality} gives
\begin{align*}
    \frac{\dif}{\dif t}C_1(\gamma(t))
    &=(\dif C_1)_{\gamma(t)}[\gamma'(t)] \notag\\
    &=\alpha(\gamma(t))(\dif C_2)_{\gamma(t)}[\gamma'(t)] \notag\\
    &=\alpha(\gamma(t))\frac{\dif}{\dif t}C_2(\gamma(t)) =0.
\end{align*}
Thus $C_1$ is constant on every fiber of $C_2$.

Choose any fixed base point $w_0\in\mathcal W$ and define
\begin{equation}
    \Gamma(c):=C_1(w_0,s_c(w_0)).
    \label{eq:global-gamma-definition}
\end{equation}
Constancy on fibers makes this definition independent of the selected point
in $C_2^{-1}(c)$, and therefore
\begin{equation}
    C_1(u)=\Gamma(C_2(u))
    \qquad\text{for every }u.
    \label{eq:global-foliation-factorization}
\end{equation}
The implicit function theorem applied to
$C_2(w_0,s_c(w_0))=c$ gives
    \begin{equation*}
        \frac{\dif}{\dif c}s_c(w_0)
        =\frac{1}{\partial_{u_j}C_2(w_0,s_c(w_0))}.
    \end{equation*}
Differentiating \eqref{eq:global-gamma-definition} yields
\begin{align*}
    \Gamma'(c)
    =\partial_{u_j}C_1(w_0,s_c(w_0))
      \frac{\dif}{\dif c}s_c(w_0) 
    =\frac{\partial_{u_j}C_1(w_0,s_c(w_0))}
            {\partial_{u_j}C_2(w_0,s_c(w_0))} 
    >0.
\end{align*}
Thus $\Gamma$ is $C^1$ and strictly increasing.  To prove surjectivity, fix
$y\in(0,1)$.  The conditional-CDF boundary values and positivity of
$\partial_{u_j}C_1$ give a unique $t_y$ with $C_1(w_0,t_y)=y$.  Put
$c_y=C_2(w_0,t_y)$.  Then
\eqref{eq:global-foliation-factorization} gives
$\Gamma(c_y)=y$.  Hence $\Gamma$ maps $(0,1)$ onto $(0,1)$.  Its positive
derivative and the inverse function theorem show that its inverse is $C^1$,
so $\Gamma$ is the required increasing diffeomorphism.
\end{proof}

\section{Three-node peeling example: calculations}
\label{app:worked-example-details}

The chain $1\to2\to3$ verifies each population invariant used by the peeling
argument.  Recall its parameters $0<a,b<1/2$ and
\begin{align*}
    F_1(u)&=u_1,\nonumber\\
    F_2(u)&=u_2+a(2u_1-1)u_2(1-u_2),\nonumber\\
    F_3(u)&=u_3+b(2F_2(u)-1)u_3(1-u_3).
    \label{eq:appendix-worked-example-scm}
\end{align*}
The three target sets are
$S_{\mathrm A}=\{1,3\},~
    S_{\mathrm B}=\{1,3\},~
    S_{\mathrm C}=\{1,2\}.$
Node 1 is replaced uniformly whenever targeted; node 3 is uniform in
$\mathrm A$ and has density
$\nu_3^{\mathrm B}(z)=1+\delta(2z-1)$ in $\mathrm B$; node 2 has density
$\nu_2^{\mathrm C}(z)=1+\gamma(2z-1)$ in $\mathrm C$, where
$0<\delta,\gamma<1$.  The relevant derivatives and ratios are:
\begin{align*}
    \partial_{u_2}F_2
    &=1+a(2u_1-1)(1-2u_2)>1-a>0,\nonumber\\
    \partial_{u_1}F_2
    &=2a u_2(1-u_2)>0,\nonumber\\
    \partial_{u_3}F_3
    &=1+b(2F_2-1)(1-2u_3)>1-b>0,\nonumber\\
    \partial_{u_2}F_3
    &=2b u_3(1-u_3)\partial_{u_2}F_2>0,\nonumber\\
    \partial_{u_1}F_3
    &=4ab u_2(1-u_2)u_3(1-u_3)>0.
\end{align*}
Thus terminal node 3 responds to both ancestors on $\{1,2,3\}$, and after it
is peeled, terminal node 2 responds to node 1 on $\{1,2\}$.  The node
signatures, in the order $({\mathrm A},{\mathrm B},{\mathrm C})$, are
$\bsigma_1=(1,1,1)^\top$, $\bsigma_2=(0,0,1)^\top$, and
$\bsigma_3=(1,1,0)^\top$.

Uniform replacements of node 1 contribute the unit ratio factor
    $
        \rho_1^e(u)=1\cdot\partial_{u_1}F_1(u)=1
    $
but remain visible in the paired support.  Ratio factorization therefore gives
\begin{align*}
    r_{\mathrm A}(u)
    &=\partial_{u_3}F_3(u),\nonumber\\
    r_{\mathrm B}(u)
    &=\bigl[1+\delta(2F_3(u)-1)\bigr]\partial_{u_3}F_3(u),\nonumber\\
    r_{\mathrm C}(u)
    &=\bigl[1+\gamma(2F_2(u)-1)\bigr]\partial_{u_2}F_2(u).
\end{align*}
For node 3, the environment-$\mathrm C$ ratio is independent of $u_3$.
The other two ratios are normalized derivatives along $u_3$.  With
$N_{\mathrm B}(z)=z+\delta(z^2-z)$,
\begin{equation*}
    C_{3,\mathrm C}=u_3,\qquad
    C_{3,\mathrm A}=F_3,\qquad
    C_{3,\mathrm B}=N_{\mathrm B}(F_3).
\end{equation*}
Since $N_{\mathrm B}'(z)>1-\delta$ and its endpoint limits are zero and one,
$N_{\mathrm B}$ is an increasing homeomorphism.  The target CDFs therefore
induce the same oriented foliation.

Node 2 remains a non-sink while node 3 is active.  On the slice $u_1=1/2$, we have
$F_2(1/2,t)=t$.  Hence the environment-$\mathrm A$ ratio, viewed as a
function of the integration variable $t$, is
    \begin{equation*}
        r_{\mathrm A}(1/2,t,u_3)
        =\partial_{u_3}F_3(1/2,t,u_3)
        =1+b(2t-1)(1-2u_3).
    \end{equation*}
Its $u_2$-normalizer is
\begin{align*}
    \mathcal N_{2,\mathrm A}(1/2,u_3)
    =\int_0^1\left[1+b(2t-1)(1-2u_3)\right]\,\dif t 
    =1+b(1-2u_3)[t^2-t]_{t=0}^{t=1} 
    =1.
    \label{eq:worked-example-node-two-normalizer}
\end{align*}
The normalized conditional CDF is therefore
\begin{align*}
    C_{2,\mathrm A}(1/2,u_2,u_3)
    =\int_0^{u_2}\left[1+b(2t-1)(1-2u_3)\right]\,\dif t 
    =u_2+b(1-2u_3)(u_2^2-u_2).
\end{align*}
At $(u_2,u_3)=(1/2,1/4)$ the value is $1/2-b/8$.  Continuity extends the
inequality from the identity to a positive-measure neighborhood.

Marginalizing the recovered sink removes its separately normalized factor:
\begin{equation*}
    r_{\mathrm A}^{\{1,2\}}
    =r_{\mathrm B}^{\{1,2\}}=1,
    \qquad
    r_{\mathrm C}^{\{1,2\}}
    =\bigl[1+\gamma(2F_2-1)\bigr]\partial_{u_2}F_2.
    \label{eq:worked-example-peeled-ratios}
\end{equation*}
Node 2 is now a sink:
$C_{2,\mathrm A}^{\{1,2\}}=C_{2,\mathrm B}^{\{1,2\}}=u_2$ and
$C_{2,\mathrm C}^{\{1,2\}}=N_{\mathrm C}(F_2)$, where
$N_{\mathrm C}(z)=z+\gamma(z^2-z)$.  Integrating the last factor over $u_2$
leaves all one-dimensional ratios equal to one, completing order 3,2,1.

All conditional normalizers in this smooth example are finite on every fiber.
For a general positive integrable ratio, Tonelli's theorem guarantees
finiteness for almost every conditioning value.  The conditional-law
definition in \Cref{sec:foliation} absorbs arbitrary choices on exceptional fibers, while a
true sink retains the unique continuous representative $u_j$ or $N_j^e(F_j)$.

\section{Proof of the sink characterization}
\label{app:proof-sink-theorem}

The two conditional-law tests are jointly sufficient and necessary for
sinkhood: factorization proves the forward direction, while terminal response
excludes every active non-sink.

\begin{proof}[Proof of \Cref{thm:sink-characterization}]
Fix the minimum-code minimizer in the theorem.  By
\Cref{thm:residual-identification}, relabel the recovered coordinates so that
$\lambda_{ej}=\sigma_{ej}$ for all $(e,j)$.  The reflection conjugacy in
\Cref{lem:reflection-conjugacy} preserves both tests, so it suffices to work in
the true residual orientation $h=q$.
We first prove the forward implication.  Assume that $j$ is a sink of
$\calG[R]$.  By the ancestral dependence established in
\Cref{lem:ratio-factorization}, a factor $\rho_i^e$ can depend on $u_j$ only
if $i=j$ or if $j$ is an ancestor of $i$.  Sinkhood places every proper
descendant of $j$ outside $R$, so each factor with $i\ne j$ is independent of
$u_j$.  Define
    \begin{equation*}
        \beta_{j,e}^R(u_{R\setminus\{j\}})
        :=\prod_{i\in S_e\cap R,\ i\ne j}\rho_i^e(u_R).
    \end{equation*}
The preceding argument shows that $\beta_{j,e}^R$ does not depend on $u_j$.
By \Cref{lem:sink-marginalization},
\begin{equation*}
    r_e^R(u_R)
    =\beta_{j,e}^R(u_{R\setminus\{j\}})
      =\begin{cases}
        1,&j\notin S_e,\\
        \rho_j^e(u_R),&j\in S_e.
      \end{cases}
\end{equation*}

Let
    \begin{equation*}
        \mathcal N_{j,e}^R(u_{R\setminus\{j\}})
        :=\int_0^1r_e^R(u_{R\setminus\{j\}},t)\,\dif t
    \end{equation*}
be the conditional normalizer.  If $j\notin S_e$, then
    \begin{align*}
        \mathcal N_{j,e}^R
        =\beta_{j,e}^R\int_0^1 1\,\dif t
        =\beta_{j,e}^R,
    \end{align*}
and hence $K_{j,e}^R={\beta_{j,e}^R} / {\beta_{j,e}^R}=1.$
If $j\in S_e$, separate normalization instead gives
    \begin{align*}
        \mathcal N_{j,e}^R
        =\beta_{j,e}^R
          \int_0^1\rho_j^e(u_{R\setminus\{j\}},t)\,\dif t
        =\beta_{j,e}^R,
    \end{align*}
and therefore $K_{j,e}^R=\rho_j^e$.  Combining the cases gives
\begin{equation*}
    K_{j,e}^R=
    \begin{cases}
        1,&j\notin S_e,\\
        \rho_j^e,&j\in S_e.
    \end{cases}
\end{equation*}
Here $\beta_{j,e}^R$ is finite and positive at every interior point.  Thus a
true sink has a pointwise conditional formula on every fiber.

Integrating these conditional densities, the non-target case gives 
\begin{equation*}
C_{j,e}^R(u_R)=\int_0^{u_j}1\,\dif t=u_j.
\end{equation*}

In the target case, the substitution already derived in
\eqref{eq:terminal-cdf-identity}, now with $\ell=j$, gives
    \begin{align*}
        C_{j,e}^R(u_R)
        =\int_0^{u_j}
          \nu_j^e(F_j(u_{R\setminus\{j\}},t))
          \partial_tF_j(u_{R\setminus\{j\}},t)\,\dif t
        =N_j^e(F_j(u_R)).
    \end{align*}
Thus
\begin{equation*}
    C_{j,e}^R=
    \begin{cases}
        u_j,&j\notin S_e,\\
        N_j^e(F_j(u_R)),&j\in S_e.
    \end{cases}
\end{equation*}
These pointwise functions are representatives of the regular conditional-CDF
classes, so the almost-everywhere non-target identity holds.

For two environments $e,e'$ targeting $j$, define $\Gamma_{e,e'}:=N_j^e\circ(N_j^{e'})^{-1}.$
Both replacement CDFs are increasing diffeomorphisms, so $\Gamma_{e,e'}$ is an
increasing diffeomorphism of $(0,1)$.  Moreover,
    \begin{align*}
        C_{j,e}^R
        &=N_j^e(F_j)\\
        &=\Gamma_{e,e'}(N_j^{e'}(F_j))\\
        &=\Gamma_{e,e'}\circ C_{j,e'}^R.
    \end{align*}
Thus the target-foliation test holds.  A recovered residual reflection is
handled by \Cref{lem:reflection-conjugacy}.  If coordinate $j$ is reflected,
then, in the reflected input $\widetilde u$,
\begin{equation*}
    \widetilde C_{j,e}^R(\widetilde u_R)
    =1-N_j^e\!\left(F_j^R(\Refl_R(\widetilde u_R))\right).
    \label{eq:sink-target-reflected-cdf}
\end{equation*}
This conjugates $\Gamma_{e,e'}$ by $s\mapsto1-s$ and preserves its
orientation.

Conversely, suppose $j$ is not a sink.  By Assumption~\ref{ass:trf}, choose a
sink descendant $\ell$ in $\calG[R]$ such that
$\partial_{u_j}F_\ell^R\not\equiv0$.  Because $R$ is ancestor closed and
$\ell\in R$, every residual ancestor of $\ell$ also lies in $R$.  Thus the
full solution coordinate factors through the projection
$\operatorname{pr}_R:(0,1)^d\to(0,1)^R$:
$F_\ell=F_\ell^R\circ\operatorname{pr}_R,
    ~
    \partial_{u_j}F_\ell
    =\bigl(\partial_{u_j}F_\ell^R\bigr)\circ\operatorname{pr}_R.$
Hence the TRF response is nonzero both on the restricted active cube and in
the full-coordinate notation used by \Cref{lem:terminal-response-transfer}.
There are two exhaustive cases.

If $\supp(\bsigma_\ell)\nsubseteq\supp(\bsigma_j)$, choose $e\in\supp(\bsigma_\ell)\setminus\supp(\bsigma_j)$.
Then $\ell\in S_e$ and $j\notin S_e$.  By
\Cref{lem:terminal-response-transfer},
$\alpha_{j\ell}^e\not\equiv0$.  Positivity of all ratio factors allows us to
differentiate the logarithm of the finite product:
\begin{align*}
    \partial_{u_j}\log r_e^R
    =\partial_{u_j}
      \sum_{i\in S_e\cap R}\log\rho_i^e 
    =\sum_{i\in S_e\cap R}\alpha_{ji}^e.
\end{align*}
After zero functions are omitted, this is a constant-coefficient relation
with every coefficient equal to one.  The response family is linearly
independent by \Cref{lem:response-independence}, and it contains the nonzero
$\ell$ term.  Therefore
\begin{equation}
    \partial_{u_j}\log r_e^R\not\equiv0.
    \label{eq:reverse-case-one-nonzero-score}
\end{equation}

Suppose the almost-everywhere non-target identity held.
\Cref{lem:conditional-identity-score}, applied to the positive $C^1$ density
$r_e^R$, would give
    \begin{equation*}
        \partial_{u_j}\log r_e^R\equiv0,
    \end{equation*}
contradicting \eqref{eq:reverse-case-one-nonzero-score}.  Hence the
non-target identity fails under the regular-conditional formulation.

It remains to consider
$\supp(\bsigma_\ell)\subseteq\supp(\bsigma_j)$.  Distinct signatures make this
inclusion strict.  Choose environments $e\in\supp(\bsigma_\ell), 
        e'\in\supp(\bsigma_j)\setminus\supp(\bsigma_\ell).$
Environment $e$ targets both $j$ and $\ell$, whereas $e'$ targets $j$ but not
$\ell$.  Since $\ell$ is an active sink, dependence on $u_\ell$ could arise
from the $\ell$-indexed factor or a descendant-indexed factor.  The former is
absent because $\ell\notin S_{e'}$, and sinkhood excludes the latter.  Hence $\partial_{u_\ell}r_{e'}^R\equiv0.$
Since the $u_\ell$-fiber is an interval and $r_{e'}^R$ is $C^1$, the
fundamental theorem of calculus makes $r_{e'}^R$ independent of $u_\ell$.
Suppose, for contradiction, that the almost-everywhere target-foliation test
held for $e$ and $e'$:
    \begin{equation*}
        C_{j,e}^R=\Gamma\circ C_{j,e'}^R
        \qquad\text{almost everywhere}
    \end{equation*}
for an increasing homeomorphism $\Gamma$.  Applying
\Cref{lem:ae-foliation-score-transfer} with $r=r_e^R$ and $s=r_{e'}^R$ shows
that $\partial_{u_j}\log r_e^R$ is independent of $u_\ell$ on the entire
cube.  On the other hand, the product factorization gives the pointwise
identity
\begin{align*}
    \partial_{u_j}\log r_e^R
    &=\sum_{i\in S_e\cap R}\alpha_{ji}^e.
\end{align*}
Because $\ell$ is a sink, the term $\alpha_{j\ell}^e$ is the only term on the
right that can depend on $u_\ell$: every other factor is indexed by a node
outside $\{\ell\}\cup\de(\ell)$.  Thus
    \begin{equation*}
        \alpha_{j\ell}^e
        =\partial_{u_j}\log r_e^R
         -\sum_{i\in(S_e\cap R)\setminus\{\ell\}}\alpha_{ji}^e
    \end{equation*}
is a difference of functions that are all independent of $u_\ell$.
Consequently $\alpha_{j\ell}^e$ is independent of $u_\ell$ on the entire cube.
This contradicts
\Cref{lem:terminal-response-transfer}.  Hence the target-foliation test fails.
The two signature cases are exhaustive, so every non-sink fails at least one
test, proving the reverse implication.
\end{proof}

\section{Full causal identification from the observed laws}
\label{app:proof-full-identification}

Iterating the sink characterization preserves ancestor closure, recovers one
endogenous coordinate per step, and exposes direct edges through the inverse
Jacobian.

\begin{proof}[Proof of \Cref{thm:full-identification}]
Fix an arbitrary global minimizer of the minimum-code problem and an arbitrary
sequence of admissible peeling choices.  Here \emph{admissible} means choosing
a coordinate that passes both observable sink tests and then an environment
$e_j$ with $\lambda_{e_j,j}=1$.  By
\Cref{thm:residual-identification}, relabel coordinates by the minimizer's
matched permutation.  By
\Cref{lem:reflection-conjugacy}, it is enough to prove the statement in the
true residual orientation; the reflected conclusion follows by conjugation.

Let $R_0=[d]$.  After $t$ nodes have been removed, let
$\overline R_t=[d]\setminus R_t$.  We maintain the following four
invariants:
\begin{enumerate}[label=\textup{(I\arabic*)},leftmargin=*]
    \item $R_t$ is ancestor closed;
    \item for every environment $e$,
    \begin{equation}
        r_e^{R_t}(u_{R_t})
        =\prod_{i\in S_e\cap R_t}\rho_i^e(u_{R_t});
        \label{eq:full-proof-active-factor-invariant}
    \end{equation}
    \item for every removed node $k\in\overline R_t$, the constructed coordinate has
    the form $Y_k=M_k\circ F_k$ for a scalar strictly monotone diffeomorphism
    $M_k$;
    \item every choice through step $t$ belongs to a nonempty set determined by
    the observed law family, and the recovered coordinate has the form in (I3)
    independently of that choice.
\end{enumerate}

At $t=0$, $R_0=[d]$ is ancestor closed,
\eqref{eq:full-proof-active-factor-invariant} is
\Cref{lem:ratio-factorization}, the third invariant is vacuous, and the
fourth follows from the arbitrary global minimizer fixed above.  Thus the base
case holds.

Assume the invariants at some $t<d$.  By
\Cref{thm:sink-characterization}, the observable tests on $R_t$ identify
exactly the sinks of $\calG[R_t]$.  Choose one, denoted $j_t$, according to the
arbitrary choice sequence fixed at the outset.  Its recovered target signature is
nonzero, so the set of targeting environments is nonempty.  Choose any
$e_{j_t}$ with $\lambda_{e_{j_t},j_t}=1$.
The target-CDF class contains the continuous function
$N_{j_t}^{e_{j_t}}\circ F_{j_t}$.  Its continuous representative is unique:
two continuous functions that agree almost everywhere on the open cube agree
everywhere.  Select this representative and define
\begin{align}
    Y_{j_t}(u_{R_t})
    :=C_{j_t,e_{j_t}}^{R_t}(u_{R_t}) 
    =N_{j_t}^{e_{j_t}}(F_{j_t}(u_{R_t})) 
    =M_{j_t}(F_{j_t}(u_{R_t})),
    \label{eq:componentwise-endogenous-recovery}
\end{align}
where $M_{j_t}:=N_{j_t}^{e_{j_t}}$ is a scalar increasing diffeomorphism
from $I_{j_t}$ to $(0,1)$.  In a reflected residual orientation,
\Cref{lem:reflection-conjugacy} replaces this with a decreasing scalar
diffeomorphism, which remains inside the allowed ambiguity.
We regard $Y_{j_t}$ as a function on the full cube by composition with the
projection onto $u_{R_t}$.  Ancestor closure ensures that $F_{j_t}$ depends
on these retained coordinates, so this extension preserves
\eqref{eq:componentwise-endogenous-recovery}.

Sinkhood places every descendant of $j_t$ outside
$R_t\setminus\{j_t\}$.  Removing $j_t$ therefore preserves all ancestors of
the remaining nodes, and
$R_{t+1}:=R_t\setminus\{j_t\}
    ~\text{is ancestor closed.}$
\Cref{lem:sink-marginalization} applied to this new ancestor-closed set gives $r_e^{R_{t+1}}
        =\prod_{i\in S_e\cap R_{t+1}}\rho_i^e
        ~\text{for every }e.$

The construction \eqref{eq:componentwise-endogenous-recovery} establishes
the third invariant for the newly removed node, and the fixed choices
establish the fourth because every admissible sink and targeting environment
gives a scalar monotone transform of the same endogenous coordinate.
Assumption~\ref{ass:trf} is quantified over every
ancestor-closed active set, so the sink theorem remains applicable at the
next step.  This completes the induction step.

Exactly one node is removed per iteration, so $R_d=\varnothing$.  Collecting
the $d$ scalar identities yields, after the common permutation and possible
residual reflections,
\begin{equation}
    Y(u)=M(F(u)),
    \qquad
    M(z):=(M_1(z_1),\ldots,M_d(z_d)).
    \label{eq:recovered-chart-factorization}
\end{equation}
Each $M_i$ is a scalar diffeomorphism and $F$ is a triangular
diffeomorphism.  Their composition $Y$ is therefore a diffeomorphism, proving
claims (i) and (ii).

For direct-edge identification, let $\Psi:=F^{-1}$ and fix node $i$.
The inverse structural equation is
\begin{equation}
    f_i(z_{\pa(i)},\Psi_i(z))=z_i.
    \label{eq:inverse-structural-equation}
\end{equation}
For fixed $(z_{\pa(i)},z_i)$, the scalar equation in
\eqref{eq:inverse-structural-equation} has a unique solution because
$u_i\mapsto f_i(z_{\pa(i)},u_i)$ is a diffeomorphism.  Denote this inverse by
\begin{equation}
    \eta_i(z_{\pa(i)},z_i)
    :=f_i(z_{\pa(i)},\cdot)^{-1}(z_i),
    \qquad
    \Psi_i(z)=\eta_i(z_{\pa(i)},z_i).
    \label{eq:inverse-mechanism-explicit-form}
\end{equation}
The parametric implicit-function theorem gives $\eta_i\in C^1$ because
$\partial_{u_i}f_i>0$.  For a displayed parent $j\in\pa(i)$, differentiate
\eqref{eq:inverse-structural-equation} with respect to $z_j$, holding $z_i$
fixed:
\begin{align}
    0
    &=\partial_{z_j}f_i(z_{\pa(i)},\Psi_i(z))
      +\partial_{u_i}f_i(z_{\pa(i)},\Psi_i(z))
       \partial_{z_j}\Psi_i(z), \notag\\
    \partial_{z_j}\Psi_i(z)
    &=-\frac{\partial_{z_j}f_i}
            {\partial_{u_i}f_i}
      \bigg|_{u_i=\Psi_i(z)}.
    \label{eq:inverse-mechanism-derivative}
\end{align}
Structural activity means that $f_i$ varies with $z_j$.  Since the
parent domain is connected and $f_i$ is $C^1$, this implies
$\partial_{z_j}f_i\not\equiv0$.  Every mechanism point is attained by the
inverse chart: for any $(z_{\pa(i)},u_i)$, choose
    \begin{equation*}
        z_i=f_i(z_{\pa(i)},u_i).
    \end{equation*}
Since $F$ maps onto $\calZ=\prod_k I_k$, the remaining endogenous coordinates
can be chosen arbitrarily in their intervals, and
\eqref{eq:inverse-mechanism-explicit-form} then gives $\Psi_i(z)=u_i$.
Consequently a point where $\partial_{z_j}f_i$ is nonzero maps to a point where
the numerator in \eqref{eq:inverse-mechanism-derivative} is nonzero.  The
denominator in
\eqref{eq:inverse-mechanism-derivative} is everywhere positive, so
\begin{equation}
    j\in\pa(i)\quad\Longrightarrow\quad
    \partial_{z_j}\Psi_i\not\equiv0.
    \label{eq:inverse-parent-nonzero-derivative}
\end{equation}
If $j\notin\pa(i)$ and $j\ne i$, then the inverse equation defining $\Psi_i$
contains no $z_j$, and hence
\begin{equation}
    \partial_{z_j}\Psi_i\equiv0.
    \label{eq:inverse-nonparent-zero-derivative}
\end{equation}

Equation \ref{eq:recovered-chart-factorization} gives
$H:=Y^{-1}=\Psi\circ M^{-1}$.  For $j\ne i$, the chain rule yields
\begin{equation}
    \partial_{y_j}H_i(y)
    =\partial_{z_j}\Psi_i(M^{-1}(y))\,
      (M_j^{-1})'(y_j).
    \label{eq:recovered-inverse-derivative-chain-rule}
\end{equation}
The derivative of the scalar diffeomorphism $M_j^{-1}$ is nonzero
everywhere.  Thus
\eqref{eq:recovered-inverse-derivative-chain-rule} is identically zero if and
only if $\partial_{z_j}\Psi_i$ is identically zero.  Combining
\eqref{eq:inverse-parent-nonzero-derivative} and
\ref{eq:inverse-nonparent-zero-derivative} proves
\begin{equation}
    j\to i
    \quad\Longleftrightarrow\quad
    j\ne i\ \text{ and }\ \partial_{y_j}H_i\not\equiv0.
    \label{eq:appendix-edge-recovery}
\end{equation}

Finally, let two admissible models induce the same observed law family.  Their
minimum-code feasible set and objective coincide.  Fix any common global
minimizer and any common admissible sequence of sink and environment choices;
the argument above applies because all relevant candidate sets are determined
by those laws.  Minimum-code recovery relates the common chart to each
model's residuals by a permutation and reflections, and the unique continuous
representative at every chosen sink constructs one common $Y$.  If their
endogenous vectors are $\mathbf Z^{(1)}$ and $\mathbf Z^{(2)}$, then, under matched
labels,
    \begin{equation*}
        Y_i=M_i^{(1)}(Z_i^{(1)})=M_i^{(2)}(Z_i^{(2)}).
    \end{equation*}
Solving for the second model gives
\begin{equation*}
    Z_i^{(2)}
    =(M_i^{(2)})^{-1}\circ M_i^{(1)}(Z_i^{(1)}),
\end{equation*}
a strictly monotone scalar transformation.  The common inverse chart $H$
and \eqref{eq:appendix-edge-recovery} give the same labeled DAG for both.
Therefore the models are causally equivalent.
\end{proof}

\subsection{Identification under atomic designs}
\label{app:atomic-design}

Atomic environments expose every endogenous coordinate directly, eliminating
the terminal-response condition required by compressed designs.

\begin{proof}[Proof of \Cref{prop:atomic-trf-free}]
For each node $i$, the row indexed by $e_i$ contains a one in column $i$ and
zeros in every other column.  Hence the target signatures are nonzero and
pairwise distinct.  \Cref{thm:residual-identification} therefore applies to
every global minimizer.  Relabel by the recovered column
permutation; by \Cref{lem:reflection-conjugacy}, it suffices to work in the
true residual orientation.

In the atomic environment $e_i$, ratio factorization contains exactly one
factor:
\begin{equation*}
    r_{e_i}(u)=\rho_i^{e_i}(u)
    =\nu_i^{e_i}(F_i(u))\,\partial_{u_i}F_i(u).
\end{equation*}
Separate normalization gives the conditional normalizer along $u_i$:
\begin{align*}
    \mathcal N_{i,e_i}^{[d]}(u_{-i})
    =\int_0^1 r_{e_i}(u_{-i},t)\,\dif t 
    =\int_0^1 \rho_i^{e_i}(u_{-i},t)\,\dif t 
    =1.
\end{align*}
Write $I_i=(\alpha_i,\beta_i)$, allowing infinite endpoints, and let
$N_i^{e_i}(z):=\int_{\alpha_i}^{z}\nu_i^{e_i}(y)\,\dif y$ be the replacement
CDF.  Since $F_i(u_{-i},\cdot)$ is an increasing diffeomorphism from $(0,1)$
onto $I_i$, the substitution $z=F_i(u_{-i},t)$ gives
\begin{align*}
    C_{i,e_i}^{[d]}(u)
    &=\frac{1}{\mathcal N_{i,e_i}^{[d]}(u_{-i})}
      \int_0^{u_i}\rho_i^{e_i}(u_{-i},t)\,\dif t \notag\\
    &=\int_0^{u_i}
      \nu_i^{e_i}(F_i(u_{-i},t))
      \partial_tF_i(u_{-i},t)\,\dif t 
    =\int_{\alpha_i}^{F_i(u)}\nu_i^{e_i}(z)\,\dif z 
    =N_i^{e_i}(F_i(u)).
\end{align*}
This identity holds for every node $i$.  Thus the observed laws
simultaneously supply
\begin{equation*}
    Y_i=M_i\circ F_i,
    \qquad M_i:=N_i^{e_i},
\end{equation*}
for every node.  Each $M_i$ is an increasing scalar diffeomorphism, so
$Y=M\circ F$ is a diffeomorphism.  If residual coordinate $i$ is reflected,
\Cref{lem:reflection-conjugacy} replaces this coordinate by
$1-N_i^{e_i}(F_i)$, which is still a strictly monotone scalar transform.

Writing $H=Y^{-1}$, the inverse-mechanism argument in equations
\ref{eq:inverse-structural-equation}--\ref{eq:appendix-edge-recovery}
identifies every direct edge.  After column permutation, the rows $e_i$ are
recognizable as singleton rows of the recovered code matrix, so the observed laws
also identify their target labels.  Hence every global minimizer
identifies the endogenous coordinates and direct-edge DAG under atomic
environments.
\end{proof}

\section{Sharp intervention lower bound}
\label{app:environment-lower-bound}

The collision constructions below establish the exact necessity of nonzero,
distinct target signatures for the worst-case design complexity $m^{\star}(d)$ in
\Cref{cor:environment-count}.  The learner observes environment labels while
the target sets remain latent.

\begin{proposition}[Signature collisions]
\label{prop:signature-collisions}
For every $d\geq2$ and every labeled target design, uniform causal
identification requires:
\begin{enumerate}[label=(\alph*),leftmargin=*,itemsep=2pt,topsep=2pt]
    \item every node has a nonzero signature;
    \item every pair of nodes has distinct signatures.
\end{enumerate}
Violating either requirement yields two models with the same paired law family
that satisfy scalar noise solvability, global diffeomorphic decoding, positive
intrinsic density on each paired support, and terminal-response
faithfulness, and they belong to different causal equivalence classes.
\end{proposition}

\begin{proof}
\textit{Zero signature.}
Let node $j$ have the zero signature and choose any $p\ne j$.  Define
\begin{equation*}
    \ell_{\mathrm{sig}}(t)=\frac{1}{1+e^{-t}},
    \qquad
    b_a(z,u)=\ell_{\mathrm{sig}}\big(\log(u/(1-u))+az\big),
    \quad a\ne0.
    \label{eq:logistic-shift-mechanism}
\end{equation*}
Write $\logit(u)=\log(u/(1-u))$.  Since
$\ell_{\mathrm{sig}}'(t)=\ell_{\mathrm{sig}}(t)
(1-\ell_{\mathrm{sig}}(t))$, direct differentiation gives
\begin{align}
    \partial_u b_a(z,u)
    &=\frac{b_a(z,u)(1-b_a(z,u))}{u(1-u)}>0,
    \label{eq:logistic-shift-noise-derivative}\\
    \partial_z b_a(z,u)
    &=a\,b_a(z,u)(1-b_a(z,u))\ne0.
    \label{eq:logistic-shift-parent-derivative}
\end{align}
Moreover,
\begin{equation}
    \lim_{u\downarrow0}b_a(z,u)=0,
    \qquad
    \lim_{u\uparrow1}b_a(z,u)=1,
    \label{eq:logistic-shift-fixed-endpoints}
\end{equation}
for every $z\in(0,1)$.  Solving $x=b_a(z,u)$ for $u$ gives
\begin{equation}
    u=\ell_{\mathrm{sig}}\big(\logit(x)-az\big).
    \label{eq:logistic-shift-scalar-inverse}
\end{equation}
Equations \ref{eq:logistic-shift-noise-derivative}--%
\ref{eq:logistic-shift-scalar-inverse} show that, for each fixed $z$, the
map $u\mapsto b_a(z,u)$ is a smooth increasing diffeomorphism from $(0,1)$
onto the fixed interval $(0,1)$.  Equation
\ref{eq:logistic-shift-parent-derivative} makes the displayed parent
structurally active.

In model A, let all variables except $j$ be
independent uniform roots, set
\begin{equation*}
    Z_j=b_a(Z_p,U_j),
\end{equation*}
and use the identity decoder $g_{\mathrm A}(z)=z$.  Its only edge is $p\to j$.  In
model B, let all $W_i=U_i$ be independent uniform roots, use the empty DAG,
and use the triangular decoder
\begin{equation*}
    (g_{\mathrm B}(w))_p=w_p,
    \qquad
    (g_{\mathrm B}(w))_j=b_a(w_p,w_j),
    \qquad
    (g_{\mathrm B}(w))_k=w_k~~(k\notin\{p,j\}).
\end{equation*}
For an observed point $x=g_{\mathrm B}(w)$, the inverse coordinates are
\begin{equation}
    w_p=x_p,\qquad
    w_j=\ell_{\mathrm{sig}}\big(\log(x_j/(1-x_j))-a x_p\big)
    \label{eq:zero-code-decoder-inverse}
\end{equation}
and $w_k=x_k$ for $k\notin\{p,j\}$.  The Jacobian of $g_{\mathrm B}$ is triangular and
its $j$th diagonal entry is the positive derivative in
\eqref{eq:logistic-shift-noise-derivative}.  Together with the explicit
inverse \eqref{eq:zero-code-decoder-inverse}, this proves that $g_{\mathrm B}$ is a
smooth global diffeomorphism of the cube.

Choose, for every targeted root and environment, the same positive $C^1$
replacement density in both models.  Couple the factual models with the same
$\mathbf U$ and couple corresponding replacement draws.  For environment $e$, write
\begin{equation*}
    \widetilde U_k^{(e)}:=
    \begin{cases}
        \xi_k^{(e)},&k\in S_e,\\
        U_k,&k\notin S_e,
    \end{cases}
    \qquad k\ne j,
\end{equation*}
where the $\xi_k^{(e)}$ are the common replacement draws.  Since
$\bsigma_j=\mathbf 0$,
$j\notin S_e$ for every $e$, so the noise $U_j$ is always reused.

Under model A, the counterfactual observation is
\begin{equation*}
    X_{\mathrm A,k}^{(e)}=\widetilde U_k^{(e)}\quad(k\ne j),
    \qquad
    X_{\mathrm A,j}^{(e)}=b_a(\widetilde U_p^{(e)},U_j).
\end{equation*}
Under model B, its empty-DAG counterfactual latent is
$W_k^{(e)}=\widetilde U_k^{(e)}$ for $k\ne j$ and $W_j^{(e)}=U_j$.  Applying the decoder
gives
\begin{equation*}
    X_{\mathrm B,k}^{(e)}=\widetilde U_k^{(e)}\quad(k\ne j),
    \qquad
    X_{\mathrm B,j}^{(e)}=b_a(\widetilde U_p^{(e)},U_j).
\end{equation*}
Thus
\begin{equation*}
    \mathbf X_{\mathrm A}^{(e)}=\mathbf X_{\mathrm B}^{(e)}
    \qquad\text{almost surely for every labeled environment }e.
\end{equation*}
The same calculation in the factual setting gives
$\mathbf X_{\mathrm A}=\mathbf X_{\mathrm B}$ almost surely.  Hence, under this coupling,
    \begin{equation*}
        (\mathbf X_{\mathrm A},\mathbf X_{\mathrm A}^{(e)})
        =(\mathbf X_{\mathrm B},\mathbf X_{\mathrm B}^{(e)})
        \qquad\text{almost surely for every }e.
    \end{equation*}
This pointwise coupling proves equality of the paired law families,
including the within-pair dependence.

Both models satisfy the remaining assumptions.  Every target replacement has
positive density on the full fixed conditional support $(0,1)$.  To verify the
intrinsic paired density explicitly, fix an environment $e$ and collect its
replacement draws as $\xi_{S_e}^{(e)}$.  In the residual chart of either
model, the calculation above gives
\begin{equation}
    (q(\mathbf X),q(\mathbf X^{(e)}))
    =\iota_e(\mathbf U,\xi_{S_e}^{(e)}),
    \label{eq:zero-code-intrinsic-parametrization}
\end{equation}
because every non-target residual, including $U_j$, is reused and every
targeted node is a root with identity residual coordinate.  The source vector
$(\mathbf U,\xi_{S_e}^{(e)})$ has density
\begin{equation}
    (u,w)\longmapsto\prod_{k\in S_e}\nu_k^e(w_k)>0
    \label{eq:zero-code-intrinsic-source-density}
\end{equation}
with respect to $\mathrm{Leb}^{d+|S_e|}$.  Since
$\mu_e=(\iota_e)_\#\mathrm{Leb}^{d+|S_e|}$, equations
\ref{eq:zero-code-intrinsic-parametrization}--%
\ref{eq:zero-code-intrinsic-source-density} prove positivity of the paired
density with respect to $\mu_e$ on the whole support relation.

Model A also satisfies TRF.  Its ancestor-closed active sets are obtained by
choosing any subset of the isolated roots, together with one of the three
possibilities $\varnothing$, $\{p\}$, or $\{p,j\}$ for the nontrivial
two-node component.  Every active set with a non-sink contains $\{p,j\}$; its
only non-sink is $p$, whose terminal descendant is $j$, and
\begin{equation*}
    \partial_{u_p}F_j(u)
    =a\,b_a(u_p,u_j)(1-b_a(u_p,u_j))\ne0.
\end{equation*}
After $j$ is deleted, $p$ is a sink and TRF becomes vacuous.  Model B also has
vacuous TRF because its DAG is empty.  The two DAGs differ by the edge
$p\to j$, placing the models in different causal equivalence classes.

\textit{Duplicate signature.}
Let nodes $p$ and $j$ have the same signature.  Take an empty DAG with
independent standard Gaussian roots
\begin{equation*}
    Z_i=\Phi^{-1}(U_i),
\end{equation*}
where $\Phi$ is the standard Gaussian CDF.  In every environment targeting
the duplicate block, replace both coordinates independently from
$\mathsf N(0,\tau_e^2)$ for some $\tau_e>0$; an environment targets either
both coordinates or neither because their signatures agree.  Other root
coordinates and their positive replacement densities can be chosen
identically in the two models.

Let $\mathbf O$ be a two-dimensional orthogonal matrix with every entry
nonzero.  Model A uses the identity decoder.  Model B has independent
standard Gaussian roots $\mathbf W$ and uses the decoder
\begin{equation*}
    (g_{\mathrm B}(w))_{\{p,j\}}=\mathbf O^\top w_{\{p,j\}},
    \qquad
    (g_{\mathrm B}(w))_k=w_k\quad(k\notin\{p,j\}).
    \label{eq:duplicate-code-rotated-decoder}
\end{equation*}
The inverse applies $\mathbf O$ to the displayed block, so this decoder is a global
smooth diffeomorphism.

Let $\mathbf G\sim\mathsf N(0,\mathbf I_2)$ be the factual block in model A and
$\mathbf W\sim\mathsf N(0,\mathbf I_2)$ the factual block in model B.
The factual laws already agree, including when $m=0$.  On the duplicate block,
\begin{equation*}
    \mathbf X_{\mathrm A,\{p,j\}}=\mathbf G\sim\mathsf N(0,\mathbf I_2),
    \qquad
    \mathbf X_{\mathrm B,\{p,j\}}=\mathbf O^\top \mathbf W
    \sim\mathsf N(0,\mathbf I_2),
\end{equation*}
and all coordinates outside the block are chosen identically in the two
models.  Hence $P_0^{\mathrm A}=P_0^{\mathrm B}$.

The paired block laws coincide environment by environment.  When environment
$e$ leaves the duplicate block untargeted, both models reuse the block:
\begin{equation}
    (\mathbf X_{\mathrm A,\{p,j\}},\mathbf X_{\mathrm A,\{p,j\}}^{(e)})
    =(\mathbf G,\mathbf G),
    \qquad
    (\mathbf X_{\mathrm B,\{p,j\}},\mathbf X_{\mathrm B,\{p,j\}}^{(e)})
    =(\mathbf O^\top \mathbf W,\mathbf O^\top \mathbf W).
    \label{eq:duplicate-code-nontarget-pairs}
\end{equation}
Orthogonal invariance gives $\mathbf O^\top \mathbf W\sim\mathsf N(0,\mathbf I_2)$, so the two
diagonal pair laws in \eqref{eq:duplicate-code-nontarget-pairs} are equal.

If environment $e$ targets the block, let
$\mathbf E_e^{\mathrm A}\sim\mathsf N(0,\tau_e^2\mathbf I_2)$ and
$\mathbf E_e^{\mathrm B}\sim\mathsf N(0,\tau_e^2\mathbf I_2)$ be independent of the respective factual
blocks.  Then
\begin{equation}
    (\mathbf X_{\mathrm A,\{p,j\}},\mathbf X_{\mathrm A,\{p,j\}}^{(e)})
    =(\mathbf G,\mathbf E_e^{\mathrm A}),
    \qquad
    (\mathbf X_{\mathrm B,\{p,j\}},\mathbf X_{\mathrm B,\{p,j\}}^{(e)})
    =(\mathbf O^\top \mathbf W,\mathbf O^\top \mathbf E_e^{\mathrm B}).
    \label{eq:duplicate-code-target-pairs}
\end{equation}
The first pair in \eqref{eq:duplicate-code-target-pairs} is jointly Gaussian
with mean zero and block covariance
\begin{equation*}
    \begin{pmatrix}
        \mathbf I_2&0\\
        0&\tau_e^2\mathbf I_2
    \end{pmatrix}.
\end{equation*}
The second pair has the same covariance because
$\mathbf O^\top \mathbf I_2\mathbf O=\mathbf I_2$ and
$\mathbf O^\top(\tau_e^2\mathbf I_2)\mathbf O=\tau_e^2\mathbf I_2$; independence makes its cross-covariance
zero.  Equality of means and covariances therefore gives equality of the two
Gaussian pair laws.  All coordinates outside the block are chosen
identically and independently in the two models, including their
reused/replaced coupling.  Thus every complete labeled pair law is the same.

Each scalar root map $u\mapsto\Phi^{-1}(u)$ is a smooth increasing
diffeomorphism from $(0,1)$ onto the fixed interval $\R$.  Gaussian
replacement densities are positive on that full interval.  In non-target
coordinates the residual pair lies on the equality constraint.  In a target
coordinate, a replacement $E\sim\mathsf N(0,\tau_e^2)$ becomes the residual
value $V=\Phi(E)$, whose density on $(0,1)$ is
\begin{equation*}
    \zeta_e(v)
    =\frac{\phi_{\tau_e}(\Phi^{-1}(v))}
           {\phi(\Phi^{-1}(v))}>0,
\end{equation*}
where $\phi$ is the standard Gaussian density and $\phi_{\tau_e}$ is the
$\mathsf N(0,\tau_e^2)$ density.  Thus, under
the support parametrization $\iota_e$, the full source density is the product
of unit factual densities and positive factors of the form $\zeta_e$ (and the
corresponding positive factors for nodes outside the block).  Its pushforward
has positive density with respect to $\mu_e$ on the paired support
relation.  Both DAGs are empty, so structural
activity and terminal-response faithfulness are vacuous.

The representations belong to different causal equivalence classes.  For the same
observation $x$, the latent blocks satisfy
\begin{equation*}
    \mathbf W_{\{p,j\}}=\mathbf O\mathbf Z_{\{p,j\}}.
\end{equation*}
Suppose a permutation $\pi$ and scalar monotone maps $m_p,m_j$ represented
this relation componentwise.  For either output coordinate $r$, the value
$m_r(Z_{\pi(r)})$ remains fixed when the other input coordinate varies.  Every
row of $\mathbf O$ has two nonzero entries, so $(\mathbf O\mathbf Z)_r$ changes under
that same variation.  This contradiction rules out every componentwise
monotone representation and places the models in different causal equivalence
classes.
\end{proof}

\begin{proof}[Proof of \Cref{cor:environment-count}]
The argument combines a design upper bound, a minimax lower bound, and the
scalar boundary case.

\textit{Sufficiency for $d\geq2$.}
With $m$ labeled environments, a node signature is a vector in
$\{0,1\}^m$.  Exactly one of the $2^m$ vectors is zero, so there are $2^m-1$ distinct nonzero signatures.  If
\begin{equation}
    d\leq2^m-1,
    \label{eq:signature-design-capacity}
\end{equation}
choose any injection from the $d$ labeled nodes into these nonzero vectors
and define the target sets row by row from the resulting signature matrix.
For every SCM and replacement family satisfying the other model assumptions,
this design has pairwise distinct nonzero target signatures.  The paired laws
recover these signatures through
\Cref{thm:residual-identification}, and \Cref{thm:full-identification} then recovers
the causal equivalence class.  Thus any $m$ satisfying
\eqref{eq:signature-design-capacity} is sufficient.

\textit{Necessity for $d\geq2$.}
Fix an arbitrary labeled design with $m$ environments.  Suppose
\begin{equation}
    d>2^m-1.
    \label{eq:signature-design-overcapacity}
\end{equation}
If all $d$ columns were nonzero and pairwise distinct, they would be $d$
distinct elements of a set of cardinality $2^m-1$, contradicting
\eqref{eq:signature-design-overcapacity}.  Therefore every such design has
at least one of the following: \textbf{1) a zero column}, ~\textbf{2) or two equal columns}.

For either alternative,
\Cref{prop:signature-collisions} constructs two admissible models with the
same labeled paired laws but outside the causal equivalence
class.  Hence every design satisfying
\eqref{eq:signature-design-overcapacity} fails uniform identification over the
admissible models.
This proves the minimax lower bound.

Combining the two directions, the smallest integer $m$ satisfying
\eqref{eq:signature-design-capacity} obeys
\begin{align*}
    2^m&\geq d+1,\notag\\
    m&\geq\log_2(d+1),\notag\\
    m^{\star}(d)&=\left\lceil\log_2(d+1)\right\rceil.
\end{align*}

\textit{The case $d=1$.}
The one-node DAG is uniquely empty.  Consider any two scalar admissible model
explanations of the same observational variable $X$:
    \begin{equation*}
        X=g_1(Z^{(1)})=g_2(Z^{(2)}).
    \end{equation*}
Since both decoders are scalar diffeomorphisms,
\begin{equation}
    Z^{(2)}=g_2^{-1}\circ g_1(Z^{(1)}).
    \label{eq:scalar-observational-equivalence}
\end{equation}
A scalar diffeomorphism on a connected interval is strictly increasing or
strictly decreasing, so \eqref{eq:scalar-observational-equivalence} is exactly
the allowed componentwise monotone ambiguity.  For the residual charts, let
$T:=q_2\circ q_1^{-1}$.  Both charts map the common observational law to
$\Unif(0,1)$, so $T_\#\Unif(0,1)=\Unif(0,1)$.
\Cref{lem:scalar-uniform-rigidity} gives $T(u)=u$ in the increasing case and
$T(u)=1-u$ in the decreasing case.  This is exactly the allowed residual
identity/reflection ambiguity.  The observational law alone therefore
identifies the equivalence class, and $m^{\star}(1)=0$.
\end{proof}

\section{Mechanism regimes for terminal response}
\label{app:nonlinear-trf}

\begin{proof}[Proof of \Cref{prop:nonlinear-trf}]
The two parts follow from the sign-coherent recursion and the analytic
zero-set argument.

\textit{Sign-coherent mechanisms.}
Because the domain of each structural mechanism is connected, a continuous
nowhere-zero edge derivative $\partial_{z_k}f_i$ has constant sign.  The path
expansion follows by repeated substitution.  Fix a
source node $j$ and write $D_i(u):=\partial_{u_j}F_i(u)$.  Differentiating
$F_i(u)=f_i(F_{\pa(i)}(u),u_i)$ gives the recursion
\begin{equation}
    D_i(u)
    =\ind\{i=j\}\,\partial_{u_i}f_i(F_{\pa(i)}(u),u_i)
     +\sum_{k\in\pa(i)}
       \partial_{z_k}f_i(F_{\pa(i)}(u),u_i)D_k(u).
    \label{eq:nonlinear-response-recursion}
\end{equation}
If $i=j$, no parent of $j$ depends on the later residual $u_j$, so $D_j(u)=\partial_{u_j}f_j(F_{\pa(j)}(u),u_j)>0.$

If $i$ precedes $j$ or is not a descendant of $j$, the recursion and
topological induction give $D_i=0$.  For a descendant, substitute
\eqref{eq:nonlinear-response-recursion} recursively into each nonzero parent
term.  Every substitution appends one directed edge, and acyclicity terminates
the expansion after finitely many steps at $D_j$.  Conversely, every directed
path from $j$ to the descendant occurs exactly once.  Therefore, for every
strict ancestor--descendant pair $j\in\an(\ell)$,
\begin{equation}
    \partial_{u_j}F_\ell(u)
    =\partial_{u_j}F_j(u)
      \sum_{p:j\leadsto\ell}
      \prod_{(k\to i)\in p}
      \partial_{z_k}f_i(F_{\pa(i)}(u),u_i).
    \label{eq:nonlinear-path-expansion}
\end{equation}
The leading derivative is positive by scalar noise solvability.  Every path
product is nonzero, and the sign-coherence condition makes all summands have
the same sign.  Hence \eqref{eq:nonlinear-path-expansion} is nowhere zero.
Now fix an ancestor-closed active set $R$ and a non-sink $j$ of $\calG[R]$.
Following directed edges inside the finite active DAG reaches a sink descendant
$\ell\in R$.  Every ancestor of $\ell$ lies in $R$, so restriction of the
full response factors through
$\operatorname{pr}_R:(0,1)^d\to(0,1)^R$ and gives
\begin{equation}
    \partial_{u_j}F_\ell
    =\bigl(\partial_{u_j}F_\ell^R\bigr)\circ\operatorname{pr}_R.
    \label{eq:sign-coherent-active-response}
\end{equation}
The left side is nowhere zero by \eqref{eq:nonlinear-path-expansion}, and
$\operatorname{pr}_R$ is onto.  Therefore
$\partial_{u_j}F_\ell^R$ is nowhere zero on $(0,1)^R$.  This is TRF.

\textit{Analytic fixed-support family.}
For fixed parent values, $\logit(u_i)$ ranges over $\R$.
Thus \eqref{eq:analytic-fixed-support-family} is an increasing analytic
diffeomorphism from $(0,1)$ onto the fixed interval $I_i$, with
\begin{equation*}
    \partial_{u_i}f_i
    =\frac{\tau_i'(\cdot)}{u_i(1-u_i)}>0.
\end{equation*}
Moreover, for an edge $k\to i$,
\begin{equation*}
    \partial_{z_k}f_i
    =\tau_i'(\cdot)\,\theta_{ik}\phi_{ik}'(z_k),
    \label{eq:analytic-edge-activity}
\end{equation*}
so the displayed edge is active whenever $\theta_{ik}\ne0$.

Fix $u^\circ\in(0,1)^d$.  The maps $\logit$, $\tau_i$, and
$\phi_{ik}$ are real analytic on their open domains.  For a root, the formula
in \eqref{eq:analytic-fixed-support-family} is therefore jointly analytic in
$(u,\theta)$.  Inductively, if the solution coordinates of every parent of
$i$ are jointly analytic, then the finite weighted sum inside $\tau_i$ and
its composition with $\tau_i$ are jointly analytic as well.  A topological
induction proves that every $F_i(u;\theta)$ is jointly real analytic.
Partial differentiation preserves real analyticity, so for a fixed
ancestor--descendant pair the response
\begin{equation*}
    G_{j\ell}(\theta)
    :=\partial_{u_j}F_\ell(u^\circ;\theta)
\end{equation*}
is real analytic on $\R^{|E|}$.  Choose one directed path
$p:j=v_0\to\cdots\to v_s=\ell$, set its edge weights to one, and set all
off-path weights to zero.  At this parameter vector $\theta^p$, the chain rule
reduces the response to
\begin{equation*}
    G_{j\ell}(\theta^p)
    =\partial_{u_j}F_j(u^\circ;\theta^p)
      \prod_{r=1}^s
      \partial_{z_{v_{r-1}}}f_{v_r}
      (F_{\pa(v_r)}(u^\circ;\theta^p),u_{v_r}^\circ;\theta^p)>0.
\end{equation*}
Hence $G_{j\ell}$ is a nonzero real-analytic function.  The zero set of a
nonzero real-analytic function has Lebesgue measure zero.  A finite union over
all ancestor--descendant pairs, together with the coordinate hyperplanes
$\{\theta_{ik}=0\}$, is still null.  Absolute continuity of the edge-weight law
therefore proves the simultaneous response and edge-activity statements.

Finally, let $R$ be ancestor closed and let $j$ be a non-sink of $\calG[R]$.
Following a directed path inside $R$ reaches a sink descendant $\ell$.  All
ancestors of $\ell$ lie in $R$.  Define $u_R^\circ:=(u^\circ)_R$.  Restricting
the solution map therefore gives the explicit equality
\begin{equation*}
    \partial_{u_j}F_\ell^R(u_R^\circ)
    =\partial_{u_j}F_\ell(u^\circ)\ne0.
\end{equation*}
In particular, the restricted response is a nonzero function, which is TRF.
\end{proof}

\subsection{Genericity in linear SCMs}
\label{app:linear-genericity}

\begin{proposition}[Genericity of terminal response in linear SCMs]
\label{prop:linear-genericity}
Fix a DAG and draw its nonzero edge weights from any joint distribution with
a density.  Then, with probability one, every ancestor has a nonzero total
effect on every descendant.  Hence Assumption~\ref{ass:trf} holds almost
surely.
\end{proposition}

\begin{proof}[Proof of \Cref{prop:linear-genericity}]
Let $\mathbf B$ be the weighted adjacency matrix in a topological ordering.  Then
$\mathbf B$ is strictly triangular and therefore nilpotent: $\mathbf B^d=0$.  Write the
scalar noise maps as $\varepsilon_i:(0,1)\to\R$ and put
$\boldsymbol\varepsilon(\mathbf U)=(\varepsilon_1(U_1),\ldots,\varepsilon_d(U_d))$.  The linear SCM and
its solution are
\begin{equation}
    \mathbf Z=\mathbf B\mathbf Z+\boldsymbol\varepsilon(\mathbf U),
    \qquad
    \mathbf Z=(\mathbf I_d-\mathbf B)^{-1}\boldsymbol\varepsilon(\mathbf U).
    \label{eq:linear-scm-resolvent}
\end{equation}
Nilpotence gives the finite Neumann expansion
\begin{equation}
    (\mathbf I_d-\mathbf B)^{-1}=\mathbf I_d+\mathbf B+\mathbf B^2+\cdots+\mathbf B^{d-1}.
    \label{eq:finite-path-expansion}
\end{equation}

Fix a strict ancestor--descendant pair $(j,i)$.  For every $k\geq1$, matrix
multiplication gives
\begin{equation}
    (\mathbf B^k)_{ij}
    =\sum_{j=v_0\to v_1\to\cdots\to v_k=i}
      \prod_{r=1}^k \mathbf B_{v_r v_{r-1}},
    \label{eq:matrix-power-path-expansion}
\end{equation}
where the sum is over length-$k$ directed paths from $j$ to $i$.  Combining
\eqref{eq:finite-path-expansion} and
\eqref{eq:matrix-power-path-expansion} yields the total-effect polynomial
\begin{equation}
    [(\mathbf I_d-\mathbf B)^{-1}]_{ij}
    =\sum_{p\in\Path(j\leadsto i)}m_p(\mathbf B),
    \qquad
    m_p(\mathbf B):=\prod_{(a\to b)\in p}\mathbf B_{ba}.
    \label{eq:total-effect-path-polynomial}
\end{equation}
At least one path exists because $j$ is an ancestor of $i$.  Distinct paths
in a DAG use distinct edge sets and hence contribute distinct monomials.
Therefore the right side of \eqref{eq:total-effect-path-polynomial} is a
nonzero polynomial.

The zero set of a nonzero real polynomial has Lebesgue measure zero.  Since
the joint edge-weight law has a density, $\Pp\left([(\mathbf I_d-\mathbf B)^{-1}]_{ij}=0\right)=0$
for this fixed pair.  There are finitely many ancestor--descendant pairs, so union of their cancellation events also has probability 0.  Hence,
almost surely,
\begin{equation}
    [(\mathbf I_d-\mathbf B)^{-1}]_{ij}\ne0
    \quad\text{for every strict ancestor--descendant pair }(j,i).
    \label{eq:all-total-effects-nonzero}
\end{equation}

The total effect determines the residual derivative required by TRF.
Differentiating \eqref{eq:linear-scm-resolvent} with respect to $u_j$ gives
\begin{equation}
    \partial_{u_j}F_i(u)
    =[(\mathbf I_d-\mathbf B)^{-1}]_{ij}\varepsilon_j'(u_j).
    \label{eq:linear-residual-response}
\end{equation}
Scalar noise solvability gives $\varepsilon_j'(u_j)>0$, while
\eqref{eq:all-total-effects-nonzero} makes the matrix factor nonzero.
Therefore $\partial_{u_j}F_i\not\equiv0$ for every strict
ancestor--descendant pair.

Finally fix an ancestor-closed active set $R$ and a non-sink $j$ of
$\calG[R]$.  Following any directed edge from $j$ inside the finite active
DAG must eventually reach a sink descendant $\ell\in R$.  Every vertex on a
directed path from $j$ to $\ell$ is an ancestor of $\ell$, and ancestor
closure places every such vertex in $R$.  Thus the total-effect polynomial
from $j$ to $\ell$ in the restricted SCM is the same as in the full SCM.
Equation \ref{eq:linear-residual-response} gives
\begin{equation*}
    \partial_{u_j}F_\ell\not\equiv0
    \quad\text{on }(0,1)^R,
\end{equation*}
which is exactly Assumption~\ref{ass:trf}.
\end{proof}

\section{Finite-sample bounds from observed-law distances}
\label{sec:mmd-upper}

The population identification result admits two complementary finite-sample
realizations.  Observed-law minimum distance converts distributional accuracy
into target accuracy on compact model classes, while a constructive
probit--linear analysis certifies the residual chart, adaptive peeling, and
direct-edge decisions.  A weak-response lower bound identifies the necessary
signal scale, and selective robustness extends the guarantee to perturbed data
laws.  Appendix~\ref{app:finite-sample} specializes the atomic estimator used in
the numerical study.

Let $\mathfrak M$ denote the admissible paired-intervention models in
\Cref{sec:problem}.  For $\mathfrak m\in\mathfrak M$, write
\begin{equation*}
 P_c^{\mathfrak m}:=
 \begin{cases}
  \mathcal L_{\mathfrak m}(X),&c=0,\\
  \mathcal L_{\mathfrak m}(X,X^{(c)}),&1\le c\le m,
 \end{cases}
 \qquad
 \calT(\mathfrak m):=(P_c^{\mathfrak m})_{c=0}^m .
\end{equation*}
Let $\vartheta(\mathfrak m)$ denote the causal equivalence class and DAG under
the matched node labels identified in \Cref{thm:full-identification}, and set
$\mathcal Y:=\vartheta(\mathfrak M)$.

\begin{assumption}[Population identifiability]
\label{ass:population-interface}
For every $\mathfrak m,\mathfrak m'\in\mathfrak M$,
\begin{equation*}
 \calT(\mathfrak m)=\calT(\mathfrak m')
 \quad\Longrightarrow\quad
 \vartheta(\mathfrak m)=\vartheta(\mathfrak m').
\end{equation*}
\end{assumption}

\paragraph{Observed-data formulation.}
Two sampling regimes support the results below.  The constructive estimator
uses mutually independent samples for chart fitting, ratio estimation, score
calibration, and graph recovery.  The robust distributional estimator requires
i.i.d. rows within each sample group and permits dependence between groups.
Both estimators observe factual rows, same-unit pairs, and environment labels;
they recover the residual chart, intervention targets, and graph.

\subsection{Compactification and inverse modulus}
\label{sec:compactification-inverse-modulus}

For each channel $c$, let $k_c$ be a measurable characteristic kernel on the
channel sample space, with reproducing-kernel Hilbert space (RKHS) $\cH_c$,
feature map $\varphi_c$, and
\begin{equation}
    \sup_x k_c(x,x)\le K_c<\infty.
    \label{eq:kernel-bound}
\end{equation}
This is the standard maximum mean discrepancy (MMD) construction
\cite{gretton-mmd}, applied channelwise.
For a law $P$, its RKHS mean embedding is
$\muc_c(P)=\E_P\varphi_c(X)$.  Define the observed-law metric
\begin{equation*}
    d_{\cT}(\mathfrak m,\mathfrak m')=
    \max_{0\le c\le m}
    \norm{\muc_c(P_c^{\mathfrak m})-
          \muc_c(P_c^{\mathfrak m'})}_{\cH_c}.
\end{equation*}

\begin{assumption}[Compact finite-sample class]
\label{ass:compact-class}
The restricted class $\mathfrak M_B\subset\mathfrak M$ is a compact metric
space.  For every $c$,
$\mathfrak m\mapsto\muc_c(P_c^{\mathfrak m})$ is continuous.  The target image
$\vartheta(\mathfrak M_B)$ is metrized by $d_\vartheta$, and
$\mathfrak m\mapsto\vartheta(\mathfrak m)$ is continuous.
Assumption~\ref{ass:population-interface} holds on $\mathfrak M_B$.
\end{assumption}

Sufficient conditions for Assumption~\ref{ass:compact-class} fix
the graph and signature alphabets, extend primitive maps to compact closures,
bound them uniformly in $C^{s+1}$, impose uniform lower singular-value and
density bounds, and take a closed class.  A $C^{s+1}$ bound gives
precompactness in $C^s$ by Arzela--Ascoli; lower singular-value and density
bounds keep the closure inside the admissible class.  If multiple graph strata
are included, a positive edge margin is needed to make those strata closed.

\begin{definition}[Inverse modulus]
For $t\ge0$, define
\begin{equation*}
    \omega_B(t)=
    \sup\left\{
      d_\vartheta(\vartheta(\mathfrak m),\vartheta(\mathfrak m')):
      \mathfrak m,\mathfrak m'\in\mathfrak M_B,\
      d_{\cT}(\mathfrak m,\mathfrak m')\le t
    \right\}.
\end{equation*}
\end{definition}

\begin{lemma}[Compact identification gives a uniform inverse modulus]
\label{lem:inverse-modulus}
Under Assumptions~\ref{ass:population-interface} and
\ref{ass:compact-class}, $\omega_B(t)\to0$ as $t\downarrow0$.
\end{lemma}

\begin{proof}
Assume for contradiction that the conclusion fails.  Then there are
$\epsilon>0$, sequences $t_n\downarrow0$, and
$\mathfrak m_n,\mathfrak m_n'\in\mathfrak M_B$ such that
$d_{\cT}(\mathfrak m_n,\mathfrak m_n')\le t_n$ but
$d_\vartheta(\vartheta(\mathfrak m_n),\vartheta(\mathfrak m_n'))
\ge\epsilon$.  After passing to a subsequence, compactness gives
$\mathfrak m_n\to\mathfrak m$ and
$\mathfrak m_n'\to\mathfrak m'$.  Continuity of the channel embeddings gives
$d_{\cT}(\mathfrak m,\mathfrak m')=0$.  Since every kernel is characteristic,
$P_c^{\mathfrak m}=P_c^{\mathfrak m'}$ for all $c$, hence
$\calT(\mathfrak m)=\calT(\mathfrak m')$.  Assumption
~\ref{ass:population-interface} gives
$\vartheta(\mathfrak m)=\vartheta(\mathfrak m')$.  Continuity of $\vartheta$
then makes
$d_\vartheta(\vartheta(\mathfrak m_n),\vartheta(\mathfrak m_n'))\to0$, a
contradiction.
\end{proof}

Lemma~\ref{lem:inverse-modulus} converts finite empirical observed-law error into
finite target error.  A polynomial rate follows under a quantitative condition
such as
\begin{equation}
    \omega_B(t)\le L_B t^{\alpha_B},
    \qquad 0<\alpha_B\le1.
    \label{eq:holder-inverse}
\end{equation}
The H\"older condition is an additional regularity assumption.

\subsection{Empirical embedding concentration}
\label{sec:empirical-embedding-concentration}

\begin{lemma}[Simultaneous empirical mean-embedding bound]
\label{lem:embedding-concentration}
Let $X_{c,1},\ldots,X_{c,n_c}$ be i.i.d. from $P_c$, independently across
channels, and let
$\widehat{\muc}_c=n_c^{-1}\sum_i\varphi_c(X_{c,i})$.  For
$\delta\in(0,1)$, set
\begin{equation}
    a_c(\delta)=
    \sqrt{\frac{K_c}{n_c}}+
    \sqrt{\frac{2K_c\log((m+1)/\delta)}{n_c}},
    \qquad
    a(\delta)=\max_c a_c(\delta).
    \label{eq:embedding-radius}
\end{equation}
Then, with probability at least $1-\delta$,
\begin{equation}
    \norm{\widehat{\muc}_c-\muc_c(P_c)}_{\cH_c}
    \le a_c(\delta)
    \quad\text{simultaneously for every }c.
    \label{eq:embedding-event}
\end{equation}
\end{lemma}

\begin{proof}
Write $\bxi_i=\varphi_c(X_{c,i})-\muc_c(P_c)$.  Independence and centering
give the exact second-moment calculation
\begin{align*}
    \E\left\|\widehat{\muc}_c-\muc_c(P_c)\right\|_{\cH_c}^2
    =\frac{1}{n_c^2}\E\left\|\sum_{i=1}^{n_c}\bxi_i\right\|_{\cH_c}^2
    =\frac{1}{n_c^2}\sum_{i=1}^{n_c}\E\|\bxi_i\|_{\cH_c}^2
    \le\frac{K_c}{n_c}.
\end{align*}
The last inequality uses
$\E\|\varphi_c(X)\|^2=\E k_c(X,X)\le K_c$ and discards the nonpositive
centering correction.  Jensen therefore gives
$\E\|\widehat{\muc}_c-\muc_c(P_c)\|_{\cH_c}
    \le\sqrt{K_c/n_c}.$

If one observation is replaced by $X_{c,i}'$, the norm of the change in the
mean embedding is at most
\begin{equation*}
    \frac{1}{n_c}\|\varphi_c(X_{c,i})-\varphi_c(X_{c,i}')\|_{\cH_c}
    \le\frac{2\sqrt{K_c}}{n_c}.
\end{equation*}
McDiarmid's inequality applied to the scalar function
$f=\|\widehat{\muc}_c-\muc_c(P_c)\|$ thus yields, for every $t>0$,
\begin{equation*}
    \Pp\left(f-\E f\ge t\right)
    \le\exp\left(-\frac{n_ct^2}{2K_c}\right).
\end{equation*}
Set $t=\sqrt{2K_c\log((m+1)/\delta)/n_c}$.  The failure probability for one
channel is $\delta/(m+1)$, and the union bound over $c=0,\ldots,m$ proves
\eqref{eq:embedding-event}.
\end{proof}

\subsection{Minimum-distance estimator and target error}
\label{sec:minimum-distance-estimator}

Define
\begin{equation*}
    \mathcal J_n(\mathfrak m)=\max_{0\le c\le m}
    \norm{\widehat{\muc}_c-\muc_c(P_c^{\mathfrak m})}_{\cH_c}.
\end{equation*}
Compactness and continuity give an exact minimizer.  An
$\eta_{\mathrm{opt}}$-accurate numerical solution is represented by any measurable
$\eta_{\mathrm{opt}}$-minimizer:
\begin{equation*}
    \mathcal J_n(\widehat{\mathfrak m})
    \le \inf_{\mathfrak m\in\mathfrak M_B}
       \mathcal J_n(\mathfrak m)+\eta_{\mathrm{opt}}.
\end{equation*}

\begin{theorem}[Compact-class inverse-modulus bound]
\label{thm:mmd-upper}
Assume the data are generated by $\mathfrak m_\star\in\mathfrak M_B$ and
Assumptions~\ref{ass:population-interface}--\ref{ass:compact-class} hold.
Then, with probability at least $1-\delta$,
\begin{equation}
    d_\vartheta\!\left(
      \vartheta(\widehat{\mathfrak m}),\vartheta(\mathfrak m_\star)
    \right)
    \le
    \omega_B\!\left(2a(\delta)+\eta_{\mathrm{opt}}\right).
    \label{eq:mmd-upper}
\end{equation}
If the quantitative inverse bound \eqref{eq:holder-inverse} holds, the right
side is at most
$L_B(2a(\delta)+\eta_{\mathrm{opt}})^{\alpha_B}$.
\end{theorem}

\begin{proof}
Work on the simultaneous event in Lemma~\ref{lem:embedding-concentration}.
The true model has $\mathcal J_n(\mathfrak m_\star)\le a(\delta)$, so
$\mathcal J_n(\widehat{\mathfrak m})
\le a(\delta)+\eta_{\mathrm{opt}}$.  For every channel,
\begin{align*}
    \norm{\muc_c(P_c^{\widehat{\mathfrak m}})-
           \muc_c(P_c^{\mathfrak m_\star})}_{\cH_c}
    &\le
      \norm{\muc_c(P_c^{\widehat{\mathfrak m}})-\widehat{\muc}_c}_{\cH_c}
      +
      \norm{\widehat{\muc}_c-\muc_c(P_c^{\mathfrak m_\star})}_{\cH_c}\\
    &\le 2a(\delta)+\eta_{\mathrm{opt}}.
\end{align*}
Thus
$d_{\cT}(\widehat{\mathfrak m},\mathfrak m_\star)
\le2a(\delta)+\eta_{\mathrm{opt}}$.  The definition of $\omega_B$ proves
\eqref{eq:mmd-upper}.
\end{proof}

\begin{corollary}[Exact recovery of a separated discrete target]
\label{cor:exact-graph}
Let $\vartheta_{\mathrm{disc}}(\mathfrak m)$ be a finite-valued target such as
the matched labeled DAG, and
define
\begin{equation*}
    \Delta_{\mathrm{disc}}=
    \inf\left\{
      d_{\cT}(\mathfrak m,\mathfrak m'):
      \mathfrak m,\mathfrak m'\in\mathfrak M_B,\
      \vartheta_{\mathrm{disc}}(\mathfrak m)
      \ne\vartheta_{\mathrm{disc}}(\mathfrak m')
    \right\}.
\end{equation*}
If $\Delta_{\mathrm{disc}}>0$ and
$2a(\delta)+\eta_{\mathrm{opt}}<\Delta_{\mathrm{disc}}$, then
$\vartheta_{\mathrm{disc}}(\widehat{\mathfrak m})
=\vartheta_{\mathrm{disc}}(\mathfrak m_\star)$ with probability at least
$1-\delta$.
\end{corollary}

\begin{proof}
The proof of Theorem~\ref{thm:mmd-upper} gives
$d_{\cT}(\widehat{\mathfrak m},\mathfrak m_\star)
\le2a(\delta)+\eta_{\mathrm{opt}}$.  A different discrete target would contradict
the definition of $\Delta_{\mathrm{disc}}$.
\end{proof}

\begin{remark}[Two complementary upper bounds]
Theorem~\ref{thm:mmd-upper} gives a compact-class guarantee for observed-law
minimum distance.  The general estimator below provides an explicit
probit--linear construction.  Candidate embeddings for minimum distance may be
computed analytically or by an independent simulator; a uniform simulator
error adds to $\eta_{\mathrm{opt}}$ and the observed-law radius.
\end{remark}

\section{Finite-sample recovery with a probit--linear chart}
\label{sec:probit-linear-finite-sample}

The population argument identifies causal variables and their graph from
exact intervention laws.  Here we ask when finitely many paired observations
support the same decisions.  Theorem~\ref{thm:controlled-graph-final} gives the
result: under its stated conditions, the estimator returns the correct DAG
or abstains with probability at least $1-\delta$.  Recovery requires the
uncertainty in each sink and edge decision to be smaller than the corresponding
signal margin.

Two coordinate systems organize the construction.  The residual chart
$q:X\mapsto U$ recovers the independent factual noise inputs.
Causal dependence lies in the structural map $F$, which turns these inputs
into endogenous variables.  Peeling recovers those variables up to
componentwise monotone transformations, forming a coordinate map $Y$.
We first estimate $q$ and the intervention targets from paired differences.
We then estimate environment density ratios and normalize them into
conditional CDFs, whose comparisons identify and remove sinks.
Finally, the inverse of $Y$ reveals the direct edges.
Sections~\ref{sec:adaptive-simultaneous-event} and
\ref{sec:independent-graph-recovery} assemble the intermediate bounds into
the peeling and graph guarantees.

\paragraph{Notation.}
The active set $R\subseteq[d]$ contains the nodes still to be recovered;
$j\in R$ denotes a coordinate, and $e,f$ denote intervention environments.
The signature entry $\sigma_{ej}$ equals one when environment $e$ targets
node $j$, and zero otherwise.  The polynomial degree $p$ and trimming level $\eta$
are fixed throughout the construction.  We display them when defining an
estimator or comparing approximation errors, and otherwise suppress them in
the CDFs and scores.  A hat denotes a fitted or empirical quantity, while a
check denotes its numerical evaluation.  A superscript $\sharp$ distinguishes
an exactly represented input from its ideal real-valued counterpart when that
distinction enters a bound.  Within individual proofs, fixed indices are
suppressed after their scope is stated.

\subsection{Residual-chart recovery}
\label{sec:residual-chart-recovery}

\paragraph{Probit--linear observation model.}
\label{sec:probit-linear-residual-chart}

The probit--linear model makes the residual chart estimable from second
moments while leaving the endogenous structural map nonlinear.
The probit transform $\Phi^{-1}$ turns uniform noise coordinates into Gaussian
ones.  Whitening the observations removes their covariance, leaving an
unknown orthogonal transformation for the paired interventions to identify.

Let $\Phi$ be the standard normal CDF, applied coordinatewise, and set
$\bzeta^0=\Phi^{-1}(\mathbf U)\sim\mathsf N(\mathbf 0,\mathbf I_d)$.
The probit-linear chart model assumes
\begin{equation*}
    \mathbf X=\bmu+\mathbf A_{\mathrm{mix}}\bzeta^0,
    \qquad \mathbf A_{\mathrm{mix}}\in\R^{d\times d}
    \text{ invertible},
\end{equation*}
so that
\begin{equation}
    q(\mathbf x)=\Phi\!\left(\mathbf A_{\mathrm{mix}}^{-1}(\mathbf x-\bmu)\right).
    \label{eq:probit-linear-chart}
\end{equation}
The endogenous structural map $F$ may remain nonlinear.  Equivalently, choose
the decoder
$g(\mathbf z)=\bmu+\mathbf A_{\mathrm{mix}}
\Phi^{-1}(F^{-1}(\mathbf z))$, which remains nonlinear whenever $F$ is.

A target is a node whose mechanism is replaced in a particular environment.
A sink has no children among the remaining nodes.
The target signatures tell us which environments to compare when searching
for sinks; the sink order is recovered later.

For a paired observation in environment $e$, write
$\bzeta^{0,e}=\Phi^{-1}(q(\mathbf X^{(e)}))$ and
$\bDelta_e^{\zeta}=\bzeta^{0,e}-\bzeta^0$.  Exact pairing gives
$(\bDelta_e^{\zeta})_j=0$ for $j\notin S_e$.  Define
\begin{equation*}
    \bm\Omega_e=\E[\bDelta_e^{\zeta}(\bDelta_e^{\zeta})^\top].
\end{equation*}

\begin{assumption}[Target-subspace excitation]
\label{ass:excitation}
For every $e$, the principal block
$(\bm\Omega_e)_{S_eS_e}$ is positive definite.
Equivalently,
\begin{equation*}
    \rangeop(\bm\Omega_e)
    =\spanop\{\mathbf e_j:j\in S_e\}.
\end{equation*}
For finite-sample bounds, assume its smallest nonzero eigenvalue is at least
$\gamma>0$ and $\norm{\bDelta_e^{\zeta}}_{\psi_2}\le K_\Delta$.
\end{assumption}

Assumption~\ref{ass:excitation} ensures that paired differences explore every
targeted direction.  Their covariance can therefore reveal the whole target
subspace.

\paragraph{Population whitening and binary projector algebra.}
\label{sec:population-projector-algebra}

After whitening, paired differences span the directions changed by each
intervention.  The projector onto this span keeps those directions and removes
the others.  All environments share the same unknown orthogonal transformation, so their
projectors share an eigenbasis.  A weighted sum encodes each direction's target
signature as its eigenvalue, recovering coordinates and signatures together.

Let
$\bSigmaX=\Cov(\mathbf X)
=\mathbf A_{\mathrm{mix}}\mathbf A_{\mathrm{mix}}^\top$ and
\begin{equation}
    \mathbf O=\bSigmaX^{-1/2}\mathbf A_{\mathrm{mix}}.
    \label{eq:orthogonal-mixing}
\end{equation}
Then $\mathbf O$ is orthogonal and the whitened observation is
$\widetilde{\mathbf X}=\bSigmaX^{-1/2}(\mathbf X-\bmu)=\mathbf O\bzeta^0$.  Let
$\mathbf D_e
=\diag(\sigma_{e1},\ldots,\sigma_{ed})$.

\begin{proposition}[Population residual chart and target signatures]
\label{prop:population-chart}
Under Assumption~\ref{ass:excitation}, the range projector of
\begin{equation*}
    \mathbf B_e=\E[(\widetilde{\mathbf X}^{(e)}-\widetilde{\mathbf X})
      (\widetilde{\mathbf X}^{(e)}-\widetilde{\mathbf X})^\top]
\end{equation*}
is
\begin{equation}
    \mathbf P_e
    =\mathbf O\mathbf D_e\mathbf O^\top.
    \label{eq:projector-code}
\end{equation}
For weights $w_e=2^{e-1}$, define
\begin{equation}
    \mathbf C_{\mathrm{sig}}
    =\sum_{e=1}^m w_e\mathbf P_e.
    \label{eq:signature-operator}
\end{equation}
Then
\begin{equation*}
    \mathbf C_{\mathrm{sig}}
    =\mathbf O\diag(c_1,\ldots,c_d)\mathbf O^\top,
    \qquad
    c_i=\sum_{e=1}^m2^{e-1}\sigma_{ei}.
\end{equation*}
If signatures are nonzero and distinct, the eigenvalues $c_i$ are distinct
positive integers.  Hence $\mathbf O$ is identified up to a signed permutation, the
binary signatures are recovered by reading the bits of $c_i$, and
\eqref{eq:probit-linear-chart} is recovered up to coordinate permutation and
reflections.
\end{proposition}

\begin{proof}
Since $\widetilde{\mathbf X}^{(e)}-\widetilde{\mathbf X}
=\mathbf O\bDelta_e^{\zeta}$,
$\mathbf B_e=\mathbf O\bm\Omega_e\mathbf O^\top$.  Assumption
~\ref{ass:excitation} says that the range projector of $\bm\Omega_e$ is
$\mathbf D_e$, proving \eqref{eq:projector-code}.  Summing the
projectors yields
\begin{equation*}
    \mathbf C_{\mathrm{sig}}
    =\mathbf O\left(\sum_e2^{e-1}\mathbf D_e\right)
      \mathbf O^\top
     =\mathbf O\diag(c_1,\ldots,c_d)\mathbf O^\top.
\end{equation*}
Distinct signatures have distinct binary encodings.  Each eigenspace is
therefore one dimensional, so its normalized eigenvector is the corresponding
column of $\mathbf O$ up to sign and ordering.  Finally,
$\mathbf A_{\mathrm{mix}}=\bSigmaX^{1/2}\mathbf O$ and
$\mathbf A_{\mathrm{mix}}^{-1}=\mathbf O^\top\bSigmaX^{-1/2}$, which gives
the chart.
A sign flip before $\Phi$ maps $u_i$ to $1-u_i$.
\end{proof}

\subsubsection{Chart perturbation bounds}
\label{sec:chart-perturbation-bound}

The sample estimator follows the same steps: estimate the whitened difference
moments, extract their range projectors, and diagonalize their weighted sum.
The next proposition bounds the error at each step.

Let $\widehat{\bmu}$, $\widehat{\bSigma}_X$, and
$\widehat{\widetilde{\mathbf X}}=(\widehat{\bSigma}_X)^{-1/2}
(\mathbf X-\widehat{\bmu})$ be empirical
estimates.  Let $\widehat{\mathbf B}_e$ be the empirical second moment of whitened paired
differences.  Threshold the spectrum of $\widehat{\mathbf B}_e$ to obtain a range
projector $\widehat{\mathbf P}_e$, form
$\widehat{\mathbf C}_{\mathrm{sig}}
=\sum_e2^{e-1}\widehat{\mathbf P}_e$, and diagonalize
$\widehat{\mathbf C}_{\mathrm{sig}}$.

\begin{proposition}[Deterministic chart perturbation]
\label{prop:chart-perturbation}
Assume
\begin{equation*}
    \norm{\widehat{\mathbf B}_e-\mathbf B_e}_{\op}
    \le\epsilon_B<\gamma/4
    \quad\text{for all }e,
\end{equation*}
and use any projector threshold in
$[2\epsilon_B,\gamma-2\epsilon_B]$.  Then
\begin{equation*}
    \norm{\widehat{\mathbf P}_e
          -\mathbf P_e}_{\op}
    \le \epsilon_{\mathrm{proj}}
    :=\frac{2\epsilon_B}{\gamma-\epsilon_B}.
\end{equation*}
Consequently,
\begin{equation*}
    \norm{\widehat{\mathbf C}_{\mathrm{sig}}
          -\mathbf C_{\mathrm{sig}}}_{\op}
    \le \epsilon_{\mathrm{sig}}
    :=(2^m-1)\epsilon_{\mathrm{proj}}.
\end{equation*}
If $\epsilon_{\mathrm{sig}}<1/2$, nearest-integer rounding recovers all code
integers.  If also $\epsilon_{\mathrm{sig}}<g_c/4$, where
$g_c=\min_{i\ne j}\abs{c_i-c_j}\ge1$, then there are a permutation matrix
$\bPi$ and diagonal reflection matrix
$\mathbf J$ such that the recovered eigenvector matrix
$\widehat{\mathbf O}$ satisfies
\begin{equation*}
    \norm{\widehat{\mathbf O}
      -\mathbf O\bPi\mathbf J}_{\op}
    \le C_d\frac{\epsilon_{\mathrm{sig}}}{g_c}.
\end{equation*}
One may take $C_d=2\sqrt{2d}$; the proof gives the stronger Frobenius-norm
bound with this constant.
\end{proposition}

\begin{proof}
Fix $e$ and order the eigenvalues of $\mathbf B_e$ increasingly.  The range
projector $\mathbf P_e$ projects onto the eigenspace with
eigenvalues at least $\gamma$, while
the nullspace has eigenvalue zero.  Weyl's inequality gives, for every
eigenvalue index, $\abs{\widehat\lambda_k(\mathbf B_e)-\lambda_k(\mathbf B_e)}
    \le\norm{\widehat{\mathbf B}_e-\mathbf B_e}_{\op}\le\epsilon_B.$

Consequently the empirical null cluster lies in $[0,\epsilon_B]$ and the
empirical positive cluster lies in $[\gamma-\epsilon_B,\infty)$.  A threshold
    $\xi_e\in[2\epsilon_B,\gamma-2\epsilon_B]$ therefore selects exactly the
same rank as $\mathbf P_e$; the interval is nonempty because
$\epsilon_B<\gamma/4$.

The two range subspaces have spectral separation at least
$\gamma-\epsilon_B$.  The Davis--Kahan sin-$\bTheta$ bound applied to them gives
\begin{equation*}
    \|\sin\bTheta_e(\rangeop(\widehat{\mathbf P}_e),
                         \rangeop(\mathbf P_e))\|_{\op}
    \le\frac{\epsilon_B}{\gamma-\epsilon_B}.
\end{equation*}
For orthogonal projectors of equal rank,
$\|\widehat{\mathbf P}_e-
\mathbf P_e\|_{\op}=\|\sin\bTheta_e\|_{\op}$.  In particular, the
slightly looser bound used below is $\|\widehat{\mathbf P}_e-
      \mathbf P_e\|_{\op}
    \le 2\epsilon_B / (\gamma-\epsilon_B) = \epsilon_{\mathrm{proj}}.$

Summing weighted errors and using the triangle inequality gives
\begin{align*}
    \|\widehat{\mathbf C}_{\mathrm{sig}}-\mathbf C_{\mathrm{sig}}\|_{\op}
    &=\left\|\sum_{e=1}^m2^{e-1}
      (\widehat{\mathbf P}_e
       -\mathbf P_e)\right\|_{\op}\notag\\
    &\le\sum_{e=1}^m2^{e-1}
       \|\widehat{\mathbf P}_e
       -\mathbf P_e\|_{\op}
    \le(2^m-1)\epsilon_{\mathrm{proj}}=\epsilon_{\mathrm{sig}}.
\end{align*}

The eigenvalues of $\mathbf C_{\mathrm{sig}}$ are the integers $c_i$.  Weyl's
inequality applied to $\widehat{\mathbf C}_{\mathrm{sig}}$ gives
$\abs{\widehat c_i-c_i}\le\epsilon_{\mathrm{sig}}$.

If $\epsilon_{\mathrm{sig}}<1/2$, the nearest integer to each $\widehat c_i$ is uniquely
$c_i$.  For the eigenvectors, let $\mathbf v_i$ be the eigenvector for $c_i$
and let $\widehat{\mathbf v}_i$ be the eigenvector matched to the nearest
integer.  The
separation from the other population eigenvalues is at least
$g_c-\epsilon_{\mathrm{sig}}$.  A one-dimensional Davis--Kahan bound therefore gives
\begin{equation*}
    \sin\angle(\widehat{\mathbf v}_i,\mathbf v_i)
    \le\frac{\epsilon_{\mathrm{sig}}}{g_c-\epsilon_{\mathrm{sig}}}
    \le\frac{4}{3}\frac{\epsilon_{\mathrm{sig}}}{g_c}
    \quad\text{when }\epsilon_{\mathrm{sig}}<g_c/4.
\end{equation*}
Choosing signs and assembling the columns yields the signed permutation
$\bPi\mathbf J$.
For example, converting the columnwise angle bounds to Frobenius norm gives
\begin{equation*}
    \|\widehat{\mathbf O}
      -\mathbf O\bPi\mathbf J\|_{\mathrm F}
    \le2\sqrt{2d}\frac{\epsilon_{\mathrm{sig}}}{g_c},
\end{equation*}
which is the stated finite-dimensional constant.
\end{proof}

\begin{corollary}[Chart error on the perturbation event]
\label{cor:chart-error}
Suppose $\lambda_{\min}(\bSigmaX)\ge\lambda_->0$ and
\begin{equation*}
    \norm{\widehat{\bSigma}_X-\bSigmaX}_{\op}
    \le\epsilon_\Sigma<\lambda_-/2,
    \qquad
    \norm{\widehat{\bmu}-\bmu}_2\le\epsilon_\mu.
\end{equation*}
Let $\mathbf L=\mathbf A_{\mathrm{mix}}^{-1}
=\mathbf O^\top\bSigmaX^{-1/2}$ and
$\widehat{\mathbf L}=\widehat{\mathbf O}^\top
 (\widehat{\bSigma}_X)^{-1/2}$.  Under the alignment in
Proposition~\ref{prop:chart-perturbation},
\begin{equation}
    \norm{\widehat{\mathbf L}
      -\mathbf J\bPi^\top\mathbf L}_{\op}
    \le C\left(
       \lambda_-^{-1/2}\frac{C_d\epsilon_{\mathrm{sig}}}{g_c}
       +\lambda_-^{-3/2}\epsilon_\Sigma
    \right)=:\epsilon_L.
    \label{eq:linear-chart-error}
\end{equation}
For a fresh factual observation,
\begin{equation*}
    \left(
    \E\norm{\widehat{\mathbf L}(\mathbf X-\widehat{\bmu})
      -\mathbf J\bPi^\top
       \mathbf L(\mathbf X-\bmu)}_2^2
    \right)^{1/2}
    \le \epsilon_L\sqrt{\tr\bSigmaX}
       +\norm{\widehat{\mathbf L}}_{\op}\epsilon_\mu.
\end{equation*}
The same bound multiplied by $1/\sqrt{2\pi}$ controls residual-coordinate
root-mean-square error because $\Phi$ is $1/\sqrt{2\pi}$-Lipschitz.
\end{corollary}

\begin{proof}
First, $\widehat{\bSigma}_X\succeq(\lambda_-/2)\mathbf I_d$ by Weyl.  The resolvent
representation of the inverse square root gives
\begin{align}
    (\widehat{\bSigma}_X)^{-1/2}-\bSigmaX^{-1/2}
    &=\frac{1}{\pi}\int_0^\infty t^{-1/2}
      \left[(\widehat{\bSigma}_X+t\mathbf I_d)^{-1}
            -(\bSigmaX+t\mathbf I_d)^{-1}\right]\dif t \notag\\
    &=\frac{1}{\pi}\int_0^\infty t^{-1/2}
      (\widehat{\bSigma}_X+t\mathbf I_d)^{-1}
      (\bSigmaX-\widehat{\bSigma}_X)
      (\bSigmaX+t\mathbf I_d)^{-1}\dif t.
    \label{eq:inverse-square-root-resolvent}
\end{align}
The minimum-eigenvalue bounds make the integral finite and imply, with a
universal numerical $C_{\mathrm{isr}}$,
\begin{equation*}
    \|(\widehat{\bSigma}_X)^{-1/2}-\bSigmaX^{-1/2}\|_{\op}
    \le C_{\mathrm{isr}}\lambda_-^{-3/2}\epsilon_\Sigma.
\end{equation*}
Let $\widetilde{\mathbf L}
=\mathbf J\bPi^\top
 \mathbf O^\top\bSigmaX^{-1/2}$ be the aligned population chart.  Add and
subtract $\widehat{\mathbf O}^\top\bSigmaX^{-1/2}$:
\begin{align*}
    \|\widehat{\mathbf L}-\widetilde{\mathbf L}\|_{\op}
    &\le\|\widehat{\mathbf O}^\top
       -\mathbf J\bPi^\top
        \mathbf O^\top\|_{\op}
       \|\bSigmaX^{-1/2}\|_{\op} 
~+~\|\widehat{\mathbf O}\|_{\op}
       \|(\widehat{\bSigma}_X)^{-1/2}-\bSigmaX^{-1/2}\|_{\op} \notag\\
    &\le\lambda_-^{-1/2}C_d\frac{\epsilon_{\mathrm{sig}}}{g_c}
       ~+~C_{\mathrm{isr}}\lambda_-^{-3/2}\epsilon_\Sigma.
\end{align*}
This is~\eqref{eq:linear-chart-error} after absorbing fixed numerical factors.

For a fresh $\mathbf X$, expand the centered chart discrepancy as
\begin{align*}
    \widehat{\mathbf L}(\mathbf X-\widehat{\bmu})
      -\mathbf J\bPi^\top
       \mathbf L(\mathbf X-\bmu) 
    = \left(\widehat{\mathbf L}
       -\mathbf J\bPi^\top
        \mathbf L\right)(\mathbf X-\bmu)
       +\widehat{\mathbf L}(\bmu-\widehat{\bmu}).
\end{align*}
Cauchy--Schwarz and
$\E\|\mathbf X-\bmu\|_2^2=\tr\bSigmaX$ give
\begin{equation*}
    \left(\E\|\cdot\|_2^2\right)^{1/2}
    \le\epsilon_L\sqrt{\tr\bSigmaX}
      +\|\widehat{\mathbf L}\|_{\op}\epsilon_\mu.
    \label{eq:chart-random-error-expanded}
\end{equation*}
Finally, $|\Phi(a)-\Phi(b)|\le|a-b|/\sqrt{2\pi}$ follows from the maximum
of the standard normal density, giving the residual-coordinate statement.
\end{proof}

\begin{assumption}[Explicit covariance moment-generating bounds]
\label{ass:explicit-mgf}
Let $\mathbf X^\circ=\mathbf X-\bmu$.  For every unit vector $\mathbf v$ and every real
$\lambda$,
\begin{equation}
    \E\exp(\lambda \mathbf v^\top\mathbf X^\circ)
    \le \exp(\lambda^2\kappa_X^2/2).
    \label{eq:linear-mgf}
\end{equation}
For $|\lambda|\le\kappa_X^{-2}$, also assume
\begin{equation}
    \E\exp\left(
      \lambda\{(\mathbf v^\top\mathbf X^\circ)^2
        -\E(\mathbf v^\top\mathbf X^\circ)^2\}
    \right)
    \le \exp(\lambda^2\kappa_X^4/2).
    \label{eq:quadratic-mgf}
\end{equation}
For the raw paired difference $\bDelta_e^X=\mathbf X^{(e)}-\mathbf X$, assume the analogue of
\eqref{eq:quadratic-mgf} with parameter $\kappa_e$.  The factual sample used
for $(\widehat{\bmu},\widehat{\bSigma}_X)$ is independent of all paired samples.
Finally,
\begin{equation*}
    \lambda_{\min}(\bSigmaX)\ge\lambda_->0,
    \qquad
    \|\mathbf C_e\|_{\op}\le L_{C,e},
    \qquad \mathbf C_e=\E[\bDelta_e^X(\bDelta_e^X)^\top].
\end{equation*}
\end{assumption}

For $n\ge1$, $\kappa>0$, and $q>0$, define
\begin{equation*}
    t(n,\kappa,q)=\kappa^2
      \max\left\{\sqrt{\frac{2q}{n}},\frac{2q}{n}\right\}.
\end{equation*}

\begin{theorem}[Simultaneous residual-chart and signature recovery]
\label{thm:explicit-stage1}
Under Assumptions~\ref{ass:excitation} and~\ref{ass:explicit-mgf}, set
\begin{align}
    \chi_0&=\log\frac{8\cdot9^d}{\delta},
    &\chi_{\mathrm{pair}}&=\log\frac{4m\cdot9^d}{\delta},
    \label{eq:stage1-log-factors}\\
    \epsilon_\mu&=2\kappa_X\sqrt{\frac{2\chi_0}{n_0}},
    &\epsilon_\Sigma&=
      2t(n_0,\kappa_X,\chi_0)
      +\frac{8\kappa_X^2\chi_0}{n_0},
    \label{eq:stage1-factual-radii}\\
    \epsilon_{C,e}&=2t(n_e,\kappa_e,\chi_{\mathrm{pair}}).
    \label{eq:stage1-pair-raw-radius}
\end{align}
If $\epsilon_\Sigma<\lambda_-/2$, define
\begin{align}
    \epsilon_{\mathrm{wh}}
    =\lambda_-^{-3/2}\epsilon_\Sigma,\quad
    \epsilon_{B,e} 
    =\frac{2\epsilon_{C,e}}{\lambda_-}
      +\epsilon_{\mathrm{wh}}L_{C,e}
       \left(\sqrt{\frac{2}{\lambda_-}}
             +\frac{1}{\sqrt{\lambda_-}}\right),
    \quad
    \epsilon_B=\max_e\epsilon_{B,e}.
    \label{eq:stage1-whitened-radius}
\end{align}
Then, with probability at least $1-\delta$, simultaneously,
\begin{equation*}
    \|\widehat{\bmu}-\bmu\|_2\le\epsilon_\mu,
    \quad
    \|\widehat{\bSigma}_X-\bSigmaX\|_{\op}\le\epsilon_\Sigma,
    \quad
    \|\widehat{\mathbf B}_e-\mathbf B_e\|_{\op}\le\epsilon_{B,e}
    \quad(e\in[m]).
\end{equation*}
Consequently, if $\epsilon_B<\gamma/4$ and the deterministic separation
conditions of Proposition~\ref{prop:chart-perturbation} hold, code and chart
recovery obey that proposition and Corollary~\ref{cor:chart-error} with
confidence $1-\delta$.
\end{theorem}

\begin{proof}
The mgf bound \eqref{eq:quadratic-mgf} and Chernoff's method give, for a fixed unit
$\mathbf v$ and
$W_s=(\mathbf v^\top\mathbf X_s^\circ)^2
-\E(\mathbf v^\top\mathbf X^\circ)^2$,
\begin{equation}
    \Pp\left(\left|\frac1n\sum_{s=1}^nW_s\right|>x\right)
    \le2\exp\left[-\frac n2
      \min\left\{\frac{x^2}{\kappa_X^4},
                  \frac{x}{\kappa_X^2}\right\}\right].
    \label{eq:scalar-quadratic-bernstein}
\end{equation}
Indeed, for $x\le\kappa_X^2$ choose
$\lambda=x/\kappa_X^4$; for $x>\kappa_X^2$ choose the endpoint
$\lambda=\kappa_X^{-2}$ and loosen
$-nx/\kappa_X^2+n/2\le-nx/(2\kappa_X^2)$.  The same argument applies to
$\bDelta_e^X$ with $\kappa_e$.

A $1/4$-net $\mathcal V_{1/4}$ of the unit sphere has size at most $9^d$, and every
symmetric matrix $\mathbf A$ satisfies
\begin{equation}
    \|\mathbf A\|_{\op}
    \le2\max_{\mathbf v\in\mathcal V_{1/4}}
      |\mathbf v^\top\mathbf A\mathbf v|.
    \label{eq:quarter-net-operator}
\end{equation}
Substitute $x=t(n_0,\kappa_X,\chi_0)$ in
\eqref{eq:scalar-quadratic-bernstein}, take a union over the net, and use
\eqref{eq:quarter-net-operator}.  The raw second-moment error is at most
$2t(n_0,\kappa_X,\chi_0)$ except on an event of probability $\delta/4$.
For the mean,~\eqref{eq:linear-mgf} gives
\begin{equation*}
    \Pp(|\mathbf v^\top(\widehat{\bmu}-\bmu)|>s)
    \le2\exp\!\left(-\frac{n_0s^2}{2\kappa_X^2}\right).
\end{equation*}
The same net with
$s=\kappa_X\sqrt{2\chi_0/n_0}$ gives
$\|\widehat{\bmu}-\bmu\|_2\le2s=\epsilon_\mu$ except with probability
$\delta/4$.  Since
\begin{equation*}
    \widehat{\bSigma}_X
    =\frac1{n_0}\sum_s\mathbf X_s^\circ(\mathbf X_s^\circ)^\top
      -(\widehat{\bmu}-\bmu)(\widehat{\bmu}-\bmu)^\top,
\end{equation*}
the rank-one correction has norm at most
$\epsilon_\mu^2=8\kappa_X^2\chi_0/n_0$.  This proves the first two radii.

For every pair channel, use
$x=t(n_e,\kappa_e,\chi_{\mathrm{pair}})$, union over $m$ nets, and use the raw
pair second moment.  The total pair failure probability is
at most $\delta/2$, and
$\|\widehat{\mathbf C}_e-\mathbf C_e\|_{\op}\le\epsilon_{C,e}
    ~\text{for every }e.$

Estimated whitening adds the following perturbation.  Set
$\mathbf W=\bSigmaX^{-1/2}$ and
$\widehat{\mathbf W}=(\widehat{\bSigma}_X)^{-1/2}$.  On the covariance
event, $\widehat{\bSigma}_X\succeq(\lambda_-/2)\mathbf I_d$.  The resolvent
identity in
\eqref{eq:inverse-square-root-resolvent} gives
\begin{align*}
    \|\widehat{\mathbf W}-\mathbf W\|_{\op}
    &\le\frac{\epsilon_\Sigma}{\pi}
      \int_0^\infty
      \frac{t^{-1/2}}{(t+\lambda_-/2)(t+\lambda_-)}\dif t \notag\\
    &=\frac{2}{1+\sqrt2}\lambda_-^{-3/2}\epsilon_\Sigma
      \le\epsilon_{\mathrm{wh}}.
\end{align*}
Also $\|\widehat{\mathbf W}\|_{\op}\le\sqrt{2/\lambda_-}$ and
$\|\mathbf W\|_{\op}\le1/\sqrt{\lambda_-}$.  With
$\mathbf B_e=\mathbf W\mathbf C_e\mathbf W$ and
$\widehat{\mathbf B}_e=\widehat{\mathbf W}
 \widehat{\mathbf C}_e\widehat{\mathbf W}$, add and subtract
$\widehat{\mathbf W}\mathbf C_e\widehat{\mathbf W}$:
\begin{align*}
    \|\widehat{\mathbf B}_e-\mathbf B_e\|_{\op}
    &\le\|\widehat{\mathbf W}\|_{\op}^2
       \|\widehat{\mathbf C}_e-\mathbf C_e\|_{\op}~+~\|\widehat{\mathbf W}-\mathbf W\|_{\op}
       \|\mathbf C_e\|_{\op}
       (\|\widehat{\mathbf W}\|_{\op}
        +\|\mathbf W\|_{\op}) \notag\\
    &\le\epsilon_{B,e}.
\end{align*}
The three allocated failure probabilities sum to $\delta$, completing the
simultaneous proof.
\end{proof}

\begin{remark}[Fixed threshold and relative separation]
\label{rem:stage1-threshold-contract}
Theorem~\ref{thm:explicit-stage1} uses explicit constants.  Once its fixed
population quantities are specified, choose
\begin{equation}
    \xi_e=\gamma/2\qquad(e\in[m]).
    \label{eq:stage1-fixed-threshold}
\end{equation}
Indeed, $\epsilon_B<\gamma/4$ gives
$2\epsilon_B<\gamma/2<\gamma-2\epsilon_B$, so
\eqref{eq:stage1-fixed-threshold} lies strictly inside the admissible interval
  of Proposition~\ref{prop:chart-perturbation}.  The estimator evaluates
  \eqref{eq:stage1-log-factors}--\eqref{eq:stage1-whitened-radius}
and assumes the four strict inequalities
\begin{equation}
    \epsilon_\Sigma<\lambda_-/2,
    \quad \epsilon_B<\gamma/4,
    \quad \epsilon_{\mathrm{sig}}<1/2,
    \quad \epsilon_{\mathrm{sig}}<g_c/4,
    \label{eq:stage1-separation-conditions}
\end{equation}
and uses the fixed threshold $\gamma/2$ in the projector estimator.
\end{remark}

\subsection{Independent-sample estimator}
\label{sec:independent-sample-construction}

With the chart and signatures estimated, the next task is to recover one
causal coordinate at a time.  A sink's conditional response passes two
comparisons: identity in environments that do not target it, and a shared
oriented foliation in environments that do.  The scores below measure
departures from these population conditions.

We use separate samples to fit the chart, fit the ratios, and calibrate the
scores.  This lets each fitted object be treated as fixed when analyzing the
next sample.  Graph recovery uses fresh randomization after peeling fixes
the coordinate map.  Write
\begin{equation}
    \mathcal D_{\mathrm{ch}},\quad
    \mathcal D_{\mathrm{rat}},\quad
    \mathcal D_{\mathrm{cal}},\quad
    \mathcal D_{\mathrm{gr}}
    \label{eq:four-way-sample-groups}
\end{equation}
for these three independent sample groups and the graph-query random bits,
respectively.  The corresponding information sets are
$\mathcal F_{\mathrm{ch}}:=\sigma(\mathcal D_{\mathrm{ch}})$ and
$\mathcal F_{\mathrm{fit}}
:=\sigma(\mathcal D_{\mathrm{ch}},\mathcal D_{\mathrm{rat}})$.
Conditional on the fitted chart, the ratio-training observations remain i.i.d.
This separation will let us analyze each fitted component in turn.
For each nonempty active set, order its coordinates as
$R=\{r_1<\cdots<r_{d_R}\}$ and write
$u_R=(u_{r_1},\ldots,u_{r_{d_R}})$.  Let $\pi_R$ be the uniform probability
law on $(0,1)^R$.

A calibration query is a transformed factual observation at which we evaluate
the fitted scores.  We keep queries away from the cube boundary, where probit
derivatives become large.  The factual calibration sample is transformed once
in the full residual chart.  We retain a query only if all $d$ estimated coordinates lie in
$\cU_{[d]}:=[\eta,1-\eta]^d$.  The same accepted queries, projected onto $R$,
are then reused throughout peeling; acceptance is never recomputed on a smaller
active set.  Write $\widetilde{\mathbf U}_s^\sharp$ for the exact
dyadic value represented by query $s$.  \Cref{sec:arb-certificate} explains this
representation and its outward interval enclosures.  The acceptance indicator,
accepted count, and projected empirical measure are
    \begin{equation}
    \widehat\pi_R^\sharp
    =\frac1{N_{\mathrm{cal}}^{\sharp}}
      \sum_{s:B_s^\sharp=1}
        \delta_{\widetilde{\mathbf U}_{s,R}^\sharp},
    \qquad
    B_s^\sharp
      :=\ind\{\widetilde{\mathbf U}_s^\sharp\in\cU_{[d]}\},
    \quad
    N_{\mathrm{cal}}^{\sharp}
      :=\sum_s B_s^\sharp.
    \label{eq:calibration-query-measure}
    \end{equation}
Proposition~\ref{prop:global-calibration-event} accounts for both the
estimated-chart query law and the random number of accepted observations.
Fit the residual chart and target signatures on $\mathcal D_{\mathrm{ch}}$
using whitening, paired-difference range projectors, and
\eqref{eq:signature-operator}.  Write the recovered signature matrix as
$\widehat{\bSigma}=[\widehat{\bsigma}_1\ \cdots\
\widehat{\bsigma}_d]$.  At active set $R$, the density ratio compares the environment's joint residual
density with the factual density.  We approximate this ratio by a polynomial;
the Legendre basis and its two-sample fit are developed in
Section~\ref{sec:legendre-module}.  The fitted coefficients solve
\begin{equation}
    \widehat{\mathbf G}_R\widehat{\bbeta}_e^R
    =\widehat{\mathbf b}_e^R,
    \qquad
    \widehat r_e^R
    =\widehat{\bbeta}_e^{R\top}\boldsymbol\psi_{R,p},
    \qquad
    \widehat\ell_e^R:=\log\widehat r_e^R,
    \label{eq:ratio-model}
\end{equation}
where the Gram matrix and intervention moment are defined in
\eqref{eq:two-sample-empirical-moments}.  The full-cube positivity test provides
the lower bound required before taking the logarithm.

Holding all coordinates except $u_j$ fixed traces a one-dimensional fibre.
In the true chart, whose factual density is uniform, normalizing the ratio
along this fibre gives the environment's conditional density.
Integrating that density up to $u_j$ gives its conditional CDF.
We apply the same operation to the fitted ratio on $[\eta,1-\eta]$.
The operator $\mathcal C_{j,\eta}$ performs this normalization and integration, as
defined in Section~\ref{sec:conditional-truncation}, so the fitted CDF is
\begin{equation*}
    \widehat C_{j,e}^R
      :=\mathcal C_{j,\eta}[\widehat r_e^R].
\end{equation*}
Section~\ref{sec:arb-certificate} evaluates this CDF and its gradient
on the calibration queries, yielding
$\check C_{j,e}^R$ and
$\check K_{j,e}^R$, the evaluated conditional density
$K=\partial_{u_j}C$.  The gradient $\nabla C$ records how the CDF changes
with all active coordinates.  The exact averages of these evaluated values
give the empirical identity and foliation scores:
\begin{align}
    \widehat I_{j,e}^R
    &=\widehat\pi_R^\sharp
      \left[(\check C_{j,e}^R-u_j)^2
      +\norm{\nabla\check C_{j,e}^R
                -\mathbf e_j}_2^2\right],
    \label{eq:identity-score}\\
    \widehat F_{j,ef}^R
    &=\widehat\pi_R^\sharp
      \left[
      \frac{\norm{
        \nabla\check C_{j,e}^R-
        (\check K_{j,e}^R/
         \check K_{j,f}^R)
        \nabla\check C_{j,f}^R}_2^2}
      {1+\norm{\nabla\check C_{j,e}^R}_2^2}
      \right].
    \label{eq:foliation-score}
\end{align}
Their numerical evaluations are denoted $\check I_{j,e}^R$ and
$\check F_{j,ef}^R$; Section~\ref{sec:arb-certificate} bounds the error in
forming the averages.  The identity score asks whether the conditional CDF equals $u_j$, the CDF
of a uniform variable.  This is a condition on the joint law: a residual
unchanged within every pair can still become dependent on the other residuals.
For a targeted sink, normalization makes each population CDF a monotone
transformation of the same causal coordinate.
Different environments can therefore change CDF values while preserving the
level sets and their ordering, which is the oriented foliation.
The gradients are normals to these level sets.
Their positive $u_j$ components, $K_{j,e}^R$ and $K_{j,f}^R$, determine the
scale factor used to compare their directions.
Taking the largest applicable returned score gives the computed sink score
\begin{equation}
    \check s_j^R=\max\left\{
      \max_{e:\widehat\sigma_{ej}=0}
         \check I_{j,e}^R,
      \max_{e<f:\widehat\sigma_{ej}=\widehat\sigma_{fj}=1}
         \check F_{j,ef}^R
    \right\},
    \label{eq:sink-score}
\end{equation}
where an empty inner maximum equals zero.  At the population level,
true sinks have zero score, while the sink-margin condition separates every
non-sink from zero.  These zero-score statements use population CDFs
normalized over the full fibre $[0,1]$.  The computed CDFs use
$[\eta,1-\eta]$, so their truncation bias enters the score-error radius
even when the ratio is fitted exactly.  The estimator allows for approximation
and sampling error before declaring a sink.  Algorithm~\ref{alg:general-estimator} collects
these decisions and returns $\bot$ when a required comparison is unresolved.

\begin{algorithm}[t]
\caption{General Estimator}
\label{alg:general-estimator}
\begin{algorithmic}[1]

\Require independent samples
$\mathcal D_{\mathrm{ch}},
 \mathcal D_{\mathrm{rat}},
 \mathcal D_{\mathrm{cal}},
 \mathcal D_{\mathrm{gr}}$;
fixed estimator parameters
\Ensure adjacency matrix
$\widehat{\mathbf A}_{\mathrm{out}}$ or $\bot$

\vspace{2pt}
\Statex
\textit{\color{deepblue}1. Fit the residual chart and queries}
\vspace{1pt}

\State Fit the residual chart and target signatures
from $\mathcal D_{\mathrm{ch}}$
\State Form the accepted calibration queries from
$\mathcal D_{\mathrm{cal}}$ by \eqref{eq:calibration-query-measure}

\If{$N_{\mathrm{cal}}^\sharp=0$}
    \State \Return $\bot$
\EndIf

\vspace{2pt}
\Statex
\textit{\color{deepblue}2. Certify, recover, and peel sinks}
\vspace{1pt}

\State $R\gets[d]$, $\pi\gets()$;
initialize $\widehat Y$
\Comment{active nodes and sink order}

\While{$R\neq\varnothing$}

    \State Fit $\{\widehat r_e^R\}$ from
    $\mathcal D_{\mathrm{rat}}$ and evaluate
    $\{\check s_j^R:j\in R\}$ by
    \eqref{eq:ratio-model}--\eqref{eq:sink-score}

    \If{a required comparison is unresolved}
        \State \Return $\bot$
    \EndIf

    \State
    $\widehat{\mathcal S}_R^{\mathrm{pass}}
    \gets
    \{j\in R:
      \check s_j^R+e_R^s\le t_R\}$

    \State Select $(j,e_j)$ from
$\{(j,e):j\in\widehat{\mathcal S}_R^{\mathrm{pass}},
\,\widehat\sigma_{e,j}=1\}$
by the fixed tie rules

    \If{no such $(j,e_j)$ exists}
        \State \Return $\bot$
    \EndIf

    \State
    $\widehat Y_j\gets\widehat C_{j,e_j}^R$;
    \quad $\pi\gets(\pi,j)$

    \State
    $R\gets R\setminus\{j\}$
    \Comment{peel the certified sink}

\EndWhile

\vspace{2pt}
\Statex
\textit{\color{deepblue}3. Recover direct edges}
\vspace{1pt}

\State Estimate
$\{\widehat s_{ij}:i\neq j\}$
from fresh $\mathcal D_{\mathrm{gr}}$ queries
of $[\mathrm D\widehat Y]^{-1}$

\If{a graph-query condition is unresolved}
    \State \Return $\bot$
\EndIf

\State
$\widehat{\mathbf A}_{\mathrm{out},ji}
\gets
\ind\{\widehat s_{ij}>2\epsilon_{\mathrm{gr}}\}$
for $i\neq j$;
set the diagonal to zero

\If{$\widehat{\mathbf A}_{\mathrm{out}}$ is cyclic}
    \State \Return $\bot$
\EndIf

\State \Return $\widehat{\mathbf A}_{\mathrm{out}}$
\Comment{recovered adjacency matrix}

\end{algorithmic}
\end{algorithm}

The analysis compares these empirical quantities with population scores under
the uniform query law $\pi_R$:
\begin{align}
    I_{j,e}^R
    &=\pi_R\!\left[
      (C_{j,e}^R-u_j)^2
      +\|\nabla C_{j,e}^R-\mathbf e_j\|_2^2
    \right],
    \label{eq:population-identity-score}\\
    F_{j,ef}^R
    &=\pi_R\!\left[
      \frac{\|\nabla C_{j,e}^R
       -(K_{j,e}^R/K_{j,f}^R)\nabla C_{j,f}^R\|_2^2}
      {1+\|\nabla C_{j,e}^R\|_2^2}
    \right],
    \label{eq:population-foliation-score}\\
    s_j^R
    &=\max\left\{
      \max_{e:\sigma_{ej}=0}I_{j,e}^R,
      \max_{e<f:\sigma_{ej}=\sigma_{fj}=1}
        F_{j,ef}^R
    \right\}.
    \label{eq:population-sink-score}
\end{align}
Here $\pi_R[h]=\int h\,\dif\pi_R$, and empty inner maxima equal zero.
$s_j^R$ is a scalar functional of the population conditional
laws.  Its empirical counterpart uses the recovered signatures, fitted
conditional laws, and calibration measure.

\subsection{Legendre ratio estimation}
\label{sec:legendre-module}

We now bound the error of the polynomial ratio fit used by the estimator.
Legendre polynomials are orthogonal under the uniform factual law of the true
residual chart, so each coefficient is an intervention moment.
The estimated chart requires a correction through the factual Gram matrix.
In either case, the error has two parts: the omitted polynomial tail and the
error in estimating the retained coefficients.
We control both values and first derivatives because the sink scores use
the CDFs and their gradients.

Let $P_k$ be the ordinary degree-$k$ Legendre polynomial on $[-1,1]$.  Fix
$R=\{r_1<\cdots<r_{d_R}\}$, where $d_R:=|R|$, and identify
$u_R=(u_{r_1},\ldots,u_{r_{d_R}})\in(0,1)^{d_R}$.  For multi-indices
$\boldsymbol\alpha,\boldsymbol\beta\in\mathbb N_0^{d_R}$, define the shifted
orthonormal basis:
\begin{equation*}
    \psi_{\boldsymbol\alpha}^{R}(u_R)=
    \prod_{j=1}^{d_R}\sqrt{2\alpha_j+1}\,
      P_{\alpha_j}(2u_{r_j}-1),
    \qquad
    \int_{(0,1)^{d_R}}
      \psi_{\boldsymbol\alpha}^{R}(u_R)
      \psi_{\boldsymbol\beta}^{R}(u_R)\,\dif u_R
    =\ind\{\boldsymbol\alpha=\boldsymbol\beta\}.
    \label{eq:legendre-basis}
\end{equation*}
Put $\mathcal I_p^{(R)}
    =\{\boldsymbol\alpha:\|\boldsymbol\alpha\|_1\le p\}, \quad 
    L_{R,p}=|\mathcal I_p^{(R)}|=\binom{d_R+p}{p},$
\begin{align*}    
    B_{\boldsymbol\alpha}
    =\prod_{j=1}^{d_R}\sqrt{2\alpha_j+1}, \qquad
    D_{\boldsymbol\alpha}
    =\left(\sum_{j=1}^{d_R}
      [\alpha_j(\alpha_j+1)]^2\right)^{1/2}.
\end{align*}
The classical bounds $|P_k(x)|\le1$ and
$\sup_{[-1,1]}|P_k'(x)|=k(k+1)/2$ imply
\begin{equation}
    \|\psi_{\boldsymbol\alpha}^{R}\|_\infty
    \le B_{\boldsymbol\alpha},
    \qquad
    \|\nabla\psi_{\boldsymbol\alpha}^{R}\|_{2,\infty}
    \le B_{\boldsymbol\alpha}D_{\boldsymbol\alpha}.
    \label{eq:legendre-feature-bounds}
\end{equation}
Set
$\|h\|_{C^1}:=\max\{\|h\|_\infty,
\|\nabla h\|_{2,\infty}\}$.

\begin{assumption}[Fixed Legendre tail]
\label{ass:legendre-tail}
In the true residual chart, an active density ratio has the expansion
$r=\sum_{\boldsymbol\alpha}a_{\boldsymbol\alpha}
\psi_{\boldsymbol\alpha}^{R}$ and fixed tail bounds
\begin{align}
    \sum_{\boldsymbol\alpha\notin\mathcal I_p^{(R)}}
      |a_{\boldsymbol\alpha}|B_{\boldsymbol\alpha}
    \le A_0(p),\qquad 
    \sum_{\boldsymbol\alpha\notin\mathcal I_p^{(R)}}
      |a_{\boldsymbol\alpha}|B_{\boldsymbol\alpha}
      \max\{1,D_{\boldsymbol\alpha}\}
    \le A_1(p).
    \label{eq:legendre-tail-c1}
\end{align}
Also
\begin{equation*}
    0<c_r\le r\le C_r,
    \qquad \|\nabla r\|_{2,\infty}\le G_r.
\end{equation*}
The tail bounds and envelopes $A_0,A_1,c_r,C_r,G_r$ specify the model class;
they are fixed before sampling.
\end{assumption}

Given $n$ intervention residuals $\mathbf V_1,\ldots,\mathbf V_n\sim r$, define
\begin{equation*}
    \widehat a_{\boldsymbol\alpha}
    =\frac1n\sum_{s=1}^n\psi_{\boldsymbol\alpha}^{R}(\mathbf V_{s,R}),
    \qquad
    \widehat r_p
    =\sum_{\boldsymbol\alpha\in\mathcal I_p^{(R)}}
      \widehat a_{\boldsymbol\alpha}\psi_{\boldsymbol\alpha}^{R}.
\end{equation*}
The constant coefficient equals one exactly because
$\psi_{\boldsymbol 0}^{R}\equiv1$.

\begin{theorem}[Uniform-reference $C^0/C^1$ Legendre ratio bound]
\label{thm:legendre-ratio}
Under Assumption~\ref{ass:legendre-tail}, let
\begin{equation}
    b_{\boldsymbol\alpha}(\delta)
    =B_{\boldsymbol\alpha}
      \sqrt{\frac{2\log(2L_{R,p}/\delta)}{n}}.
    \label{eq:legendre-coefficient-radius}
\end{equation}
With probability at least $1-\delta$, simultaneously,
\begin{align}
    |\widehat a_{\boldsymbol\alpha}-a_{\boldsymbol\alpha}|
    &\le b_{\boldsymbol\alpha}(\delta) \qquad (\boldsymbol\alpha\in\mathcal I_p^{(R)}),
    \label{eq:legendre-coefficient-event}\\
    \|\widehat r_p-r\|_\infty
    &\le A_0(p)
      +\sum_{\boldsymbol\alpha\in\mathcal I_p^{(R)}}
       b_{\boldsymbol\alpha}B_{\boldsymbol\alpha}
      =:\epsilon_{r,0},
    \label{eq:legendre-c0-bound}\\
    \|\widehat r_p-r\|_{C^1}
    &\le A_1(p)
      +\sum_{\boldsymbol\alpha\in\mathcal I_p^{(R)}}
       b_{\boldsymbol\alpha}B_{\boldsymbol\alpha}
       \max\{1,D_{\boldsymbol\alpha}\}
      =:\epsilon_{r,1}.
    \label{eq:legendre-c1-bound}
\end{align}
If $\epsilon_{r,0}<c_r$, then
$\widehat r_p\ge c_r-\epsilon_{r,0}>0$ on the entire cube.
\end{theorem}

\begin{proof}
Orthonormality and the uniform factual reference measure give, coefficient by
coefficient,
\begin{equation*}
    a_{\boldsymbol\alpha}
    =\int r(u_R)\psi_{\boldsymbol\alpha}^{R}(u_R)\,\dif u_R
    =\E_r[\psi_{\boldsymbol\alpha}^{R}(\mathbf V_R)].
\end{equation*}
Each summand lies in
$[-B_{\boldsymbol\alpha},B_{\boldsymbol\alpha}]$.  Hoeffding's inequality
therefore gives
\begin{equation*}
    \Pp\left(
      |\widehat a_{\boldsymbol\alpha}-a_{\boldsymbol\alpha}|>t
    \right)
    \le2\exp\left(-\frac{nt^2}{2B_{\boldsymbol\alpha}^2}\right).
\end{equation*}
Substitution of~\eqref{eq:legendre-coefficient-radius} makes this probability
$\delta/L_{R,p}$; a union bound over the exactly $L_{R,p}$ retained
coefficients proves~\eqref{eq:legendre-coefficient-event}.

On that event, split the estimation error into retained coefficients and the
tail:
\begin{equation*}
    \widehat r_p-r
    =\sum_{\boldsymbol\alpha\in\mathcal I_p^{(R)}}
      (\widehat a_{\boldsymbol\alpha}-a_{\boldsymbol\alpha})
      \psi_{\boldsymbol\alpha}^{R}
      -\sum_{\boldsymbol\alpha\notin\mathcal I_p^{(R)}}
       a_{\boldsymbol\alpha}\psi_{\boldsymbol\alpha}^{R}.
\end{equation*}
For the value norm, apply the triangle inequality and the first envelope in
\eqref{eq:legendre-feature-bounds} to each retained term, then use
\eqref{eq:legendre-tail-c1}; this gives
\eqref{eq:legendre-c0-bound}.  For the gradient norm, differentiate the finite
retained sum term by term, apply the second envelope, and use
\eqref{eq:legendre-tail-c1}.  Taking the maximum of value and gradient bounds
gives~\eqref{eq:legendre-c1-bound}.  Finally, pointwise,
$\widehat r_p(u)
    \ge r(u)-|\widehat r_p(u)-r(u)|
    \ge c_r-\epsilon_{r,0}$, 
which proves positivity conditional on the fixed lower envelope.
\end{proof}

In the estimated chart, the factual density can be nonuniform, so the same
Legendre functions need not remain orthogonal under the factual law.
The density ratio still satisfies the moment identity
$\E_0[\widetilde r\,\boldsymbol\psi]=\E_e[\boldsymbol\psi]$.
Substituting a polynomial for $\widetilde r$ gives the factual Gram system
below.  This estimates the ratio in the learned coordinates.
Section~\ref{sec:general-estimator-conditions} then compares that ratio with
the true-coordinate ratio used by the sink characterization.

Order $\mathcal I_p^{(R)}$ lexicographically in
$(\alpha_1,\ldots,\alpha_{d_R})$.  This fixes both the rows and columns of every
Gram matrix.  Collect the basis functions into the deterministic feature vector
\begin{equation*}
    \boldsymbol\psi_{R,p}(u_R)
    :=(\psi_{\boldsymbol\alpha}^{R}(u_R))_{
       \boldsymbol\alpha\in\mathcal I_p^{(R)}}
    \in\R^{L_{R,p}},
\end{equation*}
and define its Euclidean value and $C^1$ envelopes by
\begin{align*}
    B_{0,R,p}
    :=\left(
      \sum_{\boldsymbol\alpha\in\mathcal I_p^{(R)}}
        B_{\boldsymbol\alpha}^2
      \right)^{1/2},
    B_{1,R,p}
    :=\left(
      \sum_{\boldsymbol\alpha\in\mathcal I_p^{(R)}}
        B_{\boldsymbol\alpha}^2
        \max\{1,D_{\boldsymbol\alpha}\}^2
      \right)^{1/2}.\notag
\end{align*}
Thus $\|\boldsymbol\psi_{R,p}(u_R)\|_2\le B_{0,R,p}$, and for every coefficient
vector $\bbeta$,
\begin{equation}
    \|\bbeta^\top\boldsymbol\psi_{R,p}\|_\infty
      \le B_{0,R,p}\|\bbeta\|_2,
    \qquad
    \|\bbeta^\top\boldsymbol\psi_{R,p}\|_{C^1}
      \le B_{1,R,p}\|\bbeta\|_2.
    \label{eq:two-sample-feature-vector-bounds}
\end{equation}

\paragraph{Two-sample fitting with a fixed active set.}
Fix $(R,e,p)$ for the following calculation.  We suppress these fixed indices
on the feature vector, Gram matrix, moment vector, and coefficients.
Thus $\mathbf G=\mathbf G_R$ and
$\widehat r_p=\widehat r_e^R$, for example.  Write
\(
  L=L_{R,p},~
  B_0=B_{0,R,p},~ B_1=B_{1,R,p}.
\)
The same convention applies to their estimation radii, such as
$\epsilon_G=\epsilon_{G,R,p}$ and
$\epsilon_\beta=\epsilon_{\beta,R,e,p}$.
The resulting ratio-error bounds retain their indices for use later in the
analysis.

\begin{assumption}[Legendre projection under the residual-chart factual law]
\label{ass:two-sample-legendre}
For the fixed fitted chart $\widehat q$, write
$\widetilde{\mathbf U}=\widehat q(\mathbf X)$ and
$\widetilde{\mathbf V}=\widehat q(\mathbf X^{(e)})$.
Let $P_0^R$ and $P_e^R$ be their respective $R$-marginal laws,
conditional on the fitted chart.  Their density ratio is
$\widetilde r=\dif P_e^R/\dif P_0^R$, also written
$\widetilde r_e^R$ when the chart and indices need to be explicit.
Define
\begin{equation*}
    \mathbf G:=\E_0[
      \boldsymbol\psi(\widetilde{\mathbf U}_R)
      \boldsymbol\psi(\widetilde{\mathbf U}_R)^\top],
    \qquad
    \mathbf b:=\E_e[\boldsymbol\psi(\widetilde{\mathbf V}_R)].
    \label{eq:two-sample-population-moments}
\end{equation*}
Assume
\begin{equation*}
    \lambda_{\min}(\mathbf G)\ge\lambda_G>0,
    \qquad
    \bbeta^\circ:=\mathbf G^{-1}\mathbf b,
    \qquad
    r_p^\circ:=({\bbeta^\circ})^\top\boldsymbol\psi.
    \label{eq:two-sample-population-projection}
\end{equation*}
Assume the projection and density bounds
\begin{align*}
    \|r_p^\circ-\widetilde r\|_\infty
      &\le \tau_0,\\
    \|r_p^\circ-\widetilde r\|_{C^1}
      &\le \tau_1,\\
    \inf_{u_R}\widetilde r(u_R)
      &\ge c>0.
\end{align*}
Here $\tau_k=A_{G,R,e,k}(p)$ for $k=0,1$ and $c=c_{G,r}^{R,e}$.
The lower Gram bound $\lambda_G=\lambda_{G,R,p}$, projection errors
$\tau_0,\tau_1$, and density floor $c$ are fixed model-class inputs,
chosen independently of these samples.
\end{assumption}

Given factual samples
$\widetilde{\mathbf U}_{1,R},\ldots,\widetilde{\mathbf U}_{n_0,R}\sim P_0^R$
and intervention samples
$\widetilde{\mathbf V}_{1,R},\ldots,\widetilde{\mathbf V}_{n_e,R}\sim P_e^R$, define
\begin{align}
    \widehat{\mathbf G}
    &:=\frac1{n_0}\sum_{s=1}^{n_0}
      \boldsymbol\psi(\widetilde{\mathbf U}_{s,R})
      \boldsymbol\psi(\widetilde{\mathbf U}_{s,R})^\top,
    &\widehat{\mathbf b}
    &:=\frac1{n_e}\sum_{s=1}^{n_e}
      \boldsymbol\psi(\widetilde{\mathbf V}_{s,R}),
    \label{eq:two-sample-empirical-moments}\\
    \widehat{\bbeta}
    &:=\widehat{\mathbf G}^{-1}\widehat{\mathbf b},
    &\widehat r_p
    &:=\widehat{\bbeta}^\top\boldsymbol\psi.
    \notag
\end{align}

\begin{theorem}[Two-sample Legendre environment-ratio bound]
\label{thm:two-sample-legendre-ratio}
Under Assumption~\ref{ass:two-sample-legendre}, let
\begin{align*}
    \epsilon_G(\delta)
    :=(B_0)^2
      \sqrt{\frac{2\log(4L^2/\delta)}{n_0}},
    \qquad
    \epsilon_b(\delta)
    :=B_0
      \sqrt{\frac{2\log(4L/\delta)}{n_e}}.
\end{align*}
If $\epsilon_G<\lambda_G$, define
\begin{equation*}
    B_\beta:=\frac{B_0}{\lambda_G},
    \qquad
    \epsilon_\beta
    :=\frac{\epsilon_b+\epsilon_GB_\beta}
      {\lambda_G-\epsilon_G}.
    \label{eq:two-sample-coefficient-radius}
\end{equation*}
With probability at least $1-\delta$, simultaneously,
\begin{align*}
    \|\widehat{\mathbf G}-\mathbf G\|_{\op}
    &\le\epsilon_G,
    &\|\widehat{\mathbf b}-\mathbf b\|_2
    &\le\epsilon_b,\\
    \lambda_{\min}(\widehat{\mathbf G})
    &\ge\lambda_G-\epsilon_G>0,
    &\|\widehat{\bbeta}-\bbeta^\circ\|_2
    &\le\epsilon_\beta.
\end{align*}
Consequently,
\begin{align}
    \|\widehat r_p-\widetilde r\|_\infty
    &\le \tau_0
       +B_0\epsilon_\beta
      =:\epsilon_{G,r,0}^{R,e,p},
    \label{eq:two-sample-ratio-c0}\\
    \|\widehat r_p-\widetilde r\|_{C^1}
    &\le \tau_1
       +B_1\epsilon_\beta
      =:\epsilon_{G,r,1}^{R,e,p}.
    \label{eq:two-sample-ratio-c1}
\end{align}
The target-gradient envelope required by the log bridge may be taken as
\begin{equation}
    \|\nabla\widetilde r\|_{2,\infty}
    \le \tau_1+B_1B_\beta
    =:G_{G,r}^{R,e,p}.
    \label{eq:two-sample-target-gradient-envelope}
\end{equation}
If the value-error bound in \eqref{eq:two-sample-ratio-c0} is smaller than $c$,
then $\widehat r_p\ge c-\epsilon_{G,r,0}^{R,e,p}>0$ throughout the cube.
The logarithm in \eqref{eq:ratio-model} is therefore well defined.
\end{theorem}

\begin{proof}
The Radon--Nikodym identity gives
\begin{equation*}
    \mathbf b
    =\E_e[\boldsymbol\psi(\widetilde{\mathbf V}_R)]
    =\E_0[\widetilde r(\widetilde{\mathbf U}_R)
            \boldsymbol\psi(\widetilde{\mathbf U}_R)].
\end{equation*}
For an arbitrary $\bbeta\in\R^{L}$, the projection objective expands as
\begin{align*}
    \E_0\!\left[
       \bigl(\widetilde r(\widetilde{\mathbf U}_R)
             -\bbeta^\top\boldsymbol\psi(\widetilde{\mathbf U}_R)\bigr)^2
       \right] 
    =\E_0[(\widetilde r)^2]
      -2\bbeta^\top\mathbf b
      +\bbeta^\top\mathbf G\bbeta.
\end{align*}
Because $\mathbf G\succ0$, this quadratic has a unique minimizer, which
satisfies $\mathbf G\bbeta^\circ=\mathbf b$.
Thus $r_p^\circ$ is the $L^2(P_0^R)$ projection of the environment ratio,
with the factual Gram system supplying the relevant geometry.

For each pair
$\boldsymbol\alpha,\boldsymbol\gamma\in\mathcal I_p^{(R)}$, the factual Gram
summand obeys $|\psi_{\boldsymbol\alpha}^{R}(\widetilde{\mathbf U}_{s,R})
      \psi_{\boldsymbol\gamma}^{R}(\widetilde{\mathbf U}_{s,R})|
    \le B_{\boldsymbol\alpha}B_{\boldsymbol\gamma}.$

Hoeffding's inequality and a union bound over the $L^2$ ordered entries
therefore give, with failure probability at most $\delta/2$,
\begin{equation}
    |(\widehat{\mathbf G}-\mathbf G)_{
       \boldsymbol\alpha\boldsymbol\gamma}|
    \le B_{\boldsymbol\alpha}B_{\boldsymbol\gamma}
       \sqrt{\frac{2\log(4L^2/\delta)}{n_0}}.
    \label{eq:two-sample-gram-entry-event}
\end{equation}
On this event,
\begin{align*}
    \|\widehat{\mathbf G}-\mathbf G\|_{\op}
    \le\|\widehat{\mathbf G}-\mathbf G\|_{\mathrm F}
    \le\left(
      \sum_{\boldsymbol\alpha,\boldsymbol\gamma}
        B_{\boldsymbol\alpha}^2B_{\boldsymbol\gamma}^2
      \right)^{1/2}
      \sqrt{\frac{2\log(4L^2/\delta)}{n_0}}
      =\epsilon_G.
\end{align*}

Similarly, a union bound over the $L$ intervention feature coordinates
gives, with failure probability at most $\delta/2$,
\begin{equation*}
    |(\widehat{\mathbf b}-\mathbf b)_{\boldsymbol\alpha}|
    \le B_{\boldsymbol\alpha}
       \sqrt{\frac{2\log(4L/\delta)}{n_e}}.
\end{equation*}
Taking the Euclidean norm and using
$\sum_{\boldsymbol\alpha}B_{\boldsymbol\alpha}^2
 =(B_0)^2$ gives
$\|\widehat{\mathbf b}-\mathbf b\|_2
 \le\epsilon_b$.  A union bound combines the factual and intervention
events and permits shared samples across the two channels.

Weyl's inequality gives
$\lambda_{\min}(\widehat{\mathbf G})
    \ge\lambda_G-\epsilon_G>0,
    ~
    \|\widehat{\mathbf G}^{-1}\|_{\op}
    \le(\lambda_G-\epsilon_G)^{-1}.$
Moreover,
\begin{equation}
    \|\mathbf b\|_2
    \le\E_e\|\boldsymbol\psi(\widetilde{\mathbf V}_R)\|_2
    \le B_0,
    \qquad
    \|\bbeta^\circ\|_2
    \le\|\mathbf G^{-1}\|_{\op}\|\mathbf b\|_2
    \le B_\beta.
    \label{eq:two-sample-population-coefficient-bound}
\end{equation}
Subtracting the two normal equations yields the exact identity
\begin{equation}
    \widehat{\bbeta}-\bbeta^\circ
    =\widehat{\mathbf G}^{-1}
      \left[
       (\widehat{\mathbf b}-\mathbf b)
       +(\mathbf G-\widehat{\mathbf G})
          \bbeta^\circ
      \right].
    \label{eq:two-sample-coefficient-identity}
\end{equation}
Taking norms and using the preceding bounds gives
\begin{align*}
    \|\widehat{\bbeta}-\bbeta^\circ\|_2
    &\le\|\widehat{\mathbf G}^{-1}\|_{\op}
       \left(
        \|\widehat{\mathbf b}-\mathbf b\|_2
        +\|\widehat{\mathbf G}-\mathbf G\|_{\op}
          \|\bbeta^\circ\|_2
       \right)\notag\\
    &\le
      \frac{\epsilon_b
            +\epsilon_GB_\beta}
           {\lambda_G-\epsilon_G}
      =\epsilon_\beta.
\end{align*}
Finally,
\begin{equation*}
    \widehat r_p-\widetilde r
    =(\widehat{\bbeta}-\bbeta^\circ)^\top
      \boldsymbol\psi
      +(r_p^\circ-\widetilde r).
\end{equation*}
Combining the feature bounds~\eqref{eq:two-sample-feature-vector-bounds}
with the projection tails gives~\eqref{eq:two-sample-ratio-c0}
and~\eqref{eq:two-sample-ratio-c1}.
The same $C^1$ projection tail and
\eqref{eq:two-sample-population-coefficient-bound} give
\eqref{eq:two-sample-target-gradient-envelope}.
The positivity claim follows pointwise from the $C^0$ bound and the fixed
floor $c$.
\end{proof}

\begin{corollary}[Ratio-to-log-ratio bridge]
\label{cor:legendre-log-ratio}
On the event of either Theorem~\ref{thm:legendre-ratio} or
Theorem~\ref{thm:two-sample-legendre-ratio}, let $r$ denote the corresponding
population or estimated-chart target ratio and $\widehat r_p$ its fitted polynomial.  Suppose
$(\epsilon_{r,0},\epsilon_{r,1},c_r,G_r)$ denotes the value-error,
$C^1$-error, density-floor, and target-gradient envelopes from the applicable
theorem.  In the two-sample case, these are
$(\epsilon_{G,r,0}^{R,e,p},\epsilon_{G,r,1}^{R,e,p},
c_{G,r}^{R,e},G_{G,r}^{R,e,p})$.  Suppose
$\epsilon_{r,0}<c_r$ and set $c_*=c_r-\epsilon_{r,0}$.  Then
\begin{align*}
    \|\log\widehat r_p-\log r\|_\infty
    &\le \frac{\epsilon_{r,0}}{c_*},\\
    \|\nabla\log\widehat r_p-\nabla\log r\|_{2,\infty}
    &\le \frac{\epsilon_{r,1}}{c_*}
      +\frac{G_r\epsilon_{r,0}}{c_rc_*}.
\end{align*}
Consequently
$\|\log\widehat r_p-\log r\|_{C^1}
\le\epsilon_\ell$, where $\epsilon_\ell:=\max\left\{
\frac{\epsilon_{r,0}}{c_*},
\frac{\epsilon_{r,1}}{c_*}
+\frac{G_r\epsilon_{r,0}}{c_rc_*}
\right\}.$
\end{corollary}

\begin{proof}
Every point of the line segment joining $r(u)$ and $\widehat r_p(u)$ is at
least $c_*$.  The mean-value theorem for $\log$ therefore gives
$|\log\widehat r_p-\log r|\le|\widehat r_p-r|/c_*$.  For the gradient, use the
exact decomposition
\begin{equation}
    \nabla\log\widehat r_p-\nabla\log r
    =\frac{\nabla\widehat r_p-\nabla r}{\widehat r_p}
      +\nabla r\left(\frac1{\widehat r_p}-\frac1r\right).
    \label{eq:log-ratio-gradient-decomposition}
\end{equation}
The first denominator is at least $c_*$.  For the second term,
$|1/\widehat r_p-1/r|
=|\widehat r_p-r|/(\widehat r_pr)\le\epsilon_{r,0}/(c_*c_r)$.
Combining these two pointwise bounds and taking the supremum proves the result.
\end{proof}

\begin{corollary}[Analytic quadrature remainder for the fitted sieve]
\label{cor:legendre-quadrature}
For any conditioned coordinate $j$, if $2n_{\mathrm{GL}}-1\ge p$,
order-$n_{\mathrm{GL}}$
Gauss--Legendre quadrature integrates the fitted denominator, numerator, and
their non-$j$ derivatives exactly in exact arithmetic.  Hence the analytic
  quadrature remainder for the fitted polynomial is zero.  Interval bounds
  control floating-point roundoff separately.
\end{corollary}

\begin{proof}
Holding the other coordinates fixed, every term in $\widehat r_p$ and each of
its non-$j$ derivatives has degree at most $p$ in $u_j$.
The numerator interval $[0,u_j]$ is an affine image of $[-1,1]$, which
preserves polynomial degree.  Gauss--Legendre quadrature of order
$n_{\mathrm{GL}}$ is exact for degree at most $2n_{\mathrm{GL}}-1$, proving
the claim.
\end{proof}

The Legendre bounds separate ratio approximation from sampling error.
Corollary~\ref{cor:legendre-quadrature} removes analytic quadrature error for
the fitted polynomial.  Proposition~\ref{prop:global-two-sample-event} later
makes the two-sample bounds simultaneous across active sets and environments;
the calibration and peeling results then propagate them to graph recovery.
For finite-precision inputs, outward interval arithmetic additionally bounds
errors in CDFs, densities, scores, and the accepted calibration count.

\subsection{Chart-error propagation and conditional-CDF approximation}
\label{sec:general-estimator-conditions}

The preceding fit estimates a ratio in learned coordinates; the population
sink test uses the true residual coordinates.  To connect them, view chart
error as a small movement of points, called a transport.  We bound its effect
on active density ratios, then account for the tails omitted by the computed CDF.
Density and Jacobian singular-value lower bounds keep normalization and inversion stable.
Sink and edge margins ensure that the population decisions remain distinguishable
after these estimation and approximation errors are added.

\begin{assumption}[Smooth ratio and normalizer class]
\label{ass:ratio-smooth}
For every true active set $R$ and environment $e$, $r_e^R$ extends to
$[0,1]^R$ with
\begin{equation*}
    0<c_r\le r_e^R\le C_r,
    \qquad \norm{\log r_e^R}_{C^2}\le B_r.
\end{equation*}
Every conditional normalizer and conditional density used by CFP is bounded
between fixed positive constants.  More explicitly, there are fixed
$n_-,n_+,k_-,k_+,G_0>0$ such that, for every admissible $(j,e,R)$,
\begin{equation*}
    n_-\le\mathcal N_{j,e}^R\le n_+,
    \qquad
    k_-\le K_{j,e}^R\le k_+,
    \qquad
    \|\nabla C_{j,e}^R\|_{2,\infty}\le G_0.
\end{equation*}
These bounds ensure that the conditional CDFs and their gradient-based scores
are well defined on every fibre.
\end{assumption}

Let $\Omega_Y:=[\eta,1-\eta]^d$ and let $\pi_Y$ denote its normalized
Lebesgue probability measure.  Let $\mathcal Y_\star$ be the family of
population coordinate maps obtained from correct chart alignment, correct
peeling, the fixed tie breaking, and the allowed choices of targeting
environment.

\begin{assumption}[Observable sink and graph margins]
\label{ass:margins}
For the population scores \eqref{eq:population-identity-score}--
\eqref{eq:population-sink-score}, every true sink has
$s_j^R=0$ and every non-sink obeys $s_j^R\ge\Delta_{\mathrm{sink}}>0.$

For every $Y\in\mathcal Y_\star$, assume
\begin{equation*}
    \inf_u\sigma_{\min}(\mathrm DY(u))\ge\mu_Y>0,
    \qquad \sup_u\norm{\mathrm DY(u)}_{\op}\le L_Y,
\end{equation*}
and define the uniform root-mean-square edge margin on the common inner domain
\begin{equation*}
    \Delta_{\mathrm{edge}}^{\pi}
    :=\inf_{Y\in\mathcal Y_\star}\min_{j\to i}
    \left(\E_{U\sim\pi_Y}
      [\{\mathrm D H_Y(Y(\mathbf U))\}_{ij}^2]\right)^{1/2}>0,
    \qquad H_Y=Y^{-1}.
\end{equation*}
For these nonnegative scores, an empty maximum equals zero and an empty
edge-margin minimum equals $+\infty$.  Each non-sink therefore requires at
least one population sink test supplied by the available target signatures.
\end{assumption}

\begin{assumption}[Uniform residual-chart stability]
\label{ass:leakage}
After signed-permutation alignment, chart error reaches an active marginal in
one of two ways.  Under a block-local transport, the retained coordinates
depend only on their true values.  Under a coupled transport, they can also
depend on the removed coordinates, so the marginalization must be included.
Proposition~\ref{prop:explicit-leakage} controls the first case, and
Proposition~\ref{prop:general-marginal-leakage} controls the second through the
fibre integral.  Write $k(R)=2$ in the block-local case and
$k(R)=3$ in the coupled case.  The corresponding smoothness,
small-error, and density-floor conditions hold uniformly, and
\begin{equation*}
    \norm{\log\widetilde r_e^R-\log r_e^R}_{C^2}
    \le C_{\mathrm{leak}}(R,k(R))
       \epsilon_q(k(R)).
\end{equation*}
\end{assumption}

A common invertible change of coordinates contributes the same Jacobian
factor to both densities, so it cancels from their ratio.
This cancellation also holds for an active marginal when its coordinates
depend only on the retained true coordinates.
If they depend on removed coordinates as well, the Jacobian remains inside
two differently weighted marginal integrals and need not cancel.
We then bound each marginal density before taking their ratio.
Controlling those Jacobian derivatives requires one additional derivative
in the coupled case.

Here $\epsilon_q(k)$ collects chart errors through derivative order $k$,
and $C_{\mathrm{leak}}(R,k)$ converts them into log-ratio error on $R$.
The next results derive these quantities for the two cases.

Let $\phi_{\mathrm N}$ denote the standard normal density.  Its first four
derivative envelopes will be denoted by $c_0,\ldots,c_3$:
\begin{align}
    c_0&:=\sup_{z\in\R}|\phi_{\mathrm N}(z)|
      =\frac1{\sqrt{2\pi}},
    &c_1&:=\sup_{z\in\R}|\phi_{\mathrm N}'(z)|
      =\frac1{\sqrt{2\pi\mathrm e}},\notag\\ 
    c_2&:=\sup_{z\in\R}|\phi_{\mathrm N}''(z)|
      =c_0,
    &c_3&:=
      3c_1+3\sqrt3\,\exp(-3/2)c_0
      \ge\sup_{z\in\R}|\phi_{\mathrm N}'''(z)|.
    \label{eq:probit-derivative-envelopes}
\end{align}

For a scalar-, vector-, or tensor-valued map $h$ on a domain $\mathcal D$, write
\begin{equation*}
    \|h\|_{2,\infty;\mathcal D}:=\sup_{u\in\mathcal D}\|h(u)\|_2,
    \qquad
    \|\mathrm D^rh\|_{\op,\infty;\mathcal D}
      :=\sup_{u\in\mathcal D}\|\mathrm D^rh(u)\|_{\op},
\end{equation*}
and
\begin{equation*}
    \|h\|_{C^k(\mathcal D)}
    :=\max_{0\le r\le k}\sup_{u\in\mathcal D}
      \|\mathrm D^r h(u)\|_{\op},
    \qquad \mathrm D^0h(u):=h(u),
\end{equation*}
where the norm for a vector is Euclidean and the norm for a multilinear map is
its induced operator norm.  When the domain is the active trimmed cube, the
domain argument is suppressed.  In particular, the $C^2$ bounds below are
with respect to the observed coordinate $x$ in Lemma~\ref{lem:trimmed-chart-perturbation},
and with respect to the residual coordinate $u_R$ in
Proposition~\ref{prop:explicit-leakage}.

\begin{lemma}[Trimmed probit chart perturbation]
\label{lem:trimmed-chart-perturbation}
Let $\eta\in(0,1/2)$ and put
$B_\eta:=|\Phi^{-1}(\eta)|$.  After the signed
permutation alignment of Proposition~\ref{prop:chart-perturbation}, suppose
\begin{equation*}
    \|\widehat{\mathbf L}-\mathbf L\|_{\op}\le\epsilon_L,
    \qquad \|\widehat{\bmu}-\bmu\|_2\le\epsilon_\mu,
    \qquad \|\mathbf L\|_{\op}\le L_{\max},
    \qquad \|\mathbf A_{\mathrm{mix}}\|_{\op}\le A_{\max}.
    \label{eq:trimmed-chart-inputs}
\end{equation*}
For $u\in[\eta,1-\eta]^d$, define
$x(u)=\bmu+\mathbf A_{\mathrm{mix}}\Phi^{-1}(u)$,
$q(x(u)):=\Phi(\mathbf L(x(u)-\bmu))=u$, and
$\widehat q(x(u)):=\Phi(\widehat{\mathbf L}(x(u)-\widehat{\bmu}))$.  Then, with
\begin{equation*}
    E_{\mathrm{lin}}:=\epsilon_LA_{\max}\sqrt d\,B_\eta
      +(L_{\max}+\epsilon_L)\epsilon_\mu,
    \qquad L_{\max}^{+}:=L_{\max}+\epsilon_L,
    \label{eq:trimmed-chart-latent-error}
\end{equation*}
one has
\begin{align}
    \|\widehat q(x(u))-q(x(u))\|_{2,\infty;\,u\in[\eta,1-\eta]^d}
    &\le c_0E_{\mathrm{lin}}=:\epsilon_{q,0},
    \label{eq:trimmed-chart-c0}\\
    \|\mathrm D_x\widehat q-\mathrm D_xq\|_{\op,\,x([\eta,1-\eta]^d)}
    &\le c_1E_{\mathrm{lin}}L_{\max}^{+}
       +c_0\epsilon_L=:\epsilon_{q,1},
    \label{eq:trimmed-chart-c1}\\
    \|\mathrm D_x^2\widehat q-\mathrm D_x^2q\|_{\op,\,x([\eta,1-\eta]^d)}
    &\le\sqrt d\left[
      c_2E_{\mathrm{lin}}(L_{\max}^{+})^2
      +c_1(2L_{\max}\epsilon_L+\epsilon_L^2)
    \right]=:\epsilon_{q,2}.
    \label{eq:trimmed-chart-c2}\\
    \|\mathrm D_x^3\widehat q-\mathrm D_x^3q\|_{\op,\,x([\eta,1-\eta]^d)}
    &\le\sqrt d\left[
      c_3E_{\mathrm{lin}}(L_{\max}^{+})^3\right.\notag\\
    &\hspace{2.8em}\left.
      + c_2
       (3L_{\max}^2\epsilon_L
        +3L_{\max}\epsilon_L^2+\epsilon_L^3)
    \right] 
    =:\epsilon_{q,3}.
    \label{eq:trimmed-chart-c3}
\end{align}
\end{lemma}

\begin{proof}
For $u$ in the trimmed cube,
$\|\Phi^{-1}(u)\|_2\le\sqrt d\,B_\eta$, hence
\begin{equation*}
    \|\widehat{\mathbf L}(x(u)-\widehat{\bmu})-\mathbf L(x(u)-\bmu)\|_2
    \le\epsilon_LA_{\max}\sqrt d\,B_\eta
      +L_{\max}^{+}\epsilon_\mu=E_{\mathrm{lin}}.
\end{equation*}
The scalar mean-value theorem and the first envelope in
\eqref{eq:probit-derivative-envelopes} prove~\eqref{eq:trimmed-chart-c0}.
The Jacobian identity is
\begin{equation*}
    \mathrm D_xq=\diag(\phi_{\mathrm N}(\mathbf L(x-\bmu)))\mathbf L,
    \qquad
    \mathrm D_x\widehat q
    =\diag(\phi_{\mathrm N}(\widehat{\mathbf L}(x-\widehat{\bmu})))\widehat{\mathbf L}.
\end{equation*}
Add and subtract the mixed product with the true diagonal factor.  Its first
term is at most $c_1E_{\mathrm{lin}}L_{\max}^{+}$ and its second at most
$c_0\epsilon_L$, proving~\eqref{eq:trimmed-chart-c1}.  Finally, each
row Hessian is
$\phi_{\mathrm N}'(z_i)\boldsymbol\ell_i\boldsymbol\ell_i^\top$, where
$\boldsymbol\ell_i^\top$ and $\widehat{\boldsymbol\ell}_i^\top$ are the
$i$th rows of $\mathbf L$ and $\widehat{\mathbf L}$, respectively.  The product
difference is bounded by
the two terms displayed in~\eqref{eq:trimmed-chart-c2}; summing the $d$ row
norms in $\ell_2$ gives the factor $\sqrt d$.  The third derivative of the
$i$th coordinate is
$\phi_{\mathrm N}''(z_i)\boldsymbol\ell_i^{\otimes3}$.
The exact telescoping bound
\begin{equation*}
    \|\widehat{\boldsymbol\ell}_i^{\otimes3}
       -\boldsymbol\ell_i^{\otimes3}\|_{\op}
    \le3L_{\max}^2\epsilon_L
       +3L_{\max}\epsilon_L^2+\epsilon_L^3
\end{equation*}
together with the $c_3$ Lipschitz envelope for
$\phi_{\mathrm N}''$ proves~\eqref{eq:trimmed-chart-c3} after the same
Euclidean row aggregation.
\end{proof}

\begin{corollary}[Observed-coordinate to residual-transport conversion]
\label{cor:chart-to-transport}
Fix $\eta\in(0,1/2)$ and apply
Lemma~\ref{lem:trimmed-chart-perturbation} with trim level $\eta/2$.
Denote the four resulting right sides by
$\epsilon_{q,0}^{+},\ldots,\epsilon_{q,3}^{+}$; the superscript $+$ records
the wider cube.  For this fixed trim level, set
\begin{equation*}
    \begin{aligned}
    \phi_{\min}:=\phi_{\mathrm N}(B_{\eta/2}),\quad 
    \kappa_1:=
      \frac{A_{\max}}{\phi_{\min}}, \quad
    \kappa_2:=
      \frac{A_{\max}B_{\eta/2}}{\phi_{\min}^2}, \quad
    \kappa_3:=
      \frac{A_{\max}(1+2B_{\eta/2}^2)}
           {\phi_{\min}^3}.
    \end{aligned}
    \label{eq:inverse-probit-derivative-envelopes}
\end{equation*}
For
$\mathsf T(u):=\widehat q(x(u))$ on
$[\eta/2,1-\eta/2]^d$, one has
\begin{align}
    \|\mathsf T-\operatorname{id}\|_{2,\infty}
    &\le\epsilon_{q,0}^{+},
    \label{eq:full-transport-c0}\\
    \|\mathrm D\mathsf T-\mathbf I_d\|_{\op,\infty}
    &\le\epsilon_{q,1}^{+}\kappa_1,
    \label{eq:full-transport-c1}\\
    \|\mathrm D^2\mathsf T\|_{\op,\infty}
    &\le\epsilon_{q,2}^{+}\kappa_1^2
       +\epsilon_{q,1}^{+}\kappa_2.
    \label{eq:full-transport-c2}\\
    \|\mathrm D^3\mathsf T\|_{\op,\infty}
    &\le\epsilon_{q,3}^{+}\kappa_1^3
       +3\epsilon_{q,2}^{+}\kappa_1\kappa_2
       +\epsilon_{q,1}^{+}\kappa_3.
    \label{eq:full-transport-c3}
\end{align}
If the $R$-coordinates of $\mathsf T$ are block-local, the same bounds hold
for their restriction $\mathsf T_R$.  Write $a,b,h,k$ for bounds on its
value error and first three derivative errors, respectively.  The two
derivative orders needed below can be summarized by
\begin{align*}
    \epsilon_q(2)
    &:=\max_{0\le k\le2}\epsilon_{q,k}^{+},
    &C_{\mathrm{tr}}(2)
    &:=\max\left\{
      1,\kappa_1,
      \kappa_1^2+\kappa_2
    \right\},\\
    \epsilon_q(3)
    &:=\max_{0\le k\le3}\epsilon_{q,k}^{+},
    &C_{\mathrm{tr}}(3)
    &:=\max\left\{
      C_{\mathrm{tr}}(2),
      \kappa_1^3
        +3\kappa_1\kappa_2+\kappa_3
    \right\}.
\end{align*}
Here the trim level remains fixed, so it is omitted from
$C_{\mathrm{tr}}$.  For any active coordinate restriction, these bounds give
\begin{equation*}
    \max\{a,b,h\}
      \le C_{\mathrm{tr}}(2)\epsilon_q(2),
    \qquad
    \max\{a,b,h,k\}
      \le C_{\mathrm{tr}}(3)\epsilon_q(3),
\end{equation*}
The block-local proposition uses the first inequality, whereas the coupled
proposition uses the second wherever the bounds hold uniformly along its
fibres.  Thus each result uses only the derivative order it needs.
\end{corollary}

\begin{proof}
For $z_i(u)=\Phi^{-1}(u_i)$,
\begin{equation*}
    z_i'(u_i)=\frac1{\phi_{\mathrm N}(z_i(u_i))},
    \qquad
    z_i''(u_i)=\frac{z_i(u_i)}{\phi_{\mathrm N}(z_i(u_i))^2},
    \qquad
    z_i'''(u_i)=
      \frac{1+2z_i(u_i)^2}{\phi_{\mathrm N}(z_i(u_i))^3}.
    \label{eq:inverse-probit-first-third-derivatives}
\end{equation*}
On the wider trimmed cube,
$|z_i(u_i)|\le B_{\eta/2}$ and
$\phi_{\mathrm N}(z_i(u_i))\ge\phi_{\min}$.  Hence the decoder
$x(u)=\bmu+\mathbf A_{\mathrm{mix}}z(u)$ obeys
\begin{equation}
    \|\mathrm D_ux(u)\|_{\op}\le\kappa_1,
    \qquad
    \|\mathrm D_u^2x(u)\|_{\op}\le\kappa_2,
    \qquad
    \|\mathrm D_u^3x(u)\|_{\op}\le\kappa_3.
    \label{eq:decoder-derivative-envelopes}
\end{equation}
The value bound is Lemma~\ref{lem:trimmed-chart-perturbation}.  Since
$q\circ x=\operatorname{id}$, the first-order chain rule yields the exact
identity $\mathrm D\mathsf T-\mathbf I_d
    =(\mathrm D_x\widehat q-\mathrm D_xq)\mathrm D_ux$, 
which proves~\eqref{eq:full-transport-c1}.  Subtracting the second-order chain
rules for $\widehat q\circ x$ and $q\circ x$ gives
\begin{align*}
    \mathrm D^2\mathsf T
    &=(\mathrm D_x^2\widehat q-\mathrm D_x^2q)
       [\mathrm D_ux,\mathrm D_ux]
      +(\mathrm D_x\widehat q-\mathrm D_xq)\mathrm D_u^2x.
\end{align*}
Taking the induced multilinear norm and substituting
\eqref{eq:decoder-derivative-envelopes} proves
\eqref{eq:full-transport-c2}.  At third order, subtracting the two
Fa\`a di Bruno identities gives
\begin{align*}
    \mathrm D^3\mathsf T
    &=(\mathrm D_x^3\widehat q-\mathrm D_x^3q)
       [\mathrm D_ux,\mathrm D_ux,\mathrm D_ux] \notag\\
    &\quad+\sum_{\mathrm{cyc}}
       (\mathrm D_x^2\widehat q-\mathrm D_x^2q)
       [\mathrm D_u^2x,\mathrm D_ux]
      +(\mathrm D_x\widehat q-\mathrm D_xq)\mathrm D_u^3x,
\end{align*}
where the cyclic sum contains the three placements of the second derivative.
The triangle inequality gives~\eqref{eq:full-transport-c3}.  A coordinate
restriction weakly decreases each Euclidean induced norm, and the
last claim follows by taking the largest coefficient multiplying
$\epsilon_q(2)$ or $\epsilon_q(3)$ at the corresponding
derivative order.
\end{proof}

In the two transport results below, we fix the active set $R$ and an
environment $e$, and write
$r=r_e^R$ and $\widetilde r=\widetilde r_e^R$.
Local transport bounds omit the fixed $R$ index.  Constants used across
active sets, such as $C_{\mathrm{leak}}(R,k)$, retain their arguments.
When a bound is required uniformly over environments, take the maximum
of its constants over the admissible choices of $e$.

\begin{proposition}[Block-local residual-chart error]
\label{prop:explicit-leakage}
Fix an active set $R$.  Put
\begin{equation*}
    \eta\in(0,1/2),
    \qquad
    \cU_R=[\eta,1-\eta]^{d_R},
    \qquad
    \cU_R^+=[\eta/2,1-\eta/2]^{d_R}.
\end{equation*}
Assume that the estimated active coordinates depend only on the true active
coordinates.  More precisely, let $\mathsf T$ be a $C^2$ map on an open
neighborhood of $\cU_R^+$.  The factual and active interventional marginals
are transformed by this same map, so on their support,
\begin{equation*}
    \widehat q_R(x(u_R,u_{R^{\mathrm c}}))
    =\mathsf T(u_R)
    \quad\text{for all }u_R\in\cU_R^+
    \text{ and admissible }u_{R^{\mathrm c}}.
    \label{eq:block-local-transport}
\end{equation*}
Measure its displacement and derivative errors on $\cU_R^+$ by
\begin{equation}
    \begin{aligned}
    \|\mathsf T-\operatorname{id}\|_{2,\infty}
      &\le a,
    &\quad \|\mathrm D\mathsf T-\mathbf I_{d_R}\|_{\op,\infty}
      &\le b<1,\\
    \|\mathrm D^2\mathsf T\|_{\op,\infty}
      &\le h,
    &a&\le\eta/2.
    \end{aligned}
    \label{eq:transport-errors}
\end{equation}
For every active environment ratio, assume
\begin{equation*}
    \|\log r\|_{C^3(\cU_R^+)}\le B_3.
\end{equation*}
The common Jacobian cancels from the ratio, giving
\begin{equation}
    \widetilde r(u)=r(\mathsf T^{-1}(u)).
    \label{eq:ratio-transport-cancellation}
\end{equation}
Write $s=(1-b)^{-1}$, $\ell=\log r$, $B_1=\|\ell\|_{C^1(\cU_R^+)}$, and
$B_2=\|\ell\|_{C^2(\cU_R^+)}$.  The inverse derivative factor and the
resulting value, gradient, and Hessian error bounds are
\begin{align}
    L_0&:=B_1as,
    \notag\\
    L_1&:=B_1bs+B_2as,
    \notag\\
    L_2&:=B_2(s^2-1)+B_3as^3+B_1hs^3.
    \label{eq:leakage-c2-constant}
\end{align}
Then
\begin{equation*}
    \|\log\widetilde r-\log r\|_{C^2}
    \le\max\{L_0,L_1,L_2\}.
\end{equation*}
In particular, if
$a,b,h\le C_{\mathrm{tr}}(2)\epsilon_q(2)$ and
$\epsilon_q(2)\le(2C_{\mathrm{tr}}(2))^{-1}$, the right
side is at most $C_{\mathrm{leak}}(R,2)\epsilon_q(2)$ with
\begin{equation}
    C_{\mathrm{leak}}(R,2)
      :=(8B_1+6B_2+8B_3)C_{\mathrm{tr}}(2).
    \label{eq:explicit-leakage-linear-constant}
\end{equation}
\end{proposition}

\begin{proof}
For the affine--probit chart in Lemma~\ref{lem:trimmed-chart-perturbation},
block-locality removes the cross-coordinate linear block in probit coordinates.
The bound $b<1$ makes the active block nonsingular, so the active transport
is injective on $(0,1)^{d_R}$.  We now show that its inverse maps
$\cU_R$ into $\cU_R^+$.

Write $\delta=\mathsf T-\operatorname{id}$.  For fixed
$u\in\cU_R$, consider
$\Psi_u(v):=u-\delta(v),
    ~ v\in\cU_R^+.$
Each coordinate of $u$ is at least $\eta$ from the boundary of the full unit
cube, while $\|\delta(v)\|_2\le a\le\eta/2$ implies the same
coordinatewise bound.  Thus $\Psi_u(\cU_R^+)\subseteq\cU_R^+$.
Moreover,
the mean-value theorem and~\eqref{eq:transport-errors} give $\|\Psi_u(v)-\Psi_u(w)\|_2
    \le b\|v-w\|_2.$

Banach's fixed-point theorem gives a unique
$v\in\cU_R^+$ with $v=\Psi_u(v)$, equivalently
$\mathsf T(v)=u$.  The same derivative bound also gives
$\|\mathsf T(v)-\mathsf T(w)\|_2
\ge(1-b)\|v-w\|_2$, hence injectivity on $\cU_R^+$.  Therefore
$\cU_R\subseteq\mathsf T(\cU_R^+)$ and the inverse is single valued there.

Let $p_{0,R}$ and $p_{e,R}$ be the true factual and interventional marginal
densities, so $r=p_{e,R}/p_{0,R}$.  The change-of-variables formula gives,
with $v=\mathsf T^{-1}(u)$,
\begin{equation*}
    \widetilde p_{c,R}(u)
    =p_{c,R}(v)\left|\det\mathrm D\mathsf T^{-1}(u)\right|,
    \qquad c\in\{0,e\}.
    \label{eq:transport-density-change}
\end{equation*}
The common inverse Jacobian determinant cancels in
$\widetilde p_{e,R}/\widetilde p_{0,R}$, proving
\eqref{eq:ratio-transport-cancellation}.  Finally, the inverse function
theorem and the Neumann-series bound imply
\begin{equation*}
    \|\mathrm D\mathsf T^{-1}(u)\|_{\op}\le(1-b)^{-1},
    \qquad
    \|\mathsf T^{-1}(u)-u\|_2
      \le a\le as.
\end{equation*}
The value bound is the mean-value theorem.  For the gradient, use
$\nabla_u(\ell\circ\mathsf T^{-1})(u)
=(\mathrm D\mathsf T^{-1}(u))^\top\nabla\ell(v)$ and
$\|(\mathrm D\mathsf T^{-1}(u))^\top-\mathbf I_{d_R}\|_{\op}
\le b/(1-b)$, then compare
$\nabla\ell(v)$ and $\nabla\ell(u)$ using $B_2$.  This gives
$L_1$.

For the Hessian, put $\mathbf J_v=\mathrm D\mathsf T^{-1}(u)$ and
$\mathbf H_w=\mathrm D^2\ell(w)$.  The second-order chain rule gives
\begin{equation}
    \mathrm D^2(\ell\circ\mathsf T^{-1})(u)
    =\mathbf J_v^\top\mathbf H_v\mathbf J_v
      +\nabla\ell(v)\mathbin{\lrcorner}
       \mathrm D^2\mathsf T^{-1}(u),
    \label{eq:transport-hessian-chain-rule}
\end{equation}
where $\lrcorner$ denotes contraction of the output index of the inverse-map
Hessian.  The first difference splits exactly as
\begin{align*}
    \mathbf J_v^\top\mathbf H_v\mathbf J_v-\mathbf H_u
    & =\mathbf J_v^\top(\mathbf H_v-\mathbf H_u)\mathbf J_v
       +(\mathbf J_v^\top\mathbf H_u\mathbf J_v-\mathbf H_u),
\end{align*}
and therefore has operator norm at most
\begin{equation*}
    s^2B_3\|v-u\|_2+B_2(s^2-1)
    \le B_3as^3
       +B_2(s^2-1).
\end{equation*}
Differentiating the identity
$\mathsf T^{-1}\circ\mathsf T=\operatorname{id}$ twice gives $\|\mathrm D^2\mathsf T^{-1}(u)\|_{\op}
    \le hs^3$, 
so the contraction term in~\eqref{eq:transport-hessian-chain-rule} is at
most $B_1hs^3$.  
Combining the two bounds proves
\eqref{eq:leakage-c2-constant}.  Finally, $b\le1/2$ implies
$s\le2$, $s^2-1\le6b$, and $as\le2a$; substituting
$a,b,h\le C_{\mathrm{tr}}(2)\epsilon_q(2)$ yields
\eqref{eq:explicit-leakage-linear-constant}.  The Hessian coefficient
$8B_1+6B_2+8B_3$ also bounds the value and gradient coefficients.
\end{proof}

\begin{proposition}[Coupled residual-chart error along fibres]
\label{prop:general-marginal-leakage}
Fix an active set $R$, put $S=R^{\mathrm c}$, and write
$d_R=|R|$ and $d_S=|S|$.  Let
\begin{equation*}
\begin{aligned}
    \mathcal D_R=[0,1]^{d_R}, \quad
    \cU_R =[\eta,1-\eta]^{d_R}, \quad
    \cU_R^+ =[\eta/2,1-\eta/2]^{d_R}, \quad
    \cU_S=[0,1]^{d_S}, \quad
     \eta\in(0,1/2).
\end{aligned}
    \label{eq:general-leakage-cubes}
\end{equation*}
For $c\in\{0,e\}$, assume the true residual law has a joint density
$p_c(x,z)$ on the common full product support
$\mathcal D_R\times\cU_S$, where $x=u_R$ and $z=u_S$.
The same estimated chart acts on the factual and interventional samples.
For each fixed removed-coordinate value $z$, its active component defines a
map of the retained coordinates $\mathsf g_z(x):=\operatorname{pr}_R\!\bigl(\mathsf T(x,z)\bigr).$

Here $\operatorname{pr}_R$ denotes projection onto the coordinates in $R$.
Suppose the following derivative bounds hold uniformly over the source
neighborhood $(x,z)\in\cU_R^+\times\cU_S$:
\begin{align}
    \|\mathsf g_z(x)-x\|_2&\le a\le\eta/2,
    &\|\mathrm D_x\mathsf g_z(x)-\mathbf I_{d_R}\|_{\op}&\le b<1,
    \label{eq:general-fibre-c01}
\end{align}
\begin{align}
    \|\mathrm D_x^2\mathsf g_z(x)\|_{\op}&\le h,
    &\|\mathrm D_x^3\mathsf g_z(x)\|_{\op}&\le k.
    \notag
\end{align}
Assume the no-boundary-influx condition
\begin{equation}
    \mathsf g_z^{-1}(\cU_R)\cap\mathcal D_R\subseteq\cU_R^+,
    \qquad z\in\cU_S.
    \label{eq:general-no-boundary-influx}
\end{equation}
A stronger sufficient condition extends the Jacobian bound in
\eqref{eq:general-fibre-c01} to the full convex support $\mathcal D_R$; the
lower-Lipschitz argument then makes each fibre map globally injective.
For $j=0,1,2,3$, define the active-direction joint-density envelopes
\begin{equation*}
    M_{c,j}:=
    \int_{\cU_S}
      \sup_{x\in\cU_R^+}
      \|\mathrm D_x^jp_c(x,z)\|_{\op}\,\dif z<\infty,
    \qquad c\in\{0,e\}.
\end{equation*}
These envelopes integrate over the removed coordinates and control
derivatives only in the active coordinates; $\mathrm D_x^0p_c=p_c$.
Their integrability allows differentiation under the integral.  Assume the true active
marginals
\begin{equation*}
    p_{c,R}(x):=\int_{\cU_S}p_c(x,z)\,\dif z
    \quad\text{satisfy}\quad
    \inf_{x\in\cU_R}p_{c,R}(x)\ge m_c>0.
\end{equation*}

The inverse map stretches directions by at most $\kappa=(1-b)^{-1}$.
The following constants bound its Jacobian determinant, its deviation from
one, and its first two derivatives:
\begin{align*}
J_1&:=d_Rh\kappa^{d_R+2},
    &J_0&:=\kappa^{d_R},
 &J_2&:=d_Rk\kappa^{d_R+3}
       +(d_R^2+2d_R)h^2\kappa^{d_R+4},
    \notag\\
    \kappa&:=(1-b)^{-1},
    &\delta_J&:=J_0-1.
\end{align*}
For each $c\in\{0,e\}$, the resulting density errors at orders zero,
one, and two are bounded by
\begin{align}
    \Delta_{c,0}
    &:=a\kappa^{d_R}M_{c,1}
       +\delta_JM_{c,0},
    \label{eq:general-density-delta0}\\
    \Delta_{c,1}
    &:=a\kappa^{d_R+1}M_{c,2}
       +\left(\delta_J
          +b\kappa^{d_R+1}\right)M_{c,1}
       +J_1M_{c,0},
    \label{eq:general-density-delta1}\\
    \Delta_{c,2}
    &:=a\kappa^{d_R+2}M_{c,3}
       +\left[
          \delta_J
          +b\kappa^{d_R+1}(\kappa+1)
        \right]M_{c,2}\notag\\
    &\quad+\left[
          h\kappa^{d_R+3}+2\kappa J_1
        \right]M_{c,1}
       +J_2M_{c,0}.
    \label{eq:general-density-delta2}
\end{align}
Then the estimated-chart active marginal $\widetilde p_{c,R}$ obeys
\begin{equation}
    \|\mathrm D^j\widetilde p_{c,R}
       -\mathrm D^jp_{c,R}\|_{\op,\infty;\cU_R}
    \le\Delta_{c,j},
    \qquad j=0,1,2.
    \label{eq:general-marginal-density-errors}
\end{equation}

If $\Delta_{c,0}<m_c$ for both $c=0,e$, the estimated marginal remains
positive, with floor $m_c^*=m_c-\Delta_{c,0}$.  The corresponding
log-density error bounds are
\begin{align}
    \Lambda_{c,0}
    &:=\frac{\Delta_{c,0}}{m_c^*},
    \label{eq:general-log-lambda0}\\
    \Lambda_{c,1}
    &:=\frac{\Delta_{c,1}}{m_c^*}
       +\frac{M_{c,1}\Delta_{c,0}}{m_cm_c^*},
    \label{eq:general-log-lambda1}\\
    \Lambda_{c,2}
    &:=\frac{\Delta_{c,2}}{m_c^*}
       +\frac{M_{c,2}\Delta_{c,0}}{m_cm_c^*}
       +\frac{\Delta_{c,1}(2M_{c,1}+\Delta_{c,1})}{(m_c^*)^2}
       +\frac{M_{c,1}^2\Delta_{c,0}}{m_cm_c^*}
        \left(\frac1{m_c^*}+\frac1{m_c}\right).
    \label{eq:general-log-lambda2}
\end{align}
The log-ratio error is the sum of the two log-density errors:
\begin{equation}
    \|\log\widetilde r-\log r\|_{C^2(\cU_R)}
    \le
    \max_{j=0,1,2}\{\Lambda_{e,j}+\Lambda_{0,j}\}.
    \label{eq:general-marginal-leakage-bound}
\end{equation}
\end{proposition}

\begin{proof}
We first construct each inverse fibre map, then bound its Jacobian and the
resulting marginal density.  Fix $z\in\cU_S$.  For $y\in\cU_R$, the map
$x\mapsto y-(\mathsf g_z(x)-x)$ sends $\cU_R^+$ into itself because
$a\le\eta/2$, and it is a contraction
with constant $b$.  Banach's fixed-point theorem therefore produces a
unique $x=\mathsf G_z(y)\in\cU_R^+$ satisfying
$\mathsf g_z(\mathsf G_z(y))=y$.  Moreover,
for $x,x'\in\cU_R^+$, integrating the Jacobian along their line segment gives $\|\mathsf g_z(x)-\mathsf g_z(x')\|_2
      \ge(1-b)\|x-x'\|_2$,
so the inverse inside $\cU_R^+$ is single valued.  Condition
\eqref{eq:general-no-boundary-influx} rules out preimages outside this cube.
Thus every target point has a unique support preimage.  If the first-order bound
extends to $\mathcal D_R$, the same line-segment calculation proves
\eqref{eq:general-no-boundary-influx} directly.

Write $\mathbf K_z(y):=\mathrm D_y\mathsf G_z(y),
    ~
    J_z(y):=\det\mathbf K_z(y).$

The Neumann-series bound, followed by the inverse identity, yields
\begin{align*}
    \|\mathbf K_z\|_{\op}&\le\kappa,
    &\|\mathbf K_z-\mathbf I_{d_R}\|_{\op}&\le b\kappa,
    &\|\mathsf G_z(y)-y\|_2&\le a.
\end{align*}
Differentiating $\mathsf g_z\circ\mathsf G_z=\operatorname{id}$ twice gives,
for directions $v,w\in\R^{d_R}$,
\begin{equation*}
    \mathrm D_y^2\mathsf G_z(y)[v,w]
    =-\mathbf K_z(y)
      \mathrm D_x^2\mathsf g_z(\mathsf G_z(y))
      [\mathbf K_z(y)v,\mathbf K_z(y)w],
\end{equation*}
and hence
\begin{equation}
    \|\mathrm D_y^2\mathsf G_z\|_{\op}\le h\kappa^3.
    \label{eq:general-inverse-hessian-bound}
\end{equation}

To control the determinant derivatives, define $F_z(x):=\log\det\mathrm D_x\mathsf g_z(x).$

The determinant is positive: the path
$\mathbf I_{d_R}+t(\mathrm D_x\mathsf g_z-\mathbf I_{d_R})$ is nonsingular for
$t\in[0,1]$ and begins at the identity.  Jacobi's formula gives
\begin{equation}
    \mathrm D F_z(x)[v]
    =\tr\left[
       (\mathrm D_x\mathsf g_z(x))^{-1}
       \mathrm D_x^2\mathsf g_z(x)[v,\cdot]
      \right],
    \label{eq:general-logdet-first-identity}
\end{equation}
so $\|\mathrm D F_z\|_{\op}\le d_Rh\kappa$.
Differentiating~\eqref{eq:general-logdet-first-identity} and using
$\mathrm D(\mathbf A^{-1})[\mathbf H]
=-\mathbf A^{-1}\mathbf H\mathbf A^{-1}$ gives
$\|\mathrm D^2F_z\|_{\op}
    \le d_R(k\kappa+h^2\kappa^2)$.
Since $\log J_z=-F_z\circ\mathsf G_z$, the first- and second-order chain
rules, together with~\eqref{eq:general-inverse-hessian-bound}, yield
\begin{align*}
    \|\mathrm D\log J_z\|_{\op}
    &\le d_Rh\kappa^2,
    \\
    \|\mathrm D^2\log J_z\|_{\op}
    &\le d_Rk\kappa^3+2d_Rh^2\kappa^4.
\end{align*}
The singular-value bounds imply
$0<J_z\le\kappa^{d_R}$ and
$|J_z-1|\le\delta_J$.  Finally,
\begin{align*}
    \mathrm D J_z&=J_z\mathrm D\log J_z,
\\
    \mathrm D^2J_z
    &=J_z\left[
       \mathrm D^2\log J_z
       +\mathrm D\log J_z\otimes\mathrm D\log J_z
      \right]
\end{align*}
give $\|\mathrm D J_z\|_{\op}\le J_1,
    ~
    \|\mathrm D^2J_z\|_{\op}\le J_2.$

Changing variables separately inside every fixed-$z$ fibre gives the exact
estimated-chart marginal density
\begin{equation*}
    \widetilde p_{c,R}(y)
    =\int_{\cU_S}p_c(\mathsf G_z(y),z)J_z(y)\,\dif z.
\end{equation*}
Unlike the block-local ratio, this ratio generally retains the Jacobian
because $J_z(y)$ varies along the fibre.  For the value difference, the identity
\begin{align*}
    p_c(\mathsf G_z,z)J_z-p_c(y,z)
    &=J_z[p_c(\mathsf G_z,z)-p_c(y,z)]
      +(J_z-1)p_c(y,z)
\end{align*}
and the mean-value theorem give~\eqref{eq:general-density-delta0} after
integration.

For the first derivative,
\begin{equation}
    \mathrm D_y[p_c(\mathsf G_z(y),z)J_z(y)]
    =J_z\mathbf K_z^\top\nabla_xp_c(\mathsf G_z,z)
      +p_c(\mathsf G_z,z)\mathrm D J_z.
    \label{eq:general-density-first-identity}
\end{equation}
Subtract $\nabla_xp_c(y,z)$ and split the first term as
\begin{align*}
    &J_z\mathbf K_z^\top
       [\nabla_xp_c(\mathsf G_z,z)-\nabla_xp_c(y,z)]
      +(J_z-1)\nabla_xp_c(y,z)
      +J_z(\mathbf K_z^\top-\mathbf I_{d_R})\nabla_xp_c(y,z).
\end{align*}
The three displayed terms are bounded respectively by
$a\kappa^{d_R+1}M_{c,2}$,
$\delta_JM_{c,1}$, and
$b\kappa^{d_R+1}M_{c,1}$ after integration; the final term in
\eqref{eq:general-density-first-identity} contributes $J_1M_{c,0}$.
This proves~\eqref{eq:general-density-delta1}.

For the second derivative, the product and chain rules give
\begin{align}
    \mathrm D_y^2[p_c(\mathsf G_z,z)J_z]
    &=J_z\mathbf K_z^\top
       \mathrm D_x^2p_c(\mathsf G_z,z)\mathbf K_z\notag\\
    &\quad+J_z\nabla_xp_c(\mathsf G_z,z)
       \mathbin{\lrcorner}\mathrm D_y^2\mathsf G_z\notag\\
    &\quad+\mathrm D_y[p_c(\mathsf G_z,z)]\otimes\mathrm D J_z
       +\mathrm D J_z\otimes\mathrm D_y[p_c(\mathsf G_z,z)]\notag\\
    &\quad+p_c(\mathsf G_z,z)\mathrm D^2J_z.
    \label{eq:general-density-second-identity}
\end{align}
The pulled-back Hessian minus $\mathrm D_x^2p_c(y,z)$ is split into
\begin{align*}
    &J_z\mathbf K_z^\top
      [\mathrm D_x^2p_c(\mathsf G_z,z)-\mathrm D_x^2p_c(y,z)]\mathbf K_z
      +(J_z-1)\mathrm D_x^2p_c(y,z)\notag\\
    &\quad+J_z(\mathbf K_z^\top-\mathbf I_{d_R})
       \mathrm D_x^2p_c(y,z)\mathbf K_z
      +J_z\mathrm D_x^2p_c(y,z)
       (\mathbf K_z-\mathbf I_{d_R}).
\end{align*}
After integration, these four terms contribute
$a\kappa^{d_R+2}M_{c,3}
    +\left[
       \delta_J+b\kappa^{d_R+1}(\kappa+1)
     \right]M_{c,2}.$

The inverse-Hessian term in~\eqref{eq:general-density-second-identity}
contributes $h\kappa^{d_R+3}M_{c,1}$, the two cross terms contribute
$2\kappa J_1M_{c,1}$, and the last determinant term contributes
$J_2M_{c,0}$.  Adding these quantities proves
\eqref{eq:general-density-delta2} and hence
\eqref{eq:general-marginal-density-errors}.

It remains to convert the density bounds into log-density bounds.
Let $f=p_{c,R}$, $\widetilde f=\widetilde p_{c,R}$,
$\delta_j=\|\mathrm D^j\widetilde f-\mathrm D^jf\|_{\op,\infty}$, and
$m^*=m_c-\delta_0$.  The mean-value theorem for $\log$ gives
\begin{equation*}
    \|\log\widetilde f-\log f\|_\infty\le\delta_0/m^*.
\end{equation*}
For the gradient, use
\begin{equation*}
    \frac{\nabla\widetilde f}{\widetilde f}-\frac{\nabla f}{f}
    =\frac{\nabla\widetilde f-\nabla f}{\widetilde f}
      +\nabla f\left(\frac1{\widetilde f}-\frac1f\right),
\end{equation*}
which yields~\eqref{eq:general-log-lambda1}.  For the Hessian, write
\begin{equation*}
    \mathrm D^2\log f
    =\frac{\mathrm D^2f}{f}
      -\frac{\nabla f\otimes\nabla f}{f^2}.
\end{equation*}
The first quotient difference is bounded by
\begin{equation*}
    \frac{\delta_2}{m^*}
      +\frac{M_{c,2}\delta_0}{m_cm^*}.
\end{equation*}
For the outer-product quotient, use
\begin{align*}
    \|\nabla\widetilde f\otimes\nabla\widetilde f
       -\nabla f\otimes\nabla f\|_{\op}
    &\le\delta_1(2M_{c,1}+\delta_1),\\
    \left|\frac1{\widetilde f^2}-\frac1{f^2}\right|
    &\le\frac{\delta_0}{m_cm^*}
\left(\frac1{m^*}+\frac1{m_c}\right).
\end{align*}
Substituting $\delta_j\le\Delta_{c,j}$ proves
\eqref{eq:general-log-lambda0}--\eqref{eq:general-log-lambda2}.  Finally,
\begin{equation*}
    \log\widetilde r-\log r
    =(\log\widetilde p_{e,R}-\log p_{e,R})
      -(\log\widetilde p_{0,R}-\log p_{0,R}),
\end{equation*}
and the triangle inequality proves
\eqref{eq:general-marginal-leakage-bound}.
\end{proof}

\begin{corollary}[Linear bound for coupled chart error]
\label{cor:general-marginal-leakage-linear}
Under Proposition~\ref{prop:general-marginal-leakage}, let $\rho$ collect the
four transport errors.  The dimension-dependent constants below turn the
preceding bounds into a linear estimate:
\begin{equation*}
    \rho:=\max\{a,b,h,k\}\le\frac12,
    \qquad
    D_*:=d_R2^{d_R+1},
\end{equation*}
and
\begin{equation*}
    A_1:=d_R2^{d_R+2},
    \qquad
    A_2:=d_R2^{d_R+3}
      +(d_R^2+2d_R)2^{d_R+4}.
\end{equation*}
For $c\in\{0,e\}$ define
\begin{align}
    C_{c,0}
    &:=2^{d_R}M_{c,1}+D_*M_{c,0},
    \label{eq:general-linear-density-c0}\\
    C_{c,1}
    &:=2^{d_R+1}M_{c,2}
      +(D_*+2^{d_R+1})M_{c,1}
      +A_1M_{c,0},
    \label{eq:general-linear-density-c1}\\
    C_{c,2}
    &:=2^{d_R+2}M_{c,3}
      +(D_*+3\cdot2^{d_R+1})M_{c,2}+(2^{d_R+3}+d_R2^{d_R+4})M_{c,1}
      +A_2M_{c,0}.
    \label{eq:general-linear-density-c2}
\end{align}
Then $\Delta_{c,j}\le C_{c,j}\rho$.  If additionally
$C_{c,0}\rho\le m_c/2$ for $c=0,e$, define
\begin{align*}
    K_{c,0}
    &:=\frac{2C_{c,0}}{m_c},
    \\
    K_{c,1}
    &:=\frac{2C_{c,1}}{m_c}
      +\frac{2M_{c,1}C_{c,0}}{m_c^2},
    \\
    K_{c,2}
    &:=\frac{2C_{c,2}}{m_c}
      +\frac{2M_{c,2}C_{c,0}}{m_c^2}
      +\frac{4C_{c,1}(2M_{c,1}+C_{c,1})}{m_c^2}
      +\frac{6M_{c,1}^2C_{c,0}}{m_c^3}.
\end{align*}
Consequently,
\begin{equation}
    \|\log\widetilde r-\log r\|_{C^2(\cU_R)}
    \le
    \rho\max_{j=0,1,2}\{K_{e,j}+K_{0,j}\}.
    \label{eq:general-linear-leakage-bound}
\end{equation}
When the bounds from Corollary~\ref{cor:chart-to-transport} hold uniformly
over these fibres, $\rho\le C_{\mathrm{tr}}(3)\epsilon_q(3)$.  If also
\begin{equation*}
    \epsilon_q(3)
      \le\frac1{2C_{\mathrm{tr}}(3)},
    \qquad
    C_{c,0}C_{\mathrm{tr}}(3)\epsilon_q(3)
      \le\frac{m_c}{2},
    \quad c\in\{0,e\},
\end{equation*}
then Assumption~\ref{ass:leakage} holds on this active set with
\begin{equation*}
    C_{\mathrm{leak}}(R,3)
    :=C_{\mathrm{tr}}(3)
      \max_{j=0,1,2}\{K_{e,j}+K_{0,j}\},
    \qquad
    \|\log\widetilde r-\log r\|_{C^2}
    \le C_{\mathrm{leak}}(R,3)\epsilon_q(3).
\end{equation*}
\end{corollary}

\begin{proof}
Since $b\le1/2$, $\kappa\le2$.  The scalar mean-value theorem applied to
$(1-b)^{-d_R}$ on $[0,1/2]$ gives $\delta_J\le D_*b\le D_*\rho.$
Moreover, $J_1\le A_1\rho,
    ~
    J_2\le A_2\rho,$
where $h^2\le\rho^2\le\rho$ is used in the second inequality.
Substituting these three inequalities and $\kappa\le2$ into
\eqref{eq:general-density-delta0}--\eqref{eq:general-density-delta2} gives
\eqref{eq:general-linear-density-c0}--\eqref{eq:general-linear-density-c2}
term by term.

The floor condition implies $m_c^*\ge m_c/2$.  In
\eqref{eq:general-log-lambda0}--\eqref{eq:general-log-lambda2}, substitute
$\Delta_{c,j}\le C_{c,j}\rho$ and use $\rho\le1$.
The four second-order contributions are bounded respectively by
\begin{equation*}
    \frac{2C_{c,2}}{m_c}\rho,
    \quad
    \frac{2M_{c,2}C_{c,0}}{m_c^2}\rho,
    \quad
    \frac{4C_{c,1}(2M_{c,1}+C_{c,1})}{m_c^2}\rho,
    \quad
    \frac{6M_{c,1}^2C_{c,0}}{m_c^3}\rho.
\end{equation*}
This proves the three $K_{c,j}$ bounds, and summing the factual and
interventional log-density errors proves
\eqref{eq:general-linear-leakage-bound}.
\end{proof}

\subsubsection{Boundary-truncated full conditional CDF}
\label{sec:conditional-truncation}

Trimming keeps the chart derivatives controlled near the probit boundaries,
but a population conditional CDF integrates over the full coordinate interval.
The computed CDF uses the retained interval and renormalizes its mass.
The following bound measures this change in both the CDF and its gradient.
Calibration will also restrict where scores are evaluated; that query-domain
restriction is separate from changing the CDF's integration interval.

Fix $R$, $j\in R$, and
$\eta\in[0,1/2)$.  Write $w=u_{R\setminus\{j\}}$ and, for a positive $C^1$
ratio $r$, define
\begin{align*}
    \mathcal N_j[r](w)
    &:=\int_0^1r(w,t)\,\dif t,
    &\mathcal A_j[r](w,u_j)
    &:=\int_0^{u_j}r(w,t)\,\dif t,\\
    \mathcal N_{j,\eta}[r](w)
    &:=\int_\eta^{1-\eta}r(w,t)\,\dif t,
    &\mathcal A_{j,\eta}[r](w,u_j)
    &:=\int_\eta^{u_j}r(w,t)\,\dif t.
\end{align*}
The full and computed conditional CDF functionals are
\begin{equation*}
    \mathcal C_j[r]
      :=\frac{\mathcal A_j[r]}{\mathcal N_j[r]},
    \qquad
    \mathcal C_{j,\eta}[r]
      :=\frac{\mathcal A_{j,\eta}[r]}{\mathcal N_{j,\eta}[r]},
    \qquad u_R\in\cU_R=[\eta,1-\eta]^{d_R}.
\end{equation*}
At $\eta=0$ the two functionals coincide.

\begin{proposition}[Explicit inner-fibre truncation error]
\label{prop:conditional-truncation}
For this fixed ratio and coordinate, abbreviate the full-fibre quantities as
$N,A,C$ and the truncated quantities as $N_\eta,A_\eta,C_\eta$.
The CDF error norms below are evaluated on $\cU_R$.
Suppose on the full cube
\begin{equation*}
    0<r\le C_r,
    \qquad
    \|\nabla r\|_{2,\infty}\le R_1,
    \qquad
    N\ge n_->0.
\end{equation*}
Define the normalizer-tail and numerator-tail constants
\begin{align*}
    T_0:=2\eta C_r,\qquad
    t_0:=\eta C_r,\qquad
    T_1:=2\eta R_1,\qquad
    t_1:=\eta R_1,
\end{align*}
If $n_\eta:=n_-- T_0>0$, then
\begin{align}
    \|C_\eta-C\|_\infty
    &\le
      \frac{t_0+T_0}{n_\eta}
      =:E_{\eta,0},
    \label{eq:truncation-cdf-c0}\\
    \|\partial_{u_j}C_\eta
       -\partial_{u_j}C\|_\infty
    &\le
      \frac{C_rT_0}{n_\eta n_-}
      =:E_{\eta,j},
    \label{eq:truncation-cdf-j}\\
    \|\nabla_wC_\eta
       -\nabla_wC\|_{2,\infty}
    &\le
      \frac{t_1+T_1}{n_\eta}
      +\frac{2R_1T_0}{n_\eta n_-}
      +\frac{E_{\eta,0}R_1}{n_\eta}
      =:E_{\eta,\perp}.
    \label{eq:truncation-cdf-transverse}
\end{align}
Consequently,
\begin{equation}
    \|C_\eta-C\|_{C^1(\cU_R)}
    \le
    \max\left\{
      E_{\eta,0},
      \sqrt{E_{\eta,j}^2+E_{\eta,\perp}^2}
    \right\}
    =:\epsilon_{\mathrm{trunc}}(r,j,\eta).
    \label{eq:truncation-cdf-c1}
\end{equation}
\end{proposition}

\begin{proof}
The omitted normalizer comprises two intervals, each of length $\eta$,
whereas the omitted numerator comprises only $[0,\eta]$.  Hence
\begin{align*}
    |N-N_\eta|&\le T_0,
    &|A-A_\eta|&\le t_0,
    \\
    \|\nabla_wN-\nabla_wN_\eta\|_2&\le T_1,
    &\|\nabla_wA-\nabla_wA_\eta\|_2&\le t_1.
\end{align*}
In particular,
$N_\eta\ge N-T_0\ge n_\eta$.
Since $0\le A/N\le1$, adding and subtracting
$A/N_\eta$ gives
\begin{align*}
    \left|
      \frac{A_\eta}{N_\eta}
      -\frac{A}{N}
    \right|
    &\le
      \frac{|A_\eta-A|}
           {N_\eta}
      +\frac{A}{N}
       \frac{|N-N_\eta|}
            {N_\eta}
      \le\frac{t_0+T_0}{n_\eta}.
\end{align*}
This proves~\eqref{eq:truncation-cdf-c0}.

The fundamental theorem of calculus yields
$\partial_{u_j}C={r}/{N},
    ~
    \partial_{u_j}C_\eta
      ={r}/{N_\eta}.$
Their difference is at most
$C_rT_0/(n_\eta n_-)$, proving
\eqref{eq:truncation-cdf-j}.

For a transverse derivative, use the exact quotient identity
\begin{equation*}
    \nabla_wC
    =\frac{\nabla_wA}{N}
      -C\frac{\nabla_wN}{N},
\end{equation*}
and its inner-fibre analogue.  The difference between the first quotient
terms is bounded by
\begin{equation}
    \frac{t_1}{n_\eta}
      +\frac{R_1T_0}{n_\eta n_-}.
    \label{eq:truncation-first-quotient}
\end{equation}
For the second quotient, add and subtract
$C\nabla_wN_\eta/N_\eta$
and
$C\nabla_wN/N_\eta$.  Since both CDFs
lie in $[0,1]$ and
$\|\nabla_wN\|_2,
  \|\nabla_wN_\eta\|_2\le R_1$,
the three resulting terms are at most
\begin{equation}
    \frac{E_{\eta,0}R_1}{n_\eta},
    \qquad
    \frac{T_1}{n_\eta},
    \qquad
    \frac{R_1T_0}{n_\eta n_-}.
    \label{eq:truncation-second-quotient}
\end{equation}
Adding~\eqref{eq:truncation-first-quotient} and
\eqref{eq:truncation-second-quotient} proves
\eqref{eq:truncation-cdf-transverse}; combining the conditioned and
transverse derivative bounds proves~\eqref{eq:truncation-cdf-c1}.
\end{proof}

\subsection{From fitted ratios to certified sink scores}
\label{sec:certified-sink-scores}

The sink decision compares conditional CDFs and their gradients.
We first show how ratio error changes these comparisons, then bound the
additional error from evaluating them numerically.
The output of this section is a score-error bound that the next section
combines with calibration uncertainty to decide whether a node is a sink.

\subsubsection{From ratio error to sink-score error}
\label{sec:ratio-to-score-error}

The remaining step is deterministic: a small log-ratio error gives a small
conditional-CDF error, which in turn gives a small score error.  We derive
these bounds once with generic envelopes, then specialize them to each active
set.  Numerical errors enter here as prescribed bounds;
Section~\ref{sec:arb-certificate} shows how to obtain them.
A hat denotes an analytic fitted quantity and a check its numerical evaluation.

\begin{proposition}[Conditional CDF and score-integrand stability]
\label{prop:score-stability}
Under Assumption~\ref{ass:ratio-smooth}, suppose
all fitted active log ratios obey
\begin{equation*}
\max_{R,e}\norm{\widehat\ell_e^R-\log r_e^R}_{C^1}
    \le\epsilon_\ell,
\end{equation*}
on every inner cube used by the computation.  Let
$n_*>0$ be a fixed lower bound satisfying
\begin{equation*}
    \mathcal N_{j,\eta}[r_e^R](w)
      \ge n_*
      \quad\text{for every }(j,e,R,w).
\end{equation*}
For example, Proposition~\ref{prop:conditional-truncation} licenses
$n_*
 \le\min_R(\underline n_R-2\eta C_{r,R})$.
Suppose the ratio value error $E_0$ defined in
\eqref{eq:ratio-propagation-constants} satisfies
$E_0<n_*/2$.  Let $q_C$ and $q_K$ bound any analytic integration error in
the CDF's $C^1$ norm and the density's value, respectively.  Both are zero for
the polynomial fits of Section~\ref{sec:legendre-module}, evaluated by exact antiderivatives.  On the finite query family
$\mathcal Q_{\mathrm{cal}}$, let $\delta_C$ and $\delta_K$ bound the respective
numerical discrepancies as in~\eqref{eq:arb-querywise-cdf-errors}.  Assume
$0\le q_K
       \le q_C,
    ~
    0\le\delta_K
       \le\delta_C.$
Then the analytic fitted object obeys the uniform bound
\begin{equation*}
    \max_{j,e,R}
    \norm{\widehat C_{j,e}^R-C_{j,e}^R}_{C^1}
    \le \epsilon_C^{\mathrm{an}},
\end{equation*}
where $\epsilon_C^{\mathrm{an}}$ includes fitted-ratio,
boundary-truncation, and analytic integration terms as displayed in
\eqref{eq:cdf-error-expanded}.  At every $u\in\mathcal Q_{\mathrm{cal}}$,
\begin{equation*}
    \max\left\{
      |\check C(u)-C(u)|,
      \|\nabla\check C(u)-\nabla C(u)\|_2
    \right\}
    \le\epsilon_C^{\mathrm{qry}}
    :=\epsilon_C^{\mathrm{an}}
      +\delta_C.
\end{equation*}
Assume $\epsilon_C^{\mathrm{an}}\le1$ and let
$\epsilon_K^{\mathrm{an}}$ be the analytic conditional-density value
error in \eqref{eq:total-conditional-density-error}.  If
$\epsilon_K^{\mathrm{an}}\le k_-/2$, then every identity or foliation
population integrand $h$ and its analytic fitted counterpart
$\widehat h$ satisfy
\begin{equation}
    \|\widehat h-h\|_\infty
      \le C_{\mathrm{score}}\epsilon_C^{\mathrm{an}},
    \qquad
    0\le h,\widehat h\le B_{\mathrm{score}}.
    \label{eq:score-integrand-stability}
\end{equation}
The proof gives $C_{\mathrm{score}}$ and $B_{\mathrm{score}}$ explicitly in
terms of the fixed envelopes.
\end{proposition}

\begin{proof}
Fix $(e,R)$ and abbreviate $\ell=\log r$,~
$\widehat r=\exp(\widehat\ell)$.

\emph{Ratio values and gradients.}
Define the fitted-ratio envelope $\overline C_r$ and errors $E_0,E_1$ by
\begin{equation}
    \overline C_r:=C_r\exp(\epsilon_\ell),
    \qquad
    E_0:=C_r(\exp(\epsilon_\ell)-1),
    \qquad
    E_1:=E_0(B_r+\epsilon_\ell)+C_r\epsilon_\ell.
    \label{eq:ratio-propagation-constants}
\end{equation}
Since $|\widehat\ell-\ell|\le\epsilon_\ell$ and $r\le C_r$,
\begin{equation*}
    |\widehat r-r|
    =r|\exp(\widehat\ell-\ell)-1|\le E_0,
    \qquad \widehat r\le\overline C_r.
\end{equation*}
Differentiating $r=\exp(\ell)$ and adding and subtracting
$r\nabla\widehat\ell$ gives
\begin{align}
    \|\nabla\widehat r-\nabla r\|_2
    &\le|\widehat r-r|\,\|\nabla\widehat\ell\|_2
       +r\|\nabla\widehat\ell-\nabla\ell\|_2 \notag\\
    &\le E_0(B_r+\epsilon_\ell)+C_r\epsilon_\ell=E_1.
    \label{eq:ratio-c1-propagation}
\end{align}

\emph{Conditional normalization.}
Write
$Z=\mathcal N_{j,\eta}[r]$ and
$\widehat Z=\mathcal N_{j,\eta}[\widehat r]$.
The inner-fibre length is at most one, so
\begin{equation}
    |\widehat Z-Z|\le E_0,
    \qquad
    \|\nabla_w\widehat Z-\nabla_w Z\|_2\le E_1.
    \label{eq:normalizer-c1-propagation}
\end{equation}
The stated condition gives
$\widehat Z\ge n_*/2$.  For the inner conditional
densities $K_\eta=r/Z$ and
$\widehat K_\eta=\widehat r/\widehat Z$,
\begin{align}
    |\widehat K_\eta-K_\eta|
    \le\frac{|\widehat r-r|}{\widehat Z}
      +r\frac{|\widehat Z-Z|}
                  {\widehat Z Z} 
    \le\frac{2E_0}{n_*}
      +\frac{2C_rE_0}{n_*^2}
      =:D_0.
\end{align}
For a nonconditioned coordinate $k$, the quotient expansion is
\begin{align}
    \partial_k\widehat K_\eta-\partial_kK_\eta
    &=\frac{\partial_k\widehat r-\partial_kr}{\widehat Z}
      +\partial_kr\left(\frac1{\widehat Z}
                           -\frac1{Z}\right) 
    - \left(\frac{\widehat r\,\partial_k\widehat Z}
                    {(\widehat Z)^2}
            -\frac{r\,\partial_k Z}{Z^2}\right).
    \label{eq:conditional-density-c1-expansion}
\end{align}
Expanding the last parenthesis gives the exact three-term identity
\begin{align}
\frac{\widehat r\,\partial_k\widehat Z}
        {(\widehat Z)^2}
 -\frac{r\,\partial_k Z}{Z^2} 
=
 \frac{(\widehat r-r)\,\partial_k\widehat Z}
      {(\widehat Z)^2}
 +\frac{r(\partial_k\widehat Z
           -\partial_k Z)}
       {(\widehat Z)^2}
 +r\,\partial_k Z
   \left((\widehat Z)^{-2}-Z^{-2}\right).
    \label{eq:conditional-density-last-quotient-split}
\end{align}
The corresponding vector bounds use
\begin{equation}
    R_1:=C_rB_r,
    \qquad
    \|\nabla r\|_{2,\infty},\|\nabla_w Z\|_{2,\infty}\le R_1,
    \qquad
    \|\nabla_w\widehat Z\|_{2,\infty}\le R_1+E_1.
    \label{eq:ratio-derivative-envelope}
\end{equation}
Applying the expansion to the transverse gradient gives
$\|\nabla_w\widehat K_\eta-\nabla_wK_\eta\|_2\le D_1$, where
\begin{align}
    D_1
      :={}&\frac{2E_1}{n_*}
      +\frac{2R_1E_0}{n_*^2}
      +\frac{4E_0(R_1+E_1)}{n_*^2}
      +\frac{4C_rE_1}{n_*^2} 
      +\frac{8C_rR_1E_0\overline C_r}{n_*^4}.
    \label{eq:conditional-density-c1-constant}
\end{align}
The first two terms bound the first two quotients in
\eqref{eq:conditional-density-c1-expansion}; the remaining three bound
\eqref{eq:conditional-density-last-quotient-split}.  The final term uses
    $|(\widehat Z)^{-2}-Z^{-2}|
    \le4E_0(Z+\widehat Z)/
       n_*^4$ and
    $Z+\widehat Z\le C_r+\overline C_r
\le2\overline C_r$.

\emph{CDF errors.}
The population truncated CDF $C_\eta[r]$ is the integral of $K_\eta[r]$ from
$\eta$ to $u_j$, and the exact analytic fitted CDF
$\widehat C_\eta:=C_\eta[\widehat r]$ is defined analogously.  For
$k\ne j$, differentiation under the integral gives
\begin{equation}
    \partial_kC_\eta(u)
      =\int_\eta^{u_j}\partial_kK_\eta(w,t)\,\dif t,
    \qquad
    \partial_jC_\eta(u)=K_\eta(u).
    \label{eq:cdf-gradient-expanded}
\end{equation}
The $j$th gradient coordinate therefore has error at most $D_0$, and the
transverse gradient has error at most $D_1$.  Adding truncation and integration
errors gives
\begin{equation}
    \|\widehat C_\eta-C[r]\|_{C^1}
    \le \sqrt{D_0^2+D_1^2}
       +\epsilon_{\mathrm{trunc}}(r_e^R,j,\eta)
       +q_C
    =:\epsilon_C^{\mathrm{an}}.
    \label{eq:cdf-error-expanded}
\end{equation}
At a certified query $q$, the triangle inequality separates numerical
evaluation, fitting and truncation:
\begin{align}
 \|\check C_\eta-C[r]\|_{C^1;q}
 &\le
 \|\check C_\eta-\widehat C_\eta\|_{C^1;q}
 +\|\widehat C_\eta-C_\eta[r]\|_{C^1}
 +\|C_\eta[r]-C[r]\|_{C^1}\notag\\
 &\le \delta_C
       +\epsilon_C^{\mathrm{an}}
 =\epsilon_C^{\mathrm{qry}}.
 \label{eq:cdf-three-layer-triangle}
\end{align}
Here $\|\cdot\|_{C^1;q}$ denotes the maximum value and Euclidean-gradient
error at the single query.
The corresponding total value error for the conditioned derivative
$\partial_{u_j}C=K$ is
\begin{equation}
    \epsilon_K^{\mathrm{an}}
    :=D_0
      +E_{\eta,j}
      +q_K
    \le\epsilon_C^{\mathrm{an}},
    \qquad
    \epsilon_K^{\mathrm{qry}}
    :=\epsilon_K^{\mathrm{an}}
      +\delta_K
    \le\epsilon_C^{\mathrm{qry}}.
    \label{eq:total-conditional-density-error}
\end{equation}

\emph{Score integrands.}
Assume
$\epsilon_C^{\mathrm{an}}\le1$ and put $G_C:=G_0+1$.  Then all true and fitted CDF gradients
are bounded by $G_C$.  Set
\begin{equation*}
    \overline k:=k_++\epsilon_K^{\mathrm{an}},
    \qquad
    \rho_+:=\frac{2\overline k}{k_-},
    \qquad
    c_\rho:=\frac{2}{k_-}+\frac{2k_+}{k_-^2}.
\end{equation*}
The lower bound $\widehat K_f\ge k_-/2$ and the quotient identity imply
\begin{equation*}
    \left|\frac{\widehat K_e}{\widehat K_f}
              -\frac{K_e}{K_f}\right|
    \le c_\rho\epsilon_K^{\mathrm{an}},
    \qquad
    \frac{\widehat K_e}{\widehat K_f},
    \frac{K_e}{K_f}\le\rho_+.
\end{equation*}
With $B_{\mathrm{fol}}:=G_C(1+\rho_+)$, the change in the foliation numerator vector is at
most
\begin{equation*}
    \epsilon_z
    :=(1+\rho_+)\epsilon_C^{\mathrm{an}}
      +G_Cc_\rho\epsilon_K^{\mathrm{an}}
    \le(1+\rho_++G_Cc_\rho)\epsilon_C^{\mathrm{an}}.
\end{equation*}
Thus the identity and foliation integrands have the respective Lipschitz
constants
\begin{align*}
    C_{\mathrm{id}}&:=2G_C+4,\\
    C_{\mathrm{fol}}&:=
      2B_{\mathrm{fol}}(1+\rho_++G_Cc_\rho)
      +2G_CB_{\mathrm{fol}}^2,
    \notag\\
    C_{\mathrm{score}}&:=\max\{C_{\mathrm{id}},C_{\mathrm{fol}}\}.
\end{align*}
Indeed, for the identity integrand, the value-square difference is at most
$3\epsilon_C^{\mathrm{an}}$: the true residual has magnitude at most one, while
$\epsilon_C^{\mathrm{an}}\le1$ makes the fitted residual at most two.  The true CDF
gradient is bounded by $G_0$, the fitted one by $G_C=G_0+1$, so the
gradient-square difference is at most
$(G_0+1+G_C+1)\epsilon_C^{\mathrm{an}}
 =(2G_C+1)\epsilon_C^{\mathrm{an}}$.
Their sum is $C_{\mathrm{id}}\epsilon_C^{\mathrm{an}}$.  For the foliation integrand, the numerator-square
difference is at most $2B_{\mathrm{fol}}\epsilon_z$, while changing the denominator
$1+\|\nabla C_e\|_2^2$ contributes at most
$2G_CB_{\mathrm{fol}}^2\epsilon_C^{\mathrm{an}}$; all
denominators are at least one.  Finally, both integrands are bounded by
\begin{equation*}
    B_{\mathrm{score}}
    :=\max\{4+(G_C+1)^2,B_{\mathrm{fol}}^2\}.
\end{equation*}
This proves~\eqref{eq:score-integrand-stability}.

\emph{Numerical score evaluation.}
When comparing numerical and fitted quantities, both densities in the
quotient may differ from their population values.  The same calculation uses
the following constants.
Assume additionally
$\epsilon_C^{\mathrm{qry}}\le1$ and
$\epsilon_K^{\mathrm{qry}}\le k_-/2$, and put
\begin{align}
 \overline k^{\mathrm{qry}}
 &:=k_++\epsilon_K^{\mathrm{qry}},
 &\rho_+^{\mathrm{qry}}
 &:=\frac{2\overline k^{\mathrm{qry}}}{k_-},
 \notag\\
 c_\rho^{\mathrm{num}}
 &:=\frac{2}{k_-}+\frac{4\overline k^{\mathrm{qry}}}{k_-^2},
 &B_{\mathrm{fol}}^{\mathrm{num}}
 &:=G_C(1+\rho_+^{\mathrm{qry}}),
 \label{eq:numerical-score-quotient-constants}\\
 C_{\mathrm{id}}^{\mathrm{num}}
 &:=2G_C+6,
 &C_{\mathrm{fol}}^{\mathrm{num}}
 &:=2B_{\mathrm{fol}}^{\mathrm{num}}
       (1+\rho_+^{\mathrm{qry}}+G_Cc_\rho^{\mathrm{num}})
     +2G_C(B_{\mathrm{fol}}^{\mathrm{num}})^2,
 \notag\\
 C_{\mathrm{score}}^{\mathrm{num}}
 &:=\max\{C_{\mathrm{id}}^{\mathrm{num}},
            C_{\mathrm{fol}}^{\mathrm{num}}\},
 &B_{\mathrm{score}}^{\mathrm{num}}
 &:=\max\{4+(G_C+1)^2,(B_{\mathrm{fol}}^{\mathrm{num}})^2\}.
 \label{eq:numerical-score-lipschitz-constant}
\end{align}
Indeed, the density-ratio quotient rule gives
$\left|
  {\check K_e}/{\check K_f}
  -{\widehat K_e}/{\widehat K_f}
 \right|
 \le c_\rho^{\mathrm{num}}
      \delta_K$;
the factor four comes from two denominators bounded below by $k_-/2$.
Repeating the numerator-vector and denominator-square calculation with these
constants, and using
$\delta_K
 \le\delta_C$, gives
\begin{equation}
    |\check h(q)-\widehat h(q)|
    \le C_{\mathrm{score}}^{\mathrm{num}}
       \delta_C.
    \label{eq:querywise-integrand-numerical-stability}
\end{equation}
This is a finite-query statement.  Calibration sampling and query-law
transport enter the simultaneous event over all active sets.
\end{proof}

\paragraph{Specializing to an active set.}
We now restore $R$ and apply Proposition~\ref{prop:score-stability} to the
exact polynomial $\widehat r_e^{R,\sharp}$ induced by the represented
coefficients.  Its log-ratio error is bounded by $e_{R,e}^{\ell}$ in
\eqref{eq:global-log-ratio-leakage-triangle}, including input and solve errors.
Use the population envelopes
\begin{equation*}
\begin{aligned}
    r_e^R&\le C_{r,R},
    &\|\nabla\log r_e^R\|_{2,\infty}&\le B_{r,R},\\
    \mathcal N_j[r_e^R]&\ge \underline n_R,
    &k_{-,R}&\le K_{j,e}^R\le k_{+,R},\\
    \|\nabla C_{j,e}^R\|_{2,\infty}&\le G_{0,R}.
\end{aligned}
\end{equation*}
uniformly over admissible $j$ and $e$.  Let
$n_R^\eta:=\underline n_R-2\eta C_{r,R}.$
Let $q_{C,R}$ and
$q_{K,R}$ denote, respectively, the analytic
quadrature errors for the conditional CDF in $C^1$ and its conditioned
density in value, with
$0\le q_{K,R}
\le q_{C,R}$.
For any generic bound $B$ in Proposition~\ref{prop:score-stability}, write
$B|_R$ for its worst-case value after the substitutions
\begin{equation*}
 \begin{aligned}
  (\epsilon_\ell,C_r,B_r,n_*)
  &\leftarrow(\max_{e\in[m]}e_{R,e}^{\ell},
               C_{r,R},B_{r,R},n_R^\eta),\\
  (k_-,k_+,G_0)
  &\leftarrow(k_{-,R},k_{+,R},G_{0,R}),\\
  (q_C,q_K)
  &\leftarrow
  (q_{C,R},
   q_{K,R}).
 \end{aligned}
 \label{eq:active-ratio-errors}
\end{equation*}
The same specialization takes the maximum over admissible $(j,e)$ in the
truncation bound of Proposition~\ref{prop:conditional-truncation}, using
$(C_r,R_1,n_-)=(C_{r,R},C_{r,R}B_{r,R},\underline n_R)$.  Hence all formulas
remain the explicit expressions in
\eqref{eq:ratio-propagation-constants}--\eqref{eq:total-conditional-density-error}
for every active set.

Only two propagated errors enter the peeling argument: the querywise $C^1$
error of the conditional CDF and the value error of its conditioned derivative
$K=\partial_{u_j}C$.  Let $\bar\epsilon_R^C$ and $\bar\epsilon_R^K$ be the
fixed numerical budgets verified in Section~\ref{sec:arb-certificate}.
Adding these to the analytic errors gives
\begin{align}
    e_R^C
      &:=\left.\epsilon_C^{\mathrm{an}}\right|_R
        +\bar\epsilon_R^C,
    \label{eq:active-total-cdf-error}\\
    e_R^K
      &:=\left.\epsilon_K^{\mathrm{an}}\right|_R
        +\bar\epsilon_R^K.
    \label{eq:active-querywise-density-error}
\end{align}
The assumptions
$n_R^\eta>0$,
$\left.E_0\right|_R<n_R^\eta/2$,
$e_R^C\le1$, and $e_R^K\le k_{-,R}/2$
are exactly the positivity and stability conditions of the generic result.
The quadrature and numerical density errors are bounded by their corresponding
$C^1$ errors.  These fixed bounds, and therefore $e_R^C$ and $e_R^K$, are
chosen before the calibration sample is observed.

The peeling theorem depends on the final score Lipschitz and envelope bounds.
Specialize the numerical constants in
\eqref{eq:numerical-score-quotient-constants}--
\eqref{eq:numerical-score-lipschitz-constant} by
\begin{equation*}
 (C_{\mathrm{score},R},B_{\mathrm{score},R})
 :=\left.(C_{\mathrm{score}}^{\mathrm{num}},
           B_{\mathrm{score}}^{\mathrm{num}})\right|_R,
 \quad
 (G_0,k_-,k_+,\epsilon_K^{\mathrm{qry}})
 \leftarrow(G_{0,R},k_{-,R},k_{+,R},e_R^K).
\end{equation*}
Index the identity and foliation comparisons separately:
\begin{align*}
    \mathcal J_R^{\mathrm{id}}
      &:=\{(\mathrm{id},j,e):j\in R,\ \sigma_{ej}=0\},
      \notag\\
    \mathcal J_R^{\mathrm{fol}}
      &:=\{(\mathrm{fol},j,e,f):j\in R,\ 1\le e<f\le m,\
            \sigma_{ej}=\sigma_{fj}=1\},
\end{align*}
If $\mathcal J_R :=\mathcal J_R^{\mathrm{id}}
      \mathbin{\dot\cup}\mathcal J_R^{\mathrm{fol}}$ is empty, its empirical and population maximum score is
defined as zero.  The same $B_{\mathrm{score},R}$ and
$C_{\mathrm{score},R}$ remain valid.  Thus every quantity passed to the
peeling analysis is determined by $R$ and the stated inputs.
\subsubsection{Numerical evaluation of fitted scores}
\label{sec:arb-certificate}

The preceding bounds describe how an error in each fitted quantity affects
the sink score.  We now obtain the numerical error bounds used there.
Interval arithmetic encloses an exact value between two outward-rounded
endpoints, allowing each computation to be checked at finite precision.
We first certify the polynomial fit, then its conditional CDFs, and finally
the scores.  Polynomial positivity is checked on the whole cube;
CDF and score evaluation is checked at the calibration queries.
These calculations supply the numerical contributions to the score radius,
together with positivity and accepted-count checks.

Throughout the certification argument, fix an active set $R$ and degree $p$.
We omit these indices, and the environment index $e$ when only one environment
is involved.  Thus $\boldsymbol\psi$, $L$, $\widehat{\mathbf G}$,
$\widehat{\mathbf b}$ and $\widehat\bbeta$ refer to this fit.  Write
$B_0=B_{0,R,p}$ and $B_1=B_{1,R,p}$ for the feature and
derivative bounds.  We use $\xi$ for errors in the supplied inputs and
$\delta$ for errors introduced by numerical computation; their subscripts
identify the quantity being bounded.  The fixed budgets at the end of the
argument apply uniformly over the omitted indices.

\paragraph{Exact representation and outward rounding.}
Let $\mathbb F$ be the finite numbers in the chosen representation, and let
$\iota(x)$ be the exact dyadic value of $x\in\mathbb F$:
\begin{equation*}
    \iota(x)=N_x2^{-q_x}\in\mathbb Q,
      \qquad N_x\in\mathbb Z,\quad q_x\in\mathbb N_0,\quad
    q_x=0\ \text{or}\ N_x\ \text{is odd},
\end{equation*}
where for $x=0$ we set $(N_x,q_x):=(0,0)$; this reduced convention makes the
pair unique.
The map $\iota$ is applied componentwise to every supplied value.
The estimator abstains if a supplied value is nonfinite or lies outside its
fixed bound.  A superscript $\sharp$ denotes the exact value represented by
this embedding; acquisition and chart errors are bounded separately.  For a
finite interval enclosure $[x]$, define directed represented endpoints by
\begin{align*}
    \operatorname{out}_{+}[x]
    &:=\min\{y\in\mathbb F:y\ge\sup[x]\},
    &
    \operatorname{out}_{-}[x]
    &:=\max\{y\in\mathbb F:y\le\inf[x]\}.
\end{align*}
Outward rounding preserves the enclosure:
$\operatorname{out}_{-}[x]\le\inf[x]\le\sup[x]
 \le\operatorname{out}_{+}[x]$.

\paragraph{From input errors to moment errors.}
The represented training values define the exact moments
\begin{align*}
    \widehat{\mathbf G}^{\sharp}:=\frac1{n_0}\sum_{s=1}^{n_0}\boldsymbol\psi(\widetilde{\mathbf U}_{s,R}^{\sharp}) \boldsymbol\psi(\widetilde{\mathbf U}_{s,R}^{\sharp})^\top,\qquad
    \widehat{\mathbf b}^{\sharp} :=\frac1{n_e}\sum_{s=1}^{n_e} \boldsymbol\psi(\widetilde{\mathbf V}_{s,R}^{\sharp}).
\end{align*}

To compare them with the ideal empirical moments in
\eqref{eq:two-sample-empirical-moments}, suppose the supplied chart values obey
\begin{equation}
 \max_s\|\widetilde{\mathbf U}_{s,R}^{\sharp}
          -\widetilde{\mathbf U}_{s,R}\|_2
   \le\xi_U,
 \qquad
 \max_s\|\widetilde{\mathbf V}_{s,R}^{\sharp}
          -\widetilde{\mathbf V}_{s,R}\|_2
   \le\xi_V.
 \label{eq:arb-input-coordinate-bridge}
\end{equation}
The mean-value theorem and
\eqref{eq:two-sample-feature-vector-bounds} first give
$\|\boldsymbol\psi(u_R^{\sharp})
      -\boldsymbol\psi(u_R)\|_2
 \le B_1\|u_R^{\sharp}-u_R\|_2.$
 
Writing $\boldsymbol\psi_s^{\sharp}$ and $\boldsymbol\psi_s$ for the two
feature vectors, expand each outer product before taking norms:
\begin{align*}
 \boldsymbol\psi_s^{\sharp}(\boldsymbol\psi_s^{\sharp})^\top
  -\boldsymbol\psi_s\boldsymbol\psi_s^\top
 &= (\boldsymbol\psi_s^{\sharp}-\boldsymbol\psi_s)
       (\boldsymbol\psi_s^{\sharp})^\top
    +\boldsymbol\psi_s
       (\boldsymbol\psi_s^{\sharp}-\boldsymbol\psi_s)^\top,
 \notag\\
 \|\widehat{\mathbf G}^{\sharp}
      -\widehat{\mathbf G}\|_{\op}
 &\le 2B_0 B_1
       \xi_U
   =:\xi_G,
 \\
 \|\widehat{\mathbf b}^{\sharp}
      -\widehat{\mathbf b}\|_2
 &\le B_1\xi_V
   =:\xi_b.
\end{align*}
These bounds account for acquisition and chart errors separately from the
rounding errors in the calculation below.

\paragraph{Certified solve and coefficient errors.}
Outward evaluation of the normalized Legendre recurrence gives enclosures
$[\widehat{\mathbf G}]$ and
$[\widehat{\mathbf b}]$ containing these exact objects.  To certify a
requested empirical floor $\lambda_*>0$, interval Cholesky is
applied to
$[\widehat{\mathbf G}]-\lambda_*\mathbf I$.  In the fixed
dictionary order, write $[\mathbf L]$ for the lower-triangular interval factor;
its recursion is
\begin{align*}
     [\mathbf L]_{kk}&:=\sqrt{[\widehat{\mathbf G}]_{kk}-\lambda_*
       -\sum_{\ell<k}[\mathbf L]_{k\ell}^2},
    \qquad 
    [\mathbf L]_{ik}
    :=\frac{[\widehat{\mathbf G}]_{ik}
          -\sum_{\ell<k}[\mathbf L]_{i\ell}[\mathbf L]_{k\ell}}
         {[\mathbf L]_{kk}}
    ~~\text{for}~~ i>k.
\end{align*}
The condition $\inf([\widehat{\mathbf G}]_{kk}-\lambda_*
       -\sum_{\ell<k}[\mathbf L]_{k\ell}^2)>0$ at every pivot implies, inductively, that the exact
shifted Gram matrix has a real Cholesky factor, hence
\begin{equation*}
    \widehat{\mathbf G}^{\sharp}
       -\lambda_*\mathbf I\succ0,
    \qquad
    \lambda_{\min}(\widehat{\mathbf G}^{\sharp})
       >\lambda_*.
\end{equation*}
The interval solve then encloses the exact solution of the represented
system:
\begin{equation*}
    [\widehat{\bbeta}]
    \ni\widehat{\bbeta}^{\mathrm{ex}}
      :=(\widehat{\mathbf G}^{\sharp})^{-1}
         \widehat{\mathbf b}^{\sharp},
    \qquad
    \widehat r^{\mathrm{ex}}
      :=(\widehat{\bbeta}^{\mathrm{ex}})^\top
         \boldsymbol\psi.
\end{equation*}
Here ``ex'' distinguishes this solution from the ideal empirical coefficient
$\widehat\bbeta$.  On the event of
Theorem~\ref{thm:two-sample-legendre-ratio}, that ideal coefficient obeys
$\|\widehat{\bbeta}\|_2
 \le B_\beta+\epsilon_\beta
 =:B_{\widehat\beta}$,
where $B_\beta=B_0/\lambda_{G,R,p}$ and
$\epsilon_\beta=\epsilon_{\beta,R,e,p}$.
Subtracting the two normal equations gives
\begin{align*}
 \widehat{\bbeta}^{\mathrm{ex}}
  -\widehat{\bbeta}
 &=(\widehat{\mathbf G}^{\sharp})^{-1}
   \left[
    \widehat{\mathbf b}^{\sharp}
       -\widehat{\mathbf b}
    +(\widehat{\mathbf G}
       -\widehat{\mathbf G}^{\sharp})
       \widehat{\bbeta}
   \right],
\\
 \|\widehat{\bbeta}^{\mathrm{ex}}
       -\widehat{\bbeta}\|_2
 &\le
  \frac{\xi_b
        +\xi_G B_{\widehat\beta}}
       {\lambda_*}
  =:\xi_\beta.
\end{align*}
Their fitted polynomials therefore differ by at most
$\xi_0
  :=B_0\xi_\beta,
 ~
 \xi_1
  :=B_1\xi_\beta$
in value and $C^1$ norm, respectively.

The implementation returns coefficients with exact represented value
$\widehat{\bbeta}^{\sharp}$.  Their distance from the enclosed solution, and
the resulting value and $C^1$ errors, are bounded by
\begin{align*}
    \delta_\beta
    :=\operatorname{out}_{+}
      \left[
       \left(\sum_{a=1}^{L}
        \sup\left|[\widehat\beta_a]-\widehat\beta_a^{\sharp}\right|^2
       \right)^{1/2}
      \right],\qquad 
    \delta_0
    :=B_0
       \delta_\beta,
    \qquad 
    \delta_1
    :=B_1
       \delta_\beta.
\end{align*}
\paragraph{Passing to log ratios.}
Suppose $\widehat r^{\mathrm{ex}}$ has floor $c_{\mathrm{ex}}>0$ and
gradient bound $G_{\mathrm{ex}}$.  If the coefficient error leaves a positive
floor $c_{\mathrm{fl}}$, the log-ratio error is at most $\delta_\ell$, where
\begin{align*}
    c_{\mathrm{fl}}
    :=c_{\mathrm{ex}}
       -\delta_0>0,\qquad
    \delta_\ell
    :=\max\left\{
      \frac{\delta_0}
           {c_{\mathrm{fl}}},
      \frac{\delta_1}
           {c_{\mathrm{fl}}}
      +\frac{G_{\mathrm{ex}}
              \delta_0}
             {c_{\mathrm{ex}}c_{\mathrm{fl}}}
      \right\}.
\end{align*}
For the input error, use the ideal fit's floor and gradient bound:
\begin{align*}
 c_{\mathrm{ideal}}
 &:=c_{G,r}^{R,e}-\epsilon_{G,r,0}^{R,e,p}>0,
 \quad G_{\mathrm{ideal}}
 :=B_1 B_{\widehat\beta},
 \notag\\
 c_{\mathrm{io}}
 &:=\min\{c_{\mathrm{ideal}},c_{\mathrm{ex}}\}>0,
 \label{eq:arb-input-log-floors}\\
 \xi_\ell
 &:=\max\left\{
   \frac{\xi_0}
        {c_{\mathrm{io}}},
   \frac{\xi_1}{c_{\mathrm{io}}}
   +\frac{G_{\mathrm{ideal}}
           \xi_0}
          {c_{\mathrm{io}}^{2}}
 \right\}.
\end{align*}
The same decomposition as in~\eqref{eq:log-ratio-gradient-decomposition} gives $\|\log\widehat r^{\mathrm{ex}}
      -\log\widehat r\|_{C^1}
 \le\xi_\ell$.
Thus $\xi_\ell$ bounds the change from ideal to represented inputs, while
$\delta_\ell$ bounds the subsequent numerical solve.  The statistical bounds
allow the required floors and gradient envelope to be chosen as
\begin{equation}
\begin{gathered}
 0<\lambda_*
   \le\lambda_{G,R,p}-\epsilon_{G,R,p}-\xi_G,\\
 0<c_{\mathrm{ex}}
   \le c_{\mathrm{ideal}}
      -\xi_0,
 \qquad
 G_{\mathrm{ex}}
   \ge G_{\mathrm{ideal}}
      +\xi_1.
\end{gathered}
 \label{eq:arb-sharp-solve-consistency-conditions}
\end{equation}
Both floors in~\eqref{eq:arb-sharp-solve-consistency-conditions} must be
positive, and $G_{\mathrm{ex}}$ must be finite.

\paragraph{Full-cube positivity.}
Let $\widehat r^{\sharp}$ be the exact polynomial induced by the represented
coefficients.  Beginning with $[0,1]^{d_R}$, evaluate its natural interval
extension $[\widehat r^{\sharp}](B)$ on a box $B$.  A box is accepted
when its outward lower endpoint is positive, rejected when its outward upper
endpoint is nonpositive, and otherwise bisected through the midpoint of a
widest coordinate.  If every leaf is accepted before the fixed box and
depth caps, finite covering and interval inclusion give
\begin{equation*}
    \widehat r^{\sharp}(u_R)
    \ge\min_{B\ \mathrm{accepted}}
       \operatorname{out}_{-}
       [\widehat r^{\sharp}](B)>0
    \quad(u_R\in[0,1]^{d_R}).
\end{equation*}
If a box remains unresolved at either cap, the estimator returns $\bot$.

\paragraph{Finite-query conditional CDF and density.}
Let $\mathcal Q=\{u^{(1),\sharp},\ldots,u^{(N),\sharp}\}$ be the accepted
calibration queries, including multiplicities, with $N=N_{\mathrm{cal}}^\sharp$.
Choose a dyadic trim level $\eta\in(0,1/2)$ before sampling.  The interval
calculation uses $\eta$ and $1-\eta$ exactly.  For
$\varphi_a(t)=\sqrt{2a+1}P_a(2t-1)$, interval arithmetic evaluates the polynomial
antiderivative
\begin{equation*}
    J_0(t)=t,
    \qquad
    J_a(t)=
      \frac{P_{a+1}(2t-1)-P_{a-1}(2t-1)}{2\sqrt{2a+1}}
      \quad(a\ge1),
\end{equation*}
which gives the integrals without a quadrature approximation.  Within the
next displays, $u=(w,u_j)\in\mathcal Q$ denotes an exact represented query;
we omit its $\sharp$ superscript.  For a fixed coordinate $j$ and environment
$e$, define the partial integral $A$ and normalizer $Z$ by
\begin{align*}
    A
    &:=\int_\eta^{u_j}
       \widehat r^{\sharp}(w,t)\,\dif t,
    &
    Z
    &:=\int_\eta^{1-\eta}
       \widehat r^{\sharp}(w,t)\,\dif t,
    \notag\\
    C_{j,e}^{\sharp}(u)
      &:=A/Z,
    &K_{j,e}^{\sharp}(u)
      &:=\widehat r^{\sharp}(u)/Z.
\end{align*}
The interval lower bounds for $Z$ and $K_{j,e}^\sharp$ must be positive.
For $k\ne j$, the CDF derivatives follow from the quotient rule:
\begin{equation*}
    \partial_k C_{j,e}^{\sharp}(u)
    =\frac{(\partial_k A)Z
           -A(\partial_k Z)}{Z^2},
    \qquad
    \partial_jC_{j,e}^{\sharp}(u)
      =K_{j,e}^{\sharp}(u).
\end{equation*}
Write $\check C_{j,e}$ and $\check K_{j,e}$ for the computed values, with
$\nabla\check C_{j,e}$ denoting the returned gradient.  Their discrepancies
from these exact references are
\begin{align}
    \delta_C
    &:=\max_{j,e}\max_{u\in\mathcal Q}
      \max\left\{
       \begin{aligned}
       &|\check C_{j,e}(u)
          -C_{j,e}^{\sharp}(u)|,\\[-1pt]
       &\|\nabla\check C_{j,e}(u)
             -\nabla C_{j,e}^{\sharp}(u)\|_2
       \end{aligned}
      \right\},
    \notag\\
    \delta_K
    &:=\max_{j,e}\max_{u\in\mathcal Q}
       |\check K_{j,e}(u)-K_{j,e}^{\sharp}(u)|.
       \label{eq:arb-querywise-cdf-errors}
\end{align}
Both maxima range over $j\in R$ and $e\in[m]$.  Interval evaluation gives outward
upper bounds for $\delta_C$ and $\delta_K$.

\paragraph{Identity and foliation scores.}
For each fixed $j$, let $c_e(u)$, $k_e(u)$ and $\mathbf g_e(u)$ be the
exact dyadic values of the returned CDF, density and gradient.  For $N>0$,
the exact empirical scores in~\eqref{eq:identity-score}--\eqref{eq:foliation-score}
are
\begin{align*}
    \widehat I_{j,e}
    &:=\frac1{N}
      \sum_{u\in\mathcal Q}
      \left[(c_e(u)-u_j)^2
            +\|\mathbf g_e(u)-\mathbf e_j\|_2^2\right],
\\
    \widehat F_{j,ef}
    &:=\frac1{N}
      \sum_{u\in\mathcal Q}
      \frac{\|\mathbf g_e(u)
       -(k_e(u)/k_f(u))
          \mathbf g_f(u)\|_2^2}
           {1+\|\mathbf g_e(u)\|_2^2}.
\end{align*}
As in~\eqref{eq:foliation-score}, the foliation score is normalized by the
gradient of its first environment.  Let $\check I_{j,e}$ and
$\check F_{j,ef}$ be the returned scores.  The additional error in evaluating
these averages is
\begin{align}
 \delta_s
 :={}
 \max\left\{
 \max_{\substack{j\in R\\e\in[m]}}
  \left|\iota(\check I_{j,e})
    -\widehat I_{j,e}\right|,
 \max_{\substack{j\in R\\1\le e<f\le m}}
  \left|\iota(\check F_{j,ef})
    -\widehat F_{j,ef}\right|
 \right\}.
    \label{eq:arb-score-arithmetic-error}
\end{align}
Its outward interval bound is added to the propagated CDF and density errors.

To transfer the result to the ideal queries $u^{(s)}$, the represented and
ideal trim decisions must agree:
\begin{equation}
 B_s^\sharp=B_s
 \quad(s=1,\ldots,n_{\mathrm{cal}}),
 \qquad N=N_{\mathrm{cal}},
 \label{eq:arb-acceptance-input-bridge}
\end{equation}
Pair the accepted queries in sample order, and let $\mathcal H$ contain the
exact identity and foliation integrands formed from $C^\sharp$ and $K^\sharp$.
Their query-input error is
\begin{equation}
 \xi_s
 :=\max_{h\in\mathcal H}
   \frac1{N_{\mathrm{cal}}}
   \sum_{s:B_s=1}
    |h(u_R^{(s),\sharp})-h(u_R^{(s)})|,
 \label{eq:arb-score-input-bridge}
\end{equation}
when $N_{\mathrm{cal}}>0$, and zero otherwise.  Coordinate enclosures and a
fixed Lipschitz bound for each $h$ suffice to bound $\xi_s$.

\paragraph{Certifying the accepted count.}
If, conditionally on the fitted chart, the ideal accepted count satisfies
$N_{\mathrm{cal}}\sim\operatorname{Bin}(n,\theta)$ with $\theta\ge\theta_0$, then for
$1\le k\le n$ monotonicity in $\theta$ and the beta identity give
\begin{align}
    \Pp(N_{\mathrm{cal}}<k)
    &\le I_{1-\theta_0}(n-k+1,k),
    &
    \Pp(N_{\mathrm{cal}}\ge k)
    &\ge I_{\theta_0}(k,n-k+1),
    \label{eq:arb-binomial-beta-tail}
\end{align}
where $I_x(a,b)$ is the regularized incomplete beta function.  Interval arithmetic provides an
outward upper endpoint for the first expression and an outward lower endpoint
for the second.  The cases $k=0$, $k>n$, and $\theta_0\in\{0,1\}$ are evaluated
directly.

\paragraph{Collecting the numerical conditions.}
Before inspecting the corresponding ratio or calibration sample, fix six
active-set bounds that hold uniformly over every evaluated environment and
basis index:
\begin{equation*}
\begin{gathered}
 \bar\epsilon_R^{\ell,\mathrm{num}},\qquad
 \bar\epsilon_R^{\ell,\mathrm{io}},\qquad
 \bar\epsilon_R^C,\qquad
 \bar\epsilon_R^K,\qquad
 \bar\epsilon_R^{s,\mathrm{num}},\qquad
 \bar\epsilon_R^{s,\mathrm{io}},
 \qquad
 \bar\epsilon_R^K\le\bar\epsilon_R^C.
\end{gathered}
 \label{eq:fixed-numerical-bounds}
\end{equation*}
The numerical condition requires, for every evaluated index,
\begin{equation*}
\begin{gathered}
 \delta_\ell
 \le\bar\epsilon_R^{\ell,\mathrm{num}},\qquad
 \delta_C
 \le\bar\epsilon_R^C, \qquad
 \delta_K
 \le\bar\epsilon_R^K,\qquad
 \delta_s
 \le\bar\epsilon_R^{s,\mathrm{num}}.
\end{gathered}
\end{equation*}
Define $\mathcal E_{\mathrm{io}}$ by
\eqref{eq:arb-input-coordinate-bridge},
\eqref{eq:arb-acceptance-input-bridge}, and
\begin{equation*}
 \xi_\ell
 \le\bar\epsilon_R^{\ell,\mathrm{io}},\qquad
 \xi_s
 \le\bar\epsilon_R^{s,\mathrm{io}}.
\end{equation*}

Let $\mathcal E_{\mathrm{num}}$ collect all numerical validity conditions
above, over every active set and query.  The algorithm proceeds with an
active-set update only after each required interval meets its bound; an
unresolved comparison returns $\bot$.

\begin{remark}[Finite-query score enclosure]
The interval checks certify the represented calculation at the finite query
set $\mathcal Q$.  The event $\mathcal E_{\mathrm{io}}$ connects this
calculation to the ideal statistical estimator.
\end{remark}

\subsection{Adaptive peeling}
\label{sec:adaptive-simultaneous-event}

We now turn the score bounds into a sequence of sink decisions.
The active set is selected by earlier scores, using the same calibration sample.
A bound for one fixed set would not justify applying it to a set selected
from those data.  We therefore control all relevant active sets simultaneously,
so the bound covers whichever path is chosen.
Deleting a sink leaves each remaining node together with all its ancestors;
these are the ancestor-closed sets used below.  For the true DAG, let
$\an_{\cG}(j)$ denote the strict ancestors of $j$ and define
\begin{equation*}
    \mathcal R_{\cG}
    :=\left\{
      R\subseteq[d]:
      R\ne\varnothing,\ 
      \bigcup_{j\in R}\an_{\cG}(j)\subseteq R
    \right\},
    \qquad
    \mathcal R_{\mathrm{all}}
    :=2^{[d]}\setminus\{\varnothing\}.
    \label{eq:active-set-families}
\end{equation*}
We control the fitted ratios and scores simultaneously over
$\mathcal R_{\cG}$, using the shared ratio and calibration samples.
The resulting event covers whichever peeling path is selected.
Counting all nonempty subsets in $\mathcal R_{\mathrm{all}}$ gives bounds
that do not require knowing the DAG.

For $R\in\mathcal R_{\cG}$, write
$L_{R,p}=\binom{d_R+p}{p}$.  This active set contributes $L_{R,p}^2$ ordered
Gram entries and $mL_{R,p}$ intervention-moment coordinates.  Their
DAG-independent upper counts are
\begin{align*}
    \overline M_G
    :=\sum_{r=1}^d
       \binom dr\binom{r+p}{p}^{\!2}, \qquad
    \overline M_b
    :=m\sum_{r=1}^d
       \binom dr\binom{r+p}{p}.
\end{align*}
These quantities count scalar concentration inequalities.

For calibration, let
$m_{1j}:=\sum_{e=1}^m\sigma_{ej},
    ~
    m_{0j}:=m-m_{1j}.$

At node $j$, there are $m_{0j}$ identity integrands and
$\binom{m_{1j}}2$ unordered foliation integrands.  Hence
\begin{align}
    M_{\mathrm{cal}}
    &:=
      \sum_{R\in\mathcal R_{\cG}}
      \sum_{j\in R}
      \left[m_{0j}+\binom{m_{1j}}2\right], \qquad
    \overline M_{\mathrm{cal}}
    :=
      2^{d-1}\sum_{j=1}^d
      \left[m_{0j}+\binom{m_{1j}}2\right].
    \label{eq:global-calibration-count}
\end{align}
Each node belongs to exactly $2^{d-1}$ nonempty subsets, which gives
\eqref{eq:global-calibration-count}.  Replacing the bracket by
$m+\binom m2$ yields a signature-independent upper bound.

\begin{definition}[Failure-probability allocation]
\label{def:failure-probability-allocation}
Choose positive numbers
\begin{equation*}
    \delta_{\mathrm{ch}}
    +\delta_G+\delta_b+\delta_{\mathrm{cal}}+\delta_{\mathrm{gr}}
    \le\delta<1.
    \label{eq:failure-probability-allocation}
\end{equation*}
The five terms control target-signature recovery, factual Gram entries,
intervention moments, sink-score calibration, and graph-score calibration,
respectively.
\end{definition}

Instantiate Theorem~\ref{thm:explicit-stage1} with
$\delta=\delta_{\mathrm{ch}}$ and define the chart event:
\begin{equation*}
 \mathcal E_{\mathrm{ch}}
 :=\left\{
  \|\widehat{\bmu}-\bmu\|_2\le\epsilon_\mu,
  \ \|\widehat{\bSigma}_X-\bSigmaX\|_{\op}\le\epsilon_\Sigma,
  \ \|\widehat{\mathbf B}_e-\mathbf B_e\|_{\op}
       \le\epsilon_{B,e}\ \text{for every }e
 \right\}\in\mathcal F_{\mathrm{ch}}.
 \label{eq:chart-event-defined}
\end{equation*}
Thus $\Pp(\mathcal E_{\mathrm{ch}})\ge1-\delta_{\mathrm{ch}}$.
On this event, \eqref{eq:stage1-separation-conditions} aligns the residual chart
and target signatures up to one signed permutation.  The population envelopes,
query-density condition, and interval bounds are then verified directly; the
algorithm proceeds exactly when they hold.

\begin{proposition}[Uniform ratio bound over active sets]
\label{prop:global-two-sample-event}
Condition on the fitted chart and suppose $\mathcal E_{\mathrm{ch}}$ holds.
Assume the
Gram floors, projection tails, ratio-density floors, and chart-leakage bounds
hold for every
$(R,e)\in\mathcal R_{\cG}\times[m]$.  Let
$n_0^{\mathrm{rat}}$ and $n_e^{\mathrm{rat}}$ be the independent factual and
environment-$e$ ratio-training counts.  Define the population moments
\begin{align*}
    \mathbf G_R
    &:=\E_0[
        \boldsymbol\psi_{R,p}(\widetilde{\mathbf U}_R)
        \boldsymbol\psi_{R,p}(\widetilde{\mathbf U}_R)^\top],
    &\mathbf b_e^R
    &:=\E_e[\boldsymbol\psi_{R,p}(\widetilde{\mathbf V}_R)],
    \\
    \bbeta_e^{R,\circ}
    &:=\mathbf G_R^{-1}\mathbf b_e^R,
    &r_e^{R,\circ}
    &:=(\bbeta_e^{R,\circ})^\top\boldsymbol\psi_{R,p}.
\end{align*}
Assumption~\ref{ass:two-sample-legendre} supplies the one-sided bounds
\begin{align*}
    \lambda_{\min}(\mathbf G_R)
      &\ge\underline\lambda_{G,R,p}>0,
\\
    \|r_e^{R,\circ}-\widetilde r_e^R\|_{C^k}
      &\le\overline A_{G,k}^{R,e}(p),
      \qquad k\in\{0,1\},
\\
    \inf_{u_R}\widetilde r_e^R(u_R)
      &\ge\underline c_{G,r}^{R,e}>0.
\end{align*}
For the fixed degree $p$, abbreviate the feature bounds, Gram floor,
projection tails, and density floor as
\[
 B_{0,R}:=B_{0,R,p},\quad
 B_{1,R}:=B_{1,R,p},\quad
 \lambda_R:=\underline\lambda_{G,R,p},\quad
 A_{k,R,e}:=\overline A_{G,k}^{R,e}(p),\quad
 a_{R,e}:=\underline c_{G,r}^{R,e}.
\]
The ratio error follows in three steps.  First, concentration controls the
Gram matrix and intervention moment:
\begin{align}
 g_R&:=B_{0,R}^2
       \sqrt{\frac{2\log(2\overline M_G/\delta_G)}{n_0^{\mathrm{rat}}}},
       \label{eq:global-gram-radius}\\
 b_{R,e}&:=B_{0,R}
       \sqrt{\frac{2\log(2\overline M_b/\delta_b)}{n_e^{\mathrm{rat}}}}.
       \label{eq:global-moment-radius}
\end{align}
Second, if $g_R<\lambda_R$, the linear solve gives a coefficient radius,
which yields a ratio-value radius and a remaining positive density floor:
\begin{align}
 r_{\beta,R,e}
   &:=\frac{b_{R,e}+g_R B_{0,R}/\lambda_R}{\lambda_R-g_R},
       \label{eq:global-coefficient-radius}\\
 r_{0,R,e}&:=A_{0,R,e}+B_{0,R}r_{\beta,R,e},
       \label{eq:global-ratio-c0}\\
 c_{R,e}&:=a_{R,e}-r_{0,R,e}.
       \notag
\end{align}
These bounds hold simultaneously with conditional probability at least
$1-\delta_G-\delta_b$ by Theorem~\ref{thm:two-sample-legendre-ratio}.

Third, for $c_{R,e}>0$, pass to log ratios and add chart error:
\begin{align}
 e_{R,e}^{\mathrm{fit}}
 &:=\max\left\{
    \frac{r_{0,R,e}}{c_{R,e}},\quad
    \frac{A_{1,R,e}+B_{1,R}r_{\beta,R,e}}{c_{R,e}}
    +\frac{(A_{1,R,e}+B_{1,R}B_{0,R}/\lambda_R)r_{0,R,e}}
           {a_{R,e}c_{R,e}}
   \right\}\notag\\
 &\qquad+C_{\mathrm{leak}}(R,k(R))
             \epsilon_q(k(R)),
       \label{eq:global-log-ratio-statistical-error}\\
 e_{R,e}^{\ell}
 &:=e_{R,e}^{\mathrm{fit}}
      +\bar\epsilon_R^{\ell,\mathrm{io}}
      +\bar\epsilon_R^{\ell,\mathrm{num}}.
       \notag
\end{align}
The first radius includes sampling, projection, and chart error.
The total radius also includes input representation and numerical evaluation.
Let $\mathcal E_{\mathrm{rat}}\in\mathcal F_{\mathrm{fit}}$ collect these
inequalities over every indexed active set:
\begin{align*}
 \mathcal E_{G,R}
 &:={}
 \left\{
   \|\widehat{\mathbf G}_R-\mathbf G_R\|_{\op}
       \le g_R,\quad
    \lambda_{\min}(\widehat{\mathbf G}_R)
       \ge\underline\lambda_{G,R,p}-g_R
 \right\},
 \qquad R\in\mathcal R_{\cG},
\\
 \mathcal E_{b,R,e}
 &:={}
 \left\{
   \|\widehat{\mathbf b}_e^R-\mathbf b_e^R\|_2
       \le b_{R,e},\quad
    \|\widehat{\bbeta}_e^R
        -\bbeta_e^{R,\circ}\|_2
       \le r_{\beta,R,e},
 \right.\notag\\[-0.25em]
 &\hspace{9em}\left.
   \|\log\widehat r_e^R-\log r_e^R\|_{C^1}
       \le e_{R,e}^{\mathrm{fit}}
 \right\},
 \quad (R,e)\in\mathcal R_{\cG}\times[m],
\\
 \mathcal E_{\mathrm{rat}}
 &:={}
 \bigcap_{R\in\mathcal R_{\cG}}\mathcal E_{G,R}
 \cap
 \bigcap_{(R,e)\in\mathcal R_{\cG}\times[m]}\mathcal E_{b,R,e}.
\end{align*}
Conditionally on $\mathcal E_{\mathrm{ch}}$,
$\Pp(\mathcal E_{\mathrm{rat}}\mid\mathcal F_{\mathrm{ch}})
 \ge1-\delta_G-\delta_b$.  Section~\ref{sec:arb-certificate} controls input
representation through $\mathcal E_{\mathrm{io}}$ and interval arithmetic
through $\mathcal E_{\mathrm{num}}$; together they extend
$e_{R,e}^{\mathrm{fit}}$ to the total ratio error $e_{R,e}^{\ell}$.
\end{proposition}

\begin{proof}
For every active set and ordered Gram coordinate, apply the entrywise Hoeffding
calculation in
\eqref{eq:two-sample-gram-entry-event} with common log factor
$\log(2\overline M_G/\delta_G)$.  The number of entries is at most
$\overline M_G$, so their union bound costs at most $\delta_G$.  Taking the
Frobenius norm separately at each active set gives
\eqref{eq:global-gram-radius}.  Repeating the coordinatewise argument for all
intervention moments costs at most $\delta_b$ and gives
\eqref{eq:global-moment-radius}.  Both union bounds remain valid under
dependence among the reused factual Gram matrices and environment moments.

For each $(R,e)$, Weyl's inequality gives the empirical Gram floor
$\underline\lambda_{G,R,p}-g_R>0$.  The exact normal-equation subtraction
\eqref{eq:two-sample-coefficient-identity} then gives
\eqref{eq:global-coefficient-radius}.  The feature envelopes and projection
tails give the ratio-value radius in~\eqref{eq:global-ratio-c0}.
Corollary~\ref{cor:legendre-log-ratio} gives
\eqref{eq:global-log-ratio-statistical-error}.
For a fixed $(R,e)$, write $r=r_e^R$ and
$\widetilde r=\widetilde r_e^R$ for the population ratios in
the true and fitted charts.  Let $\widehat r$ be the ideal fitted polynomial,
$r^{\mathrm{ex}}$ the exact solve on represented moments, and $r^\sharp$
the represented polynomial.  On $\mathcal E_{\mathrm{io}}\cap
\mathcal E_{\mathrm{num}}$, the error is bounded by four terms:
\begin{align}
 \|\log r^\sharp-\log r\|_{C^1}
 &\le \|\log r^\sharp-\log r^{\mathrm{ex}}\|_{C^1}
      +\|\log r^{\mathrm{ex}}-\log\widehat r\|_{C^1}\notag\\
 &\quad+\|\log\widehat r-\log\widetilde r\|_{C^1}
      +\|\log\widetilde r-\log r\|_{C^1}\notag\\
 &\le\bar\epsilon_R^{\ell,\mathrm{num}}
      +\bar\epsilon_R^{\ell,\mathrm{io}}
      +e_{R,e}^{\mathrm{fit}}
      =e_{R,e}^{\ell}.
 \label{eq:global-log-ratio-leakage-triangle}
\end{align}
The first two terms are controlled by the numerical and representation bounds
in Section~\ref{sec:arb-certificate}.
The last two combine the ratio fit with Assumption~\ref{ass:leakage}.
\end{proof}

Peeling requires non-sink responses to remain visible on the queried inner
cube.  Let $\pi_R^\eta$ be uniform probability measure on $\cU_R$.
We average the full population CDF scores under this law; the error from
truncating CDF integration is already included in the approximation bound.
Thus query restriction changes where a score is averaged, while CDF truncation
changes the function being estimated.  Define the population scores on this cube by
\begin{align}
    I_{j,e}^R(\eta)
    &:=\pi_R^\eta\!\left[
       (C_{j,e}^R-u_j)^2
       +\|\nabla C_{j,e}^R-\mathbf e_j\|_2^2
      \right],
    \notag\\
    F_{j,ef}^R(\eta)
    &:=\pi_R^\eta\!\left[
      \frac{\|\nabla C_{j,e}^R
       -(K_{j,e}^R/K_{j,f}^R)\nabla C_{j,f}^R\|_2^2}
           {1+\|\nabla C_{j,e}^R\|_2^2}
      \right],
    \notag\\
    s_j^R(\eta)
    &:=\max\left\{
       \max_{e:\sigma_{ej}=0}I_{j,e}^R(\eta),
       \max_{e<f:\sigma_{ej}=\sigma_{fj}=1}
          F_{j,ef}^R(\eta)
      \right\}.
    \label{eq:trimmed-population-sink-score}
\end{align}
Empty maxima equal zero.  The inner-cube margin is
\begin{equation}
    s_j^R(\eta)=0
      \quad\text{for every true sink},\qquad
    s_j^R(\eta)
      \ge\Delta_{\mathrm{sink},R}^{\eta}>0
      \quad\text{for every non-sink}.
    \label{eq:trimmed-sink-margin}
\end{equation}
This separation holds uniformly at the selected trim level $\eta$.

\begin{proposition}[Uniform sink-score calibration]
\label{prop:global-calibration-event}
Condition on $\mathcal F_{\mathrm{fit}}$ and the preceding chart and ratio
events.  Let
$\widetilde{\mathbf U}_1,\ldots,
  \widetilde{\mathbf U}_{n_{\mathrm{cal}}}$
be independent factual queries in the fitted residual chart.  A single
full-dimensional acceptance rule supplies every active-set projection:
  \begin{align*}
      B_s
        :=\ind\{\widetilde{\mathbf U}_s\in\cU_{[d]}\},
      \qquad
      N_{\mathrm{cal}}
        :=\sum_{s=1}^{n_{\mathrm{cal}}}B_s,\qquad
      \widehat\pi_R
        :=\frac1{N_{\mathrm{cal}}}
          \sum_{s:B_s=1}
          \delta_{\widetilde{\mathbf U}_{s,R}} ~(N_{\mathrm{cal}} > 0).
  \end{align*}
For $N_{\mathrm{cal}}=0$, define the statistical event as the whole sample
space because the algorithm abstains before scoring.
On $\mathcal E_{\mathrm{io}}$,
$N_{\mathrm{cal}}^\sharp=N_{\mathrm{cal}}$.  Let
$\widetilde\pi_{[d]}$ be the conditional law of
$\widetilde{\mathbf U}$ given membership in $\cU_{[d]}$, and define
the active-set query law by projection,
\begin{equation*}
    \widetilde\pi_R
      :=(\mathrm{pr}_R)_\#\widetilde\pi_{[d]}.
    \label{eq:projected-learned-query-law}
\end{equation*}
Normalized Lebesgue measure on $\cU_{[d]}$ is a product measure, so its
$R$-projection is exactly $\pi_R^\eta$.

Suppose the full estimated-chart factual density obeys
\begin{equation}
    \|\widetilde p_{0,[d]}-1\|_{\infty;\cU_{[d]}}
      \le\delta_{\pi,d}<1.
    \label{eq:learned-query-density-error}
\end{equation}
Then total variation contracts under every coordinate projection, and hence
\begin{equation}
    \TV(\widetilde\pi_R,\pi_R^\eta)
    \le
    \TV(\widetilde\pi_{[d]},\pi_{[d]}^\eta)
    \le\frac{\delta_{\pi,d}}{1-\delta_{\pi,d}}
    =:\omega_d
    \label{eq:conditional-query-tv}
\end{equation}
simultaneously for every $R\subseteq[d]$.
For coupled transport one may take
$\delta_{\pi,d}=\Delta_{0,0}$ from
\eqref{eq:general-marginal-density-errors}; for block-local transport one may
use the corresponding Jacobian-determinant error on the full chart.
Here the leakage bound is instantiated at $R=[d]$.

Let $B_{\mathrm{score},R}$ and $C_{\mathrm{score},R}$ be the constants from
Proposition~\ref{prop:score-stability}; $e_R^C$ and $e_R^K$ are the two
propagated errors in
\eqref{eq:active-total-cdf-error}--\eqref{eq:active-querywise-density-error}.
Assume for every
$R\in\mathcal R_{\cG}$ that
\begin{equation*}
    n_R^\eta>0,\qquad
    \left.E_0\right|_R<\frac{n_R^\eta}{2},\qquad
    e_R^C\le1,\qquad
    e_R^K\le\frac{k_{-,R}}2,
    \label{eq:global-score-stability-bounds}
\end{equation*}
with all numerical bounds fixed before $\mathcal D_{\mathrm{cal}}$ is observed.
For $N_{\mathrm{cal}}>0$, group the approximation, representation, calibration,
and query-transport contributions as
\begin{align}
    r_R^{\mathrm{det}}
    &:=C_{\mathrm{score},R}e_R^C
      +\bar\epsilon_R^{s,\mathrm{num}}
      +\bar\epsilon_R^{s,\mathrm{io}}
      +B_{\mathrm{score},R}\omega_d,
    \notag\\
    r_R^{\mathrm{cal}}
    &:=
      B_{\mathrm{score},R}
      \sqrt{
       \frac{\log(2\max\{1,\overline M_{\mathrm{cal}}\}/
                         \delta_{\mathrm{cal}})}
            {2N_{\mathrm{cal}}}
      },
    \label{eq:global-calibration-radius}\\
    e_R^s
    &:=r_R^{\mathrm{det}}+r_R^{\mathrm{cal}}.
    \notag
\end{align}
For $a\in\mathcal J_R$, let $h_{R,a}^{\mathrm{fit}}$ be the corresponding
exact identity or foliation integrand formed from the represented polynomial
$\widehat r_e^{R,\sharp}$ through its exact truncated CDF and density.
The chart and ratio samples determine these functions and their input and
numerical bounds before calibration.  Conditional on
$\mathcal F_{\mathrm{fit}}$, the fits satisfying those bounds form a fixed family.
The calibration event requires each
sample average to be close to its expectation:
\begin{equation}
\begin{split}
 \mathcal E_{\mathrm{cal}}
 &:={}
 \{N_{\mathrm{cal}}=0\}\\
 &\quad\cup\left\{
  N_{\mathrm{cal}}>0,\quad
  \left|
   (\widehat\pi_R
     -\widetilde\pi_R)
     [h_{R,a}^{\mathrm{fit}}]
  \right|
  \le r_R^{\mathrm{cal}}
  \quad
  \substack{
   \text{for every }R\in\mathcal R_{\cG}\text{ satisfying the ratio-stage}\\
   \text{input and numerical bounds, and }a\in\mathcal J_R
  }
 \right\}.
\end{split}
    \label{eq:calibration-event-defined}
\end{equation}
Then
$\Pp(\mathcal E_{\mathrm{cal}}\mid\mathcal F_{\mathrm{fit}})
\ge1-\delta_{\mathrm{cal}}$.  Moreover, on
$\mathcal E_{\mathrm{cal}}$, whenever both the representation and numerical
conditions hold for a required active set $R$, simultaneously for every $j\in R$,
\begin{equation}
    \left|
      \check s_j^R
      -s_j^R(\eta)
    \right|
    \le e_R^s.
    \label{eq:global-score-error}
\end{equation}
\end{proposition}

\begin{proof}
Put $v_d:=(1-2\eta)^d$ and let
$p_{\mathrm{acc},d}:=\int_{\cU_{[d]}}
 \widetilde p_{0,[d]}(u)\,\dif u$.
Equation \ref{eq:learned-query-density-error} gives
\begin{equation*}
    |p_{\mathrm{acc},d}-v_d|\le v_d\delta_{\pi,d},
    \qquad
    p_{\mathrm{acc},d}\ge v_d(1-\delta_{\pi,d})>0.
    \label{eq:learned-query-mass-condition}
\end{equation*}
The corresponding conditional density is
$\widetilde p_{0,[d]}/p_{\mathrm{acc},d}$, whereas the full inner-cube uniform density is
$1/v_d$.
Therefore,
\begin{align*}
    \int_{\cU_{[d]}}
      \left|
       \frac{\widetilde p_{0,[d]}}{p_{\mathrm{acc},d}}-\frac1{v_d}
      \right|\dif u
    &=
      \frac1{v_dp_{\mathrm{acc},d}}
      \int_{\cU_{[d]}}
       |v_d\widetilde p_{0,[d]}-p_{\mathrm{acc},d}|\,\dif u \notag\\
    &\le
      \frac{v_d^2\delta_{\pi,d}
            +v_d|v_d-p_{\mathrm{acc},d}|}
           {v_dp_{\mathrm{acc},d}}
      \le\frac{2\delta_{\pi,d}}{1-\delta_{\pi,d}}.
\end{align*}
Dividing by two proves the full-dimensional total-variation bound.  Applying
the data processing inequality to the measurable map $\mathrm{pr}_R$ gives
the first inequality in~\eqref{eq:conditional-query-tv}.  Since every score
integrand lies in $[0,B_{\mathrm{score},R}]$, changing the projected query law
costs at most $B_{\mathrm{score},R}\omega_d$.

Conditionally on $N_{\mathrm{cal}}=n>0$, the $n$ accepted full vectors are
i.i.d. from $\widetilde\pi_{[d]}$; their $R$-projections are therefore
i.i.d. from $\widetilde\pi_R$.  Hoeffding's inequality applies
with the observed denominator $n$.  Union-bound it over the deterministic
family of at most $\overline M_{\mathrm{cal}}$ scalar integrands and then
average over the binomial count $N_{\mathrm{cal}}$.  On
$N_{\mathrm{cal}}=0$ the event holds by definition and the estimator
abstains.  This proves the radius in~\eqref{eq:global-calibration-radius}
and the probability claim for~\eqref{eq:calibration-event-defined} while
retaining the randomness of the accepted count.

On $\mathcal E_{\mathrm{cal}}$, fix an active set whose representation and
numerical bounds hold.  For one component score, let $h$ be its population
integrand and $\widehat h=h_{R,a}^{\mathrm{fit}}$ the exact integrand from the
represented polynomial.  Substituting the returned
CDF, density, and gradient values into the score formula gives the exact
integrand $\check h$.  Its exact empirical average is $\widehat s$, and its
numerical evaluation is the returned score $\check s$.
For this calculation only, use $P,\widetilde P,P_n,P_n^\sharp$ for the
uniform, learned, empirical, and represented query measures, respectively.
With $\widehat s=P_n^\sharp[\check h]$, adding and subtracting the corresponding averages gives
\begin{align*}
 |\check s-P[h]|
 &\le |\check s-\widehat s|
       +P_n^\sharp[|\check h-\widehat h|]
       +|(P_n^\sharp-P_n)[\widehat h]|\notag\\
 &\quad+|(P_n-\widetilde P)[\widehat h]|
       +|\widetilde P[\widehat h-h]|
       +|(\widetilde P-P)[h]|\notag\\
 &\le\bar\epsilon_R^{s,\mathrm{num}}
       +\bar\epsilon_R^{s,\mathrm{io}}
       +r_R^{\mathrm{cal}}
       +C_{\mathrm{score},R}e_R^C
       +B_{\mathrm{score},R}\omega_d
       =e_R^s.
\end{align*}
The first two terms cover score evaluation and numerical CDF error;
the third covers input representation.
Their bounds are given in
\eqref{eq:arb-score-arithmetic-error},
\eqref{eq:querywise-integrand-numerical-stability}, and
\eqref{eq:arb-score-input-bridge}.
Conditional Hoeffding controls the fourth term.
Score stability~\eqref{eq:score-integrand-stability} and the query-law
bound~\eqref{eq:conditional-query-tv} control the last two.
Finally, $|\max_a x_a-\max_a y_a|\le\max_a|x_a-y_a|$
transfers this componentwise bound to~\eqref{eq:global-score-error}.
\end{proof}

Combine the three random events with the two verified error conditions:
\begin{equation*}
    \mathcal E_{\mathrm{stat}}
    :=\mathcal E_{\mathrm{ch}}
      \cap\mathcal E_{\mathrm{rat}}
      \cap\mathcal E_{\mathrm{cal}},
    \qquad
    \mathcal E_{\mathrm{peel}}
    :=\mathcal E_{\mathrm{stat}}
      \cap\mathcal E_{\mathrm{io}}
      \cap\mathcal E_{\mathrm{num}}.
    \label{eq:complete-peeling-events}
\end{equation*}
The probability budget applies to $\mathcal E_{\mathrm{stat}}$.
$\mathcal E_{\mathrm{io}}$ and $\mathcal E_{\mathrm{num}}$ verify the stated
representation and numerical bounds before a score is used.

\begin{theorem}[Exact sink decisions under simultaneous control]
\label{prop:selective-peeling}
Suppose the chart and target-signature conditions recover the residual chart up
to one signed permutation.  On $\mathcal E_{\mathrm{peel}}$,
$N_{\mathrm{cal}}^\sharp=N_{\mathrm{cal}}$.  A zero count leads directly to
abstention.  For a positive count and active set $R$, let
$t_R\ge0$ be the sink tolerance and let $\Delta_{\mathrm{rej},R}\ge0$ be the
    rejection gap.  Define the upper- and lower-confidence-bound sets
\begin{align*}
    \widehat{\mathcal S}_R^{\mathrm{pass}}
    &:=\left\{
       j\in R:
       \check s_j^R
       +e_R^s\le t_R
      \right\},
\\
    \widehat{\mathcal S}_R^{\mathrm{reject}}
    &:=\left\{
       j\in R:
       \max\{0,\check s_j^R
                  -e_R^s\}
       >t_R+\Delta_{\mathrm{rej},R}
      \right\}.
\end{align*}
Coordinates outside both sets are unresolved.
Assume, for every active set $R\in\mathcal R_{\cG}$,
\begin{equation}
    2e_R^s\le t_R,
    \qquad
    t_R+\Delta_{\mathrm{rej},R}+2e_R^s
      <\Delta_{\mathrm{sink},R}^{\eta}.
    \label{eq:code-aligned-sink-separation}
\end{equation}
Then the pass set is the set of true sinks of $\cG[R]$, and the reject set is
its complement; together they partition $R$.

Starting from $R_0=[d]$, the recursion updates the active set only after the
sample-count, error, and separation conditions pass; otherwise it abstains.
Each update removes one true sink, so $d$ updates complete the peeling order.
\end{theorem}

\begin{proof}
At an iteration whose representation and numerical conditions hold,
$\mathcal E_{\mathrm{stat}}$ and
\eqref{eq:global-score-error} imply that a true sink has population score zero,
so $\check s_j^R
      +e_R^s
    \le2e_R^s\le t_R$.
Thus every true sink passes.  For a non-sink,
\begin{align*}
    \max\{0,\check s_j^R
                 -e_R^s\}
    &\ge
      \Delta_{\mathrm{sink},R}^{\eta}
      -2e_R^s
      >t_R+\Delta_{\mathrm{rej},R},
\end{align*}
so every non-sink is rejected.  This proves the exact partition.

It remains to check that the adaptive path stays within the sets covered
by the simultaneous event.  Initially, $R_0=[d]$ is ancestor-closed.
At step $t$, the exact partition selects a true sink $j_t$ of $\cG[R_t]$.
Deleting this sink preserves ancestor-closure, so the same event already
covers $R_{t+1}=R_t\setminus\{j_t\}$ whenever it is nonempty.
The chart alignment stays fixed, and each selected node has a targeting
environment because its signature is nonzero.
Induction therefore gives $d$ correct deletions and $R_d=\varnothing$.
If a required condition fails earlier, the procedure abstains before deletion.
\end{proof}

\begin{corollary}[Peeling error probability and calibration count]
\label{cor:adaptive-peeling-probability}
Under the independent channel splits and stated failure-probability allocation,
\begin{equation}
    \Pp(\text{the algorithm returns an incorrect peeling decision})
    \le
    \delta_{\mathrm{ch}}+\delta_G+\delta_b+\delta_{\mathrm{cal}}.
    \label{eq:adaptive-selective-probability}
\end{equation}
Let
\begin{align*}
    L_{\mathrm{cal}}
    :=\log\!\left(
       \frac{2\max\{1,\overline M_{\mathrm{cal}}\}}
            {\delta_{\mathrm{cal}}}
      \right),\qquad
    \tau_R
    :=\min\!\left\{
       \frac{t_R}{2},
       \frac{\Delta_{\mathrm{sink},R}^{\eta}
             -t_R-\Delta_{\mathrm{rej},R}}{2}
      \right\}-r_R^{\mathrm{det}}.
\end{align*}
The model class, sample sizes, probability allocation, and fixed numerical bounds
determine $r_R^{\mathrm{det}}$, $\tau_R$, and all thresholds before sampling.
The observed accepted count enters only through $r_R^{\mathrm{cal}}$.
For $\tau_R>0$, define the active-set threshold and its DAG-independent upper
bound:
\begin{align*}
    n_\star^{\cG}
    &:=1+\left\lfloor
       \max_{R\in\mathcal R_{\cG}}
       \frac{B_{\mathrm{score},R}^2L_{\mathrm{cal}}}
            {2\tau_R^2}
      \right\rfloor,
    &
    \overline n_\star
    &:=1+\left\lfloor
       \max_{R\in\mathcal R_{\mathrm{all}}}
       \frac{B_{\mathrm{score},R}^2L_{\mathrm{cal}}}
            {2\tau_R^2}
      \right\rfloor,
    \notag\\
    \underline p_{\mathrm{acc}}
    &:=v_d(1-\delta_{\pi,d}),
    &&n_\star^{\cG}\le\overline n_\star.
\end{align*}
The first maximum ranges over active sets; the computable second maximum ranges
over all nonempty subsets.  If the stated error conditions hold on
$\mathcal E_{\mathrm{stat}}\cap
 \{N_{\mathrm{cal}}\ge\overline n_\star\}$, then correct complete peeling has
probability at least
\begin{equation}
    1-\delta_{\mathrm{ch}}-\delta_G-\delta_b-\delta_{\mathrm{cal}}
      -\overline T_{\mathrm{bin}},
    \label{eq:adaptive-complete-success-probability}
\end{equation}
where the binomial lower-tail bound is
\begin{equation*}
 \overline T_{\mathrm{bin}}
 :=\ind\{\overline n_\star>n_{\mathrm{cal}}\}
 +\ind\{1\le\overline n_\star\le n_{\mathrm{cal}}\}
   \sum_{k=0}^{\overline n_\star-1}
      \binom{n_{\mathrm{cal}}}{k}
      \underline p_{\mathrm{acc}}^k
      (1-\underline p_{\mathrm{acc}})^{n_{\mathrm{cal}}-k}.
 \label{eq:graph-free-binomial-tail}
\end{equation*}
Its certified value is the outward upper interval endpoint in
\eqref{eq:arb-binomial-beta-tail}.
\end{corollary}

\begin{proof}
The event definitions and the tower property give
\begin{align}
    \Pp(\mathcal E_{\mathrm{stat}}^{\mathrm c})
    &\le\Pp(\mathcal E_{\mathrm{ch}}^{\mathrm c})
    +\E\!\left[
       \ind_{\mathcal E_{\mathrm{ch}}}
       \Pp(\mathcal E_{\mathrm{rat}}^{\mathrm c}
             \mid\mathcal F_{\mathrm{ch}})
      \right]
    +\E\!\left[
       \ind_{\mathcal E_{\mathrm{ch}}\cap\mathcal E_{\mathrm{rat}}}
       \Pp(\mathcal E_{\mathrm{cal}}^{\mathrm c}
             \mid\mathcal F_{\mathrm{fit}})
      \right]\notag\\
    &\le\delta_{\mathrm{ch}}+\delta_G+\delta_b
          +\delta_{\mathrm{cal}}.
    \label{eq:adaptive-tower-bound}
\end{align}
On $\mathcal E_{\mathrm{stat}}$, the rule verifies the representation and
numerical conditions before deletion.  Therefore an incorrect returned
deletion lies in $\mathcal E_{\mathrm{stat}}^{\mathrm c}$, proving
\eqref{eq:adaptive-selective-probability}.

If $N_{\mathrm{cal}}\ge\overline n_\star\ge n_\star^{\cG}$, then for every
active set $R$,
\begin{align*}
    r_R^{\mathrm{cal}}
    &=B_{\mathrm{score},R}
      \sqrt{\frac{L_{\mathrm{cal}}}{2N_{\mathrm{cal}}}}
      <\tau_R,
    \\
    e_R^s
    &=r_R^{\mathrm{det}}+r_R^{\mathrm{cal}}
      <\min\!\left\{
       \frac{t_R}{2},
       \frac{\Delta_{\mathrm{sink},R}^{\eta}
             -t_R-\Delta_{\mathrm{rej},R}}{2}
      \right\}.
\end{align*}
This is stronger than both conditions in
\eqref{eq:code-aligned-sink-separation}.

Conditionally on $\mathcal F_{\mathrm{fit}}$,
$N_{\mathrm{cal}}\sim
 \operatorname{Bin}(n_{\mathrm{cal}},p_{\mathrm{acc},d})$.  On the chart
density condition,
$p_{\mathrm{acc},d}\ge\underline p_{\mathrm{acc}}$, and binomial lower tails
are nonincreasing in their success probability.  Hence, almost surely,
$\ind_{\mathcal E_{\mathrm{ch}}}
    \Pp(N_{\mathrm{cal}}<\overline n_\star
          \mid\mathcal F_{\mathrm{fit}})
    \le\ind_{\mathcal E_{\mathrm{ch}}}\overline T_{\mathrm{bin}}$.
Taking expectations and combining this with
\eqref{eq:adaptive-tower-bound} proves the unconditional complete-peeling bound
\eqref{eq:adaptive-complete-success-probability}.
\end{proof}

\subsection{DAG recovery from fresh samples}
\label{sec:independent-graph-recovery}

Peeling recovers a coordinate map $Y$ for the causal variables, up to
componentwise monotone transformations.  Its inverse $H=Y^{-1}$ reconstructs
each node's noise from its own value and the values of its direct parents.
As shown in~\eqref{eq:edge-recovery}, the off-diagonal derivative
$\partial_{y_j}H_i$ vanishes for a non-parent and is nonzero somewhere for a
direct parent.  Squaring and averaging this derivative avoids cancellation
between positive and negative values; the edge margin makes its magnitude
detectable under the query law.
The next proposition bounds the effect of estimating $Y$ on this inverse
derivative, after which fresh queries estimate the edge scores.

\begin{proposition}[Deterministic inverse-Jacobian perturbation]
\label{prop:deterministic-graph}
Let $\Omega_Y$ be the fixed common latent domain and suppose
$Y,\widehat Y:\Omega_Y\to\R^d$ are injective $C^1$ maps onto their
images.  Suppose the assembled Jacobian obeys
\begin{equation}
    \inf_{u\in\Omega_Y}\sigma_{\min}(\mathrm DY(u))\ge\mu_Y>0,
    \qquad
    \sup_{u\in\Omega_Y}
      \norm{\mathrm D\widehat Y(u)-\mathrm DY(u)}_{\op}
    \le\epsilon_{\mathrm{Jac}}<\mu_Y/2.
    \label{eq:jacobian-error}
\end{equation}
Then $\mathrm D\widehat Y(u)$ is invertible for every $u\in\Omega_Y$.  Writing
$H:=Y^{-1}$ and $\widehat H:=\widehat Y^{-1}$ on the respective images, the
inverse function theorem gives
\begin{equation*}
    \mathrm DH(Y(u))=[\mathrm DY(u)]^{-1},
    \qquad
    \mathrm D\widehat H(\widehat Y(u))
      =[\mathrm D\widehat Y(u)]^{-1}.
    \label{eq:inverse-jacobian-evaluation-points}
\end{equation*}
Moreover,
\begin{equation}
    \sup_{u\in\Omega_Y}
    \norm{\mathrm D\widehat H(\widehat Y(u))-\mathrm DH(Y(u))}_{\op}
    \le
    \frac{\epsilon_{\mathrm{Jac}}}
         {\mu_Y(\mu_Y-\epsilon_{\mathrm{Jac}})}
    =:\epsilon_{\mathrm{inv}}.
    \label{eq:inverse-jacobian-error}
\end{equation}
For any probability law $\nu$ on $\Omega_Y$, define
$\Delta_{\mathrm{edge}}(\nu)
 :=\min_{j\to i}
   \|[\mathrm D H(Y(\cdot))]_{ij}\|_{L^2(\nu)}.$
   
If an estimated root-mean-square edge score approximates all corresponding
$L^2(\nu)$ scores within $\epsilon_{\mathrm{gr}}$ and
$3\epsilon_{\mathrm{gr}}<\Delta_{\mathrm{edge}}(\nu)$, thresholding at
$2\epsilon_{\mathrm{gr}}$ recovers the exact DAG.
\end{proposition}

\begin{proof}
Weyl's inequality gives
$\sigma_{\min}(\mathrm D\widehat Y)
 \ge\mu_Y-\epsilon_{\mathrm{Jac}}>0$.  At each fixed $u$, the resolvent identity
\begin{equation*}
    (\mathrm D\widehat Y)^{-1}-(\mathrm DY)^{-1}
    =(\mathrm D\widehat Y)^{-1}
      (\mathrm DY-\mathrm D\widehat Y)(\mathrm DY)^{-1}
\end{equation*}
and submultiplicativity give
\begin{align*}
 \|[\mathrm D\widehat Y(u)]^{-1}-[\mathrm DY(u)]^{-1}\|_{\op}
 &\le\|[\mathrm D\widehat Y(u)]^{-1}\|_{\op}
      \|\mathrm D\widehat Y(u)-\mathrm DY(u)\|_{\op}
      \|[\mathrm DY(u)]^{-1}\|_{\op}\notag\\
 &\le(\mu_Y-\epsilon_{\mathrm{Jac}})^{-1}
      \epsilon_{\mathrm{Jac}}\mu_Y^{-1}.
\end{align*}
Taking the supremum proves~\eqref{eq:inverse-jacobian-error}.  Nonedges have
population score zero
and estimated score at most $\epsilon_{\mathrm{gr}}$; edges have estimated
score at least
$\Delta_{\mathrm{edge}}(\nu)-\epsilon_{\mathrm{gr}}
 >2\epsilon_{\mathrm{gr}}$.
\end{proof}

The general estimator completes the inverse-Jacobian construction with fresh
graph queries.  Appendix~\ref{app:finite-sample} defines the atomic estimator
using direct moments, and Appendix~\ref{app:fs-evidence} reports its numerical
evaluation.  Both estimators first recover a sink order and then identify
direct edges.

After peeling fixes the coordinate map, the graph step draws fresh queries
from a finite product grid.  Its error has three sources: map estimation,
numerical evaluation, and finite query sampling.  The graph step uses the
remaining failure budget $\delta_{\mathrm{gr}}$.

Let $\mathcal F_{\mathrm{pre}}$ denote the sigma-field generated by all chart,
ratio, calibration, and peeling quantities.  Conditional on
$\mathcal F_{\mathrm{pre}}$, the population map $Y$, its fitted counterpart
$\widehat Y$, and the dyadic product-grid query design are fixed.  Write
$H=Y^{-1}$ and $\widehat H=\widehat Y^{-1}$ on their respective images.
For $i\ne j$, define the population and fitted inverse-Jacobian
fields
\begin{equation*}
 g_{ij}(u):=\bigl|[\mathrm DH(Y(u))]_{ij}\bigr|,
 \qquad
 \widehat g_{ij}(u)
 :=\bigl|[\mathrm D\widehat H(\widehat Y(u))]_{ij}\bigr|,
 \label{eq:general-graph-score-fields}
\end{equation*}

\begin{assumption}[Dyadic product-grid approximation]
\label{ass:general-graph-query}
For every correct state after peeling, conditionally on $\mathcal F_{\mathrm{pre}}$,
\begin{equation*}
 \mathcal Q_{\mathrm{gr}}=\prod_{k=1}^d\mathcal Q_{\mathrm{gr},k}
 \subseteq\Omega_Y,
 \qquad
 \pi_{\mathrm{gr}}
 =\bigotimes_{k=1}^d\Unif(\mathcal Q_{\mathrm{gr},k}),
 \label{eq:general-product-grid-law}
\end{equation*}
where every grid point is dyadic and the grid is
$\mathcal F_{\mathrm{pre}}$-measurable.  Uniformly over the probit--linear class and
all correct states after peeling,
\begin{equation*}
 \max_{i\ne j}\left|
   \pi_{\mathrm{gr}}[g_{ij}^2]-\pi_Y[g_{ij}^2]
 \right|
 \le\tau_{\mathrm{gr}}<\bigl(\Delta_{\mathrm{edge}}^{\pi}\bigr)^2.
 \label{eq:general-dyadic-quadrature-error}
\end{equation*}
Define $\Delta_{\mathrm{edge}}^{\mathrm{gr}}
 :=\sqrt{\bigl(\Delta_{\mathrm{edge}}^{\pi}\bigr)^2-\tau_{\mathrm{gr}}}>0.$
Graph recovery uses fresh fair bits independent of all fitted samples.
For a coordinate grid of size $L_k$, it draws
$b_k=\lceil\log_2L_k\rceil$ bits, interprets them as an integer, rejects an
integer at least $L_k$, and repeats; accepted coordinate is therefore
exactly uniform on $\mathcal Q_{\mathrm{gr},k}$.
\end{assumption}

\begin{assumption}[Inverse-Jacobian graph stability]
\label{ass:general-graph-stability}
For every correct state after peeling, $Y$ and $\widehat Y$ are injective on
$\Omega_Y$ and satisfy \eqref{eq:jacobian-error} with
$\epsilon_{\mathrm{Jac}}<\mu_Y/2$.  Let $\epsilon_{\mathrm{inv}}$ be the resulting
inverse-Jacobian error in \eqref{eq:inverse-jacobian-error}.  Outward
evaluation produces values $\widehat g_{ij}^{\mathrm{num}}$ satisfying
\begin{equation*}
 \max_{i\ne j}\sup_{u\in\mathcal Q_{\mathrm{gr}}}
 \left|\widehat g_{ij}^{\mathrm{num}}(u)-\widehat g_{ij}(u)\right|
 \le\epsilon_{\mathrm{gr,num}}.
 \label{eq:general-numerical-graph-error}
\end{equation*}
A fixed constant $B_{\mathrm{gr}}$ bounds both $g_{ij}$ and
$\widehat g_{ij}^{\mathrm{num}}$ on the query grid.  Set
$\epsilon_{\mathrm{det}}:=\epsilon_{\mathrm{inv}}+\epsilon_{\mathrm{gr,num}}$
and $s_{ij}:=\|g_{ij}\|_{L^2(\pi_{\mathrm{gr}})}$.  Assumptions
\ref{ass:margins} and~\ref{ass:general-graph-query} imply
$s_{ij}=0$ for nonedges and
$s_{ij}\ge\Delta_{\mathrm{edge}}^{\mathrm{gr}}$ for edges.
\end{assumption}

\begin{lemma}[Independent graph-score event]
\label{lem:general-independent-graph-event}
Let $Q_1,\ldots,Q_{n_{\mathrm{gr}}}$ be conditionally independent draws from
$\pi_{\mathrm{gr}}$, generated after peeling fixes the coordinate map, and set
\begin{equation*}
 \widehat s_{ij}
 :=\left\{\frac1{n_{\mathrm{gr}}}
       \sum_{t=1}^{n_{\mathrm{gr}}}
       \widehat g_{ij}^{\mathrm{num}}(Q_t)^2\right\}^{1/2}.
 \label{eq:general-empirical-graph-score}
\end{equation*}
Under Assumption~\ref{ass:general-graph-stability}, the deterministic
inverse-map and outward-evaluation bounds give
\begin{equation}
 \max_{i\ne j}\sup_{u\in\mathcal Q_{\mathrm{gr}}}
 |\widehat g_{ij}^{\mathrm{num}}(u)-g_{ij}(u)|\le\epsilon_{\mathrm{det}}.
 \label{eq:general-deterministic-graph-error}
\end{equation}
With $M_{\mathrm{gr}}:=\max\{d(d-1),1\}$, define
$r_{\mathrm{gr}}
 :=B_{\mathrm{gr}}^2
  \sqrt{{\log(2M_{\mathrm{gr}}/\delta_{\mathrm{gr}})} / {2n_{\mathrm{gr}}}},
~~
 \epsilon_{\mathrm{gr}}:=\epsilon_{\mathrm{det}}+\sqrt{r_{\mathrm{gr}}}.$

Then, conditionally on $\mathcal F_{\mathrm{pre}}$,
\begin{equation*}
 \mathcal E_{\mathrm{gr}}
 :=\left\{
   \max_{i\ne j}|\widehat s_{ij}-s_{ij}|\le\epsilon_{\mathrm{gr}}
 \right\},
 \qquad
 \Pp\!\left(
   \mathcal E_{\mathrm{gr}}^c
   \;\middle|\;\mathcal F_{\mathrm{pre}}
 \right)
 \le\delta_{\mathrm{gr}}.
 \label{eq:general-graph-event-probability}
\end{equation*}
If
$3\epsilon_{\mathrm{gr}}<\Delta_{\mathrm{edge}}^{\mathrm{gr}}$, thresholding
$\widehat s_{ij}$ at $2\epsilon_{\mathrm{gr}}$ identifies $j\to i$, hence
entry $(j,i)$ of the adjacency matrix, on this event.
\end{lemma}

\begin{proof}
Conditional Hoeffding and a union bound over the $M_{\mathrm{gr}}$ ordered pairs
give, with conditional probability at least $1-\delta_{\mathrm{gr}}$,
\begin{equation*}
 \max_{i\ne j}\left|
  \frac1{n_{\mathrm{gr}}}\sum_{t=1}^{n_{\mathrm{gr}}}g_{ij}(Q_t)^2-s_{ij}^2
 \right|\le r_{\mathrm{gr}}.
 \label{eq:general-graph-squared-score-event}
\end{equation*}
The inequality $|\sqrt{x}-\sqrt{y}|\le\sqrt{|x-y|}$ converts this to an
$L^2$-score error of at most $\sqrt{r_{\mathrm{gr}}}$.  The reverse triangle
inequality for empirical $L^2$ norms and
\eqref{eq:general-deterministic-graph-error} add at most
$\epsilon_{\mathrm{det}}$.  Nonedges are therefore below
$\epsilon_{\mathrm{gr}}$, whereas every edge is above
$\Delta_{\mathrm{edge}}^{\mathrm{gr}}-\epsilon_{\mathrm{gr}}>2\epsilon_{\mathrm{gr}}$.
\end{proof}

Define the selective graph output
$\widehat{\mathbf A}_{\mathrm{out}}\in
\{\bot\}\sqcup\{0,1\}^{d\times d}$ as follows.  Any abstention in the chart,
ratio, calibration, or peeling steps, or any failed graph-query conditioning
or numerical condition, returns $\bot$.  Otherwise threshold
$\widehat s_{ij}$ at $2\epsilon_{\mathrm{gr}}$ and place that decision in
$\widehat{\mathbf A}_{\mathrm{out},ji}$; return the resulting adjacency
when it is acyclic and $\bot$ otherwise.  Let $\mathcal E_{\mathrm{complete}}$ be the intersection of
$\mathcal E_{\mathrm{stat}}$ and all sample-count, envelope, representation,
numerical, and separation conditions in
Theorem~\ref{prop:selective-peeling}.

\begin{theorem}[Finite-sample graph recovery with abstention]
\label{thm:controlled-graph-final}
Let $\mathfrak m_\star$ satisfy the following four groups of conditions:
\begin{enumerate}[label=(\roman*),leftmargin=*,itemsep=1pt,topsep=2pt]
\item population identification and signal regularity in Assumptions
\ref{ass:population-interface}, \ref{ass:excitation},
\ref{ass:ratio-smooth}, and \ref{ass:margins};
\item approximation and estimation control in Assumptions
\ref{ass:explicit-mgf}, \ref{ass:two-sample-legendre}, and \ref{ass:leakage};
\item the graph-query conditions in Assumptions
\ref{ass:general-graph-query} and \ref{ass:general-graph-stability}, using the
independent samples in \eqref{eq:four-way-sample-groups}; and
\item the chart, score, peeling, and edge separations in
\eqref{eq:stage1-separation-conditions}, \eqref{eq:trimmed-sink-margin},
\eqref{eq:code-aligned-sink-separation}, and
$3\epsilon_{\mathrm{gr}}<\Delta_{\mathrm{edge}}^{\mathrm{gr}}$, together with
the numerical enclosures in \Cref{sec:arb-certificate}.
\end{enumerate}
Let $\mathbf A_\star$ be the DAG of $\mathfrak m_\star$.  Then the total output
$\widehat{\mathbf A}_{\mathrm{out}}
\in\{\bot\}\sqcup\{0,1\}^{d\times d}$ satisfies
\begin{align}
 \Pp\!\left(
 \widehat{\mathbf A}_{\mathrm{out}}
   \in\{\mathbf A_\star,\bot\}
 \right)
 &\geq1-
 \left(
  \delta_{\mathrm{ch}}+\delta_G+\delta_b
  +\delta_{\mathrm{cal}}+\delta_{\mathrm{gr}}
 \right) \notag\\
 &\geq1-\delta.
 \label{eq:controlled-graph-final-bound}
\end{align}
On $\mathcal E_{\mathrm{complete}}\cap\mathcal E_{\mathrm{gr}}$, the output is
$\mathbf A_\star$.
\end{theorem}

\begin{proof}
The chart, ratio, and calibration sigma-fields are nested in split order.
Proposition~\ref{prop:global-two-sample-event},
Proposition~\ref{prop:global-calibration-event}, and the indicator-weighted
tower argument in Corollary~\ref{cor:adaptive-peeling-probability} bound
$\mathcal E_{\mathrm{stat}}^{\mathrm{c}}$ by the first four allocations.  On
$\mathcal E_{\mathrm{stat}}$, a failed representation or numerical condition
returns $\bot$; whenever the procedure continues,
Theorem~\ref{prop:selective-peeling} permits only true-sink deletions and
determines the correct coordinate map after peeling.

Conditional on that state, the fair-bit sampler in
Assumption~\ref{ass:general-graph-query} gives the exact product-grid law.
Proposition~\ref{prop:deterministic-graph} and
Lemma~\ref{lem:general-independent-graph-event} recover every directed edge on
$\mathcal E_{\mathrm{gr}}$, whose conditional failure probability is at most
$\delta_{\mathrm{gr}}$.  Thus a wrong returned graph requires either failure of
$\mathcal E_{\mathrm{stat}}$ or failure of the graph event after a correct
peeling state.  Conditional expectation bounds their combined probability
by the five failure allocations, proving
\eqref{eq:controlled-graph-final-bound}.
On $\mathcal E_{\mathrm{complete}}\cap\mathcal E_{\mathrm{gr}}$,
all required checks pass and the output is $\mathbf A_\star$.
\end{proof}

\section{Weak-response lower bound}
\label{sec:lower}

The upper guarantees require the response margin to dominate statistical and
numerical uncertainty.  The following two-point construction proves that this
dependence is intrinsic: it satisfies the probit--linear model with atomic
target signatures, fixed support, smooth mechanisms, uniform replacements,
and a known probit residual chart, so the lower bound holds even with oracle
access to the chart, signatures, and nuisance parameters, leaving response
strength as the sole unknown.

The design fixes sample sizes, environment labels, and data splits before
any observation is read.  Chart-environment rows are atomic factual-counterfactual pairs; ratio rows are the corresponding marginal
counterfactuals.  Let $\mathcal D_{\mathrm{rep}}$ denote the represented
split-labelled data.  An allowed
estimator is any Markov kernel
\begin{equation}
 K:\mathcal D_{\mathrm{rep}}\rightsquigarrow
   \{\bot\}\sqcup\{0,1\}^{2\times2},
 \label{eq:lower-estimator-kernel}
\end{equation}
including all parameter-independent algorithmic randomness.  Its input is
exactly $\mathcal D_{\mathrm{rep}}$; the response strength, population conditional
CDFs, population Jacobians, and graph remain latent.  The number of distinct
informative environment-two units is
\begin{equation}
 N_2:=n_2^{\mathrm{ch}}+n_2^{\mathrm{rat}}.
 \label{eq:lower-informative-count}
\end{equation}
Each physical unit contributes one independent likelihood factor.

Let $d=m=2$, $S_1=\{1\}$, and $S_2=\{2\}$.  For
$\abs{\upsilon}\le1/4$, define
\begin{equation*}
    F_1^\upsilon(u)=u_1,
    \qquad
    F_2^\upsilon(u)=u_2+\upsilon(2u_1-1)(u_2^2-u_2).
    \label{eq:lower-F}
\end{equation*}
Use uniform replacements on $(0,1)$ and decoder
\begin{equation}
    g_\upsilon(\mathbf z)
    =\Phi^{-1}((F^\upsilon)^{-1}(\mathbf z)).
    \label{eq:lower-decoder}
\end{equation}
Then the factual observation is
$\mathbf X=\Phi^{-1}(\mathbf U)$ for every $\upsilon$, and its residual chart is
$q(\mathbf x)=\Phi(\mathbf x)$, the probit-linear model with
$\mathbf A_{\mathrm{mix}}=\mathbf I_2$ and $\bmu=\mathbf 0$.

\begin{theorem}[Selective Le Cam tradeoff]
\label{thm:le-cam}
Fix $0<\upsilon\le1/4$ and let
\begin{equation*}
 \mathbf A_0=\begin{pmatrix}0&0\\0&0\end{pmatrix},
 \qquad
 \mathbf A_\upsilon=\begin{pmatrix}0&1\\0&0\end{pmatrix}.
 \label{eq:lower-adjacencies}
\end{equation*}
For $b\in\{0,\upsilon\}$, define the disjoint abstention, correct-return and wrong-return events
\begin{equation*}
 \mathcal B_b:=\{\widehat{\mathbf A}_{\mathrm{out}}=\bot\},\quad
 \mathcal C_b:=\{\widehat{\mathbf A}_{\mathrm{out}}=\mathbf A_b\},\quad
 \mathcal W_b:=\{\widehat{\mathbf A}_{\mathrm{out}}
                  \notin\{\mathbf A_b,\bot\}\}.
 \label{eq:lower-selective-events}
\end{equation*}
For every estimator of the form given in \eqref{eq:lower-estimator-kernel}, put
\begin{equation}
 V_{N_2,\upsilon}:=
 \frac{\upsilon\sqrt{N_2}}{6\sqrt{1-\upsilon^2}}.
 \label{eq:lower-tv-envelope}
\end{equation}
Then
\begin{equation}
 \sum_{b\in\{0,\upsilon\}}
 \left[\Pp_b(\mathcal B_b)+\Pp_b(\mathcal W_b)\right]
 \ge1-V_{N_2,\upsilon},
 \label{eq:lower-selective-sum}
\end{equation}
and in particular
\begin{equation}
    \max_{b\in\{0,\upsilon\}}
    \Pp_b(\widehat{\mathbf A}_{\mathrm{out}}\ne\mathbf A_b)
    \ge\frac{1-V_{N_2,\upsilon}}2.
    \label{eq:le-cam-bound}
\end{equation}
If $\max_b\Pp_b(\mathcal W_b)\le\delta_{\mathrm{s}}$, then
\begin{equation}
 \max_b\Pp_b(\mathcal B_b)
 \ge\left[\frac{1-V_{N_2,\upsilon}}2-\delta_{\mathrm{s}}\right]_+.
 \label{eq:lower-soundness-forces-abstention}
\end{equation}
Conversely, if $\max_b\Pp_b(\mathcal B_b)\le\alpha$, then
\begin{equation}
 \max_b\Pp_b(\mathcal W_b)
 \ge\left[\frac{1-V_{N_2,\upsilon}}2-\alpha\right]_+.
 \label{eq:lower-coverage-forces-error}
\end{equation}
All distinguishability, and hence the bound, depends exclusively on the $N_2$
environment-two units.  Selective abstention is therefore the mechanism that
reconciles sound output with weak response.
\end{theorem}

\begin{proof}
The derivative in the own-noise coordinate is
$\partial_{u_2}F_2^\upsilon
    =1+\upsilon(2u_1-1)(2u_2-1).$
Because $|(2u_1-1)(2u_2-1)|<1$ and $|\upsilon|\le1/4$,
$3/4<\partial_{u_2}F_2^\upsilon<5/4$.  Also
$F_2^\upsilon(u_1,0+)=0$ and $F_2^\upsilon(u_1,1-)=1$, so the scalar map is an
increasing diffeomorphism of $(0,1)$ onto itself.  Its parent derivative is
$\partial_{u_1}F_2^\upsilon=2\upsilon(u_2^2-u_2)$, 
which is identically zero only at $\upsilon=0$.  Thus the two graphs differ.

The decoder in~\eqref{eq:lower-decoder} cancels the structural map in the
factual channel: if $\mathbf Z=F^\upsilon(\mathbf U)$, then
\begin{equation*}
    \mathbf X=g_\upsilon(\mathbf Z)=\Phi^{-1}(\mathbf U),
    \qquad q(\mathbf X)=\Phi(\mathbf X)=\mathbf U,
    \label{eq:lower-factual-cancellation}
\end{equation*}
so the factual law $P_0$ is the same for both parameters.  In residual
coordinates, an environment-one atomic pair is
$(U_1,U_2;W_1,U_2)$ and is parameter free.  An environment-two atomic pair is
$(U_1,U_2;U_1,V_2)$, where
$F_2^\upsilon(U_1,V_2)=W_2$.

For environment $2$, the mixed map from residuals to intrinsic coordinates is
\begin{equation*}
    \mathsf T_2^\upsilon(u_1,u_2)
    =(u_1,F_2^\upsilon(u_1,u_2)),
    \qquad
    \det\mathrm D\mathsf T_2^\upsilon
    =\partial_{u_2}F_2^\upsilon.
    \label{eq:lower-mixed-map}
\end{equation*}
The source density in mixed coordinates is uniform because the replacement is
uniform.  The change-of-variables formula therefore gives
\begin{align*}
    \rho_\upsilon(u_1,u_2,v_2)
    =\det\mathrm D\mathsf T_2^\upsilon(u_1,v_2) 
    =1+\upsilon(2u_1-1)(2v_2-1),
\end{align*}
which is positive and integrates to one; the factual $u_2$ coordinate is an
independent uniform ancillary.  Thus this is the likelihood ratio of the full
atomic pair.  One complete pair contributes this single likelihood ratio.
Integrating out $u_2$ gives
the same ratio for the environment-two ratio marginal.

For the exact information calculation, put $x=2u_1-1$, $y=2v_2-1$,
and $t=\upsilon xy$.  Under one null environment-two pair, $x$ and $y$ are
independent uniform variables on $(-1,1)$ and the likelihood ratio is $1+t$.
Absolute convergence for $|t|\le1/4$ and vanishing odd moments give
\begin{equation*}
 D_\upsilon:=\KL(P_{2,\upsilon}^{\mathrm{pair}}
                    \Vert P_{2,0}^{\mathrm{pair}})
 =\sum_{k=1}^{\infty}
   \frac{\upsilon^{2k}}{(2k)(2k-1)(2k+1)^2}.
 \label{eq:lower-exact-kl}
\end{equation*}
Indeed, the even coefficient of order $2k$ in
$(1+t)\log(1+t)-t$ is $1/((2k)(2k-1))$, and
$\E[(xy)^{2k}]=(2k+1)^{-2}$.  Hence
\begin{equation*}
 \frac{\upsilon^2}{18}
 \le D_\upsilon
 \le\frac{\upsilon^2}{18(1-\upsilon^2)}
 \le\frac{8\upsilon^2}{135}.
 \label{eq:KL-bounds}
\end{equation*}
Integrating out the ancillary factual $u_2$ leaves the same likelihood ratio,
so one environment-two ratio marginal also contributes $D_\upsilon$.

The sample blocks form an independent product subexperiment.  Exactly the
$N_2$ distinct chart-pair or ratio units in
\eqref{eq:lower-informative-count} contribute information; all other block
laws agree.  Product additivity, followed by finite represented acquisition and every
parameter-independent randomized post-processing step, therefore gives by
data processing and Pinsker
\begin{align*}
 \TV(\Pp_\upsilon,\Pp_0)
 \le\sqrt{\frac{N_2D_\upsilon}{2}} 
 \le\frac{\upsilon\sqrt{N_2}}{6\sqrt{1-\upsilon^2}}
 =V_{N_2,\upsilon}.
\end{align*}

Because $\mathbf A_0\ne\mathbf A_\upsilon$, the correct-return events
$\mathcal C_0$ and $\mathcal C_\upsilon$ are disjoint.  The variational
definition of total variation yields
$\Pp_0(\mathcal C_0)\le
 \Pp_\upsilon(\mathcal C_0)+V_{N_2,\upsilon}$.
Adding $\Pp_\upsilon(\mathcal C_\upsilon)$ and using disjointness under
$\Pp_\upsilon$ bounds the sum of the two correct-return probabilities by
$1+V_{N_2,\upsilon}$.  Taking complements proves
\eqref{eq:lower-selective-sum}.  Averaging proves
\eqref{eq:le-cam-bound}; subtracting the two wrong-return probabilities or
the two abstention probabilities and averaging proves
\eqref{eq:lower-soundness-forces-abstention} and
\eqref{eq:lower-coverage-forces-error}, respectively.
\end{proof}

\begin{corollary}[Value-only CFP margin consequence]
\label{cor:margin-lower}
For $\upsilon\ne0$, node $1$ has child $2$, while environment $2$ targets node
$2$.  The conditional CDF of node $1$ is
\begin{equation*}
    C_{1,2}(u_1,u_2)
    =u_1+\upsilon(u_1^2-u_1)(2u_2-1).
    \label{eq:lower-cdf}
\end{equation*}
Consequently,
\begin{equation}
    \kappa_\upsilon:=\norm{C_{1,2}-u_1}_{L^2((0,1)^2)}
    =\frac{\abs{\upsilon}}{\sqrt{90}}.
    \label{eq:lower-margin}
\end{equation}
Thus any uniformly reliable exact-DAG theorem requires
$N_2\kappa_\upsilon^2$ to be bounded away from zero; this is the
value-only counterpart of the value-plus-gradient score.
\end{corollary}

\begin{proof}
The normalizer along $u_1$ is
\begin{align*}
    \mathcal N_{1,2}(u_2)
    &=\int_0^1\left[1+\upsilon(2t-1)(2u_2-1)\right]\dif t 
    =1+\upsilon(2u_2-1)\int_0^1(2t-1)\dif t=1.
    \label{eq:lower-normalizer}
\end{align*}
Thus $K_{1,2}=\rho_\upsilon$ and integrating the conditional density from zero
to $u_1$ gives
\begin{align*}
    C_{1,2}(u_1,u_2)
    &=\int_0^{u_1}\left[1+\upsilon(2t-1)(2u_2-1)\right]\dif t 
    =u_1+\upsilon(u_1^2-u_1)(2u_2-1).
\end{align*}
The squared $L^2$ deviation factorizes:
\begin{align*}
    \|C_{1,2}-u_1\|_{L^2}^2
    &=\upsilon^2\left[\int_0^1(u_1^2-u_1)^2\dif u_1\right]
      \left[\int_0^1(2u_2-1)^2\dif u_2\right] 
=\upsilon^2\left(\frac1{30}\right)\left(\frac13\right)
      =\frac{\upsilon^2}{90}.
\end{align*}
Taking the square root yields~\eqref{eq:lower-margin}; substituting
$\upsilon^2=90\kappa_\upsilon^2$ into~\eqref{eq:lower-tv-envelope} makes the
required $N_2\kappa_\upsilon^2$ scaling explicit.
\end{proof}

\begin{proposition}[Sink-score identity]
\label{prop:lower-score-correspondence}
Let $U_\eta\sim\Unif([\eta,1-\eta])$ and define
\begin{align*}
 M_{x,\eta}&:=\E[(2U_\eta-1)^2],\notag\\
 M_{a,\eta}&:=\E[(U_\eta^2-U_\eta)^2],\notag\\
 \Gamma_\eta
 &:=M_{a,\eta}M_{x,\eta}+(M_{x,\eta})^2+4M_{a,\eta}>0.
\end{align*}
At $R=\{1,2\}$, the population score in
\eqref{eq:trimmed-population-sink-score} is exactly $\Delta_\upsilon^{\mathrm{sink}}
 :=s_1^R(\eta)
 =\upsilon^2\Gamma_\eta.$

Consequently,
\begin{equation*}
 V_{N_2,\upsilon}
 =
  \sqrt{\frac{N_2\Delta_\upsilon^{\mathrm{sink}}}
 {36\Gamma_\eta
  (1-\Delta_\upsilon^{\mathrm{sink}}/\Gamma_\eta)}}.
 \label{eq:lower-score-tv}
\end{equation*}
Uniform nontrivial recovery on this score requires
$N_2\Delta_\upsilon^{\mathrm{sink}}=\Omega(1)$.
\end{proposition}

\begin{proof}
The identity residual and gradient residual are
\begin{align*}
 C_{1,2}-u_1
 &=\upsilon(u_1^2-u_1)(2u_2-1),\\
 \nabla C_{1,2}-\mathbf e_1
 &=\upsilon\bigl((2u_1-1)(2u_2-1),
                2(u_1^2-u_1)\bigr).
\end{align*}
Integrating their squared value and squared Euclidean norm under two
independent copies of $U_\eta$ yields the three terms in $\Gamma_\eta$.
Node $1$ has only this non-target identity requirement, so its target-only
foliation maximum is empty.  Substituting
$\upsilon^2=\Delta_\upsilon^{\mathrm{sink}}/\Gamma_\eta$ into
\eqref{eq:lower-tv-envelope} proves the displayed identity.
\end{proof}

\begin{remark}[Response-margin scaling]
Theorem~\ref{thm:le-cam} gives the value-only scaling
$1/\kappa_\upsilon^2$ and Proposition~\ref{prop:lower-score-correspondence}
gives the corresponding score requirement
$N_2\Delta_\upsilon^{\mathrm{sink}}=\Omega(1)$.
\end{remark}

\section{Robust selective recovery}
\label{sec:robust-selective}

A second, distributional selective estimator forms an MMD plausible set around
the observed channel laws, so a single channelwise radius
can absorb both distribution shift and noisy pairs.  Let
$\widetilde P_c$ be the actual observed channel law and suppose a fixed
ideal model $\mathfrak m_\star\in\mathfrak M_B$ satisfies a known channel
budget
\begin{equation}
    \norm{\muc_c(\widetilde P_c)-
          \muc_c(P_c^{\mathfrak m_\star})}_{\cH_c}
    \le b_c.
    \label{eq:corruption-budget}
\end{equation}
Let $a_c(\delta)$ be the sampling radius in
\eqref{eq:embedding-radius} associated with channel $c$, and set $r_c=b_c+a_c(\delta).$

\begin{definition}[Plausible model set and selective output]
\label{def:plausible}
Define
\begin{equation*}
    \widehat{\mathfrak M}=
    \left\{\mathfrak m\in\mathfrak M_B:
      \norm{\muc_c(P_c^{\mathfrak m})-\widehat{\muc}_c}_{\cH_c}\le r_c
      \text{ for every }c
    \right\}.
    \label{eq:plausible-set}
\end{equation*}
For a discrete target $\vartheta_{\mathrm{disc}}$ such as the DAG, output
\begin{equation}
    \widehat\vartheta_{\mathrm{FC}}=
    \begin{cases}
      v,&\{\vartheta_{\mathrm{disc}}(\mathfrak m):
          \mathfrak m\in\widehat{\mathfrak M}\}=\{v\},\\
      \bot,&\text{otherwise}.
    \end{cases}
    \label{eq:plausible-selective-rule}
\end{equation}
An empty plausible set therefore outputs $\bot$.  For a continuous quotient
target, replace singleton agreement by a fixed maximum diameter and output
the entire target confidence set.
\end{definition}

\begin{theorem}[Selective soundness and robust completeness]
\label{thm:robust-selective}
Suppose samples are i.i.d. from $\widetilde P_c$ in every channel and
\eqref{eq:corruption-budget} holds for $\mathfrak m_\star$.  Then, with probability at
least $1-\delta$:
\begin{enumerate}[label=(\roman*),leftmargin=*]
    \item $\mathfrak m_\star\in\widehat{\mathfrak M}$;
    \item every non-$\bot$ output in \eqref{eq:plausible-selective-rule} equals
    $\vartheta_{\mathrm{disc}}(\mathfrak m_\star)$;
    \item if every $\mathfrak m$ with
    $\vartheta_{\mathrm{disc}}(\mathfrak m)
    \ne\vartheta_{\mathrm{disc}}(\mathfrak m_\star)$ has at least one
    channel $c$ satisfying
    \begin{equation}
        \norm{\muc_c(P_c^{\mathfrak m})-
              \muc_c(P_c^{\mathfrak m_\star})}_{\cH_c}>2r_c,
        \label{eq:robust-separation}
    \end{equation}
    then the procedure returns the exact target.
\end{enumerate}
For an outer approximation
$\widetilde{\mathfrak M}\supseteq\widehat{\mathfrak M}$, soundness remains valid
when a return requires target unanimity over $\widetilde{\mathfrak M}$.  The
corresponding completeness guarantee follows when the outer approximation
satisfies the two-sided sandwich and witness conditions in
Theorem~\ref{thm:robust-outer-set}.
\end{theorem}

\begin{proof}
Apply Lemma~\ref{lem:embedding-concentration} to the observed laws
$\widetilde P_c$.  On
its simultaneous event,
\begin{align*}
    \norm{\widehat{\muc}_c-\muc_c(P_c^{\mathfrak m_\star})}_{\cH_c}
    &\le
      \norm{\widehat{\muc}_c-\muc_c(\widetilde P_c)}_{\cH_c}
      +\norm{\muc_c(\widetilde P_c)-
             \muc_c(P_c^{\mathfrak m_\star})}_{\cH_c}\\
    &\le a_c(\delta)+b_c=r_c.
\end{align*}
Thus $\mathfrak m_\star\in\widehat{\mathfrak M}$, proving (i).  If the plausible target set is a
singleton, it contains the true target and therefore equals it, proving (ii).
For any $\mathfrak m\in\widehat{\mathfrak M}$, the triangle inequality gives
\begin{equation*}
    \norm{\muc_c(P_c^{\mathfrak m})-
          \muc_c(P_c^{\mathfrak m_\star})}_{\cH_c}
    \le r_c+r_c=2r_c
\end{equation*}
for every channel.  Condition \eqref{eq:robust-separation} therefore excludes
all alternate targets, proving (iii).  Replacing the exact set by a superset
preserves soundness; completeness follows when the separation condition
excludes every alternate target.
\end{proof}

\subsection{Robustness across sample groups}
\label{sec:robust-sample-groups}

The distributional estimator also covers the sample groups used by the constructive
procedure and permits dependence between groups.  Let $\cC_{\mathrm{data}}$
index one factual chart group, two paired chart groups, three ratio groups, and
one calibration group.  Conditional on the sampling design, let
$Y_{c,1},\ldots,Y_{c,n_c}$ be i.i.d. from $Q_c$ within group $c$; the groups may
be dependent.  Let $\widehat{\muc}_c^{\mathrm{obs}}$ be the mean embedding
computed from the observed rows.  For the true model
$\mathfrak m_\star\in\mathfrak M_B$, assume that a fixed budget $b_c$ covers
both law shift and the discrepancy introduced by row corruption, acquisition,
and numerical evaluation:
\begin{equation}
 \norm{\muc_c(Q_c)-\muc_c(P_c^{\mathfrak m_\star})}_{\cH_c}
 +\norm{\widehat{\muc}_c^{\mathrm{obs}}
       -\frac1{n_c}\sum_i\varphi_c(Y_{c,i})}_{\cH_c}
 \le b_c .
 \label{eq:center-corruption-budgets}
\end{equation}
Proposition~\ref{prop:budgets} gives standard choices for the two terms.

For kernels with $\sup_x k_c(x,x)\le K_c$, choose
$\delta_c\in(0,1)$ with $\sum_c\delta_c\le\delta$ and define
\begin{equation}
 a_c:=\sqrt{\frac{K_c}{n_c}}
 +\sqrt{\frac{2K_c\log(1/\delta_c)}{n_c}},
 \qquad r_c:=a_c+b_c .
 \label{eq:center-group-radius}
\end{equation}

\begin{lemma}[Embedding error across sample groups]
\label{lem:center-bridge}
There is a simultaneous event $\mathcal E_{\mathrm{samp}}$ with
$\Pp(\mathcal E_{\mathrm{samp}})\ge1-\delta$ on which
\begin{equation}
 \norm{\widehat{\muc}_c^{\mathrm{obs}}
       -\muc_c(P_c^{\mathfrak m_\star})}_{\cH_c}
 \le r_c
 \quad\text{for every }c\in\cC_{\mathrm{data}}.
 \label{eq:center-bridge}
\end{equation}
\end{lemma}

\begin{proof}
For each group, bounded-kernel concentration gives empirical-embedding error
at most $a_c$ with probability $1-\delta_c$.  A union bound permits arbitrary
dependence between groups.  Adding \eqref{eq:center-corruption-budgets} gives
\eqref{eq:center-bridge}.
\end{proof}

For a nonnegative vector $\mathbf t$, define
\begin{equation*}
 \widehat{\mathfrak M}(\mathbf t)
 :=\left\{\mathfrak m\in\mathfrak M_B:
 \norm{\muc_c(P_c^{\mathfrak m})
       -\widehat{\muc}_c^{\mathrm{obs}}}_{\cH_c}
 \le t_c\ \text{for every }c\right\}.
 \label{eq:center-exact-set}
\end{equation*}
Fix an inflation vector $\boldsymbol\rho\ge\mathbf0$.  Let
$\mathcal E_{\mathrm{out}}$ denote successful construction of an outer set
$\widetilde{\mathfrak M}$ satisfying
\begin{equation}
 \widehat{\mathfrak M}(\mathbf r)
 \subseteq\widetilde{\mathfrak M}
 \subseteq\widehat{\mathfrak M}(\mathbf r+\boldsymbol\rho).
 \label{eq:center-outer-sandwich}
\end{equation}
The selective output is
\begin{equation*}
 \widehat{\mathbf A}_{\mathrm{rob}}
 :=\begin{cases}
 \mathbf A,
 &\mathcal E_{\mathrm{out}}\text{ holds and }
   \{\mathbf A(\mathfrak m):
      \mathfrak m\in\widetilde{\mathfrak M}\}=\{\mathbf A\},\\
 \bot,&\text{otherwise}.
 \end{cases}
 \label{eq:outer-set-output-rule}
\end{equation*}

\begin{theorem}[Robust graph recovery across sample groups]
\label{thm:robust-outer-set}
Let $\mathbf A_\star$ be the adjacency matrix of $\mathfrak m_\star$.  Then
\begin{equation}
 \Pp\{\widehat{\mathbf A}_{\mathrm{rob}}
       \in\{\mathbf A_\star,\bot\}\}\ge1-\delta.
 \label{eq:center-soundness}
\end{equation}
If every alternate graph is separated in at least one sample group,
\begin{equation}
 \mathbf A(\mathfrak m)\ne\mathbf A_\star
 \Longrightarrow
 \exists c:\quad
 \norm{\muc_c(P_c^{\mathfrak m})
       -\muc_c(P_c^{\mathfrak m_\star})}_{\cH_c}
 >2r_c+\rho_c,
 \label{eq:center-robust-separation}
\end{equation}
then $\widehat{\mathbf A}_{\mathrm{rob}}=\mathbf A_\star$ on
$\mathcal E_{\mathrm{samp}}\cap\mathcal E_{\mathrm{out}}$.  Consequently,
\begin{equation*}
 \Pp(\widehat{\mathbf A}_{\mathrm{rob}}=\mathbf A_\star)
 \ge1-\delta-
 \Pp(\mathcal E_{\mathrm{samp}}\cap
      \mathcal E_{\mathrm{out}}^c).
 \label{eq:center-completeness}
\end{equation*}
\end{theorem}

\begin{proof}
On $\mathcal E_{\mathrm{samp}}$, Lemma~\ref{lem:center-bridge} places
$\mathfrak m_\star$ in $\widehat{\mathfrak M}(\mathbf r)$.  The left
inclusion in \eqref{eq:center-outer-sandwich} therefore places its graph in the
outer set, so every returned label equals $\mathbf A_\star$.  This proves
\eqref{eq:center-soundness}.

For $\mathfrak m\in\widetilde{\mathfrak M}$, the right inclusion and triangle
inequality give
\[
 \norm{\muc_c(P_c^{\mathfrak m})
       -\muc_c(P_c^{\mathfrak m_\star})}_{\cH_c}
 \le2r_c+\rho_c
\]
for every sample group.  Condition~\eqref{eq:center-robust-separation} makes
$\mathbf A_\star$ the unique graph label on
$\mathcal E_{\mathrm{samp}}\cap\mathcal E_{\mathrm{out}}$, and the probability
bound follows.
\end{proof}

\begin{proposition}[Useful corruption budgets]
\label{prop:budgets}
Under \eqref{eq:kernel-bound}, write
$\mu_{\varphi}(P):=\E_P[\varphi(X)]\in\cH$ for the generic single-channel
kernel mean embedding.  Then:
\begin{enumerate}[label=(\alph*),leftmargin=*]
    \item If $Q=(1-\epsilon)P+\epsilon R$ is Huber contamination, then
    \begin{equation*}
        \norm{\mu_{\varphi}(Q)-\mu_{\varphi}(P)}_\cH
        \le2\epsilon\sqrt K.
        \label{eq:huber-budget}
    \end{equation*}
\item If at most $k$ of $n$ represented rows are replaced or swapped after the
    center sample is drawn, then the pathwise empirical-embedding displacement
    is at most
    \begin{equation*}
        \frac{2k\sqrt K}{n}.
        \label{eq:replacement-budget}
    \end{equation*}
    An atomic chart pair counts as one joint row.
    \item If $(X,\widetilde X)$ is a coupling of $P,Q$ and the feature map is
    $L_\varphi$-Lipschitz, then
    \begin{equation*}
        \norm{\mu_{\varphi}(Q)-\mu_{\varphi}(P)}_\cH
        \le L_\varphi\E[d_\calX(X,\widetilde X)].
        \label{eq:displacement-budget}
    \end{equation*}
\end{enumerate}
The bounds apply channelwise to pair swaps, measurement perturbations, or
other fixed corruptions whenever their coupling or contamination fraction
is known.
\end{proposition}

\begin{proof}
For (a),
$\mu_{\varphi}(Q)-\mu_{\varphi}(P)
=\epsilon(\mu_{\varphi}(R)-\mu_{\varphi}(P))$ and each mean embedding has norm at
most $\sqrt K$.  For (b), each replaced row changes the empirical embedding
by at most $2\sqrt K/n$.  For (c), Jensen's inequality gives
\begin{equation*}
    \norm{\E[\varphi(\widetilde X)-\varphi(X)]}_\cH
    \le\E\norm{\varphi(\widetilde X)-\varphi(X)}_\cH
    \le L_\varphi\E[d_\calX(X,\widetilde X)].
\end{equation*}
\end{proof}

\begin{corollary}[Detection of sufficiently separated misspecification]
\label{cor:misspec-detect}
On the sampling event, if for every $\mathfrak m\in\mathfrak M_B$ there is a
channel $c$ with
\begin{equation}
    \norm{\muc_c(\widetilde P_c)-\muc_c(P_c^{\mathfrak m})}_{\cH_c}
    >b_c+2a_c(\delta),
    \label{eq:misspec-gap}
\end{equation}
then $\widehat{\mathfrak M}=\varnothing$ and the rule outputs $\bot$.
\end{corollary}

\begin{proof}
For the channel supplied by \eqref{eq:misspec-gap},
\begin{align*}
    \norm{\widehat{\muc}_c-\muc_c(P_c^{\mathfrak m})}_{\cH_c}
    &\ge
    \norm{\muc_c(\widetilde P_c)-\muc_c(P_c^{\mathfrak m})}_{\cH_c}
    -\norm{\widehat{\muc}_c-\muc_c(\widetilde P_c)}_{\cH_c}\\
    &>b_c+a_c(\delta)=r_c.
\end{align*}
Thus $\widehat{\mathfrak M}=\varnothing$.
\end{proof}

\begin{proposition}[Undetectable misspecification forces abstention]
\label{prop:intersection-impossibility}
Let $\mathfrak m_0,\mathfrak m_1$ have different discrete targets.  Suppose
one full law $Q_{\mathrm{data}}$ of the complete represented data is
admissible in both fixed corruption worlds, with group marginals
$(\widetilde P_c)_c$ inside both budget balls:
\begin{equation*}
    \norm{\muc_c(\widetilde P_c)-
          \muc_c(P_c^{\mathfrak m_b})}_{\cH_c}\le b_c,
    \qquad b\in\{0,1\},\quad c=0,\ldots,m.
    \label{eq:ball-intersection}
\end{equation*}
The conditional Markov kernel for all algorithmic randomness is shared by the
two worlds.  Uniform soundness therefore requires abstention with high
probability under their common data law.  More precisely, if a randomized
procedure has probability at
most $\delta$ of a wrong non-$\bot$ output under each admissible world, then
\begin{equation}
    \Pp_{Q_{\mathrm{data}}}(\text{output }\bot)\ge1-2\delta.
    \label{eq:abstention-necessary}
\end{equation}
\end{proposition}

\begin{proof}
The complete input law and the conditional algorithmic kernel are the same in
both worlds.
Let $A_b$ be the event that the procedure outputs the target of
$\mathfrak m_b$, and let $A_o$ be
the event of any other non-$\bot$ output.  Soundness in world $0$ gives
$\Pp_{Q_{\mathrm{data}}}(A_1\cup A_o)\le\delta$; soundness in world $1$ gives
$\Pp_{Q_{\mathrm{data}}}(A_0\cup A_o)\le\delta$.  Hence the total probability of
returning a target is at most $2\delta$, proving
\eqref{eq:abstention-necessary}.
\end{proof}

When sample groups may be dependent, a common full-law construction requires
joint compatibility in addition to equality of the group marginals.
Under a product sampling design, a common tuple of group laws induces the
required $Q_{\mathrm{data}}$.

Corollary~\ref{cor:misspec-detect} and
Proposition~\ref{prop:intersection-impossibility} together characterize the
robustness boundary: separation from the model class is detectable, whereas a
corruption compatible with two legal targets requires selective abstention.

\paragraph{Two-node response-margin example.}
\label{sec:weak-response-illustration}

This two-node family makes the response threshold and robust radius concrete.
Define
\begin{equation}
 \mathcal V=\{0\}\cup
 [\upsilon_{\min},\upsilon_{\max}],
 \qquad
 \mathbf A(0)=\begin{pmatrix}0&0\\0&0\end{pmatrix},
 \quad
 \mathbf A(\upsilon)=\begin{pmatrix}0&1\\0&0\end{pmatrix}
 \quad(\upsilon>0).
 \label{eq:controlled-weak-class}
\end{equation}
The seven sample groups comprise one factual chart group, two paired chart
groups, three ratio groups, and one calibration group.  Each chart pair is one
joint observation.  Two groups have interaction mean $\upsilon/9$; the other
groups have mean zero.  For group $c$, use the kernel
\begin{equation*}
 k_c(x,y)=\psi_c(x)\psi_c(y)
 +\lambda\prod_{j=1}^{d_c}
   \frac{1+\min(x_j,y_j)}{2},
 \qquad
 K_c\geq1+\lambda,
 \label{eq:controlled-kernel}
\end{equation*}
where the interaction indices are fixed by the group definition.  The strictly
positive product-Brownian term is characteristic, while the scalar component
retains the response margin.  Use the radius $r_c=a_c+b_c$ from
\eqref{eq:center-group-radius}; Proposition~\ref{prop:budgets} supplies $b_c$ for
Huber contamination, row replacement, and bounded displacement.

The outer-set rule covers the continuous class in
\eqref{eq:controlled-weak-class}.  Outward distance intervals certify exclusion
from $\widehat{\mathfrak M}(\mathbf r)$ when their lower endpoint exceeds
$r_c^2$, and inclusion in
$\widehat{\mathfrak M}(\mathbf r+\boldsymbol\rho)$ when their upper endpoint is
below $(r_c+\rho_c)^2$.  A unique graph label yields a graph; ambiguity yields
$\bot$.  The response parameter remains latent.

Theorem~\ref{thm:robust-outer-set} gives
$\Pp\{\widehat{\mathbf A}_{\mathrm{rob}}
\in\{\mathbf A_\star,\bot\}\}\ge1-\delta$; with the response separation in
\eqref{eq:center-robust-separation}, it returns the true graph on
$\mathcal E_{\mathrm{samp}}\cap\mathcal E_{\mathrm{out}}$.

\section{Atomic finite-sample recovery}
\label{app:finite-sample}

This appendix turns population \CFP{} into a sound graph-or-abstention rule.
Chart recovery, simultaneous response intervals, sink peeling, and an
independent direct-parent query are covered by one common event; on that event,
every returned DAG is the true DAG.  Atomic interventions and an orthogonal
chart make each comparison a bounded-moment decision while preserving the
essential separation between marginal response and direct adjacency.  The
general fixed-support construction appears in
\Cref{sec:probit-linear-finite-sample}.

\subsection{Atomic finite-sample model and selective rule}
\label{app:fs-model}

Let $\mathbf U=(U_1,\ldots,U_d)^\top$ have independent $\Unif(0,1)$
coordinates and let $\mathbf Z=F(\mathbf U)$ be generated in a topological
order by
\begin{equation}
 Z_j
 =U_j+U_j(1-U_j)
   \sum_{p\in\pa(j)}a_{pj}(2Z_p-1).
 \label{eq:fs-controlled-scm}
\end{equation}
The observation map is
\begin{equation}
 \mathbf X=\mathbf M\Phi^{-1}(\mathbf U),
 \qquad \mathbf M^\top\mathbf M=\mathbf I_d,
 \label{eq:fs-controlled-observation}
\end{equation}
where $\Phi$ is the standard-normal CDF applied coordinatewise and
$\mathbf M=[\mathbf m_1,\ldots,\mathbf m_d]$.  Environment $e_j$ replaces
$Z_j$ by an independent $\Unif(0,1)$ draw and leaves the other
structural assignments unchanged.  Every environment is labeled, and a pair
shares the same factual residual draw before the replacement is made.

Six independent splits align the statistical conditioning with the three
decisions: chart recovery, sink-order recovery, and direct-edge recovery.  Write
\begin{equation}
 \mathcal D
 =\bigl(
   \mathcal D_{\mathrm{ch},1},
   \mathcal D_{\mathrm{ch},2},
   \mathcal D_{\mathrm{ch},3},
   \mathcal D_{\mathrm{rat}},
   \mathcal D_{\mathrm{cal}},
   \mathcal D_{\mathrm{gr}}
  \bigr).
 \label{eq:fs-six-samples}
\end{equation}
Each split contains $N$ factual observations and, for every atomic environment,
$N$ factual--interventional pairs; hence $N$ denotes the sample size per split
and channel.  The three chart splits fit the residual directions, confirm them
on new pairs, and certify held-out factual moments.  The ratio and calibration
splits provide independent response intervals, while the graph split is queried
after the sink order is fixed.
Let $\mathcal F_{\mathrm{ch}}$ be the sigma-field generated by the three chart
samples.

Let $P_0$ be the factual residual law and $P_{e_j}$ the law under the atomic
replacement of node $j$.  Set
\begin{equation}
 W_k:=2U_k-1,
 \qquad \widetilde Z_k:=2Z_k-1,
 \qquad \gamma_{kj}:=3\E_{e_j}[W_kW_j]\quad(k\ne j).
 \label{eq:fs-pair-moment}
\end{equation}
The pairwise Legendre moments in $\bGamma=(\gamma_{kj})$ summarize marginal
response along directed paths.  They are estimated once and restricted to each
active set during recursion.  Direct adjacency is instead encoded by the
structural coefficients $a_{pj}$ in \eqref{eq:fs-controlled-scm} and recovered
from the independent graph split.

\begin{assumption}[Finite-sample model]
\label{ass:fs-controlled-class}
The following conditions hold.
\begin{enumerate}[leftmargin=*,label=(\roman*)]
 \item The data satisfy \eqref{eq:fs-controlled-scm}--
 \eqref{eq:fs-controlled-observation}; the $d$ labeled environments are atomic,
 the pairs are valid, and every replacement has nonzero excitation almost
 surely.
 \item The DAG has maximum indegree two.  In the canonical residual
 orientation, its direct coefficients satisfy
 $a_{pj}\in[a_{\min},a_{\max}]$ and
 $\sum_{p\in\pa(j)}a_{pj}<1$, where
 $0<a_{\min}\le a_{\max}$.  Coordinate reflections may change coefficient
 signs but preserve their magnitudes and all graph decisions.  Accordingly,
 the direct-coefficient set is $\mathcal B_a:=\{0\}\cup[-a_{\max},-a_{\min}]
                   \cup[a_{\min},a_{\max}].$
 \item The pair moments in \eqref{eq:fs-pair-moment} satisfy
 $|\gamma_{kj}|\le\beta_{\max}$, with
 $\beta_{\min}:=a_{\min}/3$.  The estimator uses the separated response set
 \begin{equation}
   \mathcal B_\gamma
   :=\{0\}\cup[-\beta_{\max},-\beta_{\min}]
        \cup[\beta_{\min},\beta_{\max}],
   \qquad 0<\beta_{\min}\le\beta_{\max}.
   \label{eq:fs-coefficient-class}
 \end{equation}
Strict-ancestor responses may satisfy
$0<|\gamma_{kj}|<\beta_{\min}$; adjacency is determined later by the direct
moment system.
 \item The six samples in \eqref{eq:fs-six-samples} are independent.  All
 model constants, interval allocations, and tie-breaking rules are fixed
 before these samples are read.
 \item For every node, the principal system indexed by its true parent set
 satisfies the fixed inverse-stability bound.  The outward linear solve
 contains the true coefficient vector and its zero full-predecessor residual
 whenever the input moment intervals contain their population values.
\end{enumerate}
\end{assumption}

\begin{lemma}[Pair-moment and direct-system identities]
\label{lem:fs-pair-moment-identity}
Define the factual cross-moment matrix and the atomic right-hand side by
\begin{equation*}
 \mathbf G[q,p]:=3\E_0[W_q\widetilde Z_p],
 \qquad \mathbf b_j[q]:=-9\E_{e_j}[W_qW_j].
 \label{eq:fs-direct-moments}
\end{equation*}
In a source-to-sink order, $\mathbf G[p,p]=1$, $\mathbf G[q,p]=0$ for
$q\notin\an(p)\cup\{p\}$, and
\begin{equation}
 \mathbf G[q,p]=\frac13\sum_{h\in\pa(p)}\mathbf G[q,h]a_{hp}
 \qquad(q\ne p).
 \label{eq:fs-cross-moment-recursion}
\end{equation}
Writing $\mathbf G_j:=\mathbf G[\Pred(j),\Pred(j)]$,
$\mathbf b_j:=\mathbf b_j[\Pred(j)]$, and
$\mathbf a_j:=(a_{pj})_{p\in\Pred(j)}$ gives
\begin{equation}
 \mathbf G_j\mathbf a_j=\mathbf b_j,
 \qquad
 \gamma_{qj}=-\frac13 \mathbf b_j[q]
              =-\frac13\sum_{p\in\pa(j)}\mathbf G[q,p]a_{pj}.
 \label{eq:fs-direct-and-pair-identity}
\end{equation}
If the recovered chart reflects coordinates by
$\mathbf D_s=\diag(s_1,\ldots,s_d)$, let
$\mathbf D_{s,j}:=\diag(s_p:p\in\Pred(j))$ and
define
\begin{equation}
 \widetilde{\mathbf G}=\mathbf D_s\mathbf G\mathbf D_s,
 \qquad
 \widetilde{\mathbf G}_j=\mathbf D_{s,j}\mathbf G_j\mathbf D_{s,j},
 \qquad
 \widetilde{\mathbf b}_j=s_j\mathbf D_{s,j}\mathbf b_j,
 \qquad
 \widetilde{\mathbf a}_j=s_j\mathbf D_{s,j}\mathbf a_j.
 \label{eq:fs-reflected-direct-system}
\end{equation}
Then
 $\widetilde{\mathbf G}_j\widetilde{\mathbf a}_j=\widetilde{\mathbf b}_j$ and
$\widetilde\gamma_{qj}=s_qs_j\gamma_{qj}$.
Consequently, $\gamma_{qj}=0$ for $q\notin\an(j)$, while every
direct edge $q\to j$ satisfies
$|\gamma_{qj}|\ge |a_{qj}|/3\ge\beta_{\min}$.
\end{lemma}

\begin{proof}
Under $P_{e_j}$, the residual density relative to the factual uniform law is
\begin{equation*}
 r_{e_j}(u)=1-W_j\sum_{p\in\pa(j)}a_{pj}\widetilde Z_p.
 \label{eq:fs-direct-ratio}
\end{equation*}
Hence independence of $W_j$ under $P_0$ and
$\E_0W_j^2=1/3$ give
\begin{equation*}
 \E_{e_j}[W_qW_j]
 =-\frac13\sum_{p\in\pa(j)}a_{pj}\E_0[W_q\widetilde Z_p],
 \label{eq:fs-pair-moment-proof}
\end{equation*}
which proves \eqref{eq:fs-direct-and-pair-identity}.  Rewriting
\eqref{eq:fs-controlled-scm} as
$\widetilde Z_p=W_p+2U_p(1-U_p)\sum_{h\in\pa(p)}a_{hp}\widetilde Z_h$ yields
$\mathbf G[p,p]=1$ and \eqref{eq:fs-cross-moment-recursion}.  In the canonical
orientation, the recursion and the positive coefficients make every
ancestor entry of $\mathbf G$ nonnegative.  Only ancestors contribute directed
path terms, so every nonancestor has zero cross-moment.  For a direct parent
$q$ of $j$,
the $p=q$ summand in \eqref{eq:fs-direct-and-pair-identity} equals
$a_{qj}$ and all other summands are nonnegative.  Reflections change signs
while preserving the zero pattern and magnitude bound.  Finally, the reflected centered
coordinates transform by the same diagonal signs.
Hence their cross moments are $\mathbf D_s\mathbf G\mathbf D_s$, while the
 atomic right-hand side is $s_j\mathbf D_{s,j}\mathbf b_j$.  Multiplying
$\mathbf G_j\mathbf a_j=\mathbf b_j$ by these sign matrices proves
\eqref{eq:fs-reflected-direct-system} and the transformed system identity.
\end{proof}

Algorithm~\ref{alg:finite-sample-cfp} realizes selective graph recovery for the
atomic estimator $\widehat{\mathbf A}_N$.  It certifies the residual chart,
classifies every ordered-pair response, peels certified sinks, and resolves each
parent set from the independent graph split.  A complete sequence of unique
decisions returns a DAG; any unresolved decision returns $\bot$.  The binary64
study evaluates the same rule with the outward linear-system bounds from
\Cref{app:fs-numerics}.

\begin{algorithm}[H]
\caption{Atomic Interval Rule}
\label{alg:finite-sample-cfp}
\begin{algorithmic}[1]

\Require independent splits
$\mathcal D_{\mathrm{ch},1:3}$,
$\mathcal D_{\mathrm{rat}}$,
$\mathcal D_{\mathrm{cal}}$,
$\mathcal D_{\mathrm{gr}}$;
fixed model constants
\Ensure adjacency matrix $\widehat{\mathbf A}_N$ or $\bot$

\vspace{2pt}
\Statex
\textit{\color{deepblue}1. Certify the residual chart}
\vspace{1pt}

\State Fit and certify the atomic residual chart
from $\mathcal D_{\mathrm{ch},1:3}$

\If{the chart is unresolved}
    \State \Return $\bot$
\EndIf

\vspace{2pt}
\Statex
\textit{\color{deepblue}2. Classify ordered-pair responses}
\vspace{1pt}

\For{each ordered pair $(k,j)$ with $k\neq j$}

    \State Form
    $I_{kj}^{(\mathrm{rat})}$ and
    $I_{kj}^{(\mathrm{cal})}$
    from $\mathcal D_{\mathrm{rat}}$ and
    $\mathcal D_{\mathrm{cal}}$

    \State
    $I_{kj}\gets
    I_{kj}^{(\mathrm{rat})}
    \cap
    I_{kj}^{(\mathrm{cal})}$

    \If{$I_{kj}$ is unresolved in $\mathcal B_\gamma$}
        \State \Return $\bot$
    \EndIf

    \State Project $I_{kj}$ onto its resolved component
    to obtain $J_{kj}$

\EndFor

\State Form $\widehat S_{k,R}$ for all
$\varnothing\neq R\subseteq[d]$, $k\in R$
by \eqref{eq:fs-score-interval}

\vspace{2pt}
\Statex
\textit{\color{deepblue}3. Peel certified sinks}
\vspace{1pt}

\State $R\gets[d]$, $\pi\gets()$
\Comment{active nodes and sink order}

\While{$R\neq\varnothing$}

    \State
    $\widehat{\mathcal S}_R
    \gets
    \{k\in R:
      \sup\widehat S_{k,R}=0\}$

    \If{$\widehat{\mathcal S}_R=\varnothing$}
        \State \Return $\bot$
    \EndIf

    \State
    $k\gets\min\widehat{\mathcal S}_R$;
    \quad $\pi\gets(\pi,k)$

    \State
    $R\gets R\setminus\{k\}$
    \Comment{peel the certified sink}

\EndWhile

\vspace{2pt}
\Statex
\textit{\color{deepblue}4. Recover direct parents}
\vspace{1pt}

\For{each $j$ in the reverse sink order $\pi$}

    \State Estimate $\mathbf b_j$ from
    $\mathcal D_{\mathrm{gr}}$ and form the current
    $\mathbf G_j$

    \State Resolve $\widehat\pa(j)$ over
$S\subseteq\Pred(j)$, $|S|\le2$,
using $\mathbf G_j\mathbf a_j=\mathbf b_j$

    \If{$\widehat\pa(j)$ is unresolved}
        \State \Return $\bot$
    \EndIf

    \State Update $\mathbf G$ by
    \eqref{eq:fs-cross-moment-recursion}

\EndFor

\State Assemble $\widehat{\mathbf A}_N$
from $\{\widehat\pa(j):j\in[d]\}$

\State \Return $\widehat{\mathbf A}_N$
\Comment{recovered adjacency matrix}

\end{algorithmic}
\end{algorithm}

\subsection{Residual-chart recovery from atomic pairs}
\label{app:fs-chart}

Same-unit atomic pairs make the residual chart directly observable after
orthogonal mixing: each paired difference lies on one labeled residual axis.
This rank-one signal is the atomic counterpart of minimum-code chart recovery.

Let $\mathbf m_j$ be column $j$ of $\mathbf M$.  For paired unit $s$ in
environment $e_j$, set
$\Delta\mathbf X_s^{(j)}=\mathbf X_s^{(j)}-\mathbf X_s$.  Valid pairing gives
\begin{equation}
 \Delta\mathbf X_s^{(j)}=\xi_{sj}\mathbf m_j,
 \qquad
 \xi_{sj}
 =\Phi^{-1}(U_{sj}^{(j)})-\Phi^{-1}(U_{sj}).
 \label{eq:fs-rank-one-difference}
\end{equation}
The fitted axis is the leading unit eigenvector of
\begin{equation}
 \widehat{\mathbf H}_j^{\mathrm{ch}}
 :=\sum_{s=1}^N
     \Delta\mathbf X_s^{(j)}\Delta\mathbf X_s^{(j)\top}.
 \label{eq:fs-axis-moment}
\end{equation}
Its sign is fixed by requiring the largest-magnitude entry to be positive.
The same axes must explain the paired differences in the second chart sample.
The third chart sample supplies the held-out factual moments.  If
$\mathbf V=[\widehat{\mathbf m}_1,\ldots,
\widehat{\mathbf m}_d]$, the encoder is
$\mathbf L=\mathbf V^{-1}$ and the recovered residuals are
\begin{equation*}
 \widehat{\mathbf U}=\Phi(\mathbf L\mathbf X).
 \label{eq:fs-controlled-encoder}
\end{equation*}

\begin{lemma}[Exact atomic chart]
\label{lem:fs-chart-code}
Under Assumption~\ref{ass:fs-controlled-class}, if every atomic sample has
nonzero excitation, then $\widehat{\mathbf m}_j=s_j\mathbf m_j$ for signs
$s_j\in\{-1,1\}$.  Consequently
\begin{equation}
 \widehat U_j
 =\begin{cases}
    U_j,&s_j=1,\\
    1-U_j,&s_j=-1,
  \end{cases}
 \label{eq:fs-chart-reflection}
\end{equation}
and the labeled target signatures are recovered exactly.  The event has
probability one for a continuous nondegenerate replacement.
\end{lemma}

\begin{proof}
Substituting \eqref{eq:fs-rank-one-difference} into
\eqref{eq:fs-axis-moment} gives
\begin{equation*}
 \widehat{\mathbf H}_j^{\mathrm{ch}}
 =\left(\sum_{s=1}^N\xi_{sj}^2\right)\mathbf m_j\mathbf m_j^\top.
\end{equation*}
The multiplier is positive under nonzero excitation, so the leading
eigenspace is $\spanop(\mathbf m_j)$.  Orthogonality of $\mathbf M$ gives
$\mathbf V=\mathbf M\diag(s_1,\ldots,s_d)$ and hence
$\mathbf L=\diag(s_1,\ldots,s_d)\mathbf M^\top$.  Applying $\Phi$ to the
signed normal scores proves \eqref{eq:fs-chart-reflection}.  Reflections
preserve the zero/nonzero coefficient classes and squared sink scores.
\end{proof}

Held-out moments certify that the recovered coordinates have the factual
uniform-product structure required downstream.  With
$\widetilde W=2\widehat{\mathbf U}-\mathbf 1$, the targets are
\begin{equation}
 \E\widehat U_k=\frac12,
 \qquad
 \E\widetilde W_k^2=\frac13,
 \qquad
 \E\widetilde W_k\widetilde W_\ell=0\quad(k<\ell).
 \label{eq:fs-chart-moment-targets}
\end{equation}
There are $2d+\binom d2$ scalar comparisons.  The estimator accepts the chart
when all comparisons pass.

For an interval calculation, if $T_1,\ldots,T_N$ have range width $w$, empirical variance
$\widehat v$, and scalar allocation $\alpha$, define
\begin{equation}
 r_{\mathrm{EB}}(T;\alpha,w)
 :=\sqrt{\frac{2\widehat v\log(2/\alpha)}{N}}
   +\frac{7w\log(2/\alpha)}{3(N-1)}.
 \label{eq:fs-empirical-bernstein}
\end{equation}
The empirical Bernstein inequality bounds the deviation of the sample mean by
\eqref{eq:fs-empirical-bernstein} with probability at least $1-\alpha$.
Equal allocation across \eqref{eq:fs-chart-moment-targets} gives total chart
probability $\delta_{\mathrm{ch}}$.

\begin{remark}[Chart uncertainty]
By \Cref{lem:fs-chart-code}, the population chart has zero transport error.
The finite-precision rule enlarges downstream intervals by a nonnegative term
$e_{\mathrm{ch}}$, computed from rank-one residuals and axis orthogonality
across the three chart samples.  This enlargement preserves coverage under
Assumption~\ref{ass:fs-controlled-class}.
\end{remark}

Conditioning on the recovered signs in \Cref{lem:fs-chart-code} reduces all
subsequent decisions to reflected coordinates.  The corresponding objects are
$(\widetilde W,\widetilde{\mathbf Z},\widetilde{\mathbf G},\widetilde{\mathbf b},
\widetilde{\mathbf a},\widetilde{\bGamma})$ in
\eqref{eq:fs-reflected-direct-system}.  Because reflection preserves every zero
pattern and coefficient magnitude, we henceforth write them as
$(W,\widetilde{\mathbf Z},\mathbf G,\mathbf b,\mathbf a,\bGamma)$.  The encoded sample
moments then target these population quantities directly.

\subsection{Simultaneous response intervals and sink peeling}
\label{app:fs-response-peeling}

\paragraph{Population sink score.}
\label{app:fs-population-score}

The atomic pair moment preserves exactly the sink set characterized by the
population conditional-CDF foliation.  In the positive-coefficient model,
\eqref{eq:fs-pair-moment} therefore supplies a bounded score on every
active set reached by recursive sink deletion.

For $k\in R$, define
\begin{equation*}
 s_{k,R}
 :=\sum_{j\in R\setminus\{k\}}(\gamma_{kj})^2.
 \label{eq:fs-population-score}
\end{equation*}

\begin{lemma}[Population sink score]
\label{lem:fs-population-score}
Under Assumption~\ref{ass:fs-controlled-class}, let $R$ be any set reached
from $[d]$ by deleting sinks.  Then $s_{k,R}=0$ if and only if $k$ is a sink
of the active DAG on $R$.  Every non-sink satisfies
$s_{k,R}\ge\beta_{\min}^2$.
\end{lemma}

\begin{proof}
Every set reached in this way is ancestor closed.  If $k$ is a sink of the
induced graph on $R$, it is not an ancestor of any
$j\in R\setminus\{k\}$.  \Cref{lem:fs-pair-moment-identity} therefore gives
$\gamma_{kj}=0$ for every retained $j$, and hence $s_{k,R}=0$.

If $k$ is not a sink, it has a direct child $j$ that remains in $R$.
The direct-edge witness in \Cref{lem:fs-pair-moment-identity} gives
$|\gamma_{kj}|\ge\beta_{\min}$, so the corresponding summand proves
$s_{k,R}\ge\beta_{\min}^2$.  The same pair moments are used at every active
set; recursion only restricts their index set to $R$.
\end{proof}

\paragraph{Marginal-response intervals.}
\label{app:fs-coefficients}

Two independently estimated interval families certify every marginal response
before the data-dependent peeling path is chosen.  Their intersection must
identify a unique response component for each ordered pair.

For split $q\in\{\mathrm{rat},\mathrm{cal}\}$, atomic environment $j$, and
$k\ne j$, define
\begin{equation}
 \widehat\gamma_{kj}^{(q)}
 :=\frac{3}{N}\sum_{s=1}^N
   W_{sk}^{(q,j)}W_{sj}^{(q,j)}.
 \label{eq:fs-legendre-estimator}
\end{equation}
The summand lies in $[-3,3]$.  Let
$\alpha_q\le\delta_q/[d(d-1)]$ and set
\begin{equation*}
 r_{kj}^{(q)}
 :=r_{\mathrm{EB}}\!\left(
  3W_k^{(q,j)}W_j^{(q,j)};
  \alpha_q,6
 \right)+12e_{\mathrm{ch}}.
 \label{eq:fs-legendre-radius}
\end{equation*}
The raw interval is
$I_{kj}^{(q)}=[\widehat\gamma_{kj}^{(q)}-r_{kj}^{(q)},
\widehat\gamma_{kj}^{(q)}+r_{kj}^{(q)}]$.

The two samples are combined by intersection:
\begin{equation}
 I_{kj}=I_{kj}^{(\mathrm{rat})}
       \cap I_{kj}^{(\mathrm{cal})}.
 \label{eq:fs-two-sample-intersection}
\end{equation}
The interval is resolved when it meets exactly one connected component of
$\mathcal B_\gamma$ in \eqref{eq:fs-coefficient-class}.  Its projection onto
that component is denoted $J_{kj}=[\ell_{kj},u_{kj}]$ and is labeled zero or
large.  Empty intersections and intersections spanning multiple components
remain unresolved.  A covered strict-ancestor response below $\beta_{\min}$
may receive either label or remain unresolved, depending on which components
its interval meets.  Either resolved label preserves the sink set: a retained
strict descendant certifies a non-sink, and every non-sink also has a large
parent--child witness.

\begin{lemma}[Sound response classification]
\label{lem:fs-coefficient-score}
Let $\mathcal E_{\mathrm{rat}}$ and $\mathcal E_{\mathrm{cal}}$ be the events that all
$d(d-1)$ intervals from the respective samples contain their population
coefficients.  Then
\begin{equation*}
 \Pp(\mathcal E_q^c\mid\mathcal F_{\mathrm{ch}})
 \le\delta_q,
 \qquad q\in\{\mathrm{rat},\mathrm{cal}\}.
 \label{eq:fs-coefficient-event}
\end{equation*}
On $\mathcal E_{\mathrm{rat}}\cap\mathcal E_{\mathrm{cal}}$, a population zero receives
the zero label, and a parent--child coefficient in the separated part of
$\mathcal B_\gamma$ receives the large label.  Consequently, if every ordered
pair is resolved, then at every reachable active set the projected score is
zero exactly at its sinks.
Strict-ancestor responses with $0<|\gamma_{kj}|<\beta_{\min}$ enter only the
ordering step and may receive either label when resolved.
\end{lemma}

\begin{proof}
Conditional on the independently fitted chart, each summand in
\eqref{eq:fs-legendre-estimator} is bounded and has expectation
$\gamma_{kj}$.  Apply \eqref{eq:fs-empirical-bernstein} and a union bound over
the $d(d-1)$ ordered pairs.  On the common event, the intersection
\eqref{eq:fs-two-sample-intersection} contains the true coefficient.  Coverage
places a population zero in the zero component and each parent--child witness
in its separated component.  Every outgoing response of a sink is zero, while
each non-sink has a retained child with a large response.  Once every pair
meets a unique component, the projected score separates sinks regardless of
the labels assigned to small strict-ancestor responses.
\end{proof}

\paragraph{Recursive sink peeling.}
\label{app:fs-peeling}

Simultaneous response coverage converts the population sink score into a sound
recursive decision.  Squaring and summing the projected intervals preserves
the zero-versus-positive separation on every active set.

For every nonempty $R\subseteq[d]$ and $k\in R$, square the projected
intervals exactly.  If $J=[\ell,u]$, write
\begin{equation*}
 J^{\langle2\rangle}
 =\begin{cases}
  [0,\max\{\ell^2,u^2\}],&0\in J,\\
  [\min\{\ell^2,u^2\},\max\{\ell^2,u^2\}],&0\notin J.
 \end{cases}
 \label{eq:fs-square-interval}
\end{equation*}
The score interval is
\begin{equation}
 \widehat S_{k,R}
 :=\sum_{j\in R\setminus\{k\}}J_{kj}^{\langle2\rangle}.
 \label{eq:fs-score-interval}
\end{equation}
The rule forms the $2^d-1$ active-set families before selecting a recursive
path.  At a visited set $R$, a coordinate is eligible precisely when
the upper endpoint of $\widehat S_{k,R}$ is zero, and the smallest eligible
index is deleted.  A score interval with lower endpoint zero and positive
upper endpoint remains unresolved.  The rule returns $\bot$ when a
visited set contains an unresolved score or lacks an eligible coordinate.

\begin{lemma}[Sink peeling under simultaneous coverage]
\label{lem:fs-all-active-peeling}
On $\mathcal E_{\mathrm{rat}}\cap\mathcal E_{\mathrm{cal}}$, if every ordered pair is
resolved, the recursion starting from $R=[d]$ deletes a true sink at every
step and returns a complete sink-to-source order.  The same simultaneous event
covers the data-dependent path.
\end{lemma}

\begin{proof}
The initial set $[d]$ is ancestor closed, and deleting a sink preserves this
property.  Hence every set visited by the recursion satisfies the conditions of
\Cref{lem:fs-coefficient-score}.  At such a set, a true sink has score interval
$[0,0]$, whereas every non-sink has a retained parent--child witness with a
strictly positive squared lower endpoint.  The eligible coordinates are
therefore precisely the sinks of the active DAG.  Induction gives the complete
order.  The common event was indexed before the path was chosen, so its
probability also covers the selected active-set family.
\end{proof}

\subsection{Direct-edge recovery}
\label{app:fs-direct-graph}

Direct-edge recovery separates the ordering signal from the adjacency target.
The peeling coefficient $\gamma_{qj}=-\mathbf b_j[q]/3$ aggregates response
along directed paths and determines the sink order, whereas the solution of
$\mathbf G_j\mathbf a_j=\mathbf b_j$ isolates the direct coefficients.  Thus
adjacency is read from $\mathbf a_j$, even when $\mathbf b_j$ contains
indirect-path contributions.

The graph sample estimates one bounded scalar moment for each ordered pair
$q\prec j$ in the recovered source order:
\begin{equation*}
 \widehat{\mathbf b}_j[q]
 =-\frac9N\sum_{s=1}^N
    W_{sq}^{(\mathrm{gr},j)}
    W_{sj}^{(\mathrm{gr},j)}.
 \label{eq:fs-graph-rhs-estimator}
\end{equation*}
There are $\sum_{j=1}^d(j-1)=d(d-1)/2$ such moments.  Equal allocation of
$\delta_{\mathrm{gr}}$ and \eqref{eq:fs-empirical-bernstein} with range width two
produce simultaneous radii
\begin{equation}
 r_{b,jq}
 =9r_{\mathrm{EB}}\!\left(
   W_q^{(\mathrm{gr},j)}
   W_j^{(\mathrm{gr},j)};
   \alpha_{\mathrm{gr}},2
  \right)
  +36e_{\mathrm{ch}}.
 \label{eq:fs-graph-rhs-radius}
\end{equation}
The entries of $\mathbf G$ are propagated from previously accepted coefficient
intervals using \eqref{eq:fs-cross-moment-recursion}; conditional on those
intervals, this propagation is deterministic.

For node $j$, let $\Pred(j)$ be its predecessor set in the recovered order and
enumerate $\mathfrak P_j
 :=\{S\subseteq\Pred(j):|S|\le2\}.$
For each $S\in\mathfrak P_j$, solve the restricted system
$\mathbf G_j[S,S]\mathbf a_{j,S}=\mathbf b_j[S]$ with interval-enclosed inputs.  A candidate is
compatible when all of the following hold: the restricted system is
well-conditioned; every selected coefficient interval meets one nonzero
component of $\mathcal B_a$; and the full predecessor residual
\begin{equation}
 \mathbf b_j-\mathbf G_j[:,S]\mathbf a_{j,S}
 \label{eq:fs-full-predecessor-residual}
\end{equation}
contains zero coordinatewise.  Node $j$ is resolved when exactly one candidate
is compatible and each of its selected coefficients lies in a
unique nonzero component.  Otherwise the estimator returns $\bot$.

\begin{lemma}[Unique compatible parent set]
\label{lem:fs-graph-event}
Let $\mathcal E_{\mathrm{gr}}$ be the event that every interval in
\eqref{eq:fs-graph-rhs-radius} contains its population moment.  Conditional on
the chart, the ratio and calibration samples, and the resulting peeling order,
\begin{equation}
 \Pp(\mathcal E_{\mathrm{gr}}^c\mid
  \mathcal D_{\mathrm{ch},1:3},
  \mathcal D_{\mathrm{rat}},
  \mathcal D_{\mathrm{cal}})
 \le\delta_{\mathrm{gr}}.
 \label{eq:fs-graph-event}
\end{equation}
On $\mathcal E_{\mathrm{gr}}$ and a correct peeling order, Assumption~
\ref{ass:fs-controlled-class}(v) makes the true parent set compatible.  Hence
any resolved node has the true parent set, and if every node is resolved the
returned DAG equals $\mathbf A_\star$.
\end{lemma}

\begin{proof}
The graph sample is independent of the sigma-field in
\eqref{eq:fs-graph-event}.  Conditional on that sigma-field, the order and all
queried moment coordinates are fixed.  Empirical Bernstein and a union bound
over $d(d-1)/2$ bounded products prove the probability statement.

For the true parent set, \Cref{lem:fs-pair-moment-identity} makes the population
residual \eqref{eq:fs-full-predecessor-residual} equal to zero.  Simultaneous
interval containment and Assumption~\ref{ass:fs-controlled-class}(v) preserve
the true coefficient vector and zero residual through the inverse enclosure;
the direct coefficients lie in the nonzero part of $\mathcal B_a$.  The true set is
therefore among the compatible candidates.  If exactly one candidate remains,
it must be the true set.  Induction along the source order preserves the
propagated cross-moment intervals and proves the graph statement.
\end{proof}

\subsection{Finite-precision soundness}
\label{app:fs-numerics}

Outward rounding carries the selective rule to binary64 arithmetic.
Each restricted linear solve receives an outward radius derived from bounds on
the input matrix, right-hand side, and rounding error.

\begin{lemma}[Residual-enclosed linear solve]
\label{lem:fs-outward-solve}
Let $\mathbf G$ be an invertible matrix, let $\widetilde{\mathbf G}$ and
$\widetilde{\mathbf b}$ be
computed centers, and suppose componentwise deterministic bounds
$|\mathbf G-\widetilde{\mathbf G}|\le R_G$ and
$|\mathbf b-\widetilde{\mathbf b}|\le r_b$ are available, and let
$e_{\mathrm{fp}}$ bound the componentwise floating-point error in each matrix
calculation below.  Let
$\mathbf B$ be a computed inverse center and
\begin{equation}
 \tau:=\|I-\mathbf B\widetilde{\mathbf G}\|_\infty<1.
 \label{eq:fs-inverse-residual}
\end{equation}
Then
\begin{equation}
 \|\widetilde{\mathbf G}^{-1}-\mathbf B\|_\infty
 \le \frac{\|\mathbf B\|_\infty\tau}{1-\tau}.
 \label{eq:fs-inverse-enclosure}
\end{equation}
If $\widetilde{\mathbf a}$ is the computed solution center, a valid componentwise
coefficient radius is
\begin{equation}
 r_a
 =\left(|\mathbf B|+\frac{\|\mathbf B\|_\infty\tau}{1-\tau}\mathbf{1}\mathbf{1}^\top\right)
  \left(r_b+R_Ga_{\max}\mathbf{1}
       +|\widetilde{\mathbf G}\widetilde{\mathbf a}-\widetilde{\mathbf b}|
       +e_{\mathrm{fp}}\right),
 \label{eq:fs-coefficient-radius}
\end{equation}
with endpoints rounded outward.  The full residual radius is
\begin{equation}
 r_{\mathrm{res}}
 =r_b+R_Ga_{\max}\mathbf{1}
   +|\widetilde{\mathbf G}|r_a+e_{\mathrm{fp}}.
 \label{eq:fs-residual-radius}
\end{equation}
\end{lemma}

\begin{proof}
Write $\mathbf B\widetilde{\mathbf G}=I-E$ with $\|E\|_\infty=\tau<1$.  The Neumann series
gives $(I-E)^{-1}=\sum_{k\ge0}E^k$ and
$\|(I-E)^{-1}-I\|_\infty\le\tau/(1-\tau)$.  Since
$\widetilde{\mathbf G}^{-1}=(I-E)^{-1}\mathbf B$, this proves
\eqref{eq:fs-inverse-enclosure}.  The identity
 $\widetilde{\mathbf G}(\mathbf a-\widetilde{\mathbf a})
 =(\widetilde{\mathbf G}-\mathbf G)\mathbf a
  +(\mathbf b-\widetilde{\mathbf b})
  +(\widetilde{\mathbf b}-\widetilde{\mathbf G}\widetilde{\mathbf a})$
and the triangle inequality give
\eqref{eq:fs-coefficient-radius}.  Substitution into
$\mathbf b-\mathbf G_S\mathbf a_S$ gives \eqref{eq:fs-residual-radius}.  All bounds are
componentwise, with $e_{\mathrm{fp}}$ covering the finite-precision error in
both calculations.
\end{proof}

The direct-parent calculation rounds every endpoint outward.  With
$u_{\mathrm{fp}}=2^{-52}$ and $\operatorname{up}_{\mathrm{fp}}(x)$ denoting upward
rounding, the graph-moment radius is
\begin{equation*}
 \operatorname{up}_{\mathrm{fp}}\!\left[
  \sqrt{\frac{2\widehat v_{\mathrm{fl}}\log(2/\alpha)}{N}}
  +\frac{14\log(2/\alpha)}{3(N-1)}
  +64u_{\mathrm{fp}}(N+1)\right].
\end{equation*}
For candidate row $q$, the common arithmetic term in the solve and residual
enclosures is the $q$th component of $e_{\mathrm{fp}}$:
\begin{equation*}
 [e_{\mathrm{fp}}]_q
 =64u_{\mathrm{fp}}\!\left(1+|\widetilde{\mathbf b}_q|
       +a_{\max}\sum_p|\widetilde{\mathbf G}_{qp}|\right).
\end{equation*}
For a floating-point center $c$ and radius $r$, the interval endpoints are its
represented rational bounds rounded outward.  Direct-parent recovery uses
these enclosures; chart fitting, marginal coefficients, intersections, and
scores use standard binary64 arithmetic.

\subsection{Selective finite-sample theorem}
\label{app:fs-selective-theorem}

Let $\mathcal F_{\mathrm{pre}}$ be the field obtained from $\mathcal F_{\mathrm{ch}}$
after adding the ratio and calibration samples.  Set
\begin{equation*}
 \delta
 :=\delta_{\mathrm{ch}}+\delta_{\mathrm{rat}}
   +\delta_{\mathrm{cal}}+\delta_{\mathrm{gr}}.
 \label{eq:fs-total-probability}
\end{equation*}

\begin{theorem}[Selective graph recovery]
\label{thm:fs-selective-output}
Under Assumption~\ref{ass:fs-controlled-class}, the estimator defined in
\Cref{app:fs-model} satisfies
\begin{equation}
 \Pp\!\left\{\widehat{\mathbf A}_N\in\{\mathbf A_\star,\bot\}\right\}
 \ge 1-\delta.
 \label{eq:fs-sound-output}
\end{equation}
The bound holds for every integer $N\ge2$.  On the common event, the estimator
returns the true graph whenever the following finite collection of separation
conditions holds.

Suppose in addition that the following separations hold:
\begin{enumerate}[label=(\roman*),leftmargin=*,itemsep=1pt,topsep=2pt]
\item every coefficient intersection, including a small strict-ancestor
response, lies in one component of $\mathcal B_\gamma$;
\item every restricted true-parent system satisfies
\eqref{eq:fs-inverse-residual};
\item each wrong parent set is excluded by a full-residual interval; and
\item every enlarged true direct coefficient lies in a nonzero component.
\end{enumerate}
Then, on the simultaneous event,
\begin{equation}
 \widehat{\mathbf A}_N=\mathbf A_\star.
 \label{eq:fs-conditional-return}
\end{equation}
For population zeros and parent--child witnesses, radii below
$\beta_{\min}/2$ are sufficient for their respective zero and nonzero
separations.  A strict-ancestor response in the gap additionally requires its
realized intersection to meet a single component.
Analogous direct-edge and residual separations are read from
\eqref{eq:fs-coefficient-radius}--\eqref{eq:fs-residual-radius}.
\end{theorem}

\begin{proof}
Let $\mathcal E_{\mathrm{ch}}$ be simultaneous coverage of the held-out chart
moments, and use $\mathcal E_{\mathrm{rat}}$,
$\mathcal E_{\mathrm{cal}}$, and $\mathcal E_{\mathrm{gr}}$ from
\Cref{lem:fs-coefficient-score,lem:fs-graph-event}.  The exact atomic chart
lemma holds almost surely; the held-out moment event has failure probability
at most $\delta_{\mathrm{ch}}$.  Conditional on $\mathcal F_{\mathrm{ch}}$, the two
coefficient families satisfy
\begin{equation*}
 \Pp(\mathcal E_{\mathrm{rat}}^c\mid\mathcal F_{\mathrm{ch}})
 \le\delta_{\mathrm{rat}},
 \qquad
 \Pp(\mathcal E_{\mathrm{cal}}^c\mid\mathcal F_{\mathrm{ch}})
 \le\delta_{\mathrm{cal}}.
\end{equation*}
Conditional on $\mathcal F_{\mathrm{pre}}$, the independent graph sample satisfies
\eqref{eq:fs-graph-event}.  The tower property and a union bound therefore
give
\begin{equation*}
 \Pp\!\left[
  (\mathcal E_{\mathrm{ch}}\cap\mathcal E_{\mathrm{rat}}
   \cap\mathcal E_{\mathrm{cal}}\cap\mathcal E_{\mathrm{gr}})^c
 \right]
 \le\delta.
 \label{eq:fs-tower-bound}
\end{equation*}

On the common event, population zeros retain the zero label and every retained
parent--child witness retains a nonzero label by
\Cref{lem:fs-coefficient-score}; reachable sink scores absorb the labels of
small strict-ancestor responses.  Every deletion is a true sink by
\Cref{lem:fs-all-active-peeling}, and every resolved parent set is true by
\Cref{lem:fs-graph-event}.  Hence every returned graph equals
$\mathbf A_\star$, proving \eqref{eq:fs-sound-output}.  Under the additional
separation conditions, all ordered pairs, active sets, and parent sets are
resolved, and \eqref{eq:fs-conditional-return} follows.
\end{proof}

The numerical rule allocates its simultaneous error probability as
$\delta_{\mathrm{ch}}=\delta_{\mathrm{rat}}
 =\delta_{\mathrm{cal}}=\delta_{\mathrm{gr}}=0.008,
~ \delta=0.032.$
Each family divides its allocation equally among its bounded scalar events,
rounding downward when necessary.

\begin{figure*}[t]
 \centering
 \includegraphics[width=0.95\textwidth]{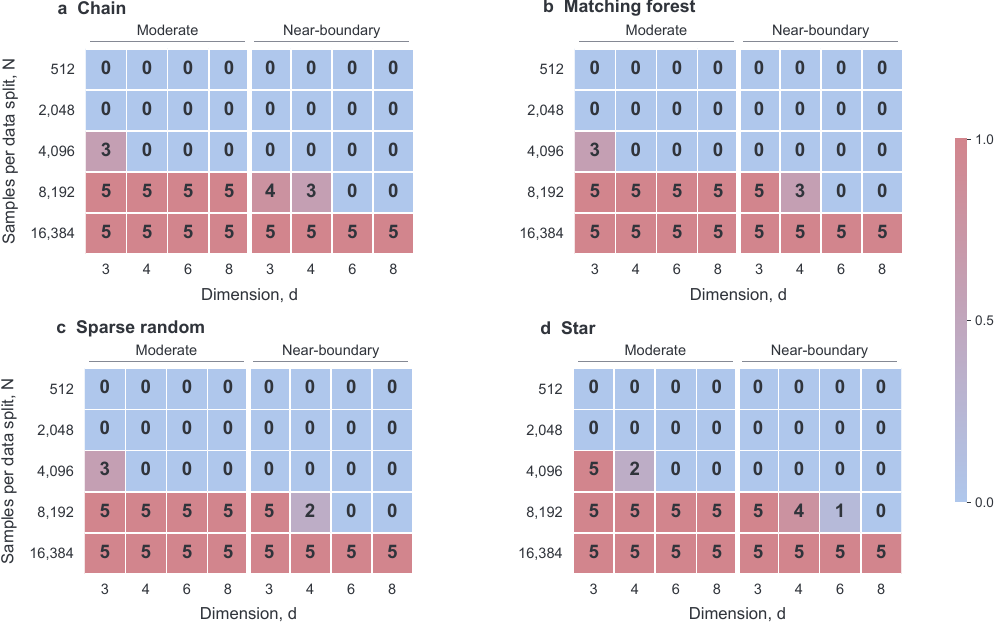}
 \caption{\textbf{Correct graph recovery spans four graph families.}
 \textbf{a--d,} Chains, matching forests, sparse random DAGs, and stars,
 respectively.  Each cell reports correct returns among five replicate series.
 Every return is correct, and every cell reaches $5/5$ at $N=16{,}384$.}
 \label{fig:finite-sample-graph-strata}
\end{figure*}

\subsection{Finite-sample results}
\label{app:fs-evidence}

The recovery rule uses sampled pairs and constants fixed before sampling;
graph labels enter only when its outputs are scored.  The experiment measures
how often increasing sample size converts abstention into a correct graph.  It
varies dimension, graph structure, response separation, and sample size across
160 independent replicate series.

The interval rule exhibits the predicted abstention-to-return transition.  Its
correct-return rate over the 160 evaluations at each sample size is
$0\%,0\%,10\%,70\%,$ and $100\%$.  Across all 800 evaluations, the rule returns
288 graphs and abstains 512 times; all 288 returned graphs have structural
Hamming distance zero.

The decision counts identify how additional data unlock a return.  Chart
recovery succeeds throughout; response classification then certifies the sink
order, and the independent graph moments certify the parent sets.  At
$N=16{,}384$, all three decisions resolve all 160 instances.

The mechanism grid confirms that ordering from marginal response remains
distinct from direct-edge recovery.  Among the 160 data-generating instances,
72 contain 484 nonzero strict-ancestor responses below $\beta_{\min}$, with
magnitudes from $1.60\times10^{-8}$ to $0.02321$.  The direct parent--child
witnesses instead range from $0.077$ to $0.116025$, all at or above their
regime-specific $\beta_{\min}$.  The grid therefore exercises indirect-path
responses while retaining the separated witness required by peeling.

The selective transition persists across every dimension--response stratum.
Near-boundary strata require larger $N$ as dimension grows, yet every stratum
reaches $20/20$ correct outputs at $N=16{,}384$
(\Cref{tab:fs-dimension-margin}).

\begin{table*}[htbp]
\centering
\caption{Correct outputs by dimension, response regime, and sample size per data split.
Each entry is out of 20 evaluations: four graph families and five
independently seeded series per family.  The remaining evaluations abstain,
and every graph return is correct.}
\label{tab:fs-dimension-margin}
\small
\setlength{\tabcolsep}{6pt}
\begin{tabular}{@{}llrrrrr@{}}
\toprule
\textbf{Regime} & \textbf{Dimension} & \textbf{512} & \textbf{2,048} & \textbf{4,096} & \textbf{8,192} & \textbf{16,384} \\
\midrule
Moderate & 3 & 0 & 0 & 14 & 20 & 20 \\
Moderate & 4 & 0 & 0 & 2  & 20 & 20 \\
Moderate & 6 & 0 & 0 & 0  & 20 & 20 \\
Moderate & 8 & 0 & 0 & 0  & 20 & 20 \\
\midrule
Near-boundary & 3 & 0 & 0 & 0 & 19 & 20 \\
Near-boundary & 4 & 0 & 0 & 0 & 12 & 20 \\
Near-boundary & 6 & 0 & 0 & 0 & 1  & 20 \\
Near-boundary & 8 & 0 & 0 & 0 & 0  & 20 \\
\midrule
All strata & -- & 0 & 0 & 16 & 112 & 160 \\
\bottomrule
\end{tabular}
\end{table*}

Within each replicate series, shrinking response intervals produce a monotone
selective transition: the largest interval radius never increases with $N$,
and every series continues to return after its first graph return.  The five
evaluations share the generating model and split seeds, with larger factual
blocks extending smaller ones and paired blocks using $N$-dependent offsets.
The series-level diagnostic therefore treats each complete series as one
independent unit.

\paragraph{Series-level error diagnostic.}
The 160 independent series contain zero observed series-level errors over their
fixed five-point sample-size grids.  We use these independent units to estimate
a one-sided upper bound on the mean series-level error probability; the five
evaluations within each series share the generating model and seeds.
Let $E_i$ be the event that series $i$ contains at least one incorrect graph
output on the five-point $N$ grid, and let $p_i=\Pp(E_i)$.  The series are independent
and may have heterogeneous $p_i$.  If
$\bar p=160^{-1}\sum_i p_i$, then the arithmetic--geometric mean inequality
gives
\begin{equation}
 \Pp\!\left(\bigcap_{i=1}^{160}E_i^c\right)
 =\prod_{i=1}^{160}(1-p_i)
 \le(1-\bar p)^{160}.
 \label{eq:fs-heterogeneous-zero-bound}
\end{equation}
All 160 observed series satisfy $E_i^c$.  Inverting
\eqref{eq:fs-heterogeneous-zero-bound} at level $0.05$ gives the one-sided
95\% upper bound
\begin{equation}
 \bar p
 \le1-0.05^{1/160}
 =0.0185491341.
 \label{eq:fs-series-upper-bound}
\end{equation}
This $1.855\%$ bound summarizes the mean probability of an
incorrect output over the fixed five-point grid; the selective guarantee is
\Cref{thm:fs-selective-output}.  Exact return counts appear in
\Cref{tab:fs-decision-counts}.

\begin{table}[htbp]
\centering
\caption{Decision counts out of 160 evaluations at each sample size per data split.
``Marginal order'' requires complete coefficient classification and peeling;
``direct graph'' resolves the independent graph moments; ``correct output''
is a graph return from the full interval rule.}
\label{tab:fs-decision-counts}
\small
\setlength{\tabcolsep}{4.2pt}
\begin{tabular}{@{}rrrrr@{}}
\toprule
$N$ & \textbf{Chart} & \textbf{Marginal order} & \textbf{Direct graph} & \textbf{Correct output} \\
\midrule
512    & 160 & 0   & 0   & 0 \\
2,048  & 160 & 0   & 0   & 0 \\
4,096  & 160 & 29  & 18  & 16 \\
8,192  & 160 & 135 & 115 & 112 \\
16,384 & 160 & 160 & 160 & 160 \\
\bottomrule
\end{tabular}
\end{table}

\subsection{Same-unit pairing supplies the chart signal}
\label{app:pairing-prerequisite}

This experiment tests whether same-unit alignment supplies the chart signal
predicted by the population theory.  It compares valid pairs with matched
perturbations that either break unit correspondence or remove one environment;
\Cref{thm:explicit-stage1} gives the corresponding population analysis.

For factual observations with covariance $\bSigmaX$, let
$\mathbf W_\Sigma=\bSigmaX^{-1/2}$ be the symmetric whitener.  Holding this
whitener fixed, form the sample paired-difference moment in environment $e$:
\begin{equation*}
 \widehat{\mathbf B}_e
 =\frac1N\sum_{s=1}^N
  \bigl[\mathbf W_\Sigma(\mathbf X_s^{(e)}-\mathbf X_s)\bigr]
  \bigl[\mathbf W_\Sigma(\mathbf X_s^{(e)}-\mathbf X_s)\bigr]^\top.
 \label{eq:fs-pairing-moment}
\end{equation*}
The eigenspace of $\widehat{\mathbf B}_e$ above a fixed relative threshold
gives the sample projector $\widehat{\mathbf P}_e$.  Form
\begin{equation*}
 \widehat{\mathbf C}_{\mathrm{sig}}
 =\sum_{e=1}^{m}2^{e-1}\widehat{\mathbf P}_e.
 \label{eq:fs-signature-operator}
\end{equation*}
Rounding its eigenvalues gives candidate binary target-signature IDs.  The
signatures are accepted when their IDs are distinct, nonzero, and separated
from the rounding boundary.  The population operator explains this construction.

\begin{proposition}[Population signature operator]
\label{prop:fs-signature-operator}
Suppose the factual covariance is nonsingular, the paired differences in
environment $e$ span exactly the residual coordinates in its intervention
signature, and the binary signature columns are distinct and nonzero.  Let
\[
 \mathbf B_e=\E\!\left[
   \mathbf W_\Sigma(\mathbf X^{(e)}-\mathbf X)
   (\mathbf X^{(e)}-\mathbf X)^\top\mathbf W_\Sigma^\top
  \right].
\]
Let $\mathbf P_e$ be the orthogonal projector onto its range.  Then the
projectors commute, and the eigendecomposition of
$\mathbf C_{\mathrm{sig}}=\sum_{e=1}^{m}2^{e-1}\mathbf P_e$ recovers the
residual directions and exact target signatures up to a common coordinate
permutation and sign reflections.
\end{proposition}

\begin{proof}
Write $\mathbf O=\mathbf W_\Sigma\mathbf A_{\mathrm{mix}}$ for the orthogonal
whitened mixing matrix in \eqref{eq:orthogonal-mixing}.  In this basis, the
paired-difference moment has range spanned by the targeted coordinate axes, so
\begin{align*}
 \mathbf P_e
 &=\mathbf O\diag(\sigma_{e1},\ldots,\sigma_{ed})\mathbf O^\top,\\
 \mathbf C_{\mathrm{sig}}
 &=\mathbf O\diag(c_1,\ldots,c_d)\mathbf O^\top,
 \qquad c_i=\sum_{e=1}^{m}2^{e-1}\sigma_{ei}.
\end{align*}
Distinct IDs separate the one-dimensional common eigenspaces and identify
$\mathbf O$ up to signed permutation.  The residual encoder
$\mathbf L=\mathbf O^\top\mathbf W_\Sigma=\mathbf A_{\mathrm{mix}}^{-1}$
then gives the chart; signs before $\Phi$ become coordinate reflections.
\end{proof}

The matched design changes pairing information while holding the underlying
mechanism and generated observations fixed within each cell.  It uses two
generator templates with mixing and data redrawn across repetitions,
$d\in\{3,8\}$, nine sample sizes
$N\in\{8,16,32,64,128,256,512,1024,2048\}$, three pairing conditions, and 50
repetitions per cell, for $2\times9\times3\times50=2700$ evaluations.  Each
evaluation contains $N$ factual rows and $N$ pairs per retained environment.
The three conditions are:
\begin{enumerate}[leftmargin=*,label=(\roman*)]
 \item valid factual--interventional pairs;
 \item a deterministic within-environment cyclic shift of the interventional
 rows by one position; and
 \item removal of one environment, leaving too few binary signatures for the
  dimension.
\end{enumerate}
The same generator and data seed define all three conditions within each cell.

\begin{figure*}[t]
 \centering
 \includegraphics[width=\textwidth]{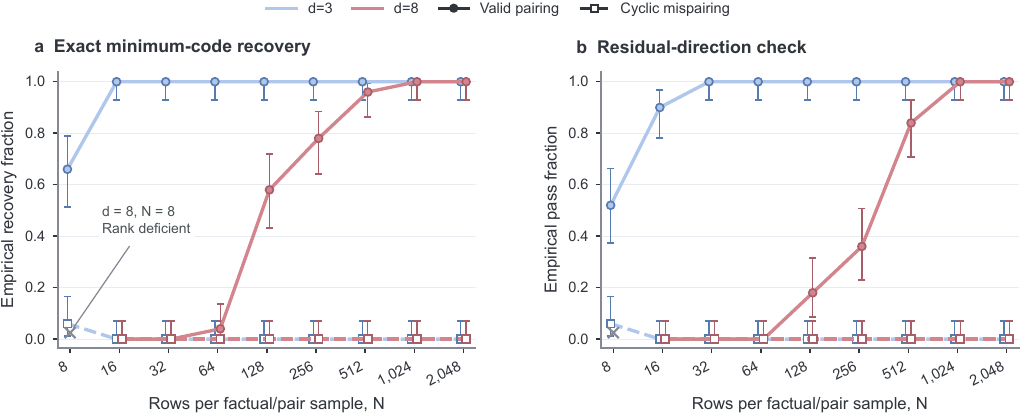}
 \caption{\textbf{Same-unit pairs identify residual directions and target
 signatures.}  \textbf{a,} Exact signature recovery up to a common coordinate
 permutation.  Valid pairing reaches $50/50$ from $N=16$ for $d=3$ and from
 $N=1{,}024$ for $d=8$; cyclic mispairing yields $3/900$ recoveries.
 \textbf{b,} Fraction of trials passing the residual-direction criterion, with
 pointwise 95\% Clopper--Pearson intervals over 50 replicates per cell.  The two
 conditions share each generated sample; crosses mark the rank-deficient
 $d=8,N=8$ cell.}
 \vspace{-1em}
 \label{fig:finite-sample-pairing}
\end{figure*}

The matched contrast confirms the predicted chart signal under same-unit
alignment.  With valid pairing, exact target-signature recovery is
$33/50$ at $d=3,N=8$ and $50/50$ for every $d=3$ cell from $N=16$ onward.  For
$d=8$, the counts across $N=16,32,64,128,256,512,1024,2048$ are
$0,0,2,29,39,48,50,50$ out of 50.  Cyclic shifting yields $3/900$ recoveries,
isolating loss of same-unit signal.  Removing one environment yields
$0/900$, matching the $2^m-1$ signature-capacity bound.

\subsection{Implementation details}
\label{app:fs-design}

Every quantity that enters the selective decision is fixed before sampling.
The design uses orthogonal mixing, identity atomic signatures,
uniform replacements, maximum indegree two, and the structural map
\eqref{eq:fs-controlled-scm}.  Moderate and near-boundary response regimes
multiply the base marginal coefficient $0.07$ by $1.5$ and $1.1$,
respectively.  Each replicate series fixes its graph structure, mixing, and
random draws; the chain, star, and matching-forest families share their
structural template, while the sparse-random graph is drawn
independently for each replicate.
The corresponding graph supplies the recovery target.

\begin{table*}[htbp]
\centering
\caption{Implementation details for the finite-sample study.
The values in this table determine the return rule; recovery metrics are
evaluated against the corresponding graph.}
\label{tab:fs-controlled-preset}

\small
\setlength{\tabcolsep}{5pt}
\renewcommand{\arraystretch}{1.18}

\begin{tabularx}{\textwidth}{
@{}
>{\raggedright\arraybackslash}p{0.23\textwidth}
>{\raggedright\arraybackslash}X
@{}
}
\toprule
\textbf{Quantity} & \textbf{Value} \\
\midrule

Model and data splits
& Orthogonal mixing; labeled uniform atomic replacements; maximum indegree two;
six independent splits; each split has $N$ factual rows and $N$ pairs per
environment
\\[2pt]

Sample-size grid
& $N \in \{512, 2048, 4096, 8192, 16384\}$
\\[2pt]

Marginal-response class
& $\beta_{\min}=0.105$ (moderate) or $0.077$ (near-boundary),
$\beta_{\max}=0.15$
\\[2pt]

Direct-coefficient class
& Generated magnitude $3\beta_{\min}$; nonzero range
$[3\beta_{\min},0.45]$; scale from pair response to direct coefficient
equal to $3$
\\[2pt]

Chart conditions
& Rank-one residual at most $10^{-9}$ on each chart split;
$\|\mathbf V^\top \mathbf V-\mathbf I\|_2\le 10^{-9}$;
$\kappa_2(\mathbf V)\le 1.000001$; trim $\eta=1/16$;
$C^3$ radius at most $10^{-7}$; +ve Jacobian floor
\\[2pt]

Direct-system conditions
& $\kappa_2(\mathbf G_j[S,S])\le 10^6$; inverse residual below $1/2$;
inactive-pair tolerance $10^{-9}$; parent sets of size at most two
\\[2pt]

Failure probabilities
& $\delta_{\mathrm{ch}}
 =\delta_{\mathrm{rat}}
 =\delta_{\mathrm{cal}}
 =\delta_{\mathrm{gr}}
 =0.008$,
so $\delta=0.032$
\\

\bottomrule
\end{tabularx}
\end{table*}

Each of the 160 replicate series fixes its graph instance, mixing, and random
draws across the five values of $N$.  Complete split-specific samples within a
series share seeds but use different paired offsets; distinct series use
independent random draws.  The latter define the independent units in
\eqref{eq:fs-series-upper-bound}.

In the pairing experiment, repetitions use independent mixing and data draws.
Within each dimension--sample-size--repetition cell, all three conditions begin
from the same generated observations before re-pairing or environment removal.
This matched construction attributes the recovery contrast to pairing
information while retaining sampling variation across repetitions.

\section{Response faithfulness and conditional-law regularity}
\label{app:identification-boundaries}

The following constructions delimit the response condition and the
conditional-law formulations used in the identification argument.

\subsection{Terminal-response faithfulness}
\label{app:trf-cancellation}

Path cancellation can preserve causal minimality while removing every terminal
response to a non-sink.  The following example isolates why compressed designs
use TRF.

\begin{example}[Causal minimality and TRF are distinct]
\label{ex:trf-cancellation}
Let $a,b\ne0$, define $\varepsilon_i(u):=\Phi^{-1}(u)$ and
$E_i:=\varepsilon_i(U_i)$, and consider
\begin{equation*}
    Z_1=E_1,
    \qquad
    Z_2=aZ_1+E_2,
    \qquad
    Z_3=bZ_2-abZ_1+E_3.
    \label{eq:path-cancellation-scm}
\end{equation*}
Every displayed parent coefficient is nonzero, and every noise coordinate
maps $(0,1)$ diffeomorphically onto the fixed conditional support $\R$.
Indeed, $\varepsilon_i'(u_i)=1/\phi(\Phi^{-1}(u_i))>0$, where $\phi$ is the
standard Gaussian density.  Thus the SCM satisfies scalar noise solvability
and causal minimality.  Substituting the second equation into the third gives
\begin{align*}
    Z_3
    =b(aZ_1+E_2)-abZ_1+E_3
    =bE_2+E_3.
\end{align*}
Consequently,
\begin{equation}
    \partial_{u_1}F_3
    =\partial_{u_1}\bigl(b\varepsilon_2(u_2)+\varepsilon_3(u_3)\bigr)
    =0,
    \label{eq:path-cancellation-zero-terminal-response}
\end{equation}
while $\partial_{u_2}F_3
        =b\,\varepsilon_2'(u_2)\ne0.$
The displayed DAG contains $1\to2$, $2\to3$, and $1\to3$.  In the full
active set, node $1$ is a non-sink and node $3$ is its only sink descendant.
Equation \ref{eq:path-cancellation-zero-terminal-response} therefore
violates the exact quantifier in Assumption~\ref{ass:trf}.
The cancellation separates structural minimality from TRF.  Compressed
multi-target designs therefore use an explicit response condition such as TRF.
Under atomic coverage, Proposition~\ref{prop:atomic-trf-free} supplies direct
nodewise recovery.
\end{example}

\subsection{Conditional-law regularity}
\label{app:conditional-law-regularity}

\paragraph{Exceptional fibers.}
\label{app:exceptional-fibre}

The following smooth fixed-support SCM has a divergent pointwise conditional
normalizer on a null fiber, making the regular-conditional formulation in
\Cref{sec:foliation} essential.  Fix $\varepsilon\in(0,1)$ and, for
$s,t\in(0,1)$, define
\begin{align*}
    A(s)
    &:=\int_0^1
      \exp\left(-\frac{(z-\tfrac12)^2}{s^4}\right)\,\dif z,
\\
    \kappa_s(t)
    &:=\frac{1}{A(s)}
      \exp\left(-\frac{(t-\tfrac12)^2}{s^4}\right),\notag\\
    \rho(s,t)
    &:=(1-\varepsilon)+\varepsilon\kappa_s(t).
\end{align*}
The function $\rho$ is positive and smooth on the open square, and
\begin{equation}
    \int_0^1\rho(s,t)\,\dif t=1
    \qquad\text{for every }s\in(0,1).
    \label{eq:spike-fibre-normalization}
\end{equation}
The dependence on $s$ is nontrivial.  Differentiation under the
integral sign is valid locally on $s\in(0,1)$ because the integrand and its
$s$-derivative are uniformly bounded on every compact $s$-subinterval.  It
gives
    \begin{equation*}
        A'(s)
        =\int_0^1
        \frac{4(z-\tfrac12)^2}{s^5}
        \exp\left(-\frac{(z-\tfrac12)^2}{s^4}\right)\,\dif z
        >0.
    \end{equation*}
At the center of the spike,
\begin{equation}
    \partial_s\rho(s,\tfrac12)
    =-\varepsilon\frac{A'(s)}{A(s)^2}<0,
    \label{eq:spike-density-genuine-dependence}
\end{equation}
so both $\rho$ and $\log\rho$ vary with $s$.

Consider the two-node SCM
\begin{equation*}
    F_1(s)=s,
    \qquad
    F_2(s,u)=\int_0^u\rho(s,t)\,\dif t
    \label{eq:spike-scm}
\end{equation*}
with graph $1\to2$ and identity decoder.  Positivity and
\eqref{eq:spike-fibre-normalization} make $u\mapsto F_2(s,u)$ a smooth
increasing diffeomorphism from $(0,1)$ onto the fixed interval $(0,1)$ for
every $s$.  The triangular map $F=(F_1,F_2)$ is therefore a smooth global
diffeomorphism of the open square: its inverse is
$(z_1,z_2)\mapsto(z_1,\psi(z_1,z_2))$, where $\psi$ is the unique solution of
$F_2(z_1,\psi)=z_2$ and is smooth by the implicit function theorem.  To verify
that the edge is active, suppose for contradiction that
$\partial_sF_2\equiv0$.  Smoothness permits differentiation with respect to
$u$, which would give
    \begin{equation*}
        0=\partial_u\partial_sF_2(s,u)
         =\partial_s\partial_uF_2(s,u)
         =\partial_s\rho(s,u)
         \qquad\text{for every }(s,u).
    \end{equation*}
This contradicts \eqref{eq:spike-density-genuine-dependence}.  Hence
$\partial_sF_2\not\equiv0$; the edge $1\to2$ is structurally active, and the
same nonzero response verifies TRF for the unique possible active non-sink.

Use two labeled environments that target nodes $1$ and $2$ separately, with
uniform replacement densities.  Their signatures are distinct and nonzero,
and the induced paired densities are positive on their complete support
relations.  For the node-$1$ environment, let $\xi_1$ be the uniform
replacement.  The counterfactual endogenous variables and their factual
residual inverse satisfy
\begin{align*}
    Z_1^{(1)}=\xi_1,
    \quad Z_2^{(1)}=F_2(\xi_1,U_2),
    \quad V_1^{(1)}=\xi_1,
    \quad V_2^{(1)}=U_2.
\end{align*}
The last equality follows from injectivity of $F_2(\xi_1,\cdot)$.  Thus the
source coordinates $(U_1,U_2,\xi_1)$ have unit density and parametrize the
whole relation $V_2^{(1)}=U_2$, proving positive intrinsic density for this
environment.

For the node-$2$ environment, let $\xi_2$ be its uniform replacement.  Here
$V_1^{(2)}=U_1$ and the target residual is the unique solution of
$F_2(U_1,V_2^{(2)})=\xi_2$.
Changing variables from $\xi_2$ to $v_2$ has positive derivative
$\partial_{v_2}F_2(U_1,v_2)=\rho(U_1,v_2)$.  Hence the intrinsic density in
the free support coordinate $v_2$ is $\rho>0$.  In this node-$2$ environment,
the residual density ratio is exactly
\begin{equation*}
    r_{e_2}(s,t)=\rho(s,t).
    \label{eq:spike-environment-ratio}
\end{equation*}
On the transverse fiber $t=1/2$,
\begin{equation*}
    A(s)
    = \int_0^1 \exp\left(-\frac{(z-\frac12)^2}{s^4}\right)\,\dif z
    \xlongequal{x=z-\frac12}
    \int_{-1/2}^{1/2} e^{-x^2/s^4}\,\dif x
    \leq \int_{\R} e^{-x^2/s^4}\,\dif x
    = \sqrt{\pi}\,s^2.
\end{equation*}
and hence
\begin{align*}
    \int_0^1r_{e_2}(s,\tfrac12)\,\dif s
    =\int_0^1\rho(s,\tfrac12)\,\dif s
    \geq
      \frac{\varepsilon}{\sqrt{\pi}}
      \int_0^1\frac{1}{s^2}\,\dif s
    =\infty.
\end{align*}
Thus the pointwise formula for the conditional density of $u_1$ given
$u_2=\tfrac12$ is undefined even though every primitive model assumption is
satisfied.  Meanwhile,
\begin{equation*}
    \int_0^1\int_0^1\rho(s,t)\,\dif t\,\dif s=1,
\end{equation*}
so \Cref{lem:conditional-cdf-class} gives a finite conditional normalizer for
almost every $u_2$.  The exceptional fiber has zero measure, and the
conditional-law class, a.e. identity test, and a.e. foliation test remain well
defined.  The construction separates joint integrability from pointwise fiber
normalizability.  Moreover,
\eqref{eq:spike-density-genuine-dependence} gives
$\partial_s\log\rho\not\equiv0$, so
\Cref{lem:conditional-identity-score} makes node $1$ fail the non-target
identity, whereas the true sink $2$ has the continuous target representative
$C_{2,{e_2}}=F_2$.

\paragraph{Disconnected conditional support.}
\label{app:disconnected-support}

Connected conditional-CDF fibers turn the differential wedge test into a
global statement.  On the disconnected domain
\begin{equation*}
    \mathcal D=((-2,-1)\cup(1,2))\times(0,1),
\end{equation*}
let $D(x,u)=u$, and set $C(x,u)=u$ on the left component and
$C(x,u)=u^2$ on the right component.  Both functions have positive
$u$-derivative in the interior and the conditional-CDF boundary values.  On
the left component,
$\dif C=\dif u,~ \dif D=\dif u,$
whereas on the right component,
$\dif C=2u\,\dif u,~ \dif D=\dif u.$

Thus, on both components, $\dif C\wedge\dif D=0.$ Now take
        $ x_L=(-3/2,1/2), x_R=(3/2,1/2). $
        
They lie in different connected components and satisfy
\begin{equation*}
    D(x_L)=D(x_R)=\frac12,
    \qquad
    C(x_L)=\frac12,
    \qquad
    C(x_R)=\frac14.
\end{equation*}
If a global scalar $\Gamma$ with $C=\Gamma\circ D$ existed, it would have to
satisfy simultaneously $\Gamma(1/2)=1/2$ and $\Gamma(1/2)=1/4$, a
contradiction.  Thus the differential criterion requires the connected-fiber
hypothesis to imply a global composition; the main a.e. foliation definition
tests that global composition directly.

\end{document}